\documentclass{article}
\usepackage{ArXiv}

\usepackage{amsmath,amsfonts,bm}

\def\eqref#1{(\ref{#1})}

\def\1{\bm{1}}

\def\vxi{{\bm{\xi}}}

\def\va{{\bm{a}}}
\def\vb{{\bm{b}}}
\def\vc{{\bm{c}}}

\def\ve{{\bm{e}}}

\def\vh{{\bm{h}}}

\def\vm{{\bm{m}}}

\def\vo{{\bm{o}}}
\def\vp{{\bm{p}}}
\def\vq{{\bm{q}}}

\def\vs{{\bm{s}}}

\def\vv{{\bm{v}}}

\def\vx{{\bm{x}}}
\def\vy{{\bm{y}}}
\def\vz{{\bm{z}}}

\DeclareMathAlphabet{\mathsfit}{\encodingdefault}{\sfdefault}{m}{sl}
\SetMathAlphabet{\mathsfit}{bold}{\encodingdefault}{\sfdefault}{bx}{n}

\usepackage{hyperref}
\usepackage{url}
\usepackage{xurl}
\usepackage{graphicx} 
\usepackage{tabularx}

\usepackage{amsmath}
\usepackage{amsfonts}
\usepackage{amssymb}
\usepackage{caption}
\usepackage{subcaption}

\usepackage{booktabs}
\usepackage[table]{xcolor}
\usepackage{multirow}

\usepackage{tcolorbox}
\usepackage{balance}

\usepackage{amsthm}
\newtheorem{definition}{Definition}
\newtheorem{proposition}[theorem]{Proposition}
\newtheorem{assumption}[theorem]{Assumption}
\newtheorem{example}[theorem]{Example}

\newcommand{\norm}[1]{\lVert #1\rVert}

\usepackage{placeins}
\usepackage{comment}
\usetikzlibrary{positioning,arrows.meta,fit,calc,decorations.pathreplacing}

\newcommand{\MtwoM}{M2M}
\newcommand{\ABMt}{\texorpdfstring{\ensuremath{\text{ABM}_{\text{tar}}}}{ABM-tar}}
\newcommand{\ABMm}{\texorpdfstring{\ensuremath{\text{ABM}_{\text{mis}}}}{ABM-mis}}

\title{Micro-Level Inductive Bias Enables Macro-Level Learning of Neural Agent-Based Models}

\author{%
\authbox{Matteo Tusoni}{Sapienza University of Rome}\hfil
\authbox{Aldo Glielmo\textdagger}{Banca d'Italia}\hfil
\authbox{Andrea Coletta\textdagger}{Banca d'Italia}\hfil
\authbox{Nicholas Bishop}{University of Oxford}\par\vspace{1.2em}
\authbox{Novella Bartolini}{Sapienza University of Rome}\hfil
\authbox{Anisoara Calinescu}{University of Oxford}\hfil
\authbox{Michael Wooldridge}{University of Oxford}}

\hypersetup{
  pdftitle={Micro-Level Inductive Bias Enables Macro-Level Learning of Neural Agent-Based Models},
  pdfauthor={Matteo Tusoni, Aldo Glielmo, Andrea Coletta, Nicholas Bishop, Novella Bartolini, Anisoara Calinescu, Michael Wooldridge}
}

\begin{document}

\makefrontpage

\begin{abstract}
Agent-based models (ABMs) explain macroscopic dynamics through the behavior and interactions of individual agents. Classical ABMs rely on hand-designed behavioral rules; Neural ABMs replace them with flexible neural networks. This flexibility comes at a cost: when only aggregate observations are available, many distinct agent-level behaviors can reproduce the same macroscopic dynamics. 
To guide the choice among these behaviors, we introduce Micro-to-Macro (M2M), a two-stage framework for learning Neural ABMs from aggregate data. M2M first pretrains the neural behavioral rule on micro-level trajectories simulated by a classical ABM, and then fine-tunes the full model end-to-end on the observed macro-level dynamics. 
Crucially, the classical ABM does not need to be correctly specified.
We show that macro-level calibration alone can under-identify agent behavior and that pretraining provides an inductive bias that selects among macro-compatible solutions. Fine-tuning corrects, to first order, the components of the pretrained policy's error that are observable through the aggregates. We give theoretical guarantees on the accuracy of the learned agent behavior.
In our main experiments on Schelling segregation, Chiarella financial markets, and predator--prey models with deliberately misspecified pretraining rules, M2M achieves comparable or better macro-level predictive accuracy while recovering substantially more accurate agent-level behavior than macro-only training.
These results show how misspecified classical ABMs can provide a useful inductive bias for learning flexible ABMs from aggregate observations.
\end{abstract}

\begingroup
\renewcommand{\thefootnote}{\textdagger}
\footnotetext{The views expressed in this paper are those of the authors and do not necessarily reflect those of Banca d'Italia.}
\let\thefootnote\relax
\endgroup

\section{Introduction}
Agent-based models (ABMs) are computational tools increasingly used to study and simulate complex systems bottom-up, by modeling the behavior of their constituent units~\cite{gilbert2019agent,farmer2009economy}. An ABM describes a system at the micro level, in terms of individual agents, their behaviors, and their interactions; the macro dynamics we typically observe emerge from simulating it forward in time~\cite{railsback2019agent}.
In financial markets, for example, the actions and interactions of many individual traders drive price dynamics~\cite{bouchaud2018trades}. As in most complex systems, however, we can typically observe only the resulting macro phenomena (e.g., the price path), and not the individual actions that produced them~\cite{fagiolo2019validation,potluru2023synthetic}.
This raises a fundamental challenge for researchers, as the true data-generating process is often unobservable, and thus building an ABM usually requires substantial effort and domain expertise~\cite{windrum2007empirical}.

Traditionally, researchers restrict the degrees of freedom of an ABM by fixing a set of hand-designed behavioral rules and estimating only a handful of parameters from real data. This strong inductive bias is what makes calibration against aggregate data tractable~\cite{lamperti2018abmcalibration,platt2020comparison,benedetti2022black,dyer2024blackbox,andelfinger2023towards,chopra2023differentiable}. However, if the hand-designed rule does not match the true data-generating process, calibration can fail, yielding an inaccurate model of the underlying system.
Recently, several works have proposed to replace the fixed rules of ABMs with a neural network that maps an agent's local state to its action~\cite{monti2020learning,coletta2022learning,monti2023learning,douven2025social,cozzi2025gdnabm}. Although developed independently and for different domains, these models share a common structure, which we formalize as a single class of \emph{Neural Agent-Based Models} (Neural ABMs; Definition~\ref{def:neural_abm}). Neural ABMs give up the strong inductive bias in exchange for flexibility, learning arbitrary interaction rules directly from data. In practice, however, they require abundant micro-level observations of agent behavior, which is exactly what is missing in most settings of interest.
On the other hand, aggregate data alone may not identify individual behavior: many individual policies can explain the same aggregate trajectory, so training on aggregates can yield policies that reproduce the aggregate statistics without resembling any plausible individual behavior.

\begin{figure*}[t]
    \centering
    \includegraphics[width=\textwidth]{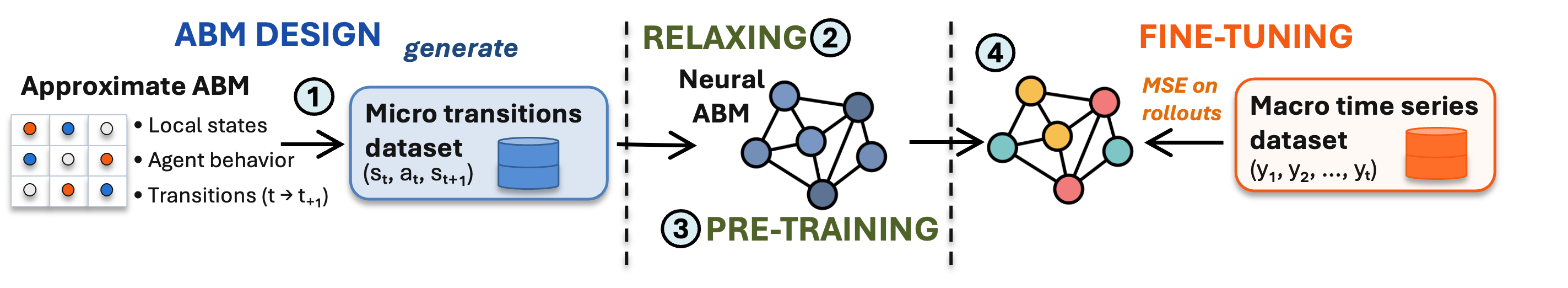}
    \caption{Overview of the \MtwoM{} pipeline. (1) A classical, possibly misspecified ABM generates micro-level transitions; (2) its behavioral rule is relaxed into a neural network; (3) the resulting Neural ABM is pre-trained on the micro transitions; (4) it is fine-tuned end-to-end on the target macro time series.}\label{fig:framework}
\end{figure*}

We show that the missing micro-level information can be supplied by the very models that Neural ABMs are meant to replace. Given aggregate observations of a system, our framework (Figure~\ref{fig:framework}) starts from a classical ABM, either adapted from a related system or designed ad hoc, and relaxes its hand-designed behavioral rule into a neural network with the same inputs, outputs, and interaction structure, so that the resulting Neural ABM generalizes the classical one.
We then train the Neural ABM in two stages. We first \emph{pretrain} the neural policy by imitation on micro transitions simulated by the classical ABM, which provides the behavioral inductive bias that macro data lack, and then \emph{fine-tune} it end-to-end on the observed aggregates by backpropagating through the differentiable multi-step rollout.

Pretraining on a \emph{misspecified} ABM can still provide an inductive bias that guides macro fine-tuning toward more accurate agent behavior than either pretraining alone or macro-only training. We give sufficient conditions that depend on the pretrained policy's error along directions to which the aggregates are insensitive, with a margin for nonlinear effects. Fine-tuning corrects the portion of the pretrained policy's error visible in the macro data and inherits the remaining portion to first order.

Since individual actions are not observable in many real systems, the agent-level accuracy of a model trained on aggregate data cannot be measured on real data; we therefore measure which behavior is selected in controlled settings where the true micro behavior is known by construction.
We test our claim on three ABMs with different interaction structures: a Schelling segregation model~\cite{schelling1971dynamics}, where agents interact locally on a lattice, a Chiarella financial market~\cite{chiarella1992dynamics}, where heterogeneous traders interact through a centralized exchange, and a predator--prey model, where predators and prey interact locally in space.
In all cases, the pretraining ABM is deliberately misspecified with respect to the system generating the macro target, and we compare three methods: \emph{Pre-trained}, a neural policy trained only on the micro data of the misspecified ABM; \emph{Macro-only}, a baseline that learns the focal behavioral rules from macro data; and \emph{Micro-to-Macro} (\emph{\MtwoM{}}), our full \textit{pretrain}-then-\textit{fine-tune} pipeline.
Our pipeline achieves comparable or lower out-of-sample macro error while recovering substantially more accurate agent-level behavior.

We summarize our contributions as follows:
\begin{itemize}
    \item We propose a Micro-to-Macro (M2M) framework, which pretrains a Neural ABM on imperfect, possibly misspecified, micro-level data and then fine-tunes it end-to-end on macro observations.
    \item We formalize a common class of \emph{Neural ABMs} and show that macro data alone can under-identify their behavior. We characterize how the inductive bias introduced by pretraining guides solution selection and give sufficient conditions for fine-tuning to improve on pretraining alone and macro-only training.
    \item We validate our claim on three models, Schelling, Chiarella, and predator--prey, where our approach improves probabilistic predictions of agent behavior over both baselines; we release our framework and simulators.
\end{itemize}

\section{Related work}
\label{sec:related}

In traditional agent-based models, the behavioral rule of each agent is specified by the modeler, and only its parameters are estimated \citep{schelling1971dynamics,epstein1996growing}. 
This hard-coded rule provides a strong inductive bias, and it is what makes calibration against \emph{aggregate} data tractable, as the parameter space is relatively low-dimensional and can sometimes be identified from a few macroscopic variables.
A large literature exploits this, calibrating fixed-rule ABMs to aggregate observations via surrogate models \citep{lamperti2018abmcalibration,glielmo2023reinforcement}, simulation-based and black-box Bayesian inference \citep{platt2020comparison,benedetti2022black, dyer2024blackbox}, and, more recently,
gradients propagated through the simulation itself
\citep{andelfinger2023towards,chopra2023differentiable,dyer2023gradient}.
Differentiable ABMs improve the calibration efficiency, but do not change the fixed-rule approach \citep{quera2023challenges}.

However, calibration can only search within the family defined by the hand-designed rule: when this rule is misspecified, no parameter value reproduces the true dynamics, and the estimated parameters absorb the structural error, fitting the aggregates with distorted agent-level behavior.
More efficient estimators do not remove this limitation, since it lies in the model class rather than in the optimizer.

A growing body of work replaces the behavioral rule itself with a learned network while retaining the multi-agent structure of ABMs.
We collect these models under the name \emph{Neural ABMs} (Definition~\ref{def:neural_abm}): \citet{douven2025social} substitutes multilayer perceptrons for Hegselmann--Krause agents; \citet{cozzi2025gdnabm} learn per-agent stochastic decisions in Schelling and predator--prey models with graph diffusion networks, and
\citet{monti2023learning,monti2020learning} infer latent agent-level variables of housing and opinion-dynamics models. These models draw on learned simulators of interacting systems \citep{battaglia2016interaction,kipf2018neural,sanchezgonzalez2020learning} and on neural cellular automata \citep{mordvintsev2020growing}, all of which learn local update rules on particles, graphs, or grids. 

Neural ABMs drop the fixed behavioral rules, and with them the inductive bias that makes classical ABMs calibratable from macro data; existing work compensates by assuming abundant micro-level data, which is rarely available in practice.
We show that macro-only training of Neural ABMs can be under-identified and can settle on degenerate policies, and that pretraining \citep{pratt1991direct,yosinski2014transferable} on imperfect, even misspecified, micro-level data selects, among the policies compatible with the macro data, one with more accurate agent-level behavior.
\section{Background}
\label{sec:neural_abm}

\paragraph{Agent-based models.}
An ABM describes a system of $N$ agents evolving in discrete time. At step $t$ the system is in state $\vx_t$ (e.g.\ agent positions, wealth, or the market price), and each agent $i$ receives a local observation $\vs_{i,t}=o_i(\vx_t)$, which collects the variables it can perceive, such as its own state and that of its neighbors. Each agent then chooses an action $a_{i,t}$ according to a behavioral rule $\pi(a \mid \vs_{i,t})$, and the environment combines the actions of all agents into the next state,
\begin{equation}
\begin{aligned}
a_{i,t}&\sim\pi(\cdot\mid \vs_{i,t}),\qquad i=1,\dots,N,\\
\vx_{t+1}&=T\big(\vx_t,\va_t\big),
\end{aligned}
\label{eq:abm}
\end{equation}
where $T$ encodes the interaction structure (e.g.\ relocation on a lattice or price formation in a market). Only aggregate statistics $\vy_t=g(\vx_t,\va_t)$   of the system, such as a move rate or a price, are typically observed. In a \emph{classical} ABM the rule $\pi=\pi_\phi$ is designed by the modeler and depends on a few interpretable parameters $\phi$ (e.g.\ a satisfaction threshold), which are calibrated on the aggregate data.

\paragraph{Neural ABMs.}
The learned-behavior models reviewed in Section~\ref{sec:related} share a common form, which we formalize as a single class:

\begin{definition}[Neural ABM]
\label{def:neural_abm}
A Neural ABM is an ABM of the form~\eqref{eq:abm} in which the behavioral rule is a neural network $\pi_\theta(a\mid \vs)$ with weights $\theta$, while the observations $o_i$, the action space, and the environment transition $T$ are those of a classical ABM. Given a classical ABM with rule $\pi_\phi$, we call the Neural ABM obtained by replacing $\pi_\phi$ with $\pi_\theta$ its \emph{neural relaxation}.
\end{definition}

The neural relaxation therefore contains the classical ABM as a special case whenever the network is expressive enough to represent $\pi_\phi$, and can additionally represent rules that the modeler did not anticipate. When $T$ and $g$ are differentiable, or are made so through continuous relaxations of discrete actions, the whole rollout is differentiable in $\theta$, and the network can be trained either on micro-level data, by imitation of the agents' actions, or on macro-level data, by backpropagating a loss on the aggregates $\vy_t$ through the rollout.

\paragraph{Misspecification.}
Let $\pi^\star$ denote the true behavioral rule of the system that generates the macro data (the \emph{target} ABM), and $\pi_{\mathrm{pre}}$ the rule of the classical ABM used to generate the pretraining data. We call the pretraining ABM \emph{misspecified} when $\pi_{\mathrm{pre}}\neq\pi^\star$, i.e.\ when the modeler's rule differs from the true one, while observations, actions, and interaction structure are shared. Throughout, $\pi^\star(a\mid\vs)$ denotes the distribution of the agent's action \emph{conditional on the observation $\vs$ available to the network}. When the simulator updates agents sequentially but the network sees only a snapshot of the state, as in Schelling (Appendix~\ref{sec:schelling-spatial-environment}), this conditional distribution can be stochastic even if the underlying decision rule is deterministic; it is this snapshot-conditional object that our metrics and analysis target. We quantify the \emph{degree of misspecification} as the average total-variation (TV) distance between the action distributions of the two rules, over the states visited by the target system,
\begin{equation}
d_\pi(\pi_{\mathrm{pre}},\pi^\star)=\mathbb{E}_{\vs\sim\rho^\star}\,\mathrm{TV}\big(\pi_{\mathrm{pre}}(\cdot|\vs),\pi^\star(\cdot|\vs)\big),
\label{eq:misspecification}
\end{equation}
where $\rho^\star$ is the distribution of agent observations under the target ABM and $\mathrm{TV}(p,q)=\tfrac12\sum_a|p(a)-q(a)|=\max_{A}|p(A)-q(A)|\in[0,1]$, i.e.\ the largest difference between the probabilities that $p$ and $q$ assign to any set of actions $A$ (the definition and its Schelling estimator are given in Appendix~\ref{sec:metrics-misspecification}). For deterministic rules, \eqref{eq:misspecification} is simply the fraction of agents whose decision would differ under the two rules. In our experiments the target ABM is a variant of the pretraining ABM that changes its decision rule (Section~\ref{sec:results}), so the micro data used for pretraining are systematically wrong with respect to the target.

\section{Micro-to-Macro}
\label{sec:micro_to_macro}

\subsection{Training}
\label{sec:micro_to_macro_background}

Our approach uses micro-level supervision to provide a behavioral inductive bias before calibrating the model on macro-level observations. When the simulator supplies action labels, we use the agent transitions $\mathcal{D}_{\mathrm{micro}}=\{(\vs,a)\}$ to imitate the classical rule $\pi_{\mathrm{pre}}$ by minimizing the categorical cross-entropy,
\begin{equation}
\theta_{\mathrm{pre}} =
\arg\min_{\theta}\;
\mathbb{E}_{(\vs,a)\sim\mathcal{D}_{\mathrm{micro}}}
\big[-\log\pi_\theta(a\mid\vs)\big].
\label{eq:pretrain}
\end{equation}
This objective fits $\pi_{\mathrm{pre}}$ on the visited states.
We then fine-tune the same model on the macro-level observations $\mathcal{D}_{\mathrm{macro}}=\{\vy_t\}$. The only supervision in this stage is on the aggregates; in addition, the rollout is initialized from an observed initial state $\vx_0$, which is used as an input to the simulator but not as a training target. Starting from $\vx_0$, we roll out~\eqref{eq:abm} for $H$ steps with $\pi_\theta$ in place of the agents' rule, relaxing discrete actions into continuous ones, and collect the simulated aggregates in the \emph{macro map}
\begin{equation}
\Phi(\theta)=\big(\hat\vy_t(\theta)\big)_{t=1}^{H},
\quad
\hat\vy_t(\theta)=g(\hat\vx_t,\hat\va_t),
\label{eq:macro_map}
\end{equation}
and the macro loss compares these aggregates with the observed ones,
\begin{equation}
L(\theta) =
\frac12\sum_{t=1}^{H}\big\|\hat\vy_t(\theta)-\vy_t\big\|^2
=\frac12\big\|\Phi(\theta)-\vy\big\|^2 ,
\label{eq:finetune}
\end{equation}
with $\vy=(\vy_1,\dots,\vy_H)$ the observed aggregates; in practice we average over steps and rollout windows, which rescales the loss by a constant and leaves its minimizers unchanged. The fine-tuned weights $\theta_{\mathrm{ft}}$ are the output of gradient descent on $L$ \emph{initialized at $\theta_{\mathrm{pre}}$}. Since $L$ generally has many minimizers, $\theta_{\mathrm{ft}}$ is not determined by $L$ alone: which minimizer is reached depends on the initialization, and this dependence is the object of Section~\ref{sec:theory_main}.
The macro loss depends on $\theta$ only through $\Phi(\theta)$: any change of the weights that leaves the aggregates unchanged is invisible to it, which is the source of under-identification.
Chiarella uses trader actions and executed orders, with additional score supervision for fundamentalists. Schelling combines move labels with one-step lattice transitions, while predator--prey uses transitions between successive stages of the lattice update. The macro objectives also use model-specific observables, weights, and auxiliary terms (Appendices~\ref{app:schelling}, \ref{app:chiarella}, and~\ref{app:predprey}).

\subsection{Theory}
\label{sec:theory_main}

In this subsection, we provide the theoretical intuition behind our Micro-to-Macro framework, while the detailed statements, assumptions, and proofs are in Appendix~\ref{app:theory}.

Let $\theta$ be the weights of the Neural ABM, $\Phi(\theta)$ the macro map~\eqref{eq:macro_map}, and $\vb(\theta)$ its agent-level behavior on the target states, normalized so that $\norm{\vb(\theta)-\vb^\star}^2$ is the excess Brier risk with respect to the target rule. We assume that the network can represent the target, i.e.\ some weights $\theta^\star$ reproduce both its behavior and its macro data, but not that the classical ABM or the pretrained weights do. The key object is the set $K$ of \emph{macro-invisible} directions: weight changes that leave the aggregates unchanged to first order. The dimension of $K$ depends on how many independent constraints the full macro trajectory imposes.

Formally, $K$ is the kernel of the Jacobian of $\Phi$ at $\theta^\star$, so its dimension is at least $d-m$ for $d$ weights and $m$ scalar macro outputs (Appendix~\ref{app:theory}). Moving the weights along a direction in $K$ leaves the macro statistics, and hence the macro loss, unchanged to first order, but it can still change the agent-level behavior $\vb(\theta)$. For example, the same move rate can arise from different sets of moving agents. 
Macro data therefore cannot penalize behavioral errors along $K$ to first order: the error the initial weights have along these directions is approximately preserved by macro training, up to curvature terms that Appendix~\ref{app:theory} bounds explicitly (in the nonlinear case $K$ is defined by the Jacobian at $\theta^\star$, which can change along the trajectory). This mechanism underlies all three parts of the following result.

\begin{theorem}[Macro under-identification and the inductive bias of pretraining (informal)]
\label{thm:main}
Assume that the macro and behavior maps are smooth on a region of weights, that the macro loss satisfies a Polyak--\L{}ojasiewicz (PL) inequality on that region, and that it is minimized by gradient flow from an \emph{admissible} initialization, i.e.\ one close enough to the region's interior that the trajectory provably remains in it (the formal assumptions are stated in Appendix~\ref{app:theory-assumptions}). Then:
\begin{enumerate}
    \item[(i)] \emph{Macro data under-identify behavior:} if the macro Jacobian has locally constant rank and some direction in $K$ changes behavior, arbitrarily close to $\theta^\star$ there are weights that reproduce the target's macro statistics exactly but behave differently (Proposition~\ref{prop:underid}).
    \item[(ii)] \emph{The initialization selects the solution:} up to an explicitly bounded nonlinear remainder, the component of the final weight error along $K$ equals that of the initial error: macro calibration removes the component of the initial error that affects the aggregates and leaves the macro-invisible component unchanged (Theorem~\ref{prop:selection}).
    \item[(iii)] \emph{Pretraining on a misspecified rule can improve behavior.} \MtwoM{} has lower Brier risk than Pre-trained and lower Brier risk than Macro-only in expectation if the behavioral error retained from the pretrained initialization along $K$, \emph{plus a margin that bounds the nonlinear remainder}, is smaller than both the initial error of the pretrained policy and the error retained from random initialization \emph{minus its own remainder} (condition~\eqref{eq:th-benefit-cond}, Corollary~\ref{thm:benefit}). The pretrained policy's initial error is bounded above by $\sqrt{2d_\pi}+\varepsilon_{\mathrm{fit}}$, where $\varepsilon_{\mathrm{fit}}$ is the pretraining fitting error on the target states (Lemma~\ref{lem:tv}).
\end{enumerate}
\end{theorem}

The margins in (iii) matter in the nonlinear case. Example~\ref{ex:margin} in Appendix~\ref{app:theory} gives a smooth model satisfying all the assumptions in which fine-tuning increases excess Brier risk even though the pretrained initialization contributes zero leading-order error along $K$. For affine maps, the comparison of the leading terms is exact (Corollary~\ref{cor:affine}).

For Macro-only, the dependence on random initialization along $K$ can yield different policies across seeds that fit the same aggregates. The upper bound on the error of Pre-trained increases with misspecification. Up to curvature terms, \MtwoM{} inherits the behavioral error associated with the component of the pretrained weight error along $K$.

The guarantees above hold for admissible initializations, whose gradient-flow trajectories remain in the region where the PL inequality holds and reach a global minimum of the macro loss. A multi-step nonlinear rollout can introduce spurious minima outside this region. Pretraining can influence which basin macro calibration starts in. Corollary~\ref{prop:basin} gives a sufficient condition for convergence to a global minimum when the initialization's macro residual is small relative to its distance from the boundary of the region. Whether a pretrained policy satisfies this condition depends on its residual and the geometry of the loss.

\section{Experimental Setup}
\label{sec:setup}

On real data, typically only the macro outcome is observed, so a good macro fit cannot be distinguished from a correct micro mechanism. We therefore work in simulated environments where the true agent behavior is known. In each environment, a \emph{target} ABM (\ABMt{}) plays the role of the real system: only its macro statistics are used for training, and its agent-level actions are held out for evaluation. The pretraining micro data come from a deliberately misspecified ABM (\ABMm{}), whose behavioral rule differs from the target's.
\paragraph{Models.}
We run experiments on three ABMs with complementary interaction structures (Table~\ref{tab:models_overview}): Schelling segregation \citep{schelling1971dynamics}, where agents relocate on a lattice based on local satisfaction; the Chiarella market \citep{chiarella1992dynamics}, where fundamentalist, chartist, and noise traders interact through a shared market; and a predator--prey model, where two populations interact locally in space. The learned policies govern relocation in Schelling, fundamentalist and chartist decisions in Chiarella, and predator movement in predator--prey. Model definitions, misspecification scenarios, architectures, and training details are given in Appendices~\ref{app:schelling}, \ref{app:chiarella}, and~\ref{app:predprey}.

\begin{table}[!ht]
    \centering
    \footnotesize
    \renewcommand{\arraystretch}{1.2}
    \setlength{\tabcolsep}{3pt}
    \begin{tabular*}{\columnwidth}{@{\extracolsep{\fill}}lllll@{}}
        \toprule
        \textbf{Model} & \textbf{Interaction} & \textbf{Agent types} & \textbf{Field} & \textbf{Ref.} \\
        \midrule
        Schelling     & Local       & 3 (same rule) & Sociology & \cite{schelling1971dynamics} \\
        Chiarella     & Centralized & 3             & Economics & \cite{chiarella1992dynamics} \\
        Predator-Prey & Local       & 2             & Ecology   & \cite{lotka1920analytical,volterra1926fluctuations} \\
        \bottomrule
    \end{tabular*}
    \caption{Overview of the three ABMs used to instantiate our framework.}
    \label{tab:models_overview}
    \vspace{-1.2em}
\end{table}

\paragraph{Compared methods.}
The three neural methods share the same architecture and differ in how they are trained:
\begin{itemize}
    \item \emph{Pre-trained}: trained on micro data from \ABMm{} using the model-specific micro objective and evaluated directly on \ABMt{}.
    \item \emph{Macro-only}: the focal policies are initialized randomly and trained on the macro data of \ABMt{} through the differentiable rollout in~\eqref{eq:finetune}.
    \item \emph{Micro-to-Macro} (\emph{\MtwoM{}}, ours): the Pre-trained network fine-tuned on the macro data of \ABMt{} by minimizing the macro loss in~\eqref{eq:finetune}, i.e.\ the full two-stage pipeline of Section~\ref{sec:micro_to_macro_background}.
\end{itemize}
The three methods differ in which training stages they use for the focal policies. In Chiarella, both macro-trained methods initialize the noise-trader policy from Stage~A (Appendix~\ref{sec:chiarella-experimental-setup}). Target agent actions are used only for evaluation. Macro-only and \MtwoM{} use the same optimizer, learning rate, schedule, and macro-training budget. Fine-tuning uses no regularization toward the pretrained weights.

The code for all experiments is publicly available\footnote{\url{https://github.com/matteotusoni/Neural_ABM}}.

\paragraph{Metrics.}
For Schelling and Chiarella, we evaluate action predictions on held-out target states using classification metrics, the Brier score, and the Brier skill score (BSS). We also report joint classification for Chiarella using the most frequent action of each trader type at every step of an autonomous rollout (Appendix~\ref{sec:metrics-classification}).
For predator--prey, the direction Brier score compares predicted direction probabilities with the logged move direction. Hunting KL is the Kullback--Leibler divergence from a reference distribution built from \ABMt{} hunting scores to the model's destination distribution. We compute it only for eligible moves with at least one prey within Chebyshev distance $R$ of the source cell, excluding the source cell itself (Appendix~\ref{sec:metrics-predprey}).
At the macro level, we report mean absolute error (MAE) on the test data. Schelling and predator--prey use one-step predictions from observed states. The synthetic Chiarella experiment evaluates autonomous rollouts and reports relative MAE in the tables (Appendix~\ref{sec:metrics-macro-mae}). The real-data protocol is described in Appendix~\ref{app:real_stocks}.

\section{Results}
\label{sec:results}

\subsection{Schelling}

In the Schelling experiments, agents of three groups live on a lattice and relocate when they are not satisfied with their neighborhood. The misspecified pretraining ABM (\ABMm{}) and the target ABM (\ABMt{}) differ in how satisfaction is computed (the full specification of both ABMs is given in Appendix~\ref{app:schelling}): in \ABMm{} an agent is satisfied if at least $3$ of its $8$ nearest neighbors belong to its own group, whereas in \ABMt{} satisfaction is a distance-weighted count of same-group neighbors within radius $2$, so that closer neighbors matter more. 

The macro data are the move rates of \ABMt{}, overall and per group. We run the experiments on two grid sizes, $16\times16$ and $64\times64$. Evaluation is on held-out
\ABMt{} simulations that are never seen during training: during macro training the rollout starts
from the initial configuration and evolves autonomously, and at evaluation the learned move rule
is applied to each true \ABMt{} state $\vx_t$ of the test simulations and compared with
move labels inferred from consecutive snapshots. The predicted move rate is the mean
predicted move probability across agents (Appendix~\ref{sec:schelling-metrics}).

\begin{figure}[!t]
    \centering

    \hspace*{0.125\columnwidth}\includegraphics[width=0.745\columnwidth]{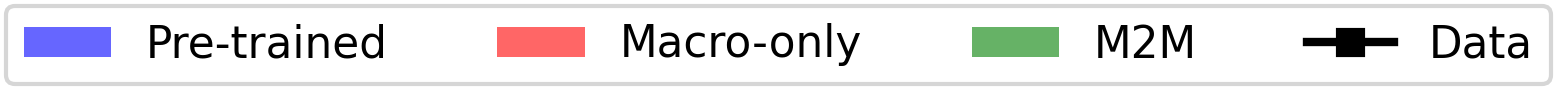}\\[0.05cm]

    \includegraphics[trim=0.5cm 0.5cm 0.5cm 0.7cm, clip, width=\columnwidth]{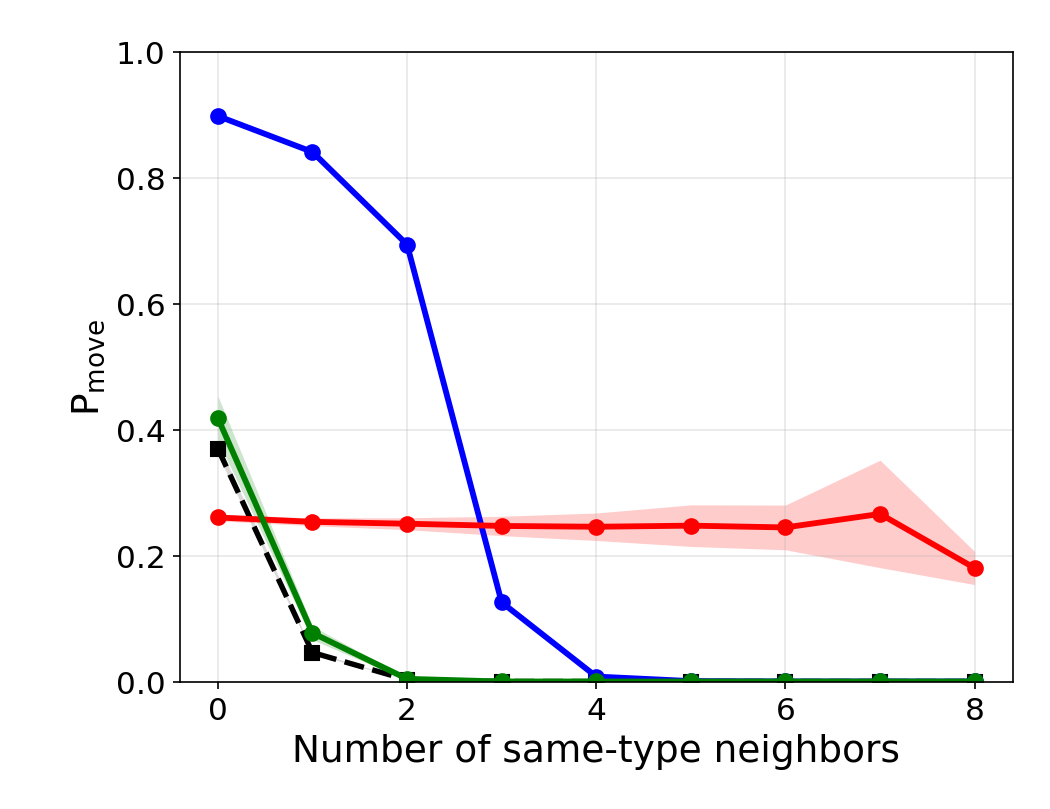}\\[0.1cm]
    \vspace{-0.2cm}
    \includegraphics[trim=0.5cm 1.9cm 0.5cm 0.3cm, clip, width=\columnwidth]{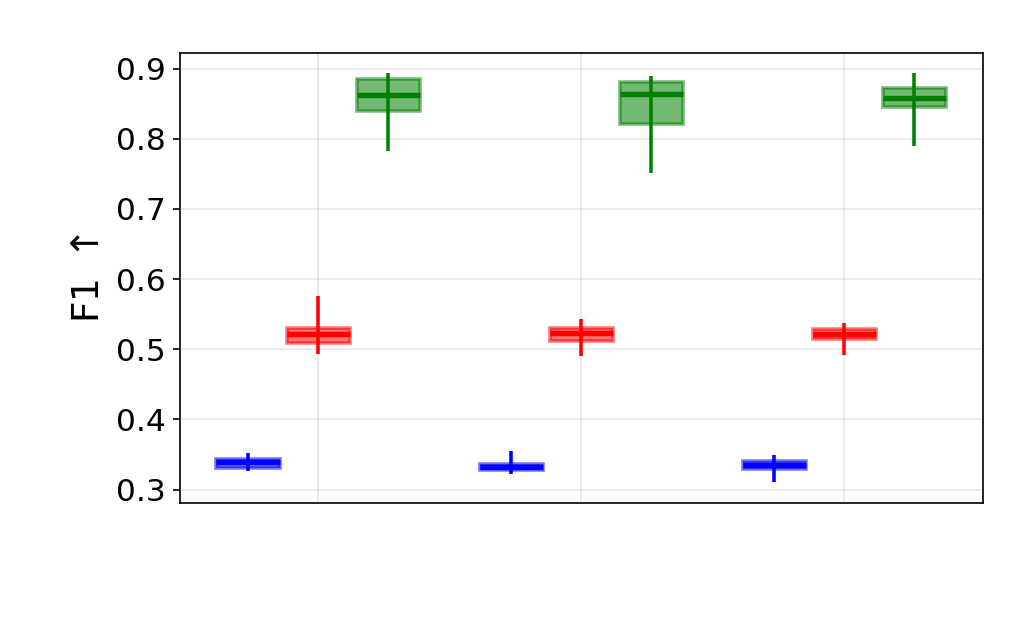}\\[-0.01cm]
    \includegraphics[trim=0.5cm 1.2cm .5cm 0.8cm, clip, width=\columnwidth]{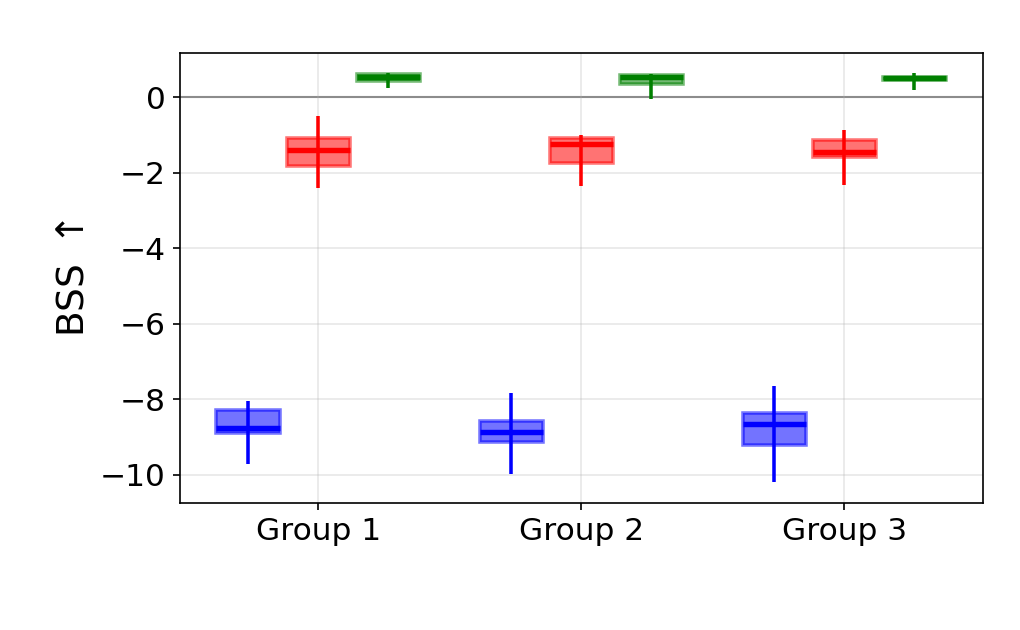}
    \caption{Schelling, $64\times64$ grid. The top panel groups agents by the number of same-type neighbors among the eight adjacent sites. It shows predicted move probabilities and the observed move frequency in \ABMt{} (Data). The middle and bottom panels show per-group macro-averaged F1 and Brier skill score across $15$ seeds (Appendix~\ref{sec:schelling-bss-mcc}).}
    \label{fig:main_schelling_results}
\end{figure}

Figure~\ref{fig:main_schelling_results} shows the results on the $64\times64$ grid: the move probability predicted by each method as a function of the number of same-type neighbors (top), and the per-group F1 and BSS (middle and bottom).
For Pre-trained, the predicted move probability falls sharply between two and three same-type neighbors, consistent with the threshold in \ABMm{}. It overpredicts moves on the target states. For Macro-only, the predicted probability varies little with neighbor count and its mean exceeds the observed move rate.
The mean predictions of \MtwoM{} follow the decline in the observed move frequency, with some overprediction at zero and one same-type neighbor. This curve averages over neighborhoods with the same count among the eight adjacent sites. The target rule also depends on the distances and group identities of agents farther away.
In each group, \MtwoM{} has the highest mean F1 and BSS. Only \MtwoM{} has positive mean BSS relative to the constant-frequency predictor.

\begin{table}[t]
\centering

\renewcommand{\arraystretch}{1.12}
\footnotesize
\setlength{\tabcolsep}{4pt}

\resizebox{\columnwidth}{!}{%
\begin{tabular}{@{}lccc@{}}
\toprule
\textbf{Metric} & \textbf{Pre-trained} & \textbf{Macro-only} & \textbf{\MtwoM{}} \\
\midrule

\multicolumn{4}{l}{\textit{$16\times16$ grid}} \\
MAE move rate $\downarrow$ & 0.464 $\pm$ 0.019 & 0.244 $\pm$ 0.021 & \textbf{0.024 $\pm$ 0.020} \\
F1 $\uparrow$                & 0.371 $\pm$ 0.019 & 0.544 $\pm$ 0.029 & \textbf{0.862 $\pm$ 0.034} \\
Bal.\ acc.\ $\uparrow$    & 0.700 $\pm$ 0.013 & 0.586 $\pm$ 0.039 & \textbf{0.902 $\pm$ 0.014} \\
Brier $\downarrow$         & 0.349 $\pm$ 0.015 & 0.132 $\pm$ 0.019 & \textbf{0.028 $\pm$ 0.009} \\
BSS $\uparrow$             & $-$5.402 $\pm$ 0.667 & $-$1.422 $\pm$ 0.409 & \textbf{0.496 $\pm$ 0.170} \\
\cmidrule(l){1-4}
\multicolumn{4}{l}{\textit{$64\times64$ grid}} \\
MAE move rate $\downarrow$ & 0.486 $\pm$ 0.005 & 0.212 $\pm$ 0.011 & \textbf{0.012 $\pm$ 0.004} \\
F1 $\uparrow$                & 0.335 $\pm$ 0.004 & 0.521 $\pm$ 0.011 & \textbf{0.850 $\pm$ 0.024} \\
Bal.\ acc.\ $\uparrow$    & 0.692 $\pm$ 0.003 & 0.521 $\pm$ 0.010 & \textbf{0.886 $\pm$ 0.012} \\
Brier $\downarrow$         & 0.364 $\pm$ 0.004 & 0.091 $\pm$ 0.009 & \textbf{0.020 $\pm$ 0.004} \\
BSS $\uparrow$             & $-$8.772 $\pm$ 0.287 & $-$1.440 $\pm$ 0.247 & \textbf{0.472 $\pm$ 0.096} \\

\bottomrule
\end{tabular}%
}
\caption{Summary of Schelling results at the two grid sizes. Mean $\pm$ standard deviation over $15$ seeds; best value per row (within each grid size) in bold.}
\label{tab:schelling_summary_main}
\end{table}

Table~\ref{tab:schelling_summary_main} summarizes the results on held-out test simulations. At both grid sizes, \MtwoM{} outperforms both baselines on the micro metrics and gives the smallest move-rate error when evaluated on the true target states. Pre-trained transfers poorly to \ABMt{} on its own, and Macro-only predominantly predicts stays after thresholding at $0.5$. Its balanced accuracy is $0.586$ on the smaller grid and $0.521$ on the larger grid (chance level $0.5$). Per-group and per-metric results are reported in Table~\ref{tab:Sh_all_metrics} in Appendix~\ref{app:schelling}.

\paragraph{Robustness to the degree of misspecification.}
We keep the pretraining rule fixed and vary the target population size, satisfaction threshold, and distance-decay exponent. For each configuration, we estimate misspecification by the fraction of target agent observations on which the two satisfaction rules disagree (Appendix~\ref{sec:schelling-ablation}).

\begin{figure}[t]
    \centering
    \makebox[\columnwidth]{\hspace{0.11\columnwidth}\includegraphics[width=0.69\columnwidth]{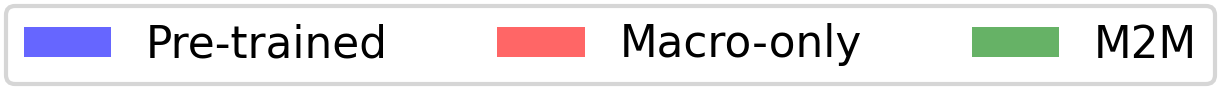}}

    \vspace{0.05cm}

    \includegraphics[trim=0 44.2bp 463.7bp 0, clip, width=\columnwidth]{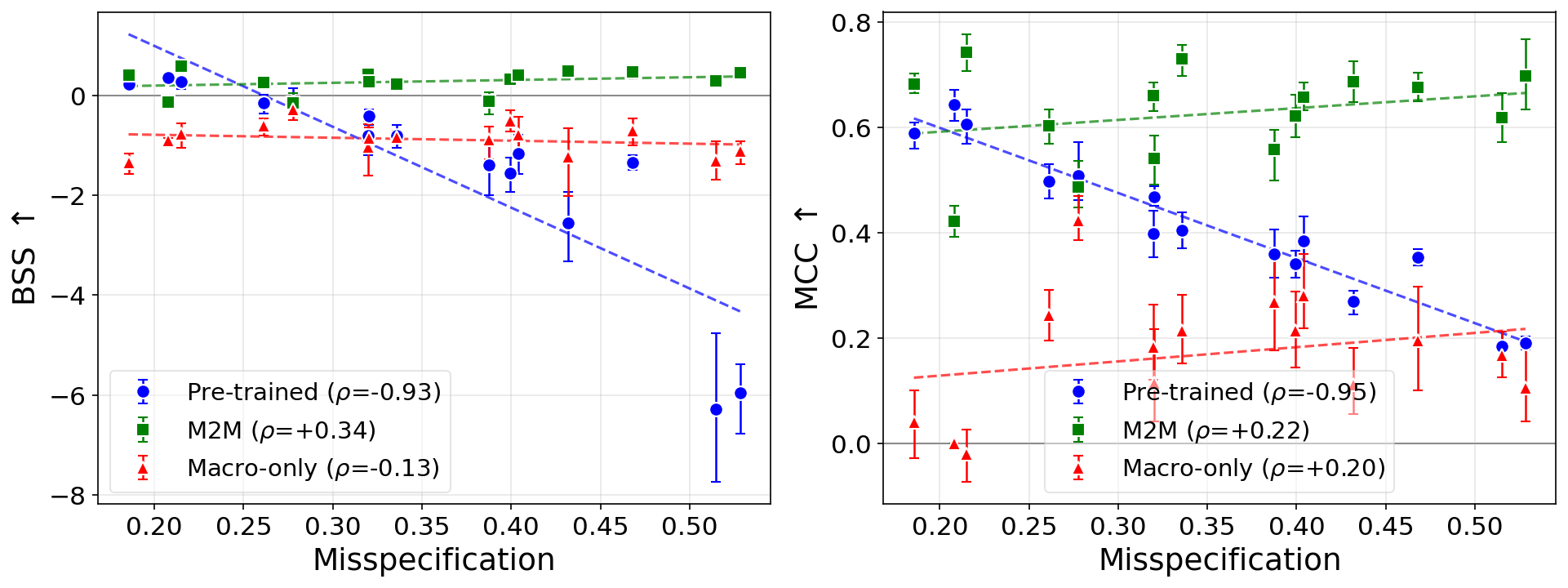}\\[-0.05cm]
    \includegraphics[trim=458.4bp 0 0 0, clip, width=\columnwidth]{Plots/Schelling/Ablation/plots/misspecification_skill.png}
    \caption{Schelling ablation: Brier skill score (top) and MCC (bottom) versus the fraction of target agent snapshots on which the two satisfaction rules disagree~\eqref{eq:schelling_rule_disagreement}. Each point represents one method on one target configuration. Error bars are $95\%$ percentile intervals from $2000$ bootstrap resamples of whole test trajectories. Dashed lines show least-squares fits. Spearman's $\rho$ is the Pearson correlation between the ranks of the scores and rule disagreement across configurations.}
    \label{fig:misspecification_gain}
\end{figure}

On the $15$ sampled targets, \MtwoM{} scores higher than Macro-only on both BSS and MCC in every configuration and higher than Pre-trained on both metrics in $13$ (Figure~\ref{fig:misspecification_gain}). Pre-trained scores higher at rule disagreements of $0.208$ and $0.278$. Across targets, disagreement is strongly negatively correlated with Pre-trained BSS and MCC (Spearman $\rho=-0.93$ and $-0.95$), while the corresponding correlations for \MtwoM{} are $0.34$ and $0.22$. \MtwoM{} has negative BSS on three targets and positive MCC on all $15$ (Table~\ref{tab:schelling_ablation_all_metrics} reports averages across configurations).

\begin{figure*}[t]
\centering
\includegraphics[width=0.4\textwidth]{Plots/legend.png}

\vspace{0.1cm}

\begin{minipage}[c]{0.66\textwidth}
\centering
\includegraphics[trim=0 0.75cm 0 0, clip,width=\linewidth]{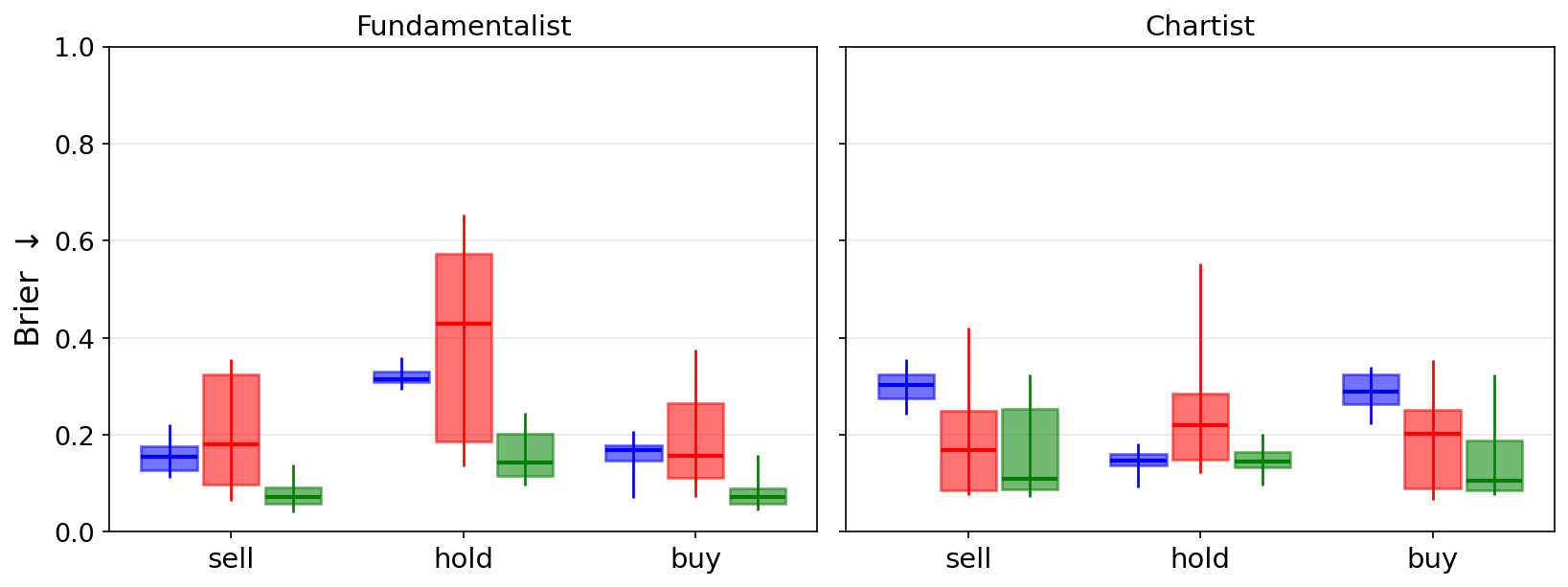}\\
\vspace{0.05cm}
\includegraphics[trim=0 0 0 0.65cm, clip, width=\linewidth]{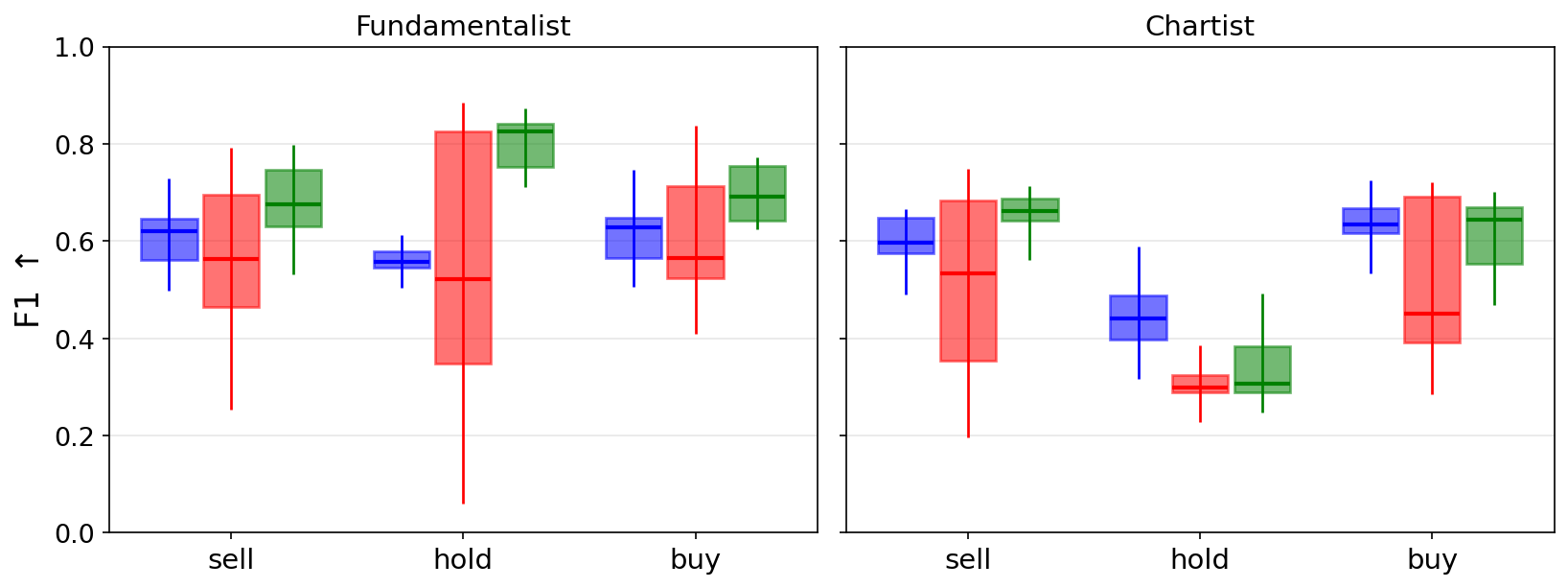}
\end{minipage}\hfill
\begin{minipage}[c]{0.31\textwidth}
\centering
\vspace{-0.15cm}
\includegraphics[trim=0.75cm 1.4cm 0.4cm 0.6cm, clip, width=\linewidth]{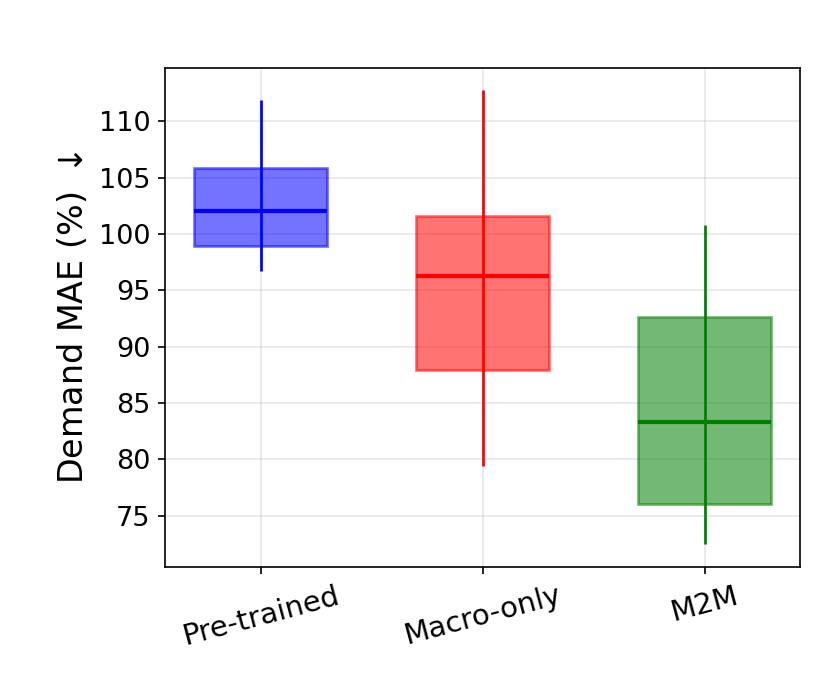}\\[0.1cm]
\vspace{-0.25cm}
\includegraphics[trim=0.75cm 0.4cm 0.4cm 1cm, clip, width=\linewidth]{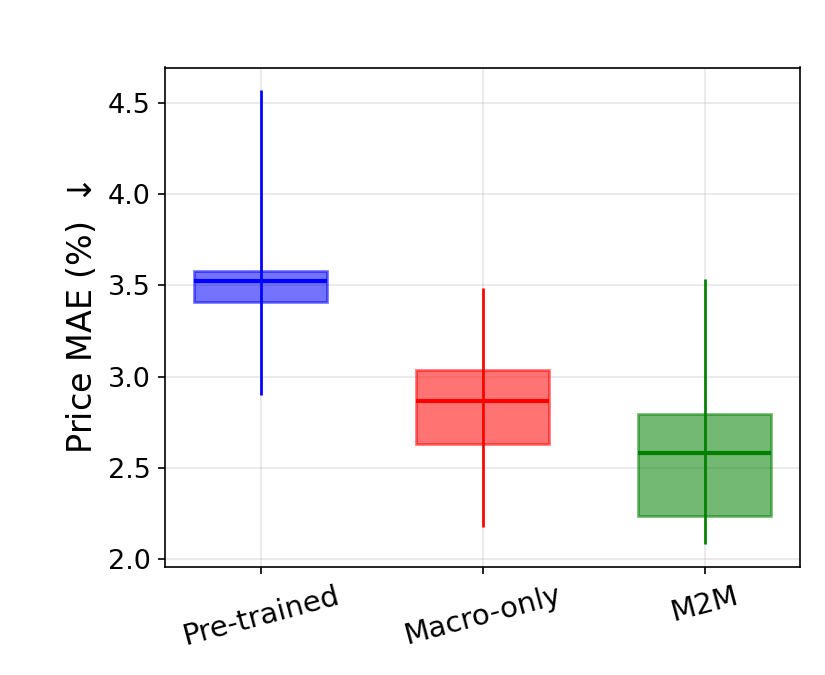}
\end{minipage}

\caption{Chiarella. Left: Brier score (top, lower is better) and F1 (bottom, higher is better) for each action of fundamentalists and chartists. Right: relative MAE (\%) of aggregate signed demand (top) and price (bottom) for rollouts initialized at the start of the test segment. Table~\ref{tab:chiarella_summary_main} evaluates rollouts initialized at the start of each run.}
\label{fig:main_chiarella_results}
\end{figure*}

\subsection{Chiarella}

In the Chiarella market, fundamentalists trade on the deviation of the price from its fundamental value, chartists on the recent trend, and noise traders at random; at each step every trader sells, holds, or buys, and the aggregate demand moves the price. \ABMm{} and \ABMt{} differ in the decision rules (the full specification of both ABMs is given in Appendix~\ref{app:chiarella}, and a side-by-side comparison in Table~\ref{tab:chiarella_comparison}): in \ABMm{} chartists are linear trend followers, whereas in \ABMt{} they follow a non-monotone take-profit rule that no choice of the linear rule's parameters can reproduce; fundamentalists are also more inert in \ABMt{}, with a wider inaction band. The macro data are the price and the traded volume of \ABMt{}. Both the chartist and the fundamentalist rules are learned. In Appendix~\ref{sec:chiarella-results-bothtraders} we also report a classical calibration of \ABMm{} on the macro data of \ABMt{}.

Among the neural methods, \MtwoM{} has the lowest mean errors for price and traded volume, though the price differences are small relative to the spread across seeds (Table~\ref{tab:chiarella_summary_main}). The calibrated classical ABM fits price more closely but has the largest volume error (Appendix~\ref{sec:chiarella-results-bothtraders}). Figure~\ref{fig:main_chiarella_results} shows the errors in price and signed demand when the rollout starts at the beginning of the test segment.

At the agent level, \MtwoM{} has the lowest Brier score for both trader types. For fundamentalists it also has the highest F1 on each action, with the largest gain on hold. For chartists, \MtwoM{} improves the probability estimates for buys and sells, while hold remains difficult for all methods and Pre-trained retains the highest overall F1 (Figure~\ref{fig:main_chiarella_results} and Table~\ref{tab:chiarella_summary_main}).

\begin{table}[t]
\centering

\renewcommand{\arraystretch}{1.12}
\footnotesize
\setlength{\tabcolsep}{4pt}

\resizebox{\columnwidth}{!}{%
\begin{tabular}{lccc}
\toprule
\textbf{Metric} & \textbf{Pre-trained} & \textbf{Macro-only} & \textbf{\MtwoM{}} \\
\midrule

\multicolumn{4}{l}{\textit{Macro-quantity MAE $\downarrow$}} \\
Total volume (\%)      & 69.37 $\pm$ 8.16 & 60.91 $\pm$ 12.50 & \textbf{52.64 $\pm$ 7.47} \\
Price (\%)           & 4.03 $\pm$ 0.36 & 4.04 $\pm$ 0.95 & \textbf{3.67 $\pm$ 0.41} \\
\cmidrule(l){1-4}
\multicolumn{4}{l}{\textit{Fundamentalist classification}} \\
F1 $\uparrow$       & 0.595 $\pm$ 0.027 & 0.575 $\pm$ 0.174 & \textbf{0.727 $\pm$ 0.047} \\
TNR $\uparrow$      & 0.831 $\pm$ 0.008 & 0.808 $\pm$ 0.064 & \textbf{0.865 $\pm$ 0.025} \\
Brier $\downarrow$ & 0.639 $\pm$ 0.038 & 0.808 $\pm$ 0.391 & \textbf{0.316 $\pm$ 0.100} \\
BSS $\uparrow$     & $-$0.291 $\pm$ 0.153 & $-$0.662 $\pm$ 0.866 & \textbf{0.365 $\pm$ 0.194} \\
\cmidrule(l){1-4}
\multicolumn{4}{l}{\textit{Chartist classification}} \\
F1 $\uparrow$       & \textbf{0.561 $\pm$ 0.032} & 0.446 $\pm$ 0.101 & 0.535 $\pm$ 0.023 \\
TNR $\uparrow$      & 0.782 $\pm$ 0.017 & 0.752 $\pm$ 0.047 & \textbf{0.786 $\pm$ 0.018} \\
Brier $\downarrow$ & 0.735 $\pm$ 0.062 & 0.623 $\pm$ 0.298 & \textbf{0.454 $\pm$ 0.163} \\
BSS $\uparrow$     & $-$0.162 $\pm$ 0.103 & 0.013 $\pm$ 0.481 & \textbf{0.281 $\pm$ 0.263} \\

\bottomrule
\end{tabular}%
}
\caption{Summary of Chiarella results. Mean $\pm$ standard deviation over $15$ seeds; best value per row in bold. F1 is macro-averaged over the actions (Sell/Hold/Buy). Macro MAEs are computed on the autonomous rollout; both MAEs are relative (\% of the mean absolute target value); classification metrics are computed on the true \ABMt{} test states.}
\label{tab:chiarella_summary_main}
\end{table}

\paragraph{Real stock data.}
We also apply the pipeline to real daily prices and volumes of $18$ large US stocks, using the Chiarella model with an earnings-based fundamental value (data, model specification, and full results are reported in Appendix~\ref{app:real_stocks}). Agent-level accuracy cannot be measured here, but qualitative implications of the selection mechanism that do not require ground truth can be examined empirically. We measure the reproducibility of the learned fundamentalist rule by its dispersion, the standard deviation across seeds of the buy-minus-sell response to the mispricing, averaged over mispricing deciles (Appendix~\ref{app:real_stocks}). Macro-only and \MtwoM{} have similar test price errors at both horizons. The fundamentalists' response to mispricing varies less across seeds under \MtwoM{} for every stock (Tables~\ref{tab:real_summary} and~\ref{tab:real_micro}).

\subsection{Predator--Prey}

In the predator--prey model, predators and prey move on a lattice and predators eat the prey they reach. \ABMm{} and \ABMt{} differ in the hunting rule of the predators.
In \ABMm{}, a predator moves toward the nearest prey
within its hunting radius and chooses a free neighbor uniformly if it
finds no target. In \ABMt{}, the predator scores each free neighbor with
a distance-decaying prey-density kernel, restricts the choice to
neighbors that hold prey whenever any are reachable, and chooses a free neighbor uniformly if all scores
are zero (Appendix~\ref{app:predprey}). Both rules choose uniformly among equally preferred destinations and keep the predator in place when no neighbor is free.
The macro data are the population counts and the per-step event counts of \ABMt{}.

\begin{table}[t]
\centering
\caption{Predator behavior and macro-level accuracy on the held-out distance-weighted \ABMt{} runs.
Values are reported as mean $\pm$ standard deviation across seeds. Best performance within each row is shown in bold.}
\label{tab:predatorprey_all_metrics}

\renewcommand{\arraystretch}{1.12}
\footnotesize
\setlength{\tabcolsep}{4pt}

\resizebox{\columnwidth}{!}{%
\begin{tabular}{lccc}
\toprule
\textbf{Metric} & \textbf{Pre-trained} & \textbf{Macro-only} & \textbf{\MtwoM{}} \\
\midrule
\multicolumn{4}{l}{\textit{Micro (predator)}} \\
Direction Brier score $\downarrow$ & 0.763 $\pm$ 0.038 & 0.711 $\pm$ 0.039 & \textbf{0.675 $\pm$ 0.038} \\
Hunting KL $\downarrow$ & 0.632 $\pm$ 0.063 & 0.448 $\pm$ 0.152 & \textbf{0.298 $\pm$ 0.101} \\
\midrule
\multicolumn{4}{l}{\textit{Macro}} \\
Prey count MAE $\downarrow$ & 1.491 $\pm$ 0.074 & 1.262 $\pm$ 0.061 & \textbf{1.257 $\pm$ 0.062} \\
Prey eaten MAE $\downarrow$ & 1.336 $\pm$ 0.127 & 1.060 $\pm$ 0.114 & \textbf{1.055 $\pm$ 0.115} \\
\bottomrule
\end{tabular}%
}
\end{table}

\noindent On held-out \ABMt{} runs, \MtwoM{} and Macro-only have similar MAEs for prey count and prey eaten per step. Across $15$ seeds, \MtwoM{} has the lowest mean direction Brier score and hunting KL among the three methods (Table~\ref{tab:predatorprey_all_metrics}).

\section{Limitations}
\label{sec:limitations}
Our quantitative evaluation of agent-level accuracy is restricted to simulated environments, since this is the only setting in which the true micro behavior is known; on real stock data (results in Appendix~\ref{app:real_stocks}) we can show that \MtwoM{} selects reproducible agent rules where Macro-only does not, but not that these rules are correct. Our notion of misspecification concerns only the behavioral rule: the pretraining ABM is assumed to share the observations, action space, and interaction structure $T$ of the target system, and a wrong interaction structure is not something micro pretraining can correct. The pipeline also requires a differentiable rollout, which for discrete actions relies on continuous relaxations, and its guarantees are local, holding exactly in the linearized model and up to curvature terms otherwise. The learned policy can inherit errors from pretraining along directions to which the aggregates are insensitive (Remark~\ref{rem:when-hurts}).

\section{Conclusions}
\label{sec:conclusion}

We formalized a common class of \emph{Neural Agent-Based Models} (Neural ABMs), that replace agent decision rules with neural networks and preserve the interaction structure of the original ABM.
We showed that learning Neural ABMs from aggregate observations alone can be under-identified: different agent-level policies can reproduce the same macro dynamics.
We use a classical ABM to provide an inductive bias, pretraining the neural policy on simulated micro-level transitions and then fine-tuning it end-to-end on the observed macro data.
Our analysis characterizes how this initialization selects among the policies compatible with the macro data, and gives sufficient conditions under which it yields lower behavioral risk than both the pretrained policy and macro-only training.

Across Schelling, Chiarella, and predator--prey systems with deliberately misspecified pretraining rules, this approach recovered substantially more accurate agent-level behavior than macro-only training with comparable or lower out-of-sample macro error.
These gains were obtained with the same optimizer and macro-training budget and without regularization toward the pretrained weights.
Even a misspecified ABM can supply behavioral information about aspects of the policy that the aggregates do not identify. Fine-tuning can then adjust the pretrained policy where the aggregates constrain it.

Future work includes transferring pretrained policies across related systems, diagnosing when misspecification in the pretraining rule affects poorly identified directions, and pretraining on data from multiple classical ABMs or from a combination of simulated and sparse real micro-level observations.

More broadly, Neural ABMs provide a way to combine the structural knowledge of classical ABMs with the flexibility of learned agent behavior.

\bibliography{references}
\balance{}

\clearpage
\onecolumn
\appendix

\clearpage
\section{Theory}
\label{app:theory}

This appendix studies how initialization affects macro calibration and the
behavior selected at convergence. We first characterize a sufficient
condition for local behavioral non-identifiability. We then derive an
endpoint expansion for Euclidean gradient flow, with explicit nonlinear
remainder bounds, and use it to compare the excess Brier risks of
Pre-trained, \MtwoM{}, and Macro-only. A final corollary gives a sufficient
condition for convergence within the region where the assumptions hold.

\subsection{Setting and assumptions}
\label{app:theory-definitions}
\label{app:theory-assumptions}

\paragraph{Observations, actions, and the two policies.}
Let $\mathcal S$ and $\mathcal A$ be the finite sets of local observations
$\vs$ and actions $a$ of an agent (Section~\ref{sec:neural_abm}). A policy
assigns to each observation $\vs$ a probability distribution over actions.
Two policies appear throughout:
\begin{itemize}
 \item the \emph{target rule} $\pi^\star(\cdot\mid\vs)$, i.e.\ the
   behavioral rule of the target ABM that generated the macro data. It is
   fixed and never observed directly;
 \item the \emph{learned policy} $\pi_\theta(\cdot\mid\vs)$, i.e.\ the
   neural network of the Neural ABM with weights $\theta\in\mathbb R^d$.
   It is the object being trained.
\end{itemize}
At the micro level, the goal is for $\pi_\theta$ to be close to $\pi^\star$.
All vector norms are Euclidean and all matrix norms are induced operator
norms.

\paragraph{Observation distribution.}
Not all observations are equally frequent, and behavioral errors are
weighted by how often agents encounter each observation. Let $\rho$ be a
probability distribution on $\mathcal S$, with $\rho(\vs)$ the frequency
of observation $\vs$ under the target ABM (denoted $\rho^\star$ in
Section~\ref{sec:neural_abm}, Eq.~\eqref{eq:misspecification}). We assume $\rho(\vs)>0$ for every
$\vs$, which only removes observations that never occur.

\paragraph{Behavior vector.}
To use linear-algebra tools, we stack the probabilities of a policy into a
single vector. For $p=|\mathcal S||\mathcal A|$, set
\[
 \vb(\theta)=
 \bigl(\sqrt{\rho(\vs)}\,\pi_\theta(a\mid\vs)\bigr)_{\vs,a}
 \in\mathbb R^p,
 \qquad
 \vb^\star=
 \bigl(\sqrt{\rho(\vs)}\,\pi^\star(a\mid\vs)\bigr)_{\vs,a}.
\]
Each entry is weighted by $\sqrt{\rho(\vs)}$ so that the squared Euclidean
distance between behavior vectors equals the $\rho$-weighted average of the
per-observation errors. Indeed, the \emph{behavioral error} is
\[
 \mathcal E(\theta)=\|\vb(\theta)-\vb^\star\|^2
 =\sum_{\vs}\rho(\vs)
   \|\pi_\theta(\cdot\mid\vs)-\pi^\star(\cdot\mid\vs)\|^2 .
\]
Hence $\vb$ turns the micro-level error into a Euclidean distance in
$\mathbb R^p$, and its Jacobian $D\vb(\theta)$ describes how a change of
the weights moves the behavior.

\paragraph{Brier risk.}
We write $X\sim q$ to mean that the random variable $X$ has distribution
$q$. Let $S\sim\rho$ be a random observation and, given $S$, let
$Y\sim\pi^\star(\cdot\mid S)$ be the action the target agent takes. With
$\ve_Y\in\mathbb R^{|\mathcal A|}$ the one-hot vector of $Y$, the
multiclass Brier risk of the learned policy is
\[
 \mathcal R_{\rm Br}(\theta)
 =\mathbb E\|\pi_\theta(\cdot\mid S)-\ve_Y\|^2 .
\]
Every risk below is evaluated under this fixed observation distribution.
Lemma~\ref{lem:brier} shows that $\mathcal R_{\rm Br}(\theta)$ and
$\mathcal E(\theta)$ differ only by a constant, so $\mathcal E$ is exactly
the excess Brier risk.

\paragraph{Region of analysis and macro loss.}
We fix an open convex set $U\subseteq\mathbb R^d$ of
weights, on which all the assumptions below are required to hold.
The macro map $\Phi:U\to\mathbb R^m$ collects the statistics used for
calibration (Eq.~\eqref{eq:macro_map}). Write $\vy^\star$ for the ideal target and
$\vy_{\rm obs}=\vy^\star+\vxi$ for the observed target, where
$\vxi\in\mathbb R^m$ is a fixed discrepancy. Define
\begin{equation}
 L_\xi(\theta)=\frac12\|\Phi(\theta)-\vy_{\rm obs}\|^2,
 \qquad L_{\star,\xi}=\inf_{\theta\in U}L_\xi(\theta).
 \label{eq:th-loss}
\end{equation}

\begin{assumption}[Fixed design and realizability]
\label{ass:realizability}
The observation weights, initial states, rollout horizons, supervised
statistics, normalizations, and any conditioned simulator randomness are
fixed. There is a reference parameter $\theta^\star\in U$ such that
\[
 \vb(\theta^\star)=\vb^\star,
 \qquad \Phi(\theta^\star)=\vy^\star.
\]
Fix one such parameter; uniqueness is not required. The reference
parameter, design, and observed target are common to all initializations.
\end{assumption}

\begin{assumption}[Regional smoothness]
\label{ass:smoothness}
The maps $\Phi$ and $\vb$ are $C^2$ on $U$. There are constants
$\beta_\Phi,\beta_b\ge0$ such that, for every $\theta,\vartheta\in U$,
\[
 \begin{split}
 \|D\Phi(\theta)-D\Phi(\vartheta)\|
 &\le\beta_\Phi\|\theta-\vartheta\|,\\
 \|D\vb(\theta)-D\vb(\vartheta)\|
 &\le\beta_b\|\theta-\vartheta\|.
 \end{split}
\]
\end{assumption}

\begin{assumption}[Gradient flow and regional PL inequality]
\label{ass:training}
Calibration follows Euclidean gradient flow:
\begin{equation}
 \dot\theta=-\nabla L_\xi(\theta)
 =-D\Phi(\theta)^\top(\Phi(\theta)-\vy_{\rm obs}),
 \qquad \theta(0)=\theta_0.
 \label{eq:th-flow}
\end{equation}
For some $\mu>0$ and every $\theta\in U$,
\begin{equation}
 \|\nabla L_\xi(\theta)\|^2
 \ge\mu\bigl(L_\xi(\theta)-L_{\star,\xi}\bigr).
 \label{eq:th-pl}
\end{equation}
This is the Polyak--\L{}ojasiewicz (PL) inequality, with the normalization
displayed in~\eqref{eq:th-pl}; see \citet{karimi2016linear}.
\end{assumption}

\begin{assumption}[Conditioning in the presence of discrepancy]
\label{ass:conditioning}
When $\vxi\ne0$, let $\sigma_+(J)$ denote the smallest positive singular
value of $J$, with $\sigma_+(0)=+\infty$, and assume
\[
 \nu:=\inf_{\theta\in U}\sigma_+\bigl(D\Phi(\theta)\bigr)>0.
\]
\end{assumption}

The conditioning assumption is used only for the noisy endpoint
expansion. It implies that $D\Phi$ has constant rank on the connected set
$U$: by continuity, no singular value can pass between zero and a value
bounded below by $\nu$.

At the reference parameter, define
\begin{equation}
 A=D\Phi(\theta^\star),\qquad B=D\vb(\theta^\star),\qquad
 K=\ker A,\qquad Q=A^+A,\qquad P=I-Q,
 \label{eq:th-projectors}
\end{equation}
where $A^+$ is the Moore--Penrose pseudoinverse. Thus $P$ and $Q$ are the
orthogonal projectors onto $K$ and $K^\perp$, respectively.

For a starting point $\theta_0\in U$, write
\begin{equation}
 \begin{aligned}
 \delta_0&=\theta_0-\theta^\star,
 &e_0&=\|\Phi(\theta_0)-\vy^\star\|,\\
 \ell_0&=\frac{2}{\sqrt\mu}
       \sqrt{L_\xi(\theta_0)-L_{\star,\xi}},
 &D_0&=\|\delta_0\|+\ell_0.
 \end{aligned}
 \label{eq:th-start}
\end{equation}

\begin{definition}[Admissible initialization]
\label{def:admissible}
The initialization $\theta_0$ is admissible if
$\overline{\mathbb B}(\theta_0,\ell_0)\subset U$.
\end{definition}

When it exists, denote the endpoint of~\eqref{eq:th-flow} by
$\theta_\infty(\theta_0)=\lim_{t\to\infty}\theta(t)$.
The associated selection score is
\begin{equation}
 \kappa_\xi(\theta_0)
 =\|BP(\theta_0-\theta^\star)+BA^+\vxi\|.
 \label{eq:th-kappa}
\end{equation}
Table~\ref{tab:th-notation} collects the main quantities of the analysis.

\begin{table}[h]
\centering
\small
\begin{tabular}{ll}
\toprule
Symbol & Meaning \\
\midrule
$\vb(\theta)$, $\vb^\star$ & $\sqrt\rho$-weighted behavior vectors of the learned and target rules \\
$\mathcal E(\theta)$ & behavioral error $\|\vb(\theta)-\vb^\star\|^2$ (excess Brier risk, Lemma~\ref{lem:brier}) \\
$\Phi$, $\vy^\star$, $\vy_{\rm obs}$, $\vxi$ & macro map, ideal and observed macro targets, discrepancy $\vy_{\rm obs}-\vy^\star$ \\
$A$, $B$ & Jacobians of $\Phi$ and $\vb$ at $\theta^\star$ \\
$K$, $P$, $Q$ & macro-invisible subspace $\ker A$ and orthogonal projectors onto $K$ and $K^\perp$ \\
$\mu$, $\nu$ & PL constant~\eqref{eq:th-pl}; smallest positive singular value of $D\Phi$ on $U$ \\
$\beta_\Phi$, $\beta_b$ & Lipschitz constants of $D\Phi$ and $D\vb$ on $U$ \\
$\delta_0$, $e_0$ & initial weight error $\theta_0-\theta^\star$; initial macro error $\|\Phi(\theta_0)-\vy^\star\|$ \\
$\ell_0$, $D_0$ & bound on the trajectory length; bound on the distance from $\theta^\star$~\eqref{eq:th-start} \\
$u_0$, $v_0$ & remainder bounds in $K$ and $K^\perp$~\eqref{eq:th-uv} \\
$\eta_\theta$, $\eta_b$ & nonlinear remainder bounds in weight and behavior space~\eqref{eq:th-remainders} \\
$\kappa_\xi(\theta_0)$ & selection score: leading-order behavioral error at convergence~\eqref{eq:th-kappa} \\
\bottomrule
\end{tabular}
\caption{Notation of the theoretical analysis.}
\label{tab:th-notation}
\end{table}

\subsection{Geometry of exact macro calibration}

Let $\mathcal M=\{\theta\in U:\Phi(\theta)=\vy^\star\}$.
Behavior is \emph{locally identifiable from macro data at $\theta^\star$}
if some neighborhood $V$ of $\theta^\star$ satisfies
$\vb(\theta)=\vb^\star$ for every $\theta\in\mathcal M\cap V$.

\begin{proposition}[Local behavioral non-identifiability]
\label{prop:underid}
Suppose that $\Phi,\vb$ are $C^2$ near $\theta^\star$,
$\Phi(\theta^\star)=\vy^\star$, and $\vb(\theta^\star)=\vb^\star$.
If $D\Phi$ has constant rank $r$ near $\theta^\star$, then:
\begin{enumerate}
 \item[(a)] near $\theta^\star$, $\mathcal M$ is a $C^2$ embedded
 submanifold of dimension $d-r\ge d-m$, with tangent space $K$ at
 $\theta^\star$;
 \item[(b)] if $BP\ne0$, behavior is not locally identifiable from macro
 data at $\theta^\star$.
\end{enumerate}
\end{proposition}

\begin{proof}
The constant-rank theorem, applied with $k=2$
\citep[Theorem~3.2.6]{schapira2011differential}, gives (a).
For (b), choose $v\in K$ with $Bv\ne0$ and a $C^2$ curve
$\gamma:(-\epsilon,\epsilon)\to\mathcal M$ such that
$\gamma(0)=\theta^\star$ and $\gamma'(0)=v$. Then
\[
 \vb(\gamma(t))-\vb^\star=tBv+o(t),
\]
which is nonzero for every sufficiently small nonzero $t$.
Since $\gamma(t)\to\theta^\star$, local identifiability fails.
\end{proof}

This is a property of the pair $(\Phi,\vb)$ and is independent of the
optimization algorithm. A nontrivial $K$ alone does not imply $BP\ne0$.
The latter is a sufficient first-order criterion; $BP=0$ does not rule out
behavioral variation of higher order along $\mathcal M$.

\subsection{Convergence and initialization-dependent selection}
\label{app:theory-supporting}

\begin{lemma}[Convergence within the regular region]
\label{lem:flow}
Suppose that $\Phi\in C^2(U)$ and that Assumption~\ref{ass:training}
holds. For any admissible $\theta_0$, the flow exists for all $t\ge0$, has
total length at most $\ell_0$, and converges to
$\theta_\infty(\theta_0)\in\overline{\mathbb B}(\theta_0,\ell_0)$, with
$L_\xi(\theta_\infty)=L_{\star,\xi}$. Moreover,
\begin{equation}
 \|\theta_\infty-\theta(t)\|\le\ell_0e^{-\mu t/2}.
 \label{eq:pf-tail}
\end{equation}
The admissible set is open, and the endpoint map is continuous on it.
\end{lemma}

\begin{proof}
The vector field $-\nabla L_\xi$ is $C^1$, so the initial-value problem
has a unique maximal solution \citep[Chapter~2]{teschl2012ordinary}.
Set $F(t)=L_\xi(\theta(t))-L_{\star,\xi}$. Along this solution,
\begin{equation}
 \dot F=-\|\nabla L_\xi(\theta(t))\|^2\le-\mu F,
 \qquad F(t)\le F(0)e^{-\mu t}.
 \label{eq:pf-decay}
\end{equation}
If $F=0$, the gradient vanishes and the solution remains constant.
Where $F>0$,
\[
 -\frac{d}{dt}\sqrt F
 =\frac{\|\nabla L_\xi\|^2}{2\sqrt F}
 \ge\frac{\sqrt\mu}{2}\|\dot\theta\|.
\]
Integration, with continuity at zeros of $F$, gives
\begin{equation}
 \int_{t_1}^{t_2}\|\dot\theta(t)\|\,dt
 \le\frac{2}{\sqrt\mu}
       \bigl(\sqrt{F(t_1)}-\sqrt{F(t_2)}\bigr).
 \label{eq:pf-length}
\end{equation}
Hence the solution remains in the compact set
$\overline{\mathbb B}(\theta_0,\ell_0)\subset U$. The continuation theorem
therefore gives existence for all $t\ge0$. Finite total length gives a
limit in this ball, and~\eqref{eq:pf-decay} gives
$L_\xi(\theta_\infty)=L_{\star,\xi}$. Taking $t_2\to\infty$ in
\eqref{eq:pf-length} proves~\eqref{eq:pf-tail}. In particular,
\begin{equation}
 \sup_{t\ge0}\|\theta(t)-\theta^\star\|\le D_0,
 \qquad \|\theta_\infty-\theta^\star\|\le D_0.
 \label{eq:pf-dist}
\end{equation}
Admissibility is equivalent to
$\ell_0(\theta_0)<\operatorname{dist}(\theta_0,U^c)$, with distance
$+\infty$ if $U=\mathbb R^d$. Since $\ell_0$ is continuous, the admissible
set is open. Finite-time continuous dependence on the initial condition,
together with the locally uniform convergence in~\eqref{eq:pf-tail},
proves continuity of the endpoint map.
\end{proof}

In affine least squares, initialization selects the solution closest to
the starting point; see \citet[Section~2.1]{gunasekar2018characterizing}
and \citet[Theorem~4.1]{shachaf2021finetuning}. The following theorem gives
an explicit approximation for nonlinear macro and behavioral maps.

\begin{theorem}[Local endpoint selection]
\label{prop:selection}
Under Assumptions~\ref{ass:realizability}--\ref{ass:training}, and
Assumption~\ref{ass:conditioning} when $\vxi\ne0$, let $\theta_0$ be
admissible. Define
\begin{equation}
 (u_0,v_0)=
 \begin{cases}
 \displaystyle
 \left(\frac{2\beta_\Phi D_0e_0}{\mu},
       \frac{\beta_\Phi}{2}\|A^+\|D_0^2\right),
       &\vxi=0,\\[2ex]
 \displaystyle
 \left(\frac{\beta_\Phi D_0\ell_0}{\nu},
       \frac{\beta_\Phi}{2}\|A^+\|D_0^2
       +\beta_\Phi\|A^+\|^2D_0\|\vxi\|\right),
       &\vxi\ne0,
 \end{cases}
 \label{eq:th-uv}
\end{equation}
and
\begin{equation}
 \eta_\theta(\theta_0)=\sqrt{u_0^2+v_0^2},\qquad
 \eta_b(\theta_0)=\|B\|\eta_\theta(\theta_0)
                       +\frac{\beta_b}{2}D_0^2.
 \label{eq:th-remainders}
\end{equation}
Then the endpoint from Lemma~\ref{lem:flow} satisfies
\begin{align}
 \theta_\infty-\theta^\star
 &=P\delta_0+A^+\vxi+r_\theta,
 &\|r_\theta\|&\le\eta_\theta(\theta_0),
 \label{eq:th-param}\\
 \vb(\theta_\infty)-\vb^\star
 &=BP\delta_0+BA^+\vxi+r_b,
 &\|r_b\|&\le\eta_b(\theta_0).
 \label{eq:th-behavior}
\end{align}
In particular,
\begin{equation}
 \left|\sqrt{\mathcal E(\theta_\infty)}
       -\kappa_\xi(\theta_0)\right|\le\eta_b(\theta_0).
 \label{eq:th-score}
\end{equation}
If both $\Phi$ and $\vb$ are affine, the remainders vanish.
\end{theorem}

\begin{proof}
Write $z_\infty=\theta_\infty-\theta^\star$ and
$w(t)=\Phi(\theta(t))-\vy_{\rm obs}$. Since $A^+\vxi\in K^\perp$,
\begin{equation}
 z_\infty-P\delta_0-A^+\vxi
 =P(\theta_\infty-\theta_0)
   +(Qz_\infty-A^+\vxi).
 \label{eq:pf-decomp}
\end{equation}
The terms on the right belong to the orthogonal spaces $K$ and
$K^\perp$. We bound them separately.

\emph{The component in $K$.}
Since $PA^\top=0$,
\[
 P\dot\theta=-P(D\Phi(\theta)-A)^\top w,
 \qquad \|D\Phi(\theta(t))-A\|\le\beta_\Phi D_0.
\]
For $\vxi=0$, realizability gives $L_{\star,0}=0$, and
\eqref{eq:pf-decay} gives $\|w(t)\|\le e_0e^{-\mu t/2}$. Therefore
\[
 \|P(\theta_\infty-\theta_0)\|
 \le\beta_\Phi D_0\int_0^\infty e_0e^{-\mu t/2}\,dt
 =\frac{2\beta_\Phi D_0e_0}{\mu}=u_0.
\]
For $\vxi\ne0$, set $J(t)=D\Phi(\theta(t))$ and
$c(t)=(J(t)^+)^\top\dot\theta(t)$. Since
$\dot\theta(t)\in\operatorname{range}(J(t)^\top)$,
\[
 J(t)^\top c(t)=\dot\theta(t),\qquad
 \|c(t)\|\le\frac1\nu\|\dot\theta(t)\|.
\]
Thus
\[
 \|P\dot\theta(t)\|
 =\|P(J(t)-A)^\top c(t)\|
 \le\frac{\beta_\Phi D_0}{\nu}\|\dot\theta(t)\|.
\]
Integration and~\eqref{eq:pf-length} give
$\|P(\theta_\infty-\theta_0)\|
\le\beta_\Phi D_0\ell_0/\nu=u_0$.

\emph{The component in $K^\perp$.}
Taylor's theorem on the convex set $U$ gives
\[
 \Phi(\theta_\infty)-\vy^\star=Az_\infty+R_\Phi,
 \qquad \|R_\Phi\|\le\frac{\beta_\Phi}{2}D_0^2.
\]
With $r_\infty=\Phi(\theta_\infty)-\vy_{\rm obs}$, applying $A^+$ yields
\begin{equation}
 Qz_\infty-A^+\vxi=A^+r_\infty-A^+R_\Phi.
 \label{eq:pf-complement}
\end{equation}
If $\vxi=0$, the endpoint has zero loss, so $r_\infty=0$ and
$\|Qz_\infty\|\le\frac{\beta_\Phi}{2}\|A^+\|D_0^2=v_0$.

If $\vxi\ne0$, set $J_\infty=D\Phi(\theta_\infty)$. Stationarity gives
$J_\infty^\top r_\infty=0$. Using
$A^+=(A^\top A)^+A^\top$ and
$\|(A^\top A)^+\|=\|A^+\|^2$,
\[
 \begin{split}
 \|A^+r_\infty\|
 &=\|(A^\top A)^+(A-J_\infty)^\top r_\infty\|\\
 &\le\beta_\Phi D_0\|A^+\|^2\|r_\infty\|.
 \end{split}
\]
Since $\theta_\infty$ attains the infimum on $U$,
\[
 \frac12\|r_\infty\|^2=L_{\star,\xi}
 \le L_\xi(\theta^\star)=\frac12\|\vxi\|^2.
\]
Substitution into~\eqref{eq:pf-complement} gives
\[
 \|Qz_\infty-A^+\vxi\|
 \le\frac{\beta_\Phi}{2}\|A^+\|D_0^2
      +\beta_\Phi\|A^+\|^2D_0\|\vxi\|=v_0.
\]

\emph{Combining the components.}
Orthogonality in~\eqref{eq:pf-decomp} gives
$\|r_\theta\|^2\le u_0^2+v_0^2$.
A second Taylor expansion gives
\[
 \vb(\theta_\infty)-\vb^\star=Bz_\infty+R_b,
 \qquad \|R_b\|\le\frac{\beta_b}{2}D_0^2.
\]
Taking $r_b=Br_\theta+R_b$ proves~\eqref{eq:th-behavior}; the reverse
triangle inequality proves~\eqref{eq:th-score}. Affine exactness follows
by taking $\beta_\Phi=\beta_b=0$.
\end{proof}

\begin{remark}[Interpretation of the selection mechanism]
\label{rem:selection-scope}
For an affine macro map, gradient flow preserves the initialization's
component in $K$ exactly. For a nonlinear macro map, the proof gives
\[
 \|P(\theta_\infty-\theta^\star)-P(\theta_0-\theta^\star)\|
 \le u_0.
\]
Thus initialization affects the selected behavior without an explicit
penalty toward the starting parameter. The term $BA^+\vxi$ describes the
leading behavioral effect of target discrepancy, while $\eta_b$ controls
the nonlinear remainder. If $\vxi=0$ and $\Phi$ is affine, the endpoint is
the Euclidean projection of $\theta_0$ onto the exact macro solution set.
\end{remark}

\subsection{Consequences for Brier risk}
\label{app:theory-main}

The Brier loss is a strictly proper quadratic scoring rule
\citep{gneiting2007strictly}. Its excess risk has the following exact form.

\begin{lemma}[Excess Brier risk]
\label{lem:brier}
Under Assumption~\ref{ass:realizability}, for every $\theta\in U$,
\[
 \mathcal R_{\rm Br}(\theta)=\mathcal R_\star+\mathcal E(\theta),
 \qquad
 \mathcal R_\star=\mathcal R_{\rm Br}(\theta^\star)
 =\sum_{\vs}\rho(\vs)
    \bigl(1-\|\pi^\star(\cdot\mid\vs)\|^2\bigr).
\]
For binary actions labeled $0,1$, the positive-class Brier risk is
$\mathbb E(\pi_\theta(1\mid S)-Y)^2
=\frac12\mathcal R_{\rm Br}(\theta)$.
\end{lemma}

\begin{proof}
For $p_{\vs}=\pi_\theta(\cdot\mid\vs)$ and
$q_{\vs}=\pi^\star(\cdot\mid\vs)$,
$\mathbb E[\ve_Y\mid S=\vs]=q_{\vs}$ and $\|\ve_Y\|^2=1$. Hence
\[
 \mathbb E[\|p_{\vs}-\ve_Y\|^2\mid S=\vs]
 =\|p_{\vs}-q_{\vs}\|^2+1-\|q_{\vs}\|^2.
\]
Averaging over $S$ proves the identity, and realizability gives
$\mathcal E(\theta^\star)=0$. In the binary case, writing
$p=\pi_\theta(1\mid S)$ gives
$\|(p,1-p)-(Y,1-Y)\|^2=2(p-Y)^2$.
\end{proof}

For $x\in\mathbb R$, write $[x]_+=\max\{x,0\}$.

\begin{corollary}[Two-sided risk bounds]
\label{cor:risk-bounds}
Under the hypotheses of Theorem~\ref{prop:selection}, every admissible
initialization satisfies
\begin{equation}
 [\kappa_\xi(\theta_0)-\eta_b(\theta_0)]_+^2
 \le\mathcal R_{\rm Br}(\theta_\infty(\theta_0))-\mathcal R_\star
 \le[\kappa_\xi(\theta_0)+\eta_b(\theta_0)]^2.
 \label{eq:th-risk-two-sided}
\end{equation}
Also,
\begin{equation}
 \left|\mathcal R_{\rm Br}(\theta_\infty(\theta_0))
            -\mathcal R_\star-\kappa_\xi(\theta_0)^2\right|
 \le2\kappa_\xi(\theta_0)\eta_b(\theta_0)+\eta_b(\theta_0)^2.
 \label{eq:th-risk-remainder}
\end{equation}
More generally, let $\Theta$ be an almost surely admissible random
initialization and suppose
\[
 k=\bigl(\mathbb E_{\rm init}\kappa_\xi(\Theta)^2\bigr)^{1/2}<\infty,
 \qquad
 \eta=\bigl(\mathbb E_{\rm init}\eta_b(\Theta)^2\bigr)^{1/2}<\infty.
\]
Then
\begin{equation}
 [k-\eta]_+^2
 \le\mathbb E_{\rm init}\mathcal R_{\rm Br}(\theta_\infty(\Theta))
           -\mathcal R_\star
 \le(k+\eta)^2.
 \label{eq:th-risk-random}
\end{equation}
\end{corollary}

\begin{proof}
The deterministic bounds follow from~\eqref{eq:th-behavior},
\eqref{eq:th-score}, and Lemma~\ref{lem:brier}; for
\eqref{eq:th-risk-remainder}, expand the squared norm of the leading
term plus $r_b$.
For the random case, the continuous endpoint map on the open admissible
set is measurable. Extend it by $\theta^\star$ on the null event of
non-admissibility. Put
\[
 X=\vb(\theta_\infty(\Theta))-\vb^\star,
 \qquad G=BP(\Theta-\theta^\star)+BA^+\vxi.
\]
Theorem~\ref{prop:selection} gives
$\|X-G\|_{L^2}\le\eta$ and $\|G\|_{L^2}=k$. The triangle and reverse
triangle inequalities in $L^2$ yield
$[k-\eta]_+\le\|X\|_{L^2}\le k+\eta$.
Squaring and applying Lemma~\ref{lem:brier} proves
\eqref{eq:th-risk-random}.
\end{proof}

Let $\theta_{\rm pre}$ be a fixed pretrained initialization and let
$\Theta_{\rm rnd}$ be a random initialization. The outputs of \MtwoM{}
and Macro-only are, respectively,
\[
 \theta_{\rm ft}=\theta_\infty(\theta_{\rm pre}),
 \qquad \Theta_{\rm mo}=\theta_\infty(\Theta_{\rm rnd}).
\]
Use the notation
\[
 \begin{aligned}
 d_{\rm pre}&=\|\vb(\theta_{\rm pre})-\vb^\star\|,
 &k_{\rm pre}&=\kappa_\xi(\theta_{\rm pre}),\\
 \eta_{\rm pre}&=\eta_b(\theta_{\rm pre}),
 &k_{\rm rnd}&=
    \bigl(\mathbb E_{\rm init}\kappa_\xi(\Theta_{\rm rnd})^2\bigr)^{1/2},\\
 U_{\rm pre}&=k_{\rm pre}+\eta_{\rm pre},
 &\eta_{\rm rnd}&=
    \bigl(\mathbb E_{\rm init}\eta_b(\Theta_{\rm rnd})^2\bigr)^{1/2}.
 \end{aligned}
\]

\begin{corollary}[A sufficient condition for Brier-risk improvement]
\label{thm:benefit}
Assume the hypotheses of Theorem~\ref{prop:selection}. Suppose that
$\theta_{\rm pre}$ is admissible, $\Theta_{\rm rnd}$ is admissible almost
surely, and $k_{\rm rnd},\eta_{\rm rnd}<\infty$. If
\begin{equation}
 U_{\rm pre}<\min\{d_{\rm pre},\ k_{\rm rnd}-\eta_{\rm rnd}\},
 \label{eq:th-benefit-cond}
\end{equation}
then \MtwoM{} has strictly smaller Brier risk than Pre-trained and than
the expected Brier risk of Macro-only. More precisely,
\begin{align}
 \mathcal R_{\rm Br}(\theta_{\rm pre})
      -\mathcal R_{\rm Br}(\theta_{\rm ft})
 &\ge d_{\rm pre}^2-U_{\rm pre}^2>0,
 \label{eq:th-gap-pre}\\
 \mathbb E_{\rm init}\mathcal R_{\rm Br}(\Theta_{\rm mo})
      -\mathcal R_{\rm Br}(\theta_{\rm ft})
 &\ge(k_{\rm rnd}-\eta_{\rm rnd})^2-U_{\rm pre}^2>0.
 \label{eq:th-gap-mo}
\end{align}
\end{corollary}

\begin{proof}
Lemma~\ref{lem:brier} gives
$\mathcal R_{\rm Br}(\theta_{\rm pre})=\mathcal R_\star+d_{\rm pre}^2$.
Corollary~\ref{cor:risk-bounds} bounds the fine-tuned risk above by
$\mathcal R_\star+U_{\rm pre}^2$ and the expected Macro-only risk below
by $\mathcal R_\star+[k_{\rm rnd}-\eta_{\rm rnd}]_+^2$.
Condition~\eqref{eq:th-benefit-cond} makes
$k_{\rm rnd}-\eta_{\rm rnd}>0$, so subtracting the bounds proves the claim.
\end{proof}

The remainder margins in~\eqref{eq:th-benefit-cond} are essential in the
nonlinear case: comparing only the leading terms $k_{\rm pre}$,
$d_{\rm pre}$, and $k_{\rm rnd}$ does not guarantee improvement.

\begin{example}[The margins cannot be dropped]
\label{ex:margin}
Let $d=2$, $\theta=(x,z)$, $\theta^\star=(0,0)$, $U=(-0.3,0.3)^2$, and
$\vxi=0$. Take one observation with two actions, macro map
$\Phi(x,z)=x(1+z)$ with $\vy^\star=0$, and behavior
$\pi_\theta(1)=\tfrac12+0.01x+z$, $\pi^\star(1)=\tfrac12$. On $U$ the
probabilities are valid, both maps are smooth, $D\Phi=(1+z,\,x)$ has
constant rank one, and
$\|\nabla L_0\|^2=x^2(1+z)^2\bigl((1+z)^2+x^2\bigr)\ge0.98\,L_0$, so the PL
inequality holds with $\mu=0.98$. Here $K=\ker A$ is the $z$-axis.
Start from $\theta_{\rm pre}=(0.1,0)$: then $P\delta_0=0$ and
$k_{\rm pre}=0$, and $\ell_0=1/7<0.2=\operatorname{dist}(\theta_{\rm
pre},U^c)$, so $\theta_{\rm pre}$ is admissible. Along the gradient flow,
$(1+z)^2-x^2$ is conserved, so the flow converges to
$\theta_{\rm ft}=(0,\sqrt{0.99}-1)$. The excess Brier risk rises from
$\mathcal E(\theta_{\rm pre})=2\cdot10^{-6}$ to
$\mathcal E(\theta_{\rm ft})\approx5.03\cdot10^{-5}$, about $25$ times
larger, although $k_{\rm pre}=0<d_{\rm pre}$; a random initialization
uniform on $\{(0,\pm0.02)\}$ also gives $k_{\rm rnd}>k_{\rm pre}$. This
does not contradict Corollary~\ref{thm:benefit}: the margin
$\eta_{\rm pre}$ prevents~\eqref{eq:th-benefit-cond} from holding.
\end{example}

\begin{corollary}[Exact affine comparison]
\label{cor:affine}
Under the hypotheses of Corollary~\ref{thm:benefit}, except for its strict
inequality~\eqref{eq:th-benefit-cond}, suppose that $\Phi$ and $\vb$ are
affine. Taking $\beta_\Phi=\beta_b=0$ gives
\[
 \begin{aligned}
 \mathcal R_{\rm Br}(\theta_{\rm ft})
 &=\mathcal R_\star+k_{\rm pre}^2,\\
 \mathcal R_{\rm Br}(\theta_{\rm pre})
 &=\mathcal R_\star+d_{\rm pre}^2,\\
 \mathbb E_{\rm init}\mathcal R_{\rm Br}(\Theta_{\rm mo})
 &=\mathcal R_\star+k_{\rm rnd}^2.
 \end{aligned}
\]
Thus \MtwoM{} strictly improves on both comparators if and only if
$k_{\rm pre}<\min\{d_{\rm pre},k_{\rm rnd}\}$.
\end{corollary}

\begin{proof}
The remainders in Theorem~\ref{prop:selection} vanish, so
$\mathcal E(\theta_\infty(\theta_0))=\kappa_\xi(\theta_0)^2$.
Apply Lemma~\ref{lem:brier}, taking expectation for Macro-only.
The equivalence follows because all three scores are nonnegative.
\end{proof}

\begin{remark}[When calibration improves or worsens behavior]
\label{rem:when-hurts}
In the affine noiseless case, let
$\delta_{\rm pre}=\theta_{\rm pre}-\theta^\star$. Then
\[
 d_{\rm pre}^2-k_{\rm pre}^2
 =\|BQ\delta_{\rm pre}\|^2
  +2\langle BP\delta_{\rm pre},BQ\delta_{\rm pre}\rangle.
\]
The two parameter components are orthogonal, but their behavioral images
under $B$ need not be. Consequently, removing the macro-visible component
can improve or worsen behavioral error. Condition~\eqref{eq:th-benefit-cond}
provides a sufficient improvement criterion when the maps are nonlinear
and the target may be perturbed.
\end{remark}

For binary positive-class Brier risk, every risk value and quantitative
risk gap above is divided by two; the strict comparison conditions are
unchanged.

\subsection{Misspecification of the pretraining rule}

The preceding comparisons allow the pretrained rule to differ from the
target. The following bound relates its initial behavioral error to
pretraining misspecification and fitting error.

\begin{lemma}[Behavioral error bound for the pretrained policy]
\label{lem:tv}
Let $\rho^\star$ be the target observation distribution and assume
$\rho=\rho^\star$. For distributions $p,q$ on $\mathcal A$, write
$\operatorname{TV}(p,q)=\frac12\sum_a|p(a)-q(a)|$.
Let $\pi_{\rm pre}$ be the rule used for pretraining and set
\[
 \begin{split}
 d_\pi(\pi_{\rm pre},\pi^\star)
 &=\mathbb E_{\vs\sim\rho^\star}
   \operatorname{TV}(\pi_{\rm pre}(\cdot\mid\vs),
                     \pi^\star(\cdot\mid\vs)),\\
 \vb_{\rm pre}
 &=\bigl(\sqrt{\rho^\star(\vs)}\,\pi_{\rm pre}(a\mid\vs)\bigr)_{\vs,a},
 \qquad
 \varepsilon_{\rm fit}=\|\vb(\theta_{\rm pre})-\vb_{\rm pre}\|.
 \end{split}
\]
Then
\[
 \|\vb_{\rm pre}-\vb^\star\|^2\le2d_\pi(\pi_{\rm pre},\pi^\star),
 \qquad
 d_{\rm pre}\le\sqrt{2d_\pi(\pi_{\rm pre},\pi^\star)}
                    +\varepsilon_{\rm fit}.
\]
Consequently,
\begin{equation}
 \mathcal R_{\rm Br}(\theta_{\rm pre})-\mathcal R_\star
 \le\left(\sqrt{2d_\pi(\pi_{\rm pre},\pi^\star)}
                 +\varepsilon_{\rm fit}\right)^2.
 \label{eq:th-misspec}
\end{equation}
\end{lemma}

\begin{proof}
Since $|p(a)-q(a)|\le1$,
$\|p-q\|^2\le\sum_a|p(a)-q(a)|=2\operatorname{TV}(p,q)$.
Average this inequality under $\rho^\star$ and apply the triangle
inequality. Equation~\eqref{eq:th-misspec} follows from
Lemma~\ref{lem:brier}.
\end{proof}

This bound controls the pretrained behavioral error from above; it is
not a growth law, and the actual error need not increase monotonically
with $d_\pi$. Moreover, $\varepsilon_{\rm fit}$ is measured on the target
observation distribution $\rho^\star$, whereas pretraining uses states
generated by the pretraining ABM, so a small pretraining loss does not by itself
guarantee a small $\varepsilon_{\rm fit}$; the lemma is a decomposition of
the error, not a guarantee that each term is small. The improvement
condition~\eqref{eq:th-benefit-cond} additionally depends on the geometry
of $A$ and $B$, the target discrepancy, and the nonlinear remainder.

\subsection{Pretrained initialization and the basin of convergence}
\label{app:theory-basin}

We now drop the admissibility assumption and allow spurious local minima
outside $U$. Let $\Omega\supseteq U$ be open, let $\Phi$ be $C^2$ on
$\Omega$, and assume $\inf_\Omega L_\xi=L_{\star,\xi}$ (automatic when
$\vxi=0$). No PL inequality is imposed outside $U$. Define
\begin{equation}
 \mathcal C_\xi=
 \left\{\theta\in U:
  \sqrt{\frac2\mu}\,\|\Phi(\theta)-\vy_{\rm obs}\|
  <\operatorname{dist}(\theta,U^c)\right\}.
 \label{eq:th-basin}
\end{equation}

\begin{corollary}[Convergence from the basin of a global minimum]
\label{prop:basin}
Assume \eqref{eq:th-pl}. Every $\theta_0\in\mathcal C_\xi$ is admissible;
its gradient flow on $\Omega$ remains in
$\overline{\mathbb B}(\theta_0,\ell_0)\subset U$ and converges to a global
minimizer of $L_\xi$ on $\Omega$. For a measurable random initialization
$\Theta_{\rm rnd}$, let $\mathsf S$ be the event that its flow converges
to a global minimizer on $\Omega$. Then
\begin{equation}
 \Pr(\mathsf S)\ge\Pr(\Theta_{\rm rnd}\in\mathcal C_\xi).
 \label{eq:th-basin-probability}
\end{equation}
\end{corollary}

\begin{proof}
For $\theta_0\in\mathcal C_\xi$, since $L_{\star,\xi}\ge0$,
\[
 \ell_0
 =\frac{2}{\sqrt\mu}\sqrt{L_\xi(\theta_0)-L_{\star,\xi}}
 \le\sqrt{\frac2\mu}\,\|\Phi(\theta_0)-\vy_{\rm obs}\|
 <\operatorname{dist}(\theta_0,U^c),
\]
so $\theta_0$ is admissible. Lemma~\ref{lem:flow} gives a trajectory in
$U$ converging to a point of loss $L_{\star,\xi}=\inf_\Omega L_\xi$; by
uniqueness of the $C^1$ flow on $\Omega$, this is the flow on $\Omega$.
The event $\mathsf S$ is measurable by continuous dependence of the flow
on its initial condition, and
$\{\Theta_{\rm rnd}\in\mathcal C_\xi\}\subseteq\mathsf S$.
\end{proof}

Condition~\eqref{eq:th-basin} compares the macro residual with the
distance from the region where spurious minima may appear. It does not
require the initialization to fit the aggregates: a large residual is
allowed if the initialization lies deep enough inside $U$. The corollary
gives a sufficient condition under which pretraining places the initial
weights in the basin of a global minimum. Whether a pretrained policy
satisfies~\eqref{eq:th-basin} depends on its macro residual and the geometry
of the loss. If $\theta_{\rm pre}\in\mathcal
C_\xi$, the comparison with Macro-only in Corollary~\ref{thm:benefit}
still requires its own hypotheses.

\begin{remark}[Scope]
\label{rem:locality}
The endpoint and risk results concern Euclidean gradient flow in the
specified smooth region. Fixing simulator randomness fixes the macro
map, but its differentiability remains a separate assumption. For
continuous observations, the same arguments apply to
$\vb(\theta)=\pi_\theta(\cdot\mid\cdot)$ in
$L^2(\rho;\mathbb R^{|\mathcal A|})$, provided the corresponding
Fr\'echet smoothness and derivative bounds hold.
\end{remark}

\clearpage
\section{Schelling}
\label{app:schelling}

The main text introduces the Schelling segregation model \citep{schelling1971dynamics} as a canonical illustration of how individually rational relocation decisions generate large-scale, unintended segregation patterns at the population level, and briefly describes how we relax its hand-designed local rule with a graph neural network trained following the two-stage procedure of Section~\ref{sec:micro_to_macro_background}. This appendix gives the full details of that construction.

We consider two variants of the classical rule, sharing the same lattice, group structure, and asynchronous relocation dynamics, but differing in how an agent's satisfaction score is computed: an \emph{unweighted} variant, in which the score is a simple count of same-group neighbors within a fixed radius, and a \emph{weighted} variant, in which the contribution of each same-group neighbor decays with its distance to the agent. The two variants differ only in the decision of whether an agent moves; the relocation rule, which sends a moving agent to a uniformly chosen vacant site anywhere on the lattice, is the same in both and is part of the environment rather than of the behavioral rule. We therefore relax only the move decision: a graph neural network operating on the lattice-induced neighborhood graph predicts, for each agent, the probability of leaving its site from its local neighborhood, while the relocation of the moving agents is replaced by its expected value, which spreads the moving mass uniformly over the vacant sites (a mean-field step). The resulting neural surrogate generalizes the classical rule up to two approximations, both confined to the environment transition: a \emph{synchronous} approximation, since the ABM updates agents asynchronously, so each agent sees the configuration already modified by those visited before it in the same step, whereas the GNN decides for all agents in parallel from $\vx_t$; and a \emph{mean-field} approximation of the relocation step, which replaces the random destinations by their expectation. The network is pretrained on micro-level transitions of the unweighted ABM (\ABMm{}), and then fine-tuned end-to-end on macro-level move-rate statistics of the weighted ABM (\ABMt{}), which therefore plays the role of the target system. Section~\ref{sec:schelling-spatial-environment} defines the spatial environment and both variants of the agent dynamics, Section~\ref{sec:schelling-architecture} describes the graph neural network surrogate, and Sections~\ref{sec:schelling-micro-pretraining} and~\ref{sec:schelling-macro-training} describe the micro-level pretraining and macro-level fine-tuning procedures, respectively.

\subsection{Spatial Environment and Agent Dynamics}
\label{sec:schelling-spatial-environment}

Both ABMs are defined on the same finite, non-periodic rectangular
lattice
\[
\mathcal{L}
=
\{1,\ldots,W\}\times\{1,\ldots,H\},
\qquad
N=WH,
\]
where each site $s\in\mathcal{L}$ has coordinates
$s=(\xi_s,\eta_s)$ and an occupancy state
\[
c_s\in\{0,1,\ldots,G\}.
\]
Here, $c_s=0$ denotes a vacant site, while
$c_s=g$ denotes occupation by an agent belonging to group
$g\in\{1,\ldots,G\}$.

A fixed population of $M$ agents is placed on distinct sites at the
beginning of each simulation, leaving $N-M$ sites vacant. Each agent is permanently assigned to
one of the $G$ groups. Agents are assigned
to groups in round-robin order, so that the groups are balanced, and
their initial positions are drawn uniformly at random.

\begin{definition}[Moore neighborhood]
\label{def:schelling-moore}
For an agent $i$ located at site $\bm{\ell}_i=(\xi_i,\eta_i)$, the Moore neighborhood of
radius $r$ is the set of agents within Chebyshev distance $r$ of $i$,
\[
\mathcal{N}_r(i)
=
\left\{
j :
\bm{\ell}_j\in\mathcal{L},\;
\max\left(
|\xi_j-\xi_i|,
|\eta_j-\eta_i|
\right)\leq r,\;
j\neq i
\right\}.
\]
\end{definition}

Figure~\ref{fig:schelling-moore} shows the two neighborhood
radii used in the experiments and how the lattice boundary limits them.

\par\smallskip\noindent
\begin{minipage}{\linewidth}
\centering
\begin{tikzpicture}[x=5.5mm,y=5.5mm,font=\small,text=black,draw=black]
  \begin{scope}
    \fill[teal!13] (0,0) rectangle (5,5);
    \fill[teal!38] (1,1) rectangle (4,4);
    \fill[white] (2,2) rectangle (3,3);
    \draw[black!55,thin,step=5.5mm] (0,0) grid (5,5);
    \draw (0,0) rectangle (5,5);
    \node[font=\small\bfseries] at (2.5,2.5) {$i$};
    \node[font=\small\bfseries] at (2.5,5.55) {Interior site};
    \node at (2.5,-0.55) {$8$ sites for $r=1$, $24$ for $r=2$};
  \end{scope}
  \begin{scope}[xshift=5.5cm]
    \fill[teal!13] (0,0) rectangle (3,3);
    \fill[teal!38] (0,0) rectangle (2,2);
    \fill[white] (0,0) rectangle (1,1);
    \draw[black!55,thin,step=5.5mm] (0,0) grid (5,5);
    \draw (0,0) rectangle (5,5);
    \node[font=\small\bfseries] at (0.5,0.5) {$i$};
    \node[font=\small\bfseries] at (2.5,5.55) {Corner site};
    \node at (2.5,-0.55) {$3$ sites for $r=1$, $8$ for $r=2$};
  \end{scope}
  \filldraw[fill=teal!38,thin] (-1.1,-1.7) rectangle +(0.45,0.45);
  \node[anchor=west] at (-0.5,-1.475) {Chebyshev distance $1$};
  \filldraw[fill=teal!13,thin] (8.9,-1.7) rectangle +(0.45,0.45);
  \node[anchor=west] at (9.5,-1.475) {Chebyshev distance $2$};
\end{tikzpicture}

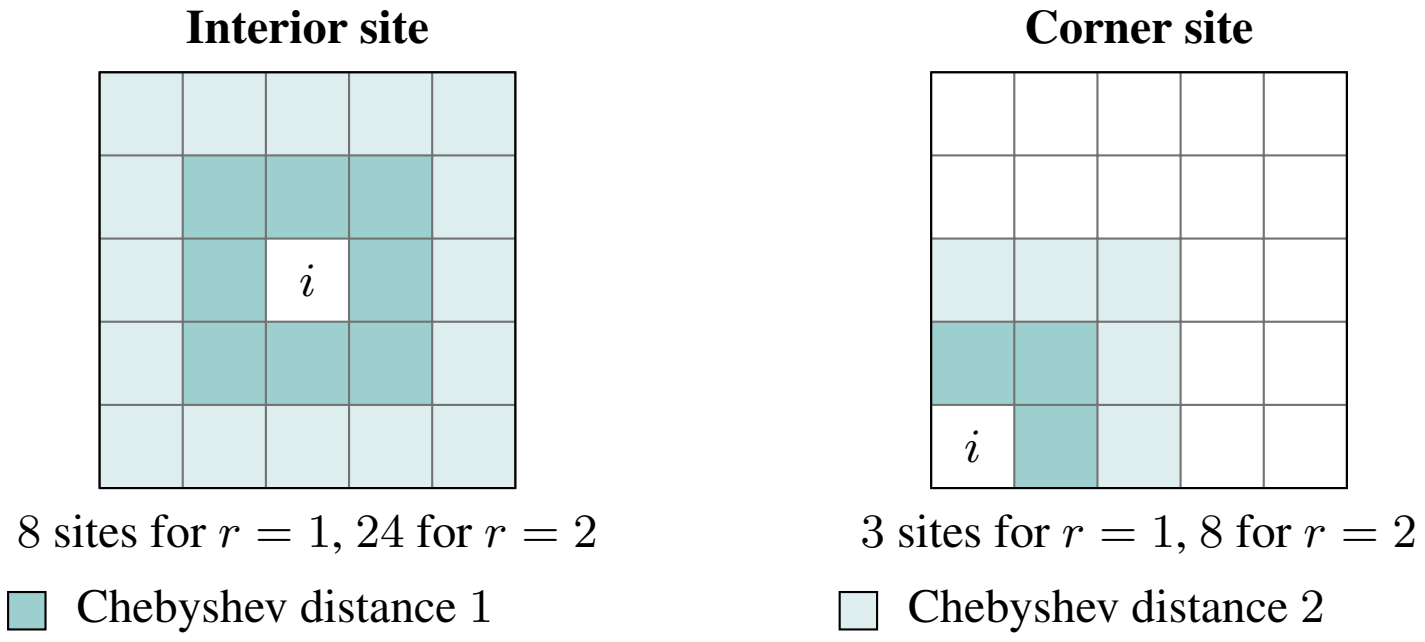
\captionof{figure}{Moore neighborhoods on the non-periodic
Schelling lattice. The darker cells lie within radius $1$ of the focal
agent $i$. Adding the lighter cells gives the radius-$2$ neighborhood.
Only occupied shaded sites contain neighbors.}
\label{fig:schelling-moore}
\end{minipage}
\par\smallskip

The system evolves in discrete time steps $t\rightarrow t+1$. At each
step, agents are visited in a random order. For each agent $i$, a
satisfaction score $S_i(t)$ is computed according to the specific ABM.
The satisfaction indicator is then given by
\[
h_i(t)
=
\begin{cases}
1, & S_i(t)\geq\tau,\\
0, & S_i(t)<\tau,
\end{cases}
\]
where $\tau$ denotes the satisfaction threshold. If $h_i(t)=0$, the
agent relocates to a uniformly selected vacant site from the entire
lattice; otherwise, it remains at its current location. Since updates
are sequential, $S_i(t)$ is evaluated on the current configuration at
the moment agent $i$ is visited, which already reflects the relocations
of the agents visited before it in the same step, rather than on the
snapshot $\vx_t$; consequently, an agent's move/stay label is not a
deterministic function of $\vx_t$. The two
ABMs differ only in the definition of the satisfaction score $S_i(t)$.

\subsection{\ABMm{}: Unweighted Count-Based Satisfaction}

The first ABM evaluates satisfaction through an unweighted count of
same-group neighbors within the Moore neighborhood of radius $1$,
$\mathcal{N}_1(i)$ (Definition~\ref{def:schelling-moore}), i.e.\ the
$8$ surrounding cells (fewer at the boundary, since the lattice is
non-periodic). Let $g_i$ denote the group of agent $i$. The satisfaction
score is
\[
S_i(t)
=
\sum_{j\in\mathcal{N}_1(i)}
\mathbf{1}\!\left[c_j(t)=g_i\right].
\]

Hence, each same-group neighbor contributes equally to the score,
independently of its position within the neighborhood. The threshold is
the integer $\tau=3$: an agent is satisfied if at least $3$ of its
neighbors belong to its own group. \ABMm{} generates the micro-level data
used for pretraining (Section~\ref{sec:schelling-micro-pretraining}).

\subsection{\ABMt{}: Distance-Weighted Satisfaction}
\label{sec:schelling-abm2}

The second ABM assigns distance-dependent weights to same-group
neighbors within the Moore neighborhood $\mathcal{N}_r(i)$ of
Definition~\ref{def:schelling-moore}, whose radius $r$ is a model
parameter, with $r=2$ in the considered implementation.

The Euclidean distance between agents $i$ and $j$ is
\[
d(i,j)
=
\sqrt{
(\xi_i-\xi_j)^2+(\eta_i-\eta_j)^2
}.
\]

The satisfaction score is defined as
\[
S_i(t)
=
\sum_{\substack{j\in\mathcal{N}_r(i)\\c_j(t)=g_i}}
d(i,j)^{-\alpha},
\]
where $\alpha$ controls the rate at which the influence of a
same-group neighbor decreases with distance. In the main experiments
we use $r=2$, $\tau=1.5$, and $\alpha=1.0$. \ABMt{} is the target
system whose macro-level move-rate statistics are used for fine-tuning
(Section~\ref{sec:schelling-macro-training}).

Thus, unlike \ABMm{}, the contribution of each same-group neighbor
depends on its spatial distance from agent $i$. Table~\ref{tab:schelling_comparison}
summarizes the differences between the two ABMs.

\begin{table}[htb]
\centering
\renewcommand{\arraystretch}{1.4}
\begin{tabular}{p{0.25\textwidth} p{0.32\textwidth} p{0.32\textwidth}}
\hline
\textbf{Characteristic}
&
\textbf{\ABMm{}: Count-Based}
&
\textbf{\ABMt{}: Distance-Weighted}
\\
\hline

Neighborhood radius
&
$r=1$
&
$r=2$
\\

Neighbor influence
&
Equal across neighbors
&
Decreases with distance
\\

Weight function
&
$w(i,j)=1$
&
$w(i,j)=d(i,j)^{-\alpha}$
\\

Satisfaction score
&
$\displaystyle
S_i(t)=
\sum_{j\in\mathcal{N}_1(i)}
\mathbf{1}\!\left[c_j(t)=g_i\right]$
&
$\displaystyle
S_i(t)=
\sum_{\substack{j\in\mathcal{N}_2(i)\\c_j(t)=g_i}}
d(i,j)^{-\alpha}$
\\

\hline
\end{tabular}
\caption{Comparison of the two Schelling ABM settings.}
\label{tab:schelling_comparison}
\end{table}

\subsection{Macro-Level Observables}
\label{sec:schelling-observables}

In addition to the individual satisfaction states, the simulations can
be characterized through aggregate observables describing the
macroscopic state of the system. In the current implementation, these
observables are computed for the weighted Schelling ABM.

\begin{enumerate}

    \item \textbf{Fraction of satisfied agents.}
    The fraction of agents that are satisfied at time $t$ is
    \[
    \bar{h}(t)
    =
    \frac{1}{M}\sum_{i=1}^{M}h_i(t).
    \]
    In the recorded snapshots, however, the happiness flag stored at time
    $t\geq1$ is the one evaluated during the transition $t-1\to t$, at the
    moment each agent is visited and before it relocates; an agent that
    has just moved carries the flag \emph{false} into its new cell. The
    recorded quantity therefore does not coincide with $h_i(t)$ computed
    on the configuration $\vx_t$. This statistic does not enter the
    training objective.

    \item \textbf{Number of moves.}
    The number of agents that change their position between consecutive
    time steps is defined as
    \[
    n_{\mathrm{moves}}(t)
    =
    \#\left\{
    i:\bm{\ell}_i(t)\neq \bm{\ell}_i(t-1)
    \right\}.
    \]
    In practice, agent identities are not tracked across snapshots: moves
    are inferred at the cell level, by counting the cells that are
    occupied at time $t-1$ and, at time $t$, are either vacant or
    occupied by an agent of a different group. Cells that change from
    vacant to occupied are not counted, so each relocation is counted
    once. As a consequence, a relocation is not detected when the
    vacated cell is re-occupied, within the same step, by an agent of the
    same group (e.g.\ when two agents of the same group exchange
    positions).

    \item \textbf{Average weighted satisfaction score.}
    For the weighted ABM, the average satisfaction score across agents
    is
    \[
    \bar{S}(t)
    =
    \frac{1}{M}\sum_{i=1}^{M}S_i(t).
    \]

    \item \textbf{Segregation index.}
    The segregation index measures the average fraction of occupied
    radius-$1$ neighbors belonging to the same group. Agents with no
    occupied neighbors are excluded from this calculation. Define
    \[
    \mathcal{I}(t)
    =
    \left\{
    i:
    \left|\mathcal{N}_1^{\mathrm{occ}}(i,t)\right|>0
    \right\},
    \qquad
    M'(t)=|\mathcal{I}(t)|.
    \]
    The segregation index is then
    \[
    \Gamma(t)
    =
    \frac{1}{M'(t)}
    \sum_{i\in\mathcal{I}(t)}
    \frac{
    \displaystyle
    \sum_{j\in\mathcal{N}_1(i)}
    \mathbf{1}\!\left[c_j(t)=g_i\right]
    }{
    \left|\mathcal{N}_1^{\mathrm{occ}}(i,t)\right|
    },
    \]
    where
    \[
    \mathcal{N}_1^{\mathrm{occ}}(i,t)
    =
    \left\{
    j\in\mathcal{N}_1(i):c_j(t)\neq0
    \right\}.
    \]

\end{enumerate}

\paragraph{Move rate.}
The move rate of the transition $t\to t+1$ is the fraction of agents that move in it,
\[
y_t=\frac{n_{\mathrm{moves}}(t+1)}{M},
\qquad
y_{t,g}=\frac{n_{\mathrm{moves},g}(t+1)}{M_g},
\]
where $n_{\mathrm{moves},g}$ counts the movers of group $g$ and $M_g$ is the number of agents of that group.
The rate is indexed by the state $\vx_t$ from which the transition departs, which is the state on which the model predicts it (Section~\ref{sec:schelling-macro-training}).

These observables characterize the evolution of the population-level
configuration without entering the individual satisfaction rule.

\subsection{GNN-ABM Model Architecture}
\label{sec:schelling-architecture}

The learned model is a differentiable surrogate for a single transition of the Schelling ABM, composed of two parts. The first is a custom message-passing graph neural network (GNN) that relaxes the behavioral rule: from the local neighborhood of each agent it predicts the probability that the agent leaves its site, replacing the hand-designed satisfaction test of Section~\ref{sec:schelling-spatial-environment}. The second is a parameter-free relocation step that plays the role of the environment transition: it removes the moving mass from each occupied site and redistributes it over the vacant sites according to the expected outcome of the uniform relocation rule shared by \ABMm{} and \ABMt{}. The destination of a moving agent is therefore not learned. This matches the definition of a neural relaxation (Section~\ref{sec:neural_abm}), in which the network replaces the behavioral rule while the environment transition is that of the classical ABM, and it is legitimate here because the relocation rule is identical in the pretraining and target ABMs, so it is not a source of misspecification. Unlike the asynchronous ABM, the model makes the decisions of all agents in parallel from $\vx_t$, i.e.\ it is a synchronous approximation of the sequential update of Section~\ref{sec:schelling-spatial-environment}. Applying this transition repeatedly generates autonomous multi-step trajectories. The two components are described below.

\paragraph{Graph and features.}
The input state is represented as a graph whose nodes correspond to
lattice sites. Each node $i$ carries an occupancy $o_i$ and the
per-group occupancies $q_{i,1},\ldots,q_{i,G}$, with
$\sum_g q_{i,g}=o_i$, resulting in a node feature vector $\vv_i$ of
dimension
\[
d_{\mathrm{node}} = 1+G = 4 .
\]
On a true ABM state these features are binary: $o_i=1$ if site $i$ is
occupied, and $q_{i,g}=1$ if it is occupied by an agent of group $g$.
After one application of the mean-field step below they become
fractional, $o_i,q_{i,g}\in[0,1]$, and the model is applied to such
\emph{soft} states during autonomous rollouts.
Two sites $i\neq j$ are connected by an edge if they lie in each other's
Chebyshev neighborhood of radius $2$ on the non-periodic lattice, i.e.\
if $\max(|\xi_i-\xi_j|,|\eta_i-\eta_j|)\leq 2$. Each edge carries the relative
displacement between the two sites in lattice units,
$\ve_{ij}=(\Delta\xi_{ij},\Delta\eta_{ij})$, whose entries are integers in
$\{-2,\ldots,2\}$; thus $d_{\mathrm{edge}}=2$. Since the edge features
do not depend on the grid size, the same network can be applied to
lattices of any size.

All hidden layers of the network have the same width
$d_{\mathrm{hidden}}=\texttt{hidden\_dim}=64$ for both grid sizes, and
all activations are ReLU. Below, $\mathrm{Lin}(a\to b)$ denotes an affine layer from
$\mathbb{R}^a$ to $\mathbb{R}^b$, and $\Vert$ denotes concatenation.

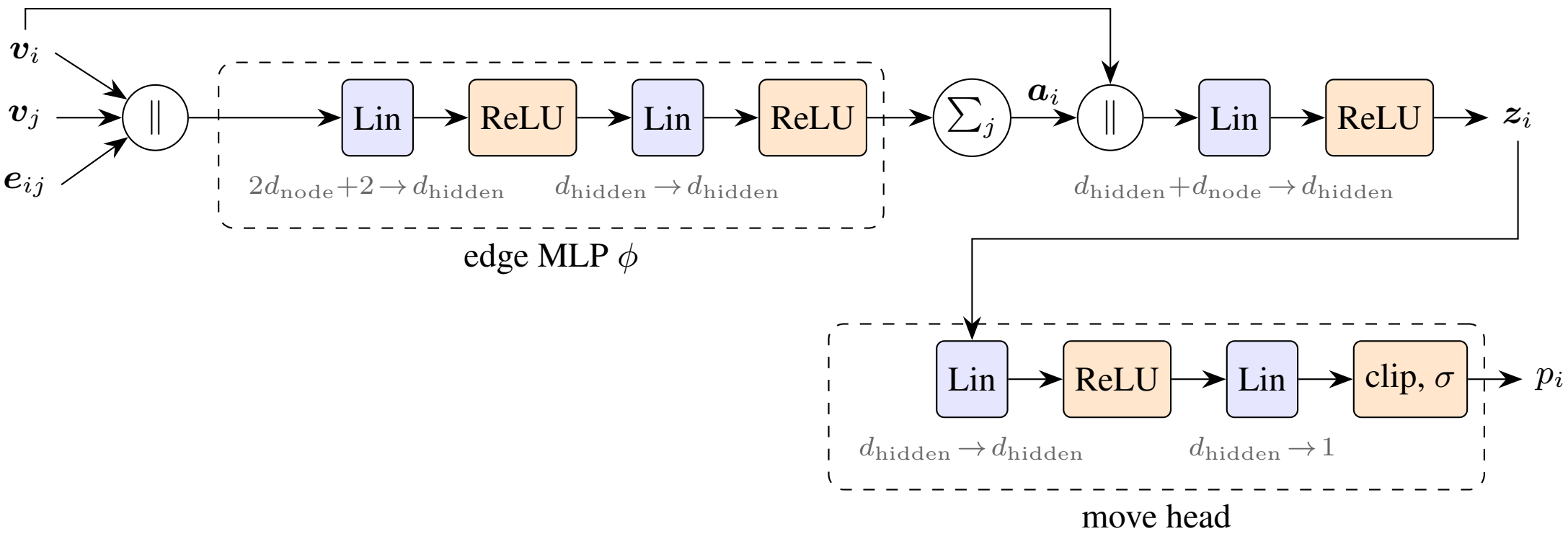
\begin{figure}[h]
\centering
\begin{tikzpicture}[
  >={Stealth[length=2.2mm]},
  node distance=5mm,
  lin/.style={draw, rounded corners=2pt, fill=blue!10, minimum height=7mm,
              inner sep=3pt, font=\small},
  act/.style={draw, rounded corners=2pt, fill=orange!20, minimum height=7mm,
              inner sep=3pt, font=\small},
  op/.style={draw, circle, inner sep=1pt, minimum size=6mm, font=\small},
  io/.style={font=\small},
  dim/.style={font=\scriptsize, text=black!60},
]
\node[io] (vj) {$\vv_j$};
\node[io, above=1.5mm of vj] (vi) {$\vv_i$};
\node[io, below=1.5mm of vj] (eij) {$\ve_{ij}$};
\node[op, right=6mm of vj] (cat1) {$\Vert$};
\foreach \n in {vi,vj,eij} \draw[->] (\n.east) -- (cat1);
\node[lin, right=14mm of cat1] (l1) {Lin};
\node[dim, below=0.5mm of l1] (d1) {$2d_{\mathrm{node}}{+}2\!\to\! d_{\mathrm{hidden}}$};
\node[act, right=of l1] (r1) {ReLU};
\node[lin, right=of r1] (l2) {Lin};
\node[dim, below=0.5mm of l2] (d2) {$d_{\mathrm{hidden}}\!\to\! d_{\mathrm{hidden}}$};
\node[act, right=of l2] (r2) {ReLU};
\draw[->] (cat1) -- (l1);
\draw[->] (l1) -- (r1);
\draw[->] (r1) -- (l2);
\draw[->] (l2) -- (r2);
\node[draw, dashed, rounded corners, inner sep=1.5mm,
      fit=(l1)(r2)(d1)(d2)] (phi) {};
\node[font=\small, anchor=north] at (phi.south) {edge MLP $\phi$};
\node[op, right=6mm of r2] (sum) {$\textstyle\sum_j$};
\draw[->] (r2) -- (sum);
\node[op, right=6mm of sum] (cat2) {$\Vert$};
\draw[->] (sum) -- node[above, font=\small] {$\va_i$} (cat2);
\draw[->] (vi.north) |- ($(cat2)+(0,10mm)$) -- (cat2);
\node[lin, right=of cat2] (l3) {Lin};
\node[dim, below=0.5mm of l3] {$d_{\mathrm{hidden}}{+}d_{\mathrm{node}}\!\to\! d_{\mathrm{hidden}}$};
\node[act, right=of l3] (r3) {ReLU};
\node[io, right=5mm of r3] (zi) {$\vz_i$};
\draw[->] (cat2) -- (l3);
\draw[->] (l3) -- (r3);
\draw[->] (r3) -- (zi);
\node[lin] (l4) at ($(sum)+(0,-24mm)$) {Lin};
\node[dim, below=0.5mm of l4] (d4) {$d_{\mathrm{hidden}}\!\to\! d_{\mathrm{hidden}}$};
\node[act, right=of l4] (r4) {ReLU};
\node[lin, right=of r4] (l5) {Lin};
\node[dim, below=0.5mm of l5] (d5) {$d_{\mathrm{hidden}}\!\to\! 1$};
\node[act, right=of l5] (sg) {clip, $\sigma$};
\node[io, right=5mm of sg] (pi) {$p_i$};
\draw[->] (zi.south) -- ++(0,-9mm) -| (l4.north);
\draw[->] (l4) -- (r4);
\draw[->] (r4) -- (l5);
\draw[->] (l5) -- (sg);
\draw[->] (sg) -- (pi);
\node[draw, dashed, rounded corners, inner sep=1.5mm,
      fit=(l4)(l5)(d4)(d5)(r4)(sg)] (mh) {};
\node[font=\small, anchor=north] at (mh.south) {move head};
\end{tikzpicture}
\caption{Schematic of the learned part of the transition: the
message-passing encoder, with the structure of the edge MLP $\phi$
(dashed box), the sum over neighbors and the node update producing
$\vz_i$, followed by the move head mapping $\vz_i$ to the move
probability $p_i$. Blue: affine layers (input$\to$output width in
gray); orange: activations; $\Vert$: concatenation.}
\label{fig:schelling_encoder}
\end{figure}

\paragraph{Message-passing encoder.}
The encoder performs a single round of message passing. For each edge,
an edge MLP (dashed box ``edge MLP $\phi$'' in the top row of
Figure~\ref{fig:schelling_encoder})
\[
\phi:\;
\mathrm{Lin}(2d_{\mathrm{node}}+2\to d_{\mathrm{hidden}})
\to\mathrm{ReLU}\to
\mathrm{Lin}(d_{\mathrm{hidden}}\to d_{\mathrm{hidden}})
\to\mathrm{ReLU}
\]
computes a message from the features of the two endpoints and the edge
feature $\ve_{ij}$. Messages are aggregated at each node by summation (node $\sum_j$ in
Figure~\ref{fig:schelling_encoder}),
$\va_i=\sum_{j}\phi(\vv_i\Vert \vv_j\Vert \ve_{ij})$, and the node representation
is obtained by concatenating the aggregated message with the node's own
features (blocks between $\va_i$ and $\vz_i$ in the top row of
Figure~\ref{fig:schelling_encoder}),
\[
\vz_i=\mathrm{ReLU}\!\left(
\mathrm{Lin}(d_{\mathrm{hidden}}+d_{\mathrm{node}}\to d_{\mathrm{hidden}})
\,[\,\va_i\Vert \vv_i\,]\right).
\]
With a single round of message passing over a radius-$2$ neighborhood,
the receptive field of each node covers the neighborhoods used by both
\ABMm{} (radius $1$) and \ABMt{} (radius $2$).

\paragraph{Move head.}
The move head
$\mathrm{Lin}(d_{\mathrm{hidden}}\to d_{\mathrm{hidden}})\to\mathrm{ReLU}\to\mathrm{Lin}(d_{\mathrm{hidden}}\to 1)$
(dashed box ``move head'' in the bottom row of
Figure~\ref{fig:schelling_encoder}) maps the node representation $\vz_i$ to a logit that is clipped to
$[-20,20]$ (after replacing non-finite values) and passed through a sigmoid, giving the probability $p_i$
that the agent at site $i$ leaves its current location. The moving mass
of site $i$ is $\mu_i=p_i\,o_i$, so that empty sites contribute no
moving mass. The encoder and the move head are the only learned components of the transition; the relocation step has no parameters.

\paragraph{Mean-field relocation.}
In the ABM, an agent that decides to move is sent to a site drawn
uniformly at random among the vacant ones. The model replaces this
random destination by its expectation. Let
\[
\kappa_j = 1-o_j,
\qquad
E=\sum_j \kappa_j,
\qquad
\bar{\mu}=\sum_i \mu_i
\]
denote the free capacity of site $j$ (with $o_j$ clamped to $[0,1]$), the total free capacity of the
lattice, and the total moving mass. If more mass tries to move than
there is free capacity, all move probabilities are rescaled by the same
factor
\[
\sigma=\min\!\left(1,\frac{E}{\bar{\mu}}\right),
\]
so that the fraction of mass leaving site $i$ is
$\omega_i=\sigma\,p_i$. The mass that leaves is pooled and redistributed
over the lattice in proportion to the free capacity of each site,
$\lambda_j=\kappa_j/E$, separately for each group:
\[
\begin{aligned}
\hat{o}_{j,t+1}
&=
o_{j,t}\,(1-\omega_j)
+
\lambda_j\sum_i o_{i,t}\,\omega_i,
\\
\hat{q}_{j,g,t+1}
&=
q_{j,g,t}\,(1-\omega_j)
+
\lambda_j\sum_i q_{i,g,t}\,\omega_i,
\qquad g=1,\ldots,G.
\end{aligned}
\]
Each vacant site therefore receives, on average, the same number of
arrivals it would receive if every moving agent picked a vacant site
uniformly at random. The step conserves the mass of each group, since
$\sum_j\lambda_j=1$, and never fills a site beyond capacity, since the
arriving mass is at most $\sigma\bar{\mu}\leq E$, so
$\hat{o}_j\leq o_j+\kappa_j=1$. In the main experiments $M/N\leq0.49$
(Section~\ref{sec:schelling-experimental-setup}), so there are more
vacant sites than agents, the moving mass always fits in the free
capacity ($\bar{\mu}\leq M<N-M=E$), and $\sigma=1$. This does not always
hold in the ablation, as discussed in Section~\ref{sec:schelling-ablation}.
The step has no trainable parameters and costs $O(N)$; since the encoder
is linear in the number of edges, the whole transition is linear in the
size of the lattice.

\paragraph{Approximations.}
The mean-field step differs from the ABM relocation in two respects.
First, it is synchronous: only the sites that are vacant in $\vx_t$
receive mass, whereas in the ABM a site vacated by an agent can be
occupied by another agent visited later in the same step. Second, it
transports the \emph{expected} configuration rather than a sampled one:
the mass arriving at a vacant site is a mixture of all groups, in
proportion to how much of each group is moving, whereas in the ABM each
site is occupied by a single agent of a single group. This approximation
affects only the autonomous rollouts used for macro-level training
(Section~\ref{sec:schelling-macro-training}); micro-level pretraining
and all metrics in the tables are teacher-forced, so in these the model is
always applied to the true, binary ABM states $\vx_t$.

\subsection{Experimental Setup and Parameters}
\label{sec:schelling-experimental-setup}
\label{sec:schelling-parameters}

We consider two configurations, a $16\times16$ and a $64\times64$
lattice. They share the satisfaction rules, losses, training protocol,
and GNN architecture, and differ only in grid size and number of agents,
chosen so that the occupancy density is roughly the same in both. Since
the transition is linear in the number of sites
(Section~\ref{sec:schelling-architecture}), the architecture needs no
change. All parameter values for both configurations are listed in
Table~\ref{tab:shelling_init_params}, and the results in
Table~\ref{tab:Sh_all_metrics}.

\begin{table*}[!t]
\centering

\renewcommand{\arraystretch}{1.12}
\setlength{\tabcolsep}{7pt}

\begin{tabular}{lcc}
\toprule
\textbf{Parameter}
& \textbf{Schelling 16$\times$16}
& \textbf{Schelling 64$\times$64} \\
\midrule

\rowcolor{gray!10}
\multicolumn{3}{l}{\textit{Run setup}} \\

\texttt{seed}
& \texttt{0--14}
& \texttt{0--14} \\

\texttt{n\_run}
& \texttt{50}
& \texttt{50} \\

\midrule

\rowcolor{gray!10}
\multicolumn{3}{l}{\textit{Simulation (shared)}} \\

\texttt{N\_agents}
& \texttt{120}
& \texttt{2000} \\

\texttt{griddim}
& \texttt{16}
& \texttt{64} \\

\texttt{Time}
& \texttt{15}
& \texttt{15} \\

\texttt{ngroups}
& \texttt{3}
& \texttt{3} \\

\texttt{ABM\_sim}
& \texttt{true}
& \texttt{true} \\

\midrule

\rowcolor{gray!10}
\multicolumn{3}{l}{\textit{\ABMm{} (micro supervision)}} \\

\texttt{threshold\_count}
& \texttt{3}
& \texttt{3} \\

\texttt{neighborhood}
& Moore, $r=1$
& Moore, $r=1$ \\

\midrule

\rowcolor{gray!10}
\multicolumn{3}{l}{\textit{\ABMt{} (macro supervision)}} \\

\texttt{threshold\_weighted}
& \texttt{1.5}
& \texttt{1.5} \\

\texttt{alpha}
& \texttt{1.0}
& \texttt{1.0} \\

\texttt{neighborhood}
& Moore, $r=2$
& Moore, $r=2$ \\

\midrule

\rowcolor{gray!10}
\multicolumn{3}{l}{\textit{GNN architecture}} \\

\texttt{hidden\_dim}
& \texttt{64}
& \texttt{64} \\

\midrule

\rowcolor{gray!10}
\multicolumn{3}{l}{\textit{Micro (one-step) training}} \\

\texttt{lr}
& \texttt{5e-3}
& \texttt{5e-3} \\

\texttt{N\_epoch}
& \texttt{30}
& \texttt{30} \\

\texttt{optimizer}
& Adam
& Adam \\

\texttt{weight\_decay}
& \texttt{1e-5}
& \texttt{1e-5} \\

\texttt{lr\_schedule}
& cosine, to $1\%$
& cosine, to $1\%$ \\

\texttt{grad\_clip}
& \texttt{0.5}
& \texttt{0.5} \\

\texttt{batch\_size}
& \texttt{32}
& \texttt{32} \\

\texttt{model\_selection}
& best val.\ loss
& best val.\ loss \\

\midrule

\rowcolor{gray!10}
\multicolumn{3}{l}{\textit{Loss weights}} \\

$\lambda_{\mathrm{state}}$
& \texttt{1.0}
& \texttt{1.0} \\

$\lambda_{\mathrm{move}}$
& \texttt{1.0}
& \texttt{1.0} \\

$\lambda_{\mathrm{capacity}}$
& \texttt{10.0}
& \texttt{10.0} \\

$\lambda_{\mathrm{mass}}$
& \texttt{5.0}
& \texttt{5.0} \\

$\lambda_{\mathrm{group}}$
& \texttt{5.0}
& \texttt{5.0} \\

$\lambda_{\mathrm{consistency}}$
& \texttt{1.0}
& \texttt{1.0} \\

\midrule

\rowcolor{gray!10}
\multicolumn{3}{l}{\textit{Evaluation \& macro-level training}} \\

\texttt{eval\_rollout\_steps}
& \texttt{15}
& \texttt{15} \\

\texttt{macro\_supervision\_mode}
& \texttt{trajectory}
& \texttt{trajectory} \\

\texttt{macro\_epoch}
& \texttt{20}
& \texttt{20} \\

\texttt{macro\_only\_lr}
& \texttt{1e-3}
& \texttt{1e-3} \\

\texttt{macro\_finetune\_lr}
& \texttt{1e-3}
& \texttt{1e-3} \\

\bottomrule
\end{tabular}

\caption{Parameters of the Schelling experiments on the $16\times16$ and $64\times64$ grids.}
\label{tab:shelling_init_params}
\end{table*}

The parameters cover (i) the ABM simulation used to generate training
and evaluation data, (ii) the GNN architecture, and (iii) the
micro-level and macro-level training stages described in the following
sections. We describe them group by group.

\paragraph{Run setup.} These parameters control the independent runs
over which results are aggregated.
\begin{itemize}
\item \texttt{seed}: run-specific random seed, controlling the initial
agent placement and the stochastic elements of both the ABM and the
training procedure. The metrics in Table~\ref{tab:Sh_all_metrics} are
aggregated over the $15$ seeds $0$--$14$ for both grid sizes.
\item \texttt{n\_run}: number of ABM simulations generated for each
seed, split $80/10/10$ into training, validation, and test sets, so each
seed is evaluated on $5$ held-out test simulations. The $r$-th
simulation of \ABMm{} and the $r$-th simulation of \ABMt{} use the same
random seed, $\texttt{seed}\cdot\texttt{n\_run}+r$, and therefore start
from the same initial configuration.
\end{itemize}

\paragraph{Simulation (shared).} These parameters are common to \ABMm{}
and \ABMt{}.
\begin{itemize}
\item \texttt{N\_agents}: population size $M$
(Section~\ref{sec:schelling-spatial-environment}).
\item \texttt{griddim}: lattice side length, $W=H=\texttt{griddim}$
(Section~\ref{sec:schelling-spatial-environment}).
\item \texttt{Time}: number of grid snapshots recorded in each
trajectory, i.e., $\texttt{Time}-1$ ABM transitions.
\item \texttt{ngroups}: number of agent groups $G$.
\item \texttt{ABM\_sim}: the ground-truth trajectories used for
pretraining and evaluation are generated by directly simulating the ABM
(rather than, e.g., being loaded from a cached dataset).
\end{itemize}

\paragraph{\ABMm{} (micro supervision).} These parameters instantiate the
count-based satisfaction rule of \ABMm{}, which generates the micro-level
pretraining data. Both grid sizes use the same configuration.
\begin{itemize}
\item \texttt{threshold\_count}: integer satisfaction threshold
$\tau=3$, fixed in the simulation code rather than exposed as a
command-line argument.
\item \texttt{neighborhood}: Moore neighborhood of radius $r=1$ on the
non-periodic lattice.
\end{itemize}

\paragraph{\ABMt{} (macro supervision).} These parameters instantiate
the distance-weighted satisfaction rule of \ABMt{}
(Section~\ref{sec:schelling-abm2}). Both grid sizes use the same
configuration, so that the two experiments differ only in scale and not
in the underlying satisfaction rule.
\begin{itemize}
\item \texttt{threshold\_weighted}: satisfaction threshold $\tau=1.5$.
\item \texttt{alpha}: distance-decay exponent $\alpha=1.0$.
\item \texttt{neighborhood}: Moore neighborhood of radius $r=2$ on the
non-periodic lattice.
\end{itemize}

\paragraph{GNN architecture.} The mean-field relocation step has no
parameters, so the only architectural setting is the encoder width.
\begin{itemize}
\item \texttt{hidden\_dim}: dimension $d_{\mathrm{hidden}}=64$ of the
node representation produced by the message-passing encoder
(Section~\ref{sec:schelling-architecture}), for both grid sizes.
\end{itemize}

\paragraph{Micro (one-step) training.} These parameters set the
micro-level pretraining schedule
(Section~\ref{sec:schelling-micro-pretraining}), identical for both grid
sizes.
\begin{itemize}
\item \texttt{lr}: initial Adam learning rate ($5\times10^{-3}$),
decayed with a cosine schedule to $1\%$ of its value over the
pretraining epochs.
\item \texttt{N\_epoch}: number of pretraining epochs ($30$).
\end{itemize}

\paragraph{Loss weights.} The $\lambda$ parameters are the weights of
the terms of the micro-level pretraining objective
$\mathcal{L}_{\mathrm{micro}}$ in Eq.~\eqref{eq:schelling-micro-loss},
identical for both grid sizes.

\paragraph{Evaluation \& macro-level training.} These parameters set
macro-level training (Section~\ref{sec:schelling-macro-training}),
identical for both grid sizes.
\begin{itemize}
\item \texttt{eval\_rollout\_steps}: length of the autonomous rollout
generated during macro-level training, over which the macro-level loss
$\mathcal{L}_{\mathrm{macro}}$ is computed. It does not affect the
reported metrics (Tables~\ref{tab:schelling_summary_main}
and~\ref{tab:Sh_all_metrics}), which are computed teacher-forced on the
true \ABMt{} states.
\item \texttt{macro\_supervision\_mode}: whether this loss is evaluated
only at the final step of the rollout (\texttt{final}) or at every step
of the trajectory (\texttt{trajectory}, used for both grid sizes).
\item \texttt{macro\_epoch}: number of macro-level training epochs
($20$).
\item \texttt{macro\_finetune\_lr}: initial Adam learning rate of
\emph{\MtwoM{}} (fine-tuning from the micro-pretrained weights).
\item \texttt{macro\_only\_lr}: initial Adam learning rate of
\emph{Macro training from scratch}.
\end{itemize}
Both learning rates are $10^{-3}$ and are decayed with a cosine schedule
to $1\%$ of their value over the macro-level epochs; both strategies use
Adam with weight decay $10^{-5}$ and gradient clipping at norm $1.0$. The Macro-only
learning rate is the best value found by a sweep over learning rates,
and \MtwoM{} reuses it unchanged, so that the two methods differ only in
their initialization (Section~\ref{sec:schelling-macro-training}).

\subsection{Micro-Level Pretraining}
\label{sec:schelling-micro-pretraining}

\begin{figure}[!b]
    \begin{subfigure}{0.33\textwidth}
      \includegraphics[width=\linewidth]{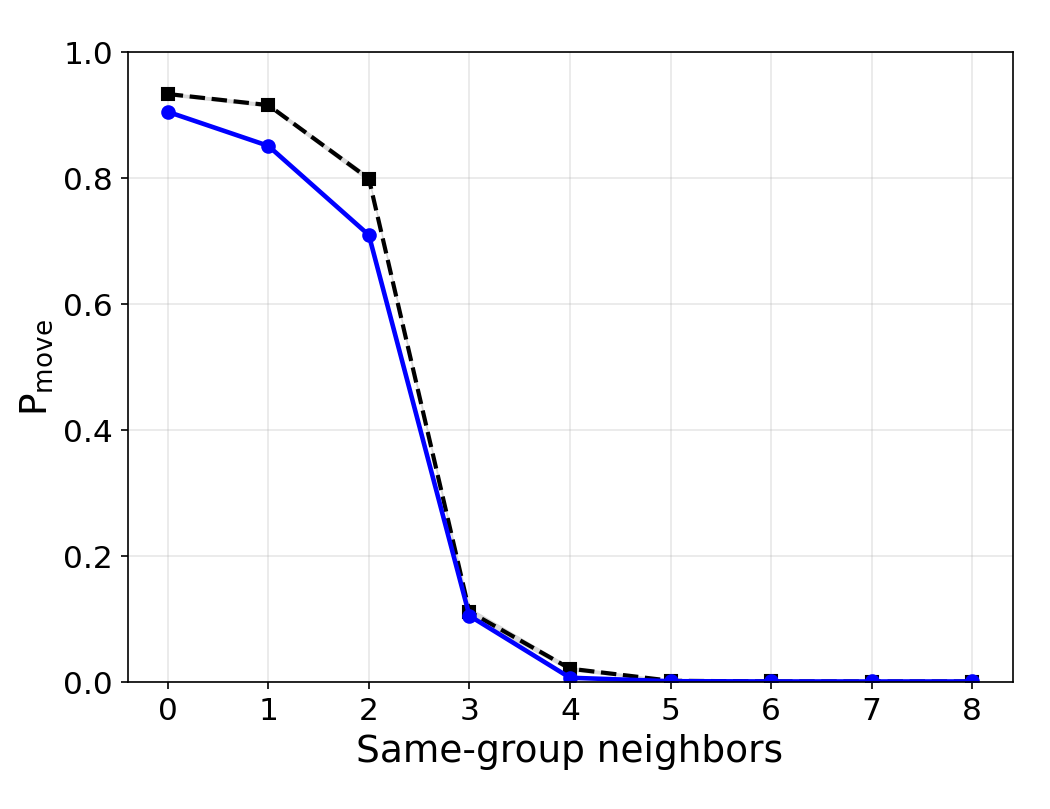}
      \caption{}
    \end{subfigure}\hfil
    \begin{subfigure}{0.33\textwidth}
      \includegraphics[width=\linewidth]{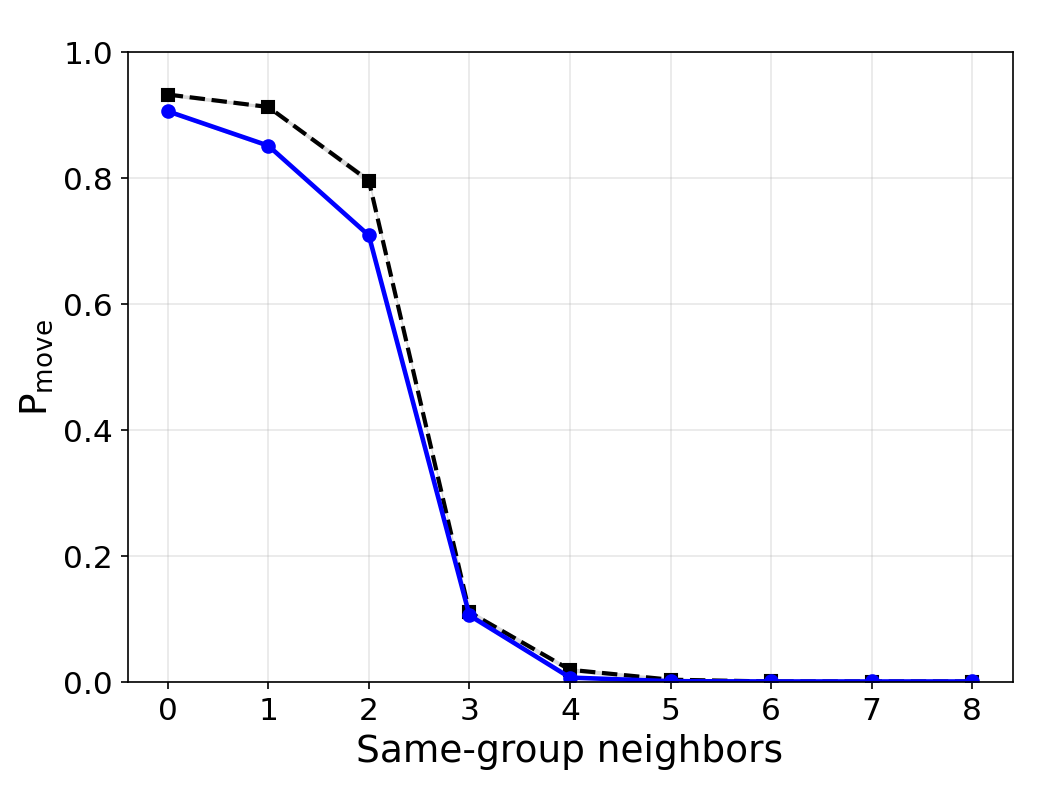}
      \caption{}
    \end{subfigure}\hfil
    \begin{subfigure}{0.33\textwidth}
      \includegraphics[width=\linewidth]{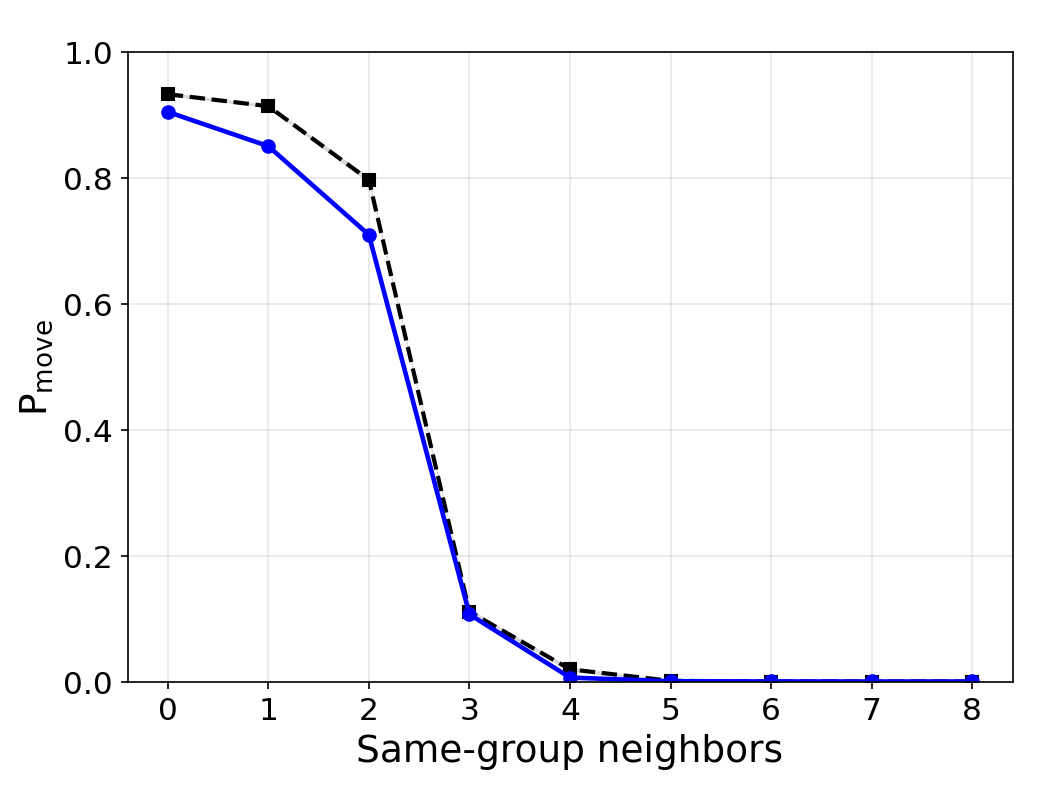}
      \caption{}
    \end{subfigure}
    \caption{Calibration of micro-level pretraining on \ABMm{}, $64\times64$ grid. Each panel shows the move probability as a function of the number of same-group neighbors, predicted by the pretrained GNN and observed in the \ABMm{} transitions. (a) group 1, (b) group 2, (c) group 3.}
    \label{fig:pretrain_calib}
\end{figure}

The first training stage pretrains the GNN to reproduce individual
transitions of \ABMm{}, the unweighted count-based rule (threshold
$\tau=3$, Moore neighborhood of radius $1$). Training is teacher-forced: for each training sample,
the model receives the true state $\vx_t$ and predicts the next state
$\vx_{t+1}$,
\[
\vx_t \longrightarrow \hat{\vx}_{t+1},
\]
without recursively feeding its own predictions back into subsequent
steps.

The pretraining objective combines six loss components:
\begin{equation}
\label{eq:schelling-micro-loss}
\begin{aligned}
\mathcal{L}_{\mathrm{micro}}
={}&
\lambda_{\mathrm{state}}\mathcal{L}_{\mathrm{state}}
+
\lambda_{\mathrm{move}}\mathcal{L}_{\mathrm{move}}
+
\lambda_{\mathrm{capacity}}\mathcal{L}_{\mathrm{capacity}}
\\
&\hspace{3em}
+
\lambda_{\mathrm{mass}}\mathcal{L}_{\mathrm{mass}}
+
\lambda_{\mathrm{group}}\mathcal{L}_{\mathrm{group}}
+
\lambda_{\mathrm{consistency}}\mathcal{L}_{\mathrm{consistency}}.
\end{aligned}
\end{equation}

The state reconstruction loss measures the discrepancy between the
predicted and true next states using mean squared error on both
occupancy and per-group shares:
\[
\mathcal{L}_{\mathrm{state}}
=
\operatorname{MSE}
(\hat{\vx}_{t+1}^{\mathrm{occ}},\vx_{t+1}^{\mathrm{occ}})
+
\operatorname{MSE}
(\hat{\vx}_{t+1}^{\mathrm{group}},\vx_{t+1}^{\mathrm{group}}).
\]
Since $\hat{\vx}_{t+1}$ is the expected next state under uniform
relocation, while $\vx_{t+1}$ is a single realization of it, this term
cannot be driven to zero at the vacant sites; its gradient reaches the
network only through the move probabilities $p_i$, and it rewards
predicting the correct amount of mass leaving each occupied site.

Move supervision uses binary cross-entropy between the predicted move
logits and a binary move indicator $\vm_t$ inferred at the cell level: a
cell counts as \emph{moved} if it is occupied at time $t$ and, at time
$t+1$, is either vacant or occupied by an agent of a different group.
As for the move counts of Section~\ref{sec:schelling-spatial-environment},
an agent whose cell is re-occupied within the same step by an agent of
the same group is therefore labeled as having stayed. The per-node loss
is multiplied by the occupancy mask, so that empty cells contribute
zero, and then averaged over all nodes (not only the occupied ones):
\[
\mathcal{L}_{\mathrm{move}}
=
\operatorname{BCE}
(\hat{\vm}_t,\vm_t).
\]

The remaining four terms penalize violations of the physical
constraints of the lattice. The capacity loss penalizes predicted
occupancy exceeding one agent per cell,
\[
\mathcal{L}_{\mathrm{capacity}}
=
\operatorname{mean}
\left[
\operatorname{ReLU}
(\hat{\vo}_{t+1}-1)^2
\right],
\]
the mass losses penalize violations of global and per-group mass
conservation,
\[
\mathcal{L}_{\mathrm{mass}}
=
\left(
\sum_s \hat{o}_{s,t+1}
-
\sum_s o_{s,t}
\right)^2,
\qquad
\mathcal{L}_{\mathrm{group}}
=
\frac{1}{G}\sum_{g=1}^{G}
\left(
\sum_s \hat{q}_{s,g,t+1}
-
\sum_s q_{s,g,t}
\right)^2,
\]
and the consistency loss penalizes disagreement between total predicted
occupancy and the sum of predicted group occupancies,
\[
\mathcal{L}_{\mathrm{consistency}}
=
\operatorname{MSE}
\left(
\hat{\vo}_{t+1},
\sum_{g=1}^{G}\hat{\vq}_{t+1,g}
\right).
\]
Because the mean-field step satisfies all four constraints by
construction (Section~\ref{sec:schelling-architecture}), these terms are
zero up to floating-point error and do not contribute to training; in
practice the model is trained by $\mathcal{L}_{\mathrm{state}}$ and
$\mathcal{L}_{\mathrm{move}}$ alone. We keep them in the objective as a
safeguard, and report them for completeness.

Figure~\ref{fig:pretrain_calib} compares predicted and observed move frequencies on \ABMm{} for each group on the $64\times64$ grid. Both decline sharply between two and three same-group neighbors, as expected from the pretraining rule.

\subsection{Macro-Level Training}
\label{sec:schelling-macro-training}

Following micro-level pretraining, the model is trained using
macroscopic observations of the weighted Schelling ABM. In contrast to
the teacher-forced pretraining stage, macro-level training is performed
using autonomous multi-step rollouts.

For Schelling, macro-level training unrolls the model autonomously from
the true initial configuration $\vx_0$ of the \ABMt{} trajectory over the full
trajectory, without re-initialization from observed states. The model
generates every subsequent state using its own predictions:
\[
\vx_0
\longrightarrow
\hat{\vx}_{1}
\longrightarrow
\hat{\vx}_{2}
\longrightarrow
\cdots
\longrightarrow
\hat{\vx}_{T},
\]
where $T$ is the last step of the trajectory.

Gradients are propagated through the whole rollout using
backpropagation through time. During macro-level training the
model observes only the true initial lattice configuration of the target
system (agent positions and groups). It never observes the individual
move/stay actions, and the loss itself depends only on aggregate
move-rate statistics. In both the micro-level
and the macro-level stage, the checkpoint with the lowest validation loss is
restored at the end of training.

The macro-level objective is based exclusively on move-rate
statistics. In particular, the loss compares the predicted and target
overall move rate together with the corresponding per-group move rates:
\[
\mathcal{L}_{\mathrm{macro}}
=
\operatorname{MSE}
\left(
\hat{\mathbf{y}}_{\mathrm{move}},
\vy_{\mathrm{move}}
\right).
\]
Along the rollout, the predicted move rate at step $t$, compared with the observed rate $y_t$ of the move from $t$ to $t+1$, is the mean
predicted move probability over the sites that are occupied in the
rolled-out soft state, and the predicted move rate of group $g$ is the
same mean restricted to the sites whose dominant group is $g$:
\[
\hat{y}_{t}
=
\frac{1}{|\mathcal{O}_t|}\sum_{i\in\mathcal{O}_t} p_{i,t},
\qquad
\hat{y}_{t,g}
=
\frac{1}{|\mathcal{O}_{t,g}|}\sum_{i\in\mathcal{O}_{t,g}} p_{i,t},
\]
\[
\mathcal{O}_t=\{i:\hat{o}_{i,t}>0.5\},
\qquad
\mathcal{O}_{t,g}=\{i\in\mathcal{O}_t:\operatorname*{arg\,max}_{g'}\hat{q}_{i,g',t}=g\}.
\]
The masks are not differentiated; gradients flow through the move
probabilities $p_{i,t}$ and, along the rollout, through the states on
which they are computed. The probabilities are taken before the global
rescaling $\sigma$, which is in any case equal to $1$ at the densities
used here. The target vector $\vy_{\mathrm{move}}$ stacks, at every step $t$, the overall move rate $y_t$ and the three per-group move rates $y_{t,g}$ of \ABMt{} (Section~\ref{sec:schelling-observables}).

Additional macro-level statistics are computed from the simulations
for evaluation only and do not enter the objective. The loss is
evaluated at every step of a single rollout from $t=0$ spanning the
whole trajectory ($14$ transitions), with one optimizer step per
training trajectory (no batching); the corresponding settings are
listed in Table~\ref{tab:shelling_init_params}.

Two macro-training strategies are compared (Section~\ref{sec:setup}):
\MtwoM{} initializes the GNN with the weights obtained during
micro-level pretraining and fine-tunes them on the macro-level
objective, while Macro-only starts from freshly initialized parameters
(Xavier-uniform weight matrices and zero biases). Their optimization
settings are reported in Section~\ref{sec:schelling-parameters}.

\newpage
\FloatBarrier
\subsection{Results}
\label{sec:schelling-results}

Table~\ref{tab:Sh_all_metrics} reports the per-metric and per-group
results on both grid sizes (mean $\pm$ standard deviation over $15$ seeds;
metrics defined in Appendix~\ref{sec:schelling-metrics}). \MtwoM{}
achieves the best value on every metric, for every agent group and on
both grids.

\begin{figure}[p]
    \centering
    \makebox[\textwidth][c]{\begin{minipage}{1.15\textwidth}
    \centering

    {\large\textbf{Schelling, $16\times16$ grid: Pre-trained vs.\ Macro-only vs.\ \MtwoM{}}}

    \bigskip
    \textbf{Per-group analysis}

    \smallskip
    {\small\textit{Move probability vs.\ number of same-type neighbors (dashed black: \ABMt{})}}\\[2pt]

    \begin{subfigure}{0.33\textwidth}
      \includegraphics[width=\linewidth]{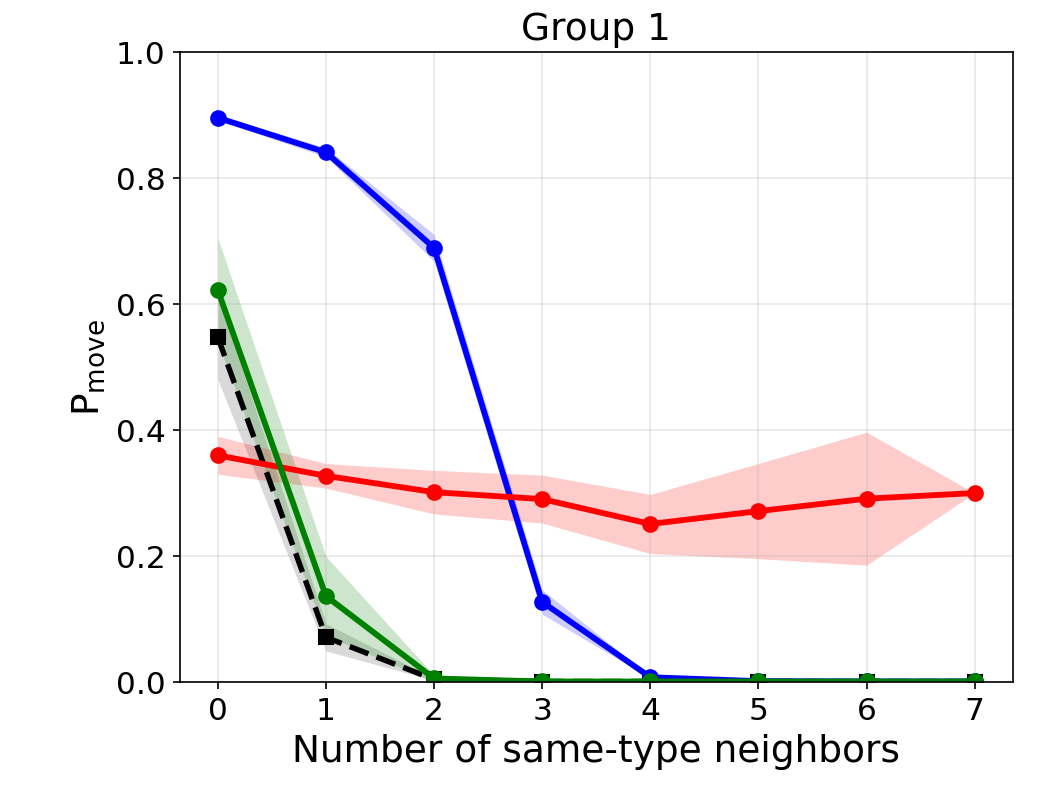}
    \end{subfigure}\hfil
    \begin{subfigure}{0.33\textwidth}
      \includegraphics[width=\linewidth]{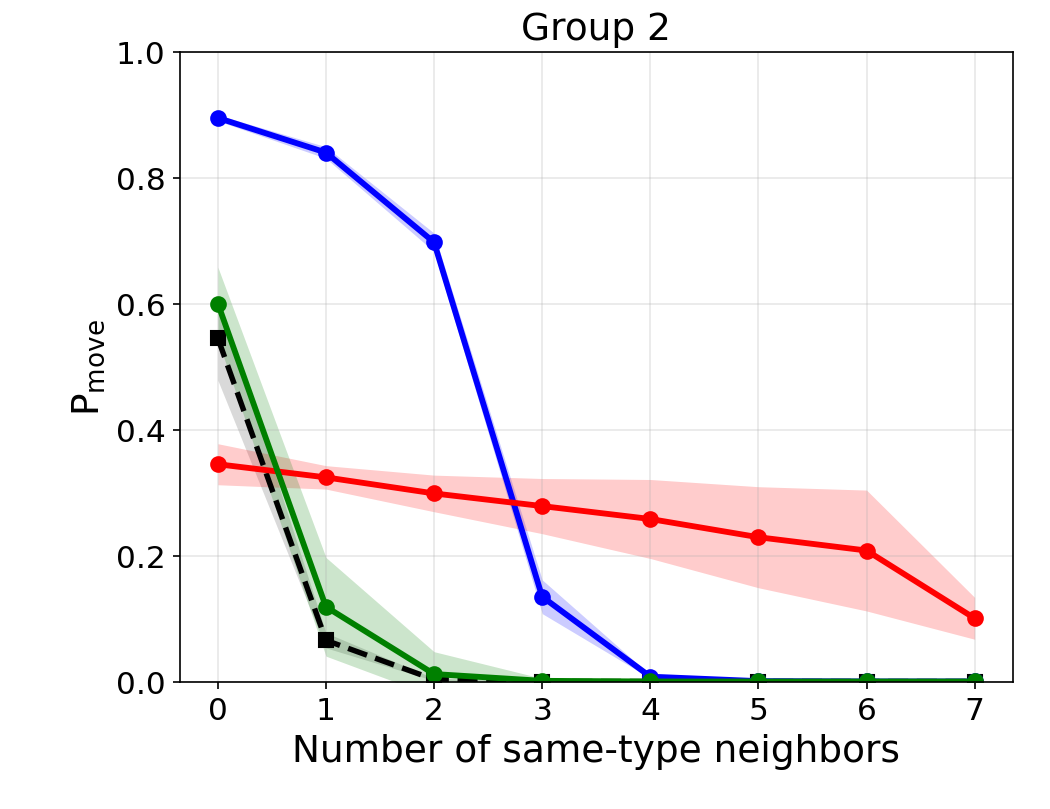}
    \end{subfigure}\hfil
    \begin{subfigure}{0.33\textwidth}
      \includegraphics[width=\linewidth]{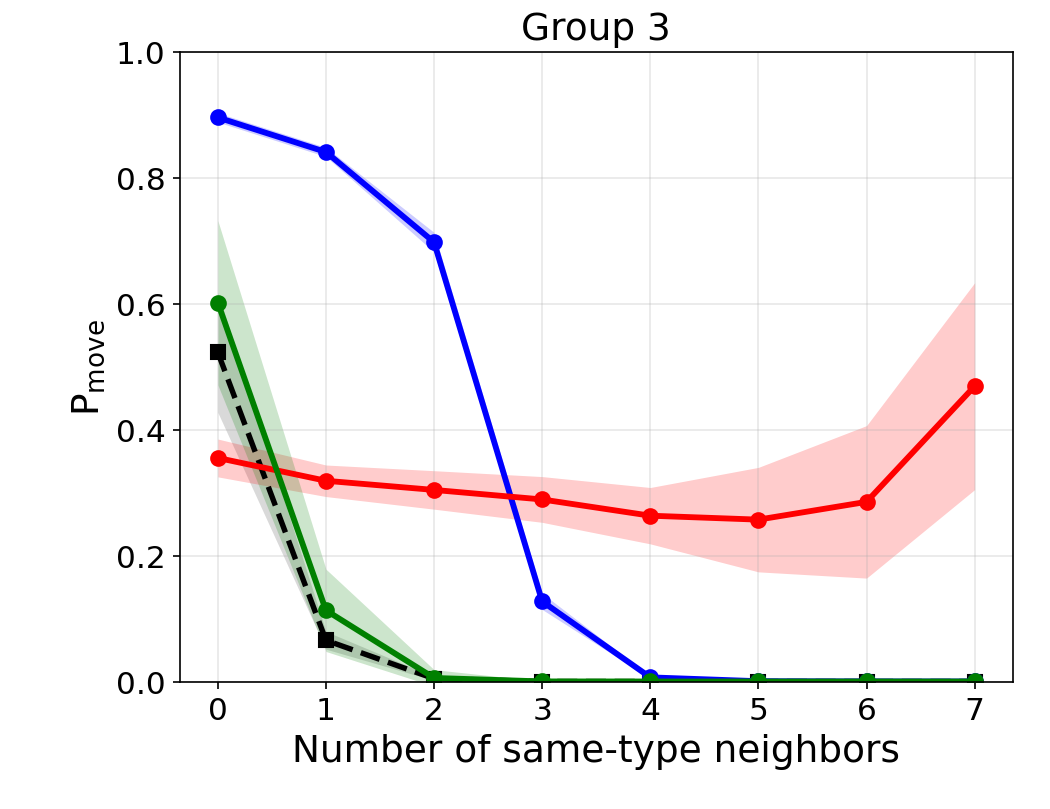}
    \end{subfigure}

    \bigskip
    {\small\textit{Move-rate MAE per group}}\\[2pt]
    \begin{subfigure}{0.33\textwidth}
      \includegraphics[width=\linewidth]{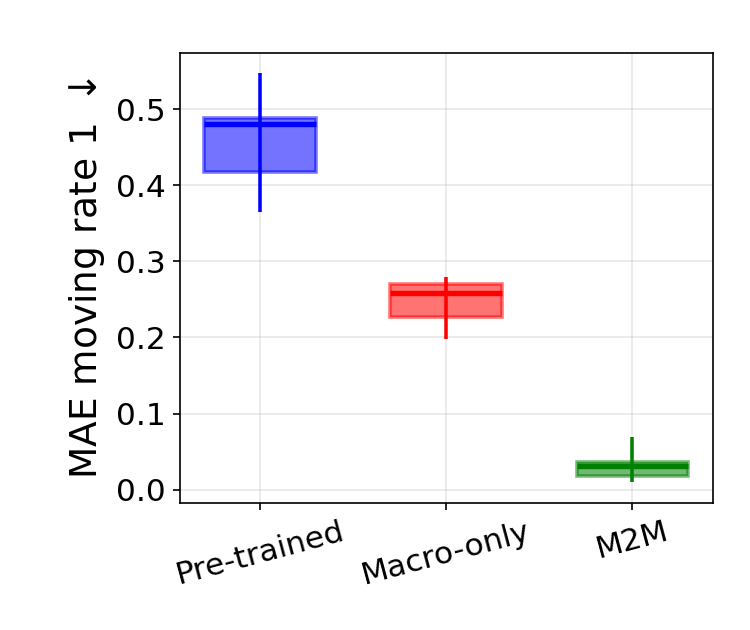}
    \end{subfigure}\hfil
    \begin{subfigure}{0.33\textwidth}
      \includegraphics[width=\linewidth]{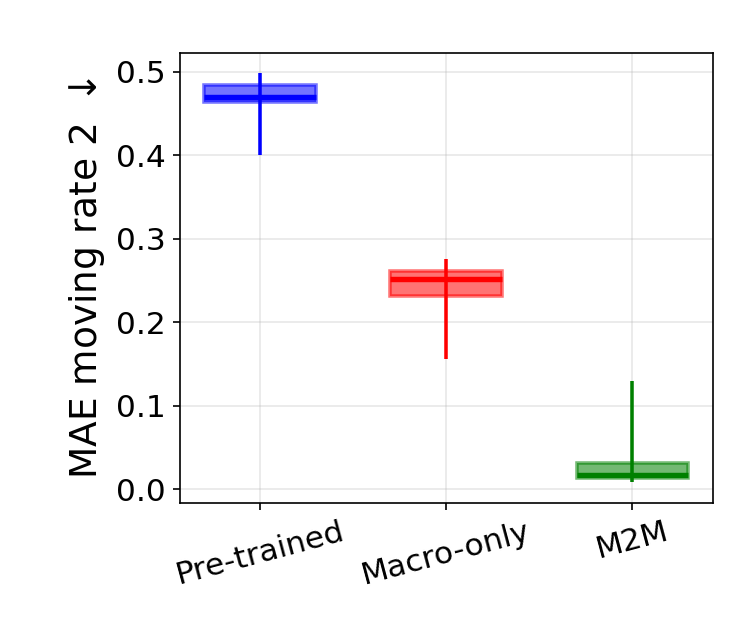}
    \end{subfigure}\hfil
    \begin{subfigure}{0.33\textwidth}
      \includegraphics[width=\linewidth]{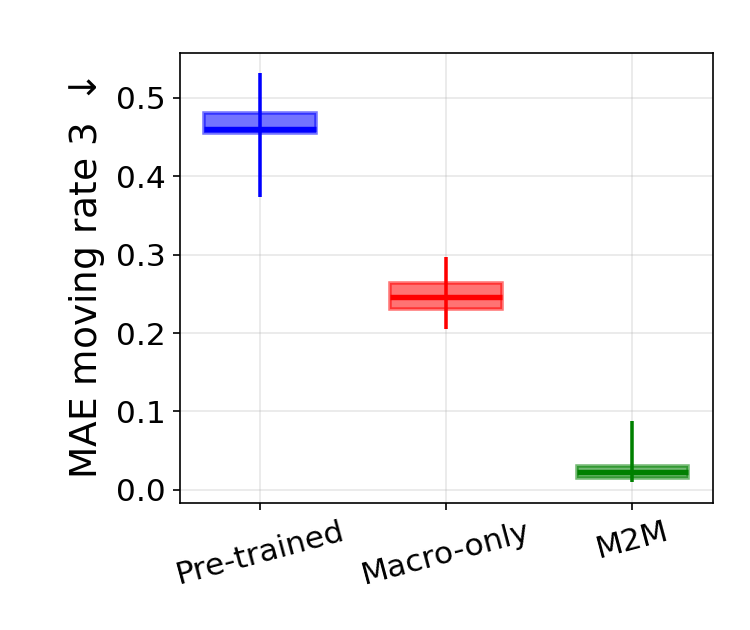}
    \end{subfigure}

     \bigskip
    {\small\textit{Per-group classification metrics: F1, accuracy, Brier score}}\\[2pt]
    \begin{subfigure}{0.33\textwidth}
      \centering
      \includegraphics[width=\linewidth]{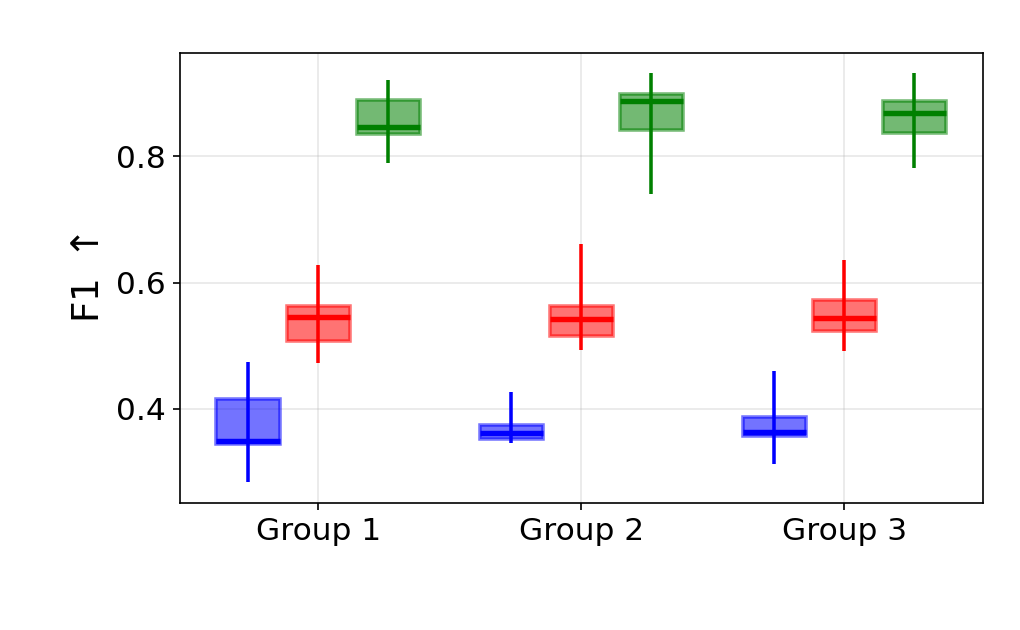}
    \end{subfigure}\hfil
    \begin{subfigure}{0.33\textwidth}
      \centering
      \includegraphics[width=\linewidth]{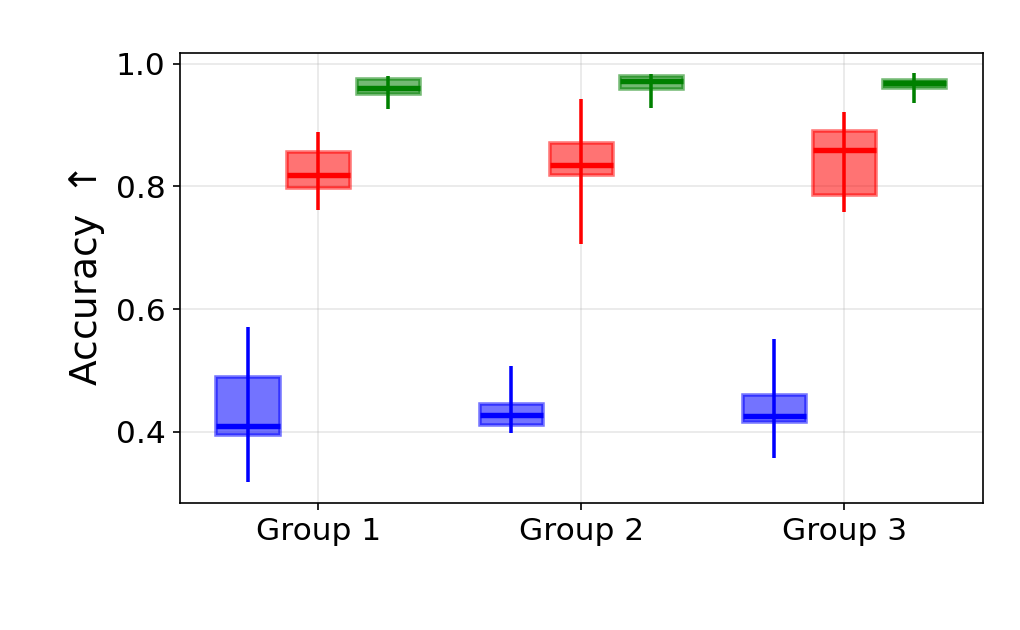}
    \end{subfigure}
    \begin{subfigure}{0.33\textwidth}
      \centering
      \includegraphics[width=\linewidth]{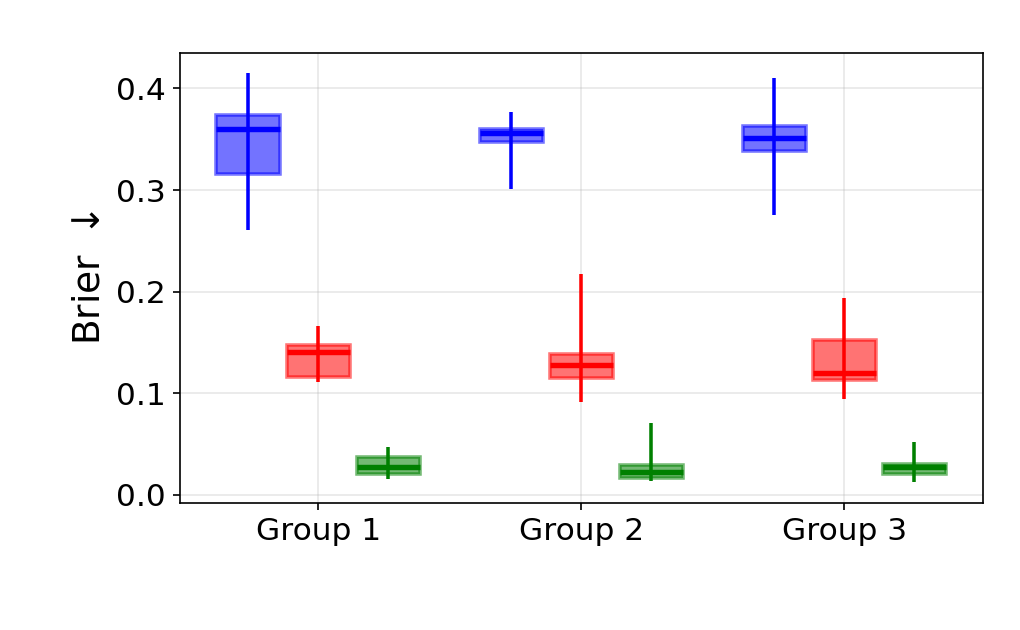}
    \end{subfigure}\hfil

    \textbf{Aggregate analysis}

    \bigskip
    {\small\textit{All agents: F1, move-rate MAE, accuracy, Brier score}}\\[2pt]
    \begin{subfigure}{0.24\textwidth}
      \centering
      \includegraphics[width=\linewidth]{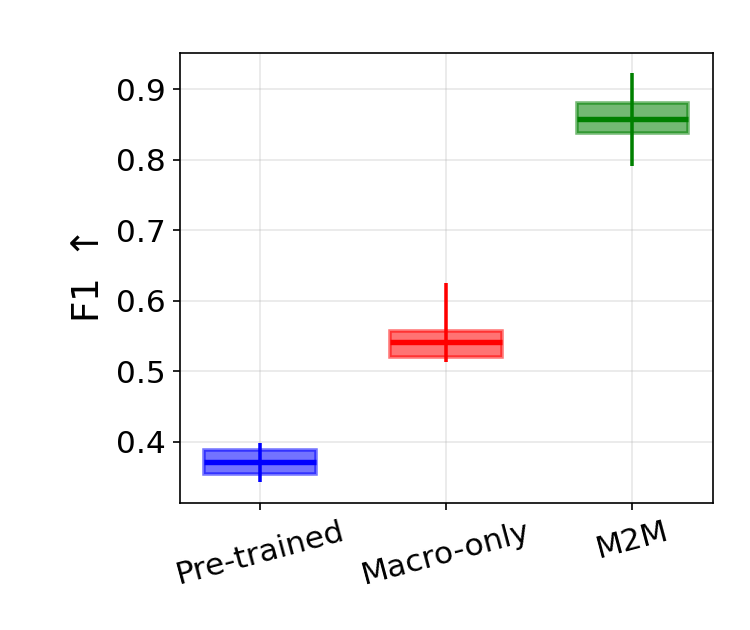}
    \end{subfigure}\hfil
    \begin{subfigure}{0.24\textwidth}
      \centering
      \includegraphics[width=\linewidth]{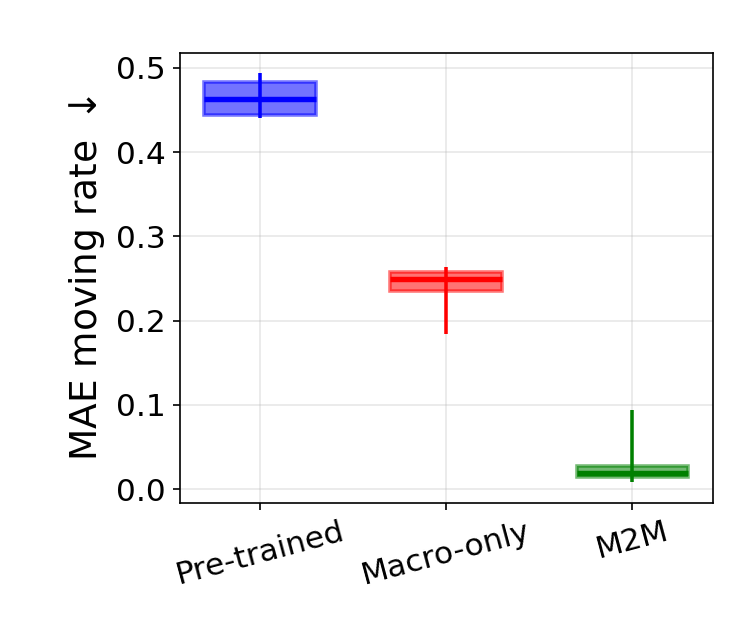}
    \end{subfigure}
    \begin{subfigure}{0.24\textwidth}
      \centering
      \includegraphics[width=\linewidth]{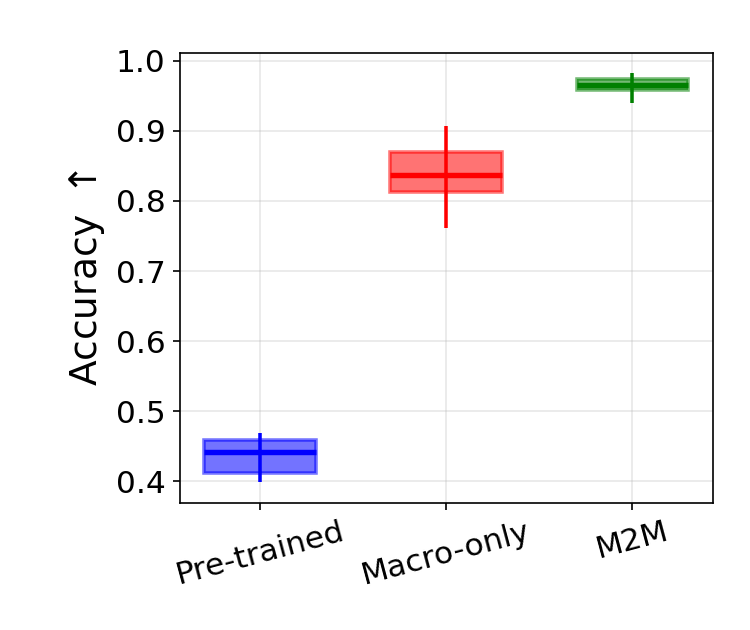}
    \end{subfigure}
    \begin{subfigure}{0.24\textwidth}
      \centering
      \includegraphics[width=\linewidth]{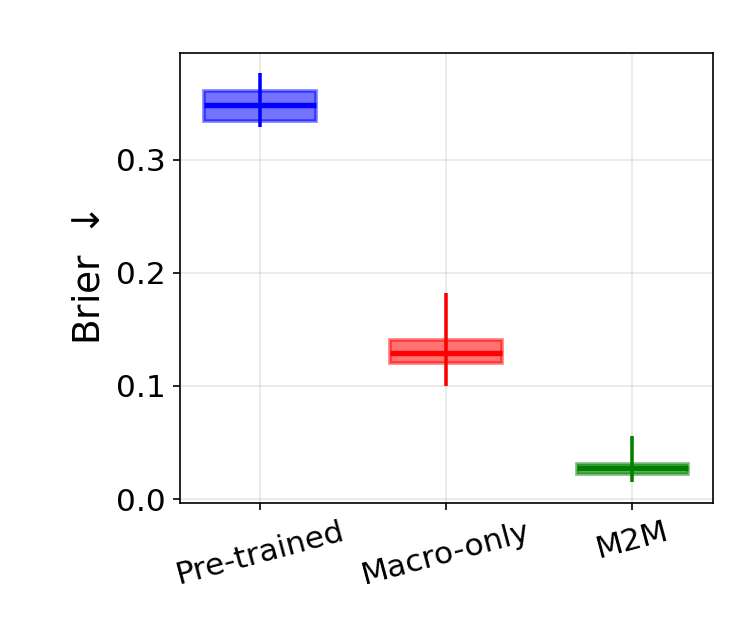}
    \end{subfigure}\hfil
    \end{minipage}}

    \bigskip
    \caption{Schelling, $16\times16$ grid: per-group (top three rows) and aggregate (bottom row) results over $15$ seeds. Pre-trained in blue, Macro-only in red, \MtwoM{} in green; dashed black: \ABMt{}.}
    \label{fig:threshold_and_distribution_small}
\end{figure}

\begin{figure}[p]
    \centering
    \makebox[\textwidth][c]{\begin{minipage}{1.15\textwidth}
    \centering

    {\large\textbf{Schelling, $64\times64$ grid: Pre-trained vs.\ Macro-only vs.\ \MtwoM{}}}

    \bigskip
    \textbf{Per-group analysis}

    \smallskip
    {\small\textit{Move probability vs.\ number of same-type neighbors (dashed black: \ABMt{})}}\\[2pt]

    \begin{subfigure}{0.33\textwidth}
      \includegraphics[width=\linewidth]{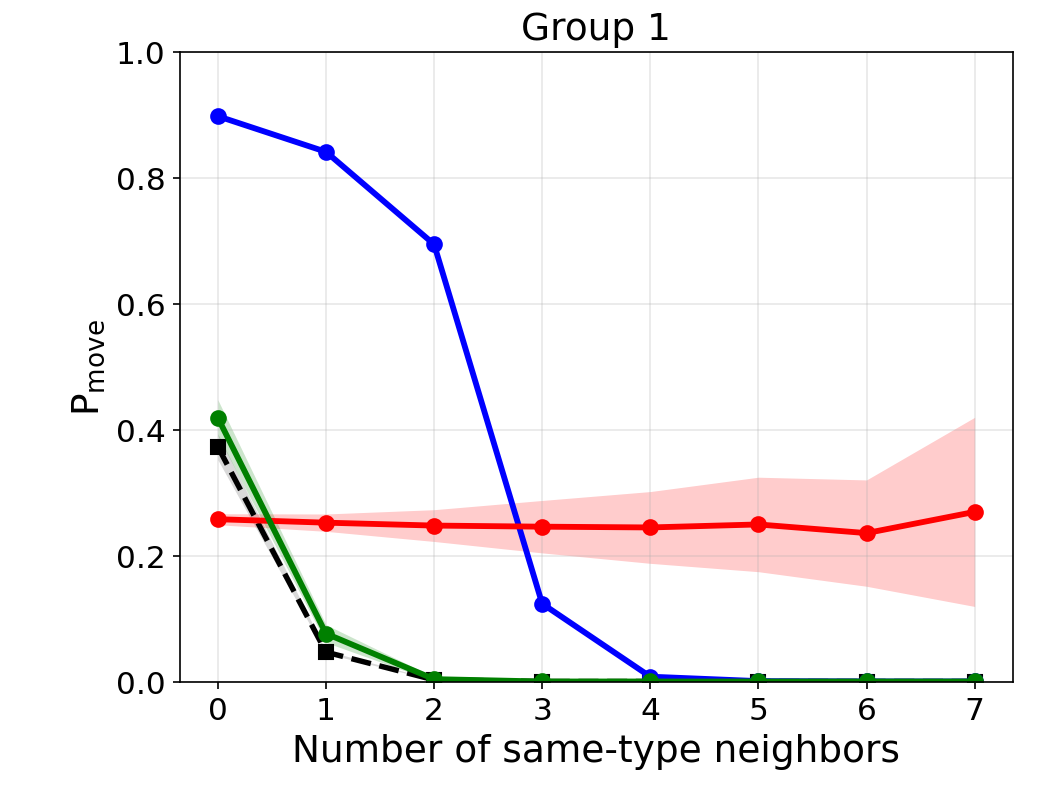}
    \end{subfigure}\hfil
    \begin{subfigure}{0.33\textwidth}
      \includegraphics[width=\linewidth]{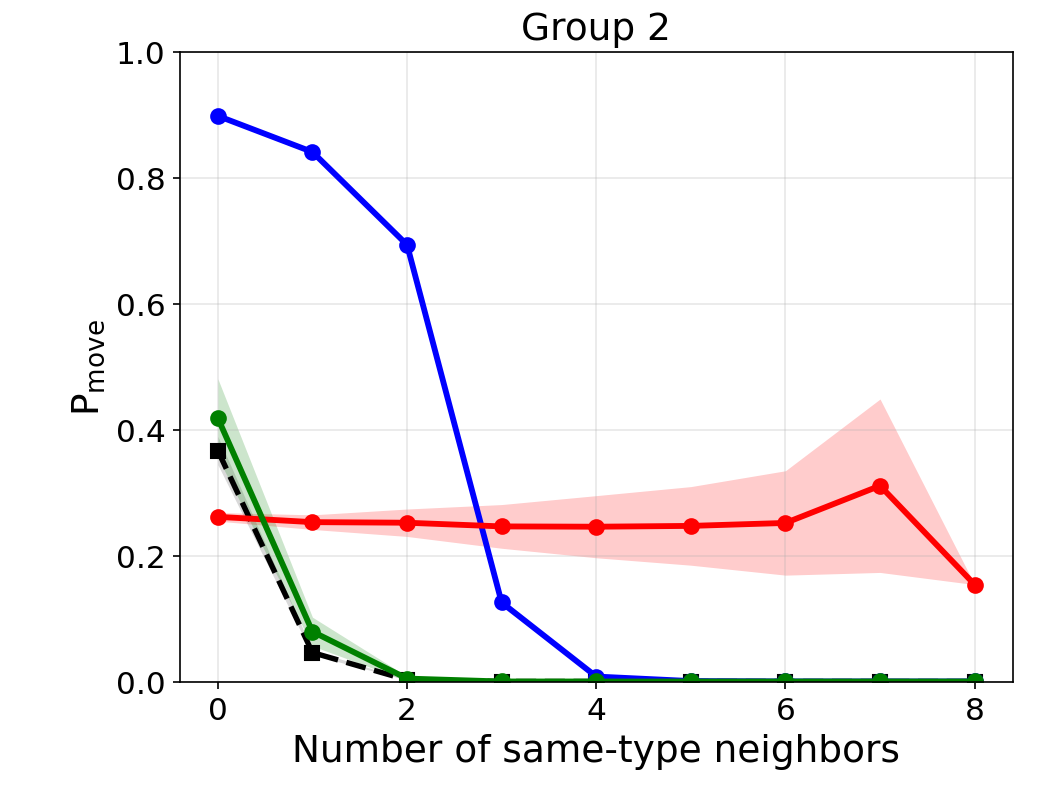}
    \end{subfigure}\hfil
    \begin{subfigure}{0.33\textwidth}
      \includegraphics[width=\linewidth]{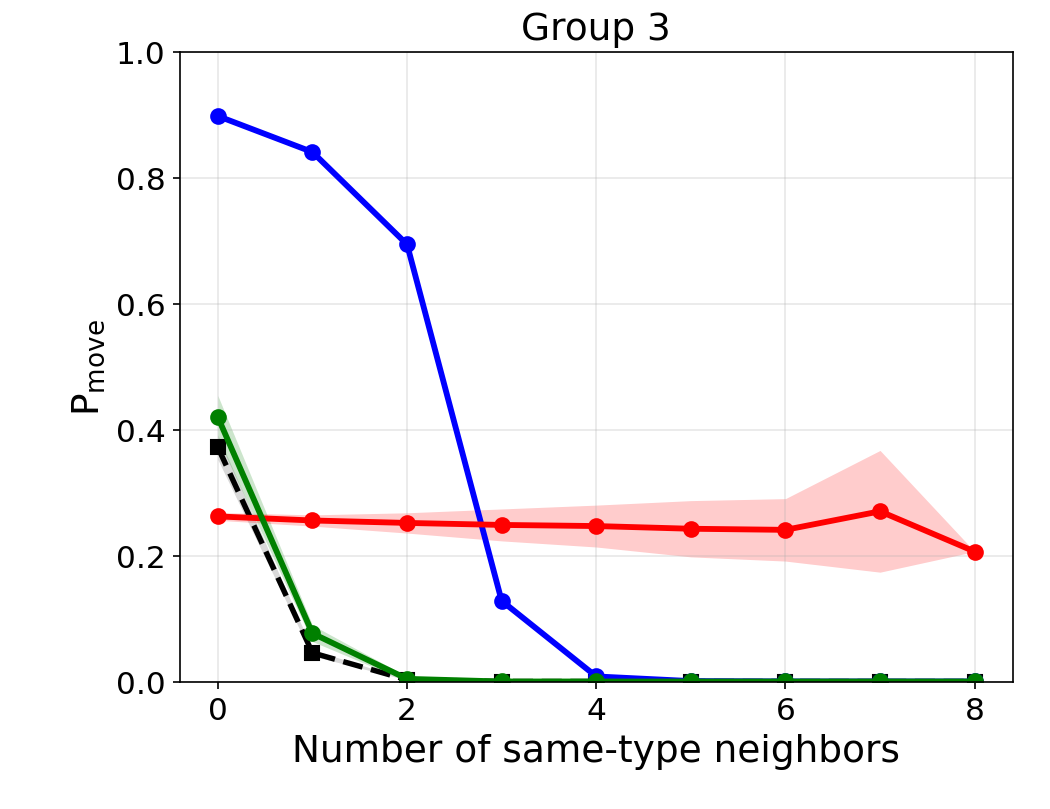}
    \end{subfigure}

    \bigskip
    {\small\textit{Move-rate MAE per group}}\\[2pt]
    \begin{subfigure}{0.33\textwidth}
      \includegraphics[width=\linewidth]{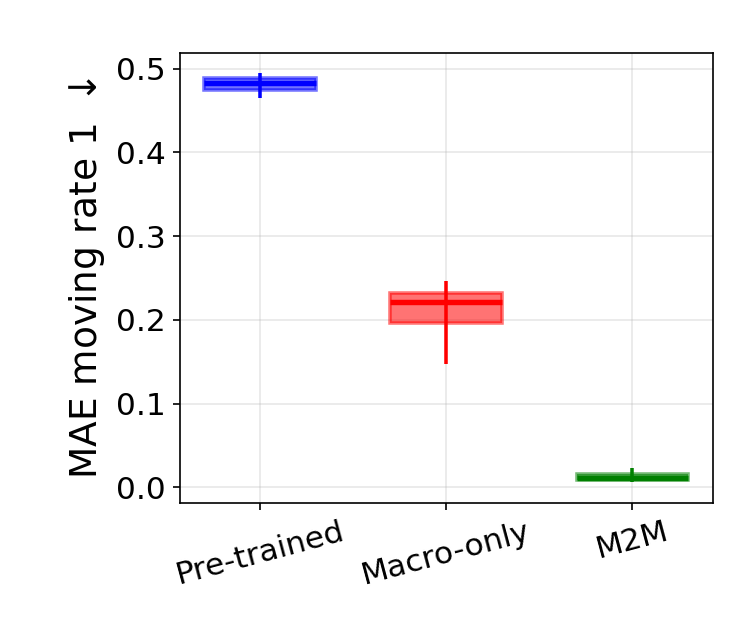}
    \end{subfigure}\hfil
    \begin{subfigure}{0.33\textwidth}
      \includegraphics[width=\linewidth]{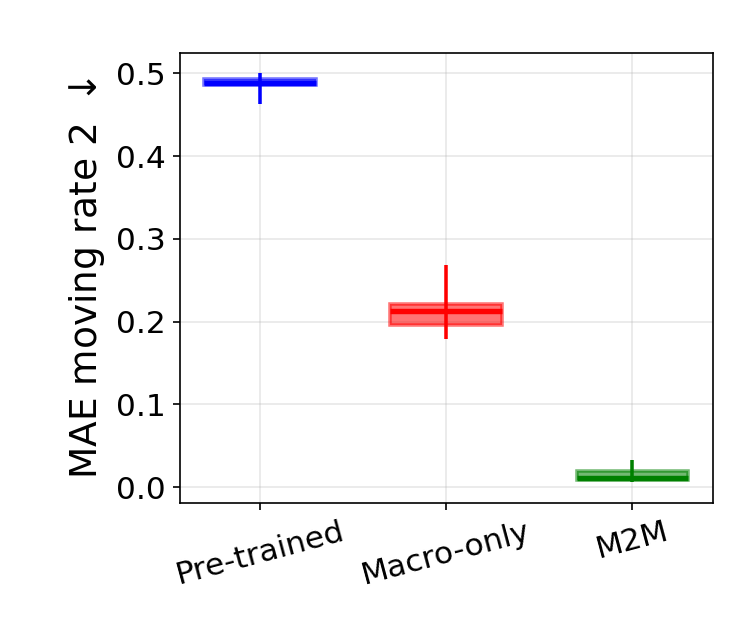}
    \end{subfigure}\hfil
    \begin{subfigure}{0.33\textwidth}
      \includegraphics[width=\linewidth]{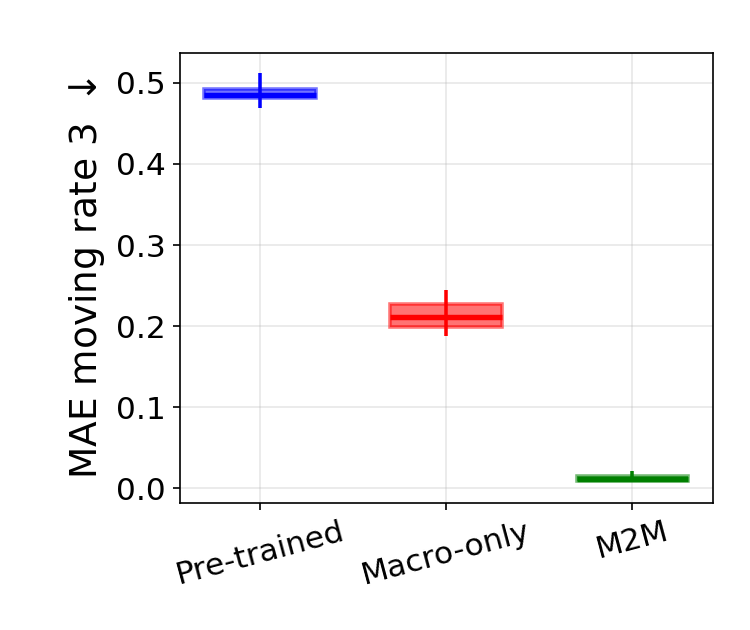}
    \end{subfigure}

     \bigskip
    {\small\textit{Per-group classification metrics: F1, accuracy, Brier score}}\\[2pt]
    \begin{subfigure}{0.33\textwidth}
      \centering
      \includegraphics[width=\linewidth]{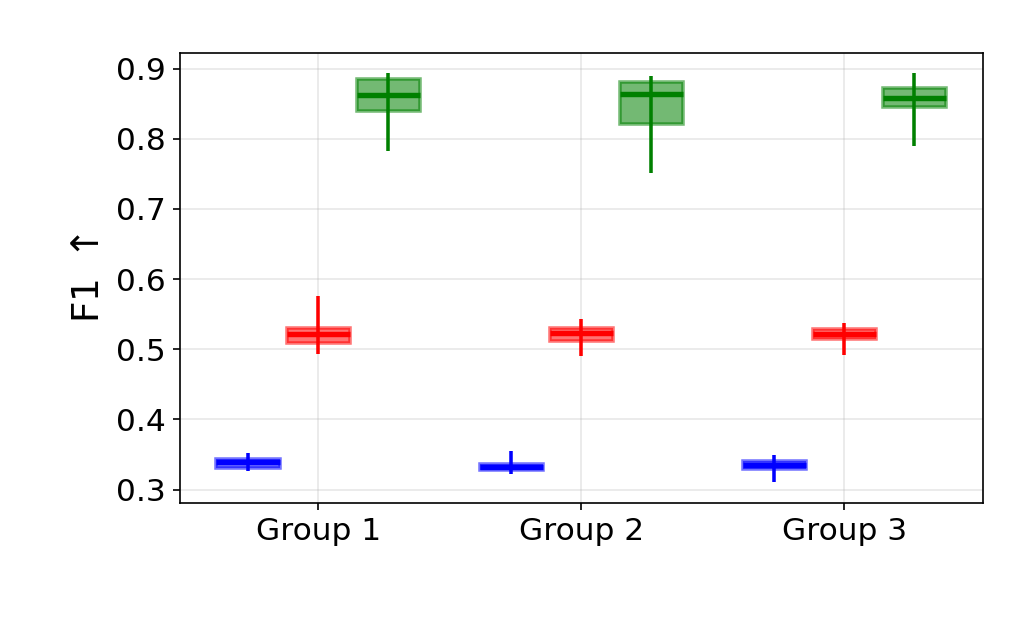}
    \end{subfigure}\hfil
    \begin{subfigure}{0.33\textwidth}
      \centering
      \includegraphics[width=\linewidth]{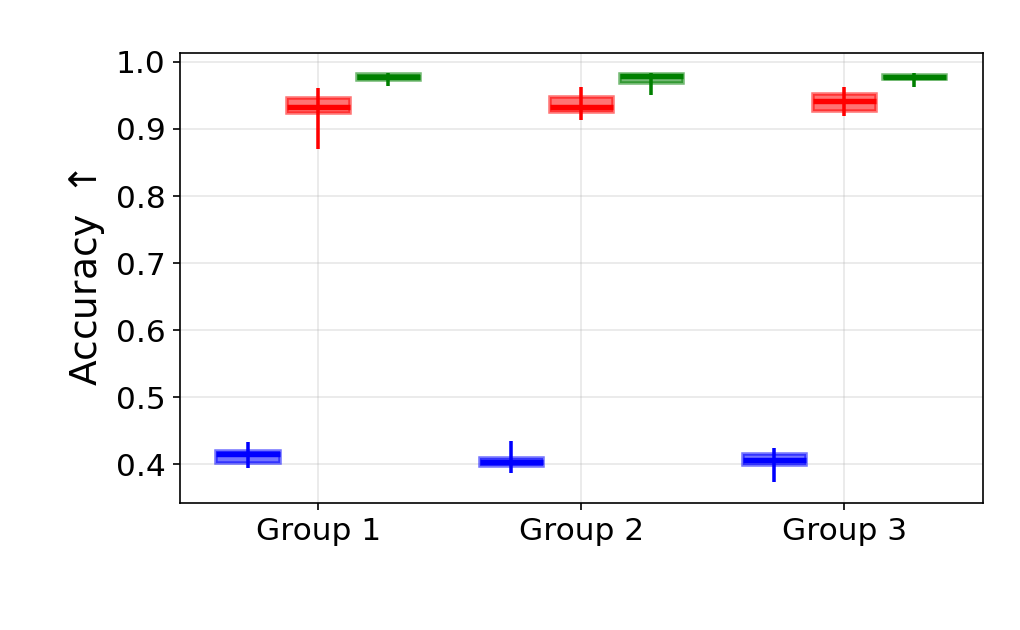}
    \end{subfigure}
    \begin{subfigure}{0.33\textwidth}
      \centering
      \includegraphics[width=\linewidth]{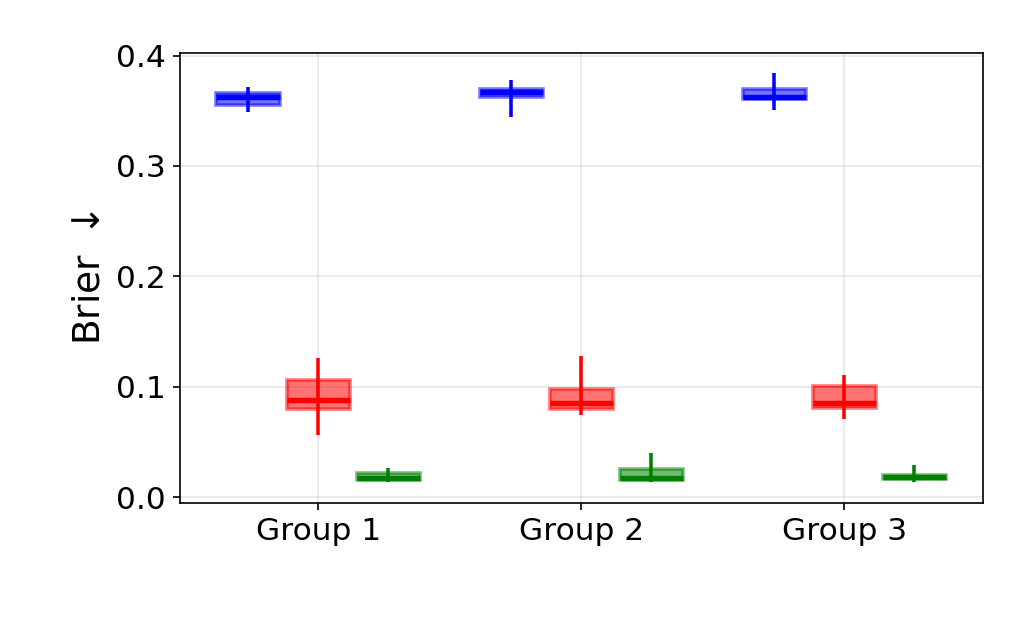}
    \end{subfigure}\hfil

    \textbf{Aggregate analysis}

    \bigskip
    {\small\textit{All agents: F1, move-rate MAE, accuracy, Brier score}}\\[2pt]
    \begin{subfigure}{0.24\textwidth}
      \centering
      \includegraphics[width=\linewidth]{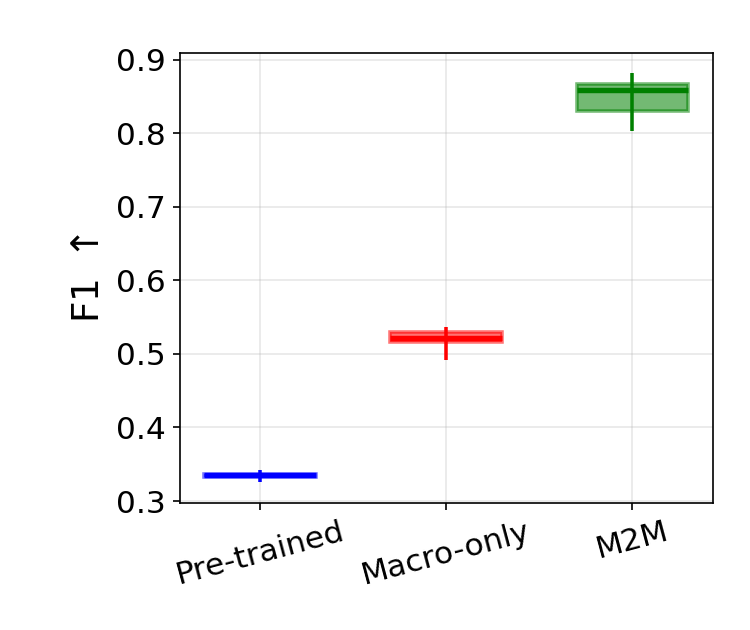}
    \end{subfigure}\hfil
    \begin{subfigure}{0.24\textwidth}
      \centering
      \includegraphics[width=\linewidth]{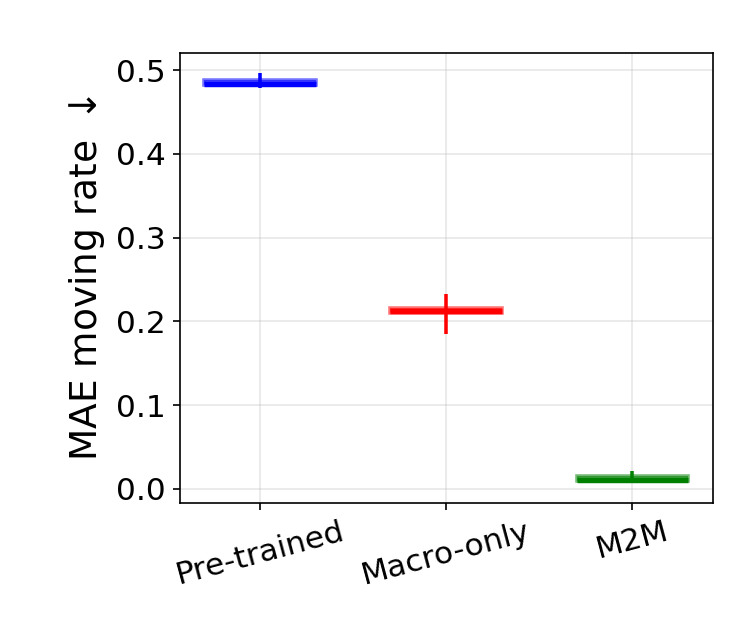}
    \end{subfigure}
    \begin{subfigure}{0.24\textwidth}
      \centering
      \includegraphics[width=\linewidth]{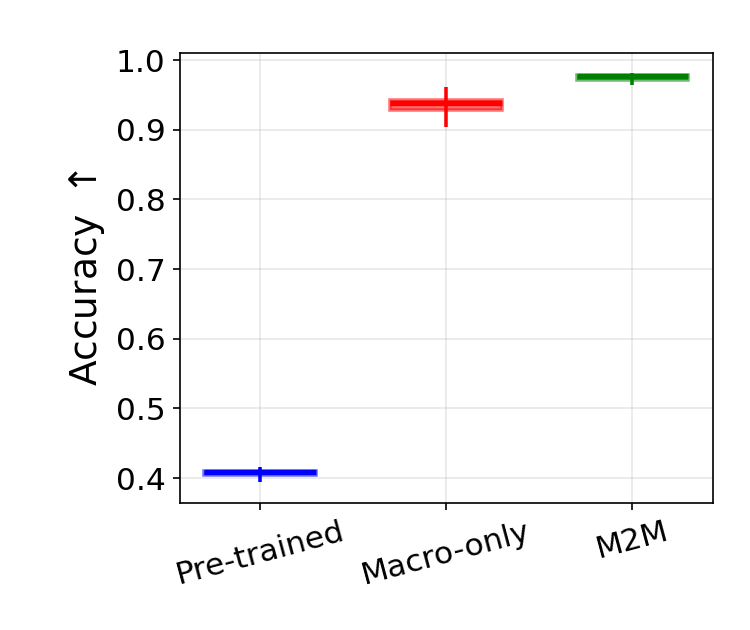}
    \end{subfigure}
    \begin{subfigure}{0.24\textwidth}
      \centering
      \includegraphics[width=\linewidth]{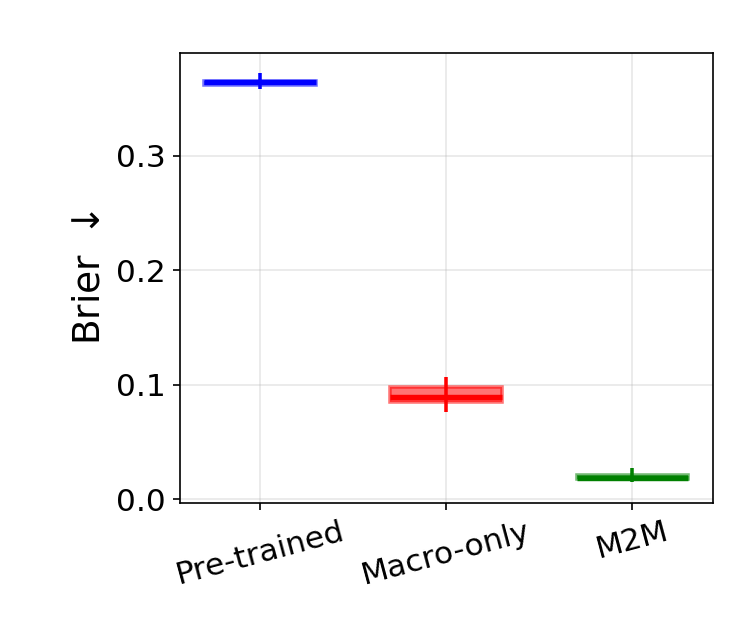}
    \end{subfigure}\hfil
    \end{minipage}}

    \bigskip
    \caption{Schelling, $64\times64$ grid: per-group (top three rows) and aggregate (bottom row) results over $15$ seeds. Pre-trained in blue, Macro-only in red, \MtwoM{} in green; dashed black: \ABMt{}.}
    \label{fig:threshold_and_distribution_big}
\end{figure}

Figures~\ref{fig:threshold_and_distribution_small}
and~\ref{fig:threshold_and_distribution_big} show the same comparison
on the $16\times16$ and $64\times64$ grids, with the same layout.
The first three rows report per-group results. The first row shows the
predicted move probability $P(\mathrm{move})$ of groups 1, 2, and 3 as a
function of the number of same-type neighbors, together with the
empirical move frequency of \ABMt{} (dashed black line); the second row
shows the move-rate MAE of each group; the third row shows the per-group
F1, accuracy, and Brier score. The last row reports the same metrics
computed over all agents: F1, move-rate MAE, accuracy, and Brier score.
Each box summarizes the distribution over the $15$ seeds.

For Pre-trained, the steepest drop in predicted move probability occurs between two and three same-type neighbors. In the target data, the observed move frequency is already close to zero at two. Macro-only's predictions vary relatively little with neighbor count. On both grids, \MtwoM{} captures the decline in move frequency and tends to overpredict at zero and one same-type neighbor. Across groups, \MtwoM{} has the lowest move-rate error and the highest F1. The ordering of the baselines depends on the metric.

\vspace{1.2em}
\begin{table}[!htbp]
\centering
\small
\setlength{\tabcolsep}{3.5pt}
\renewcommand{\arraystretch}{1.2}
\begin{tabular*}{\textwidth}{@{\extracolsep{\fill}}lcccccc@{}}
\toprule
& \multicolumn{3}{c}{$16\times16$} & \multicolumn{3}{c}{$64\times64$} \\
\cmidrule(lr){2-4}\cmidrule(l){5-7}
\textbf{Metric} & \textbf{Pre} & \textbf{Macro} & \textbf{\MtwoM{}} & \textbf{Pre} & \textbf{Macro} & \textbf{\MtwoM{}} \\
\midrule
\rowcolor{gray!10}\multicolumn{7}{l}{\textit{Combined classification}} \\
F1 & 0.371 {\tiny$\pm$} 0.019 & 0.544 {\tiny$\pm$} 0.029 & \textbf{0.862 {\tiny$\pm$} 0.034} & 0.335 {\tiny$\pm$} 0.004 & 0.521 {\tiny$\pm$} 0.011 & \textbf{0.850 {\tiny$\pm$} 0.024} \\
Accuracy & 0.435 {\tiny$\pm$} 0.025 & 0.838 {\tiny$\pm$} 0.037 & \textbf{0.966 {\tiny$\pm$} 0.011} & 0.407 {\tiny$\pm$} 0.006 & 0.936 {\tiny$\pm$} 0.014 & \textbf{0.975 {\tiny$\pm$} 0.005} \\
Balanced accuracy & 0.700 {\tiny$\pm$} 0.013 & 0.586 {\tiny$\pm$} 0.039 & \textbf{0.902 {\tiny$\pm$} 0.014} & 0.692 {\tiny$\pm$} 0.003 & 0.521 {\tiny$\pm$} 0.010 & \textbf{0.886 {\tiny$\pm$} 0.012} \\
TNR & 0.400 {\tiny$\pm$} 0.025 & 0.871 {\tiny$\pm$} 0.043 & \textbf{0.974 {\tiny$\pm$} 0.012} & 0.383 {\tiny$\pm$} 0.006 & 0.971 {\tiny$\pm$} 0.016 & \textbf{0.983 {\tiny$\pm$} 0.005} \\
Brier $\downarrow$ & 0.349 {\tiny$\pm$} 0.015 & 0.132 {\tiny$\pm$} 0.019 & \textbf{0.028 {\tiny$\pm$} 0.009} & 0.364 {\tiny$\pm$} 0.004 & 0.091 {\tiny$\pm$} 0.009 & \textbf{0.020 {\tiny$\pm$} 0.004} \\
BSS $\uparrow$ & $-$5.402 {\tiny$\pm$} 0.667 & $-$1.422 {\tiny$\pm$} 0.409 & \textbf{0.496 {\tiny$\pm$} 0.170} & $-$8.772 {\tiny$\pm$} 0.287 & $-$1.440 {\tiny$\pm$} 0.247 & \textbf{0.472 {\tiny$\pm$} 0.096} \\
\midrule
\rowcolor{gray!10}\multicolumn{7}{l}{\textit{Per-group classification}} \\
Group 1 F1 & 0.372 {\tiny$\pm$} 0.050 & 0.540 {\tiny$\pm$} 0.043 & \textbf{0.857 {\tiny$\pm$} 0.039} & 0.338 {\tiny$\pm$} 0.007 & 0.523 {\tiny$\pm$} 0.021 & \textbf{0.857 {\tiny$\pm$} 0.031} \\
Group 1 bal.\ accuracy & 0.700 {\tiny$\pm$} 0.035 & 0.586 {\tiny$\pm$} 0.064 & \textbf{0.913 {\tiny$\pm$} 0.025} & 0.694 {\tiny$\pm$} 0.005 & 0.522 {\tiny$\pm$} 0.016 & \textbf{0.891 {\tiny$\pm$} 0.018} \\
Group 1 TNR & 0.400 {\tiny$\pm$} 0.070 & 0.858 {\tiny$\pm$} 0.041 & \textbf{0.968 {\tiny$\pm$} 0.019} & 0.388 {\tiny$\pm$} 0.011 & 0.967 {\tiny$\pm$} 0.023 & \textbf{0.984 {\tiny$\pm$} 0.006} \\
Group 1 Accuracy & 0.435 {\tiny$\pm$} 0.068 & 0.825 {\tiny$\pm$} 0.037 & \textbf{0.962 {\tiny$\pm$} 0.015} & 0.412 {\tiny$\pm$} 0.011 & 0.933 {\tiny$\pm$} 0.022 & \textbf{0.976 {\tiny$\pm$} 0.006} \\
Group 2 F1 & 0.368 {\tiny$\pm$} 0.021 & 0.550 {\tiny$\pm$} 0.047 & \textbf{0.867 {\tiny$\pm$} 0.049} & 0.333 {\tiny$\pm$} 0.008 & 0.520 {\tiny$\pm$} 0.014 & \textbf{0.843 {\tiny$\pm$} 0.045} \\
Group 2 bal.\ accuracy & 0.698 {\tiny$\pm$} 0.015 & 0.586 {\tiny$\pm$} 0.051 & \textbf{0.898 {\tiny$\pm$} 0.039} & 0.690 {\tiny$\pm$} 0.005 & 0.520 {\tiny$\pm$} 0.012 & \textbf{0.878 {\tiny$\pm$} 0.023} \\
Group 2 TNR & 0.397 {\tiny$\pm$} 0.029 & 0.877 {\tiny$\pm$} 0.059 & \textbf{0.977 {\tiny$\pm$} 0.015} & 0.380 {\tiny$\pm$} 0.011 & 0.971 {\tiny$\pm$} 0.016 & \textbf{0.981 {\tiny$\pm$} 0.009} \\
Group 2 Accuracy & 0.431 {\tiny$\pm$} 0.028 & 0.844 {\tiny$\pm$} 0.054 & \textbf{0.968 {\tiny$\pm$} 0.015} & 0.404 {\tiny$\pm$} 0.011 & 0.936 {\tiny$\pm$} 0.015 & \textbf{0.973 {\tiny$\pm$} 0.010} \\
Group 3 F1 & 0.373 {\tiny$\pm$} 0.034 & 0.550 {\tiny$\pm$} 0.037 & \textbf{0.865 {\tiny$\pm$} 0.038} & 0.334 {\tiny$\pm$} 0.009 & 0.521 {\tiny$\pm$} 0.012 & \textbf{0.853 {\tiny$\pm$} 0.028} \\
Group 3 bal.\ accuracy & 0.702 {\tiny$\pm$} 0.023 & 0.588 {\tiny$\pm$} 0.029 & \textbf{0.898 {\tiny$\pm$} 0.024} & 0.691 {\tiny$\pm$} 0.006 & 0.520 {\tiny$\pm$} 0.010 & \textbf{0.886 {\tiny$\pm$} 0.014} \\
Group 3 TNR & 0.405 {\tiny$\pm$} 0.047 & 0.878 {\tiny$\pm$} 0.063 & \textbf{0.977 {\tiny$\pm$} 0.013} & 0.381 {\tiny$\pm$} 0.012 & 0.975 {\tiny$\pm$} 0.016 & \textbf{0.983 {\tiny$\pm$} 0.006} \\
Group 3 Accuracy & 0.439 {\tiny$\pm$} 0.045 & 0.844 {\tiny$\pm$} 0.055 & \textbf{0.967 {\tiny$\pm$} 0.012} & 0.405 {\tiny$\pm$} 0.013 & 0.940 {\tiny$\pm$} 0.014 & \textbf{0.976 {\tiny$\pm$} 0.006} \\
\midrule
\rowcolor{gray!10}\multicolumn{7}{l}{\textit{Macro-quantity MAE $\downarrow$}} \\
Move rate & 0.464 {\tiny$\pm$} 0.019 & 0.244 {\tiny$\pm$} 0.021 & \textbf{0.024 {\tiny$\pm$} 0.020} & 0.486 {\tiny$\pm$} 0.005 & 0.212 {\tiny$\pm$} 0.011 & \textbf{0.012 {\tiny$\pm$} 0.004} \\
Move rate (group 1) & 0.463 {\tiny$\pm$} 0.050 & 0.248 {\tiny$\pm$} 0.027 & \textbf{0.030 {\tiny$\pm$} 0.015} & 0.482 {\tiny$\pm$} 0.009 & 0.211 {\tiny$\pm$} 0.029 & \textbf{0.012 {\tiny$\pm$} 0.005} \\
Move rate (group 2) & 0.468 {\tiny$\pm$} 0.024 & 0.243 {\tiny$\pm$} 0.030 & \textbf{0.028 {\tiny$\pm$} 0.029} & 0.488 {\tiny$\pm$} 0.009 & 0.213 {\tiny$\pm$} 0.025 & \textbf{0.015 {\tiny$\pm$} 0.008} \\
Move rate (group 3) & 0.462 {\tiny$\pm$} 0.035 & 0.247 {\tiny$\pm$} 0.025 & \textbf{0.028 {\tiny$\pm$} 0.019} & 0.487 {\tiny$\pm$} 0.010 & 0.214 {\tiny$\pm$} 0.018 & \textbf{0.013 {\tiny$\pm$} 0.004} \\
\bottomrule
\end{tabular*}
\caption{Schelling: full per-group and per-metric comparison of the Pre-trained (Pre), Macro-only (Macro), and \MtwoM{} methods on the $16\times16$ and $64\times64$ grids. Values are mean $\pm$ standard deviation over $15$ seeds per grid size. Best value per row and grid size is shown in bold.}
\label{tab:Sh_all_metrics}
\label{tab:Sh_all_metrics_small}
\label{tab:Sh_all_metrics_big}
\end{table}

\FloatBarrier
\subsection{Ablation Study}
\label{sec:schelling-ablation}

To assess the sensitivity of the proposed approach to its key parameters, we conduct an ablation study using randomly sampled configurations. For each configuration, the number of agents, the satisfaction threshold $\tau$ of the weighted ABM, and the distance-decay exponent $\alpha$ are sampled from the distributions reported in Table~\ref{tab:ablation_params}.

\begin{table}[h]
\centering
\renewcommand{\arraystretch}{1.12}
\begin{tabular}{lc}
\toprule
\textbf{Parameter} & \textbf{Value} \\
\midrule
\rowcolor{gray!10}
\multicolumn{2}{l}{\textit{Sampled for each configuration}} \\
Number of agents & $\mathrm{randint}(80,160)$ \\
Weighted threshold $\tau$ & $\mathcal{U}(2.0,3.0)$ \\
Distance-decay exponent $\alpha$ & $\mathcal{U}(0.2,1.0)$ \\
\midrule
\rowcolor{gray!10}
\multicolumn{2}{l}{\textit{Fixed across configurations}} \\
Grid & $16\times16$ \\
Number of groups & $3$ \\
Neighborhood radius of \ABMt{} & $r=2$ \\
Simulation horizon \texttt{Time} & $15$ \\
\texttt{hidden\_dim} & $64$ \\
\texttt{macro\_supervision\_mode} & \texttt{trajectory} \\
\bottomrule
\end{tabular}
\caption{Parameters of the ablation study. The range of the number of agents is chosen so that the system does not fall into a trivial regime in which almost all agents move or almost all agents stay. All parameters not listed are as in the $16\times16$ column of Table~\ref{tab:shelling_init_params}.}
\label{tab:ablation_params}
\end{table}

We draw $15$ configurations, one for each seed from $0$ to $14$. For each configuration, the number of agents, $\tau$, and $\alpha$ are sampled independently and uniformly from the distributions of Table~\ref{tab:ablation_params}, and the sampled $\tau$ and $\alpha$ are rounded to three decimal places.

All other settings are fixed across configurations (Table~\ref{tab:ablation_params}), so that the configurations differ only in the sampled parameters.

Unlike in the main experiments, the number of agents can exceed half the
number of sites: with $N=256$, we have $M\geq N-M$ as soon as $M\geq128$,
which happens in $7$ of the $15$ configurations. In these configurations
the moving mass $\bar{\mu}$ can exceed the free capacity $E$, for
instance early in a rollout, when many agents are unhappy. The relocation
step then scales all move probabilities by $\sigma=E/\bar{\mu}<1$
(Section~\ref{sec:schelling-architecture}), so that the moving mass fits
in the vacant sites. This cap comes from the synchronous update and has
no counterpart in the ABM: there each move frees one site and fills
another, so the number of vacant sites stays $N-M$ and every unhappy
agent can move.

Results of this ablation study are summarized in Table~\ref{tab:schelling_ablation_all_metrics}.

\begin{table*}[t]
\centering

\renewcommand{\arraystretch}{1.12}
\setlength{\tabcolsep}{6pt}

\begin{tabular}{llccc}
\toprule
\textbf{Category} & \textbf{Metric} &
\textbf{Pre-trained} & \textbf{Macro-only} & \textbf{\MtwoM{}} \\
\midrule

\rowcolor{gray!10}
\multicolumn{5}{l}{\textit{Combined classification}} \\

& F1
& 0.596 $\pm$ 0.119
& 0.518 $\pm$ 0.126
& \textbf{0.793 $\pm$ 0.068} \\

& Accuracy
& 0.660 $\pm$ 0.096
& 0.671 $\pm$ 0.188
& \textbf{0.875 $\pm$ 0.093} \\

& Balanced accuracy
& 0.801 $\pm$ 0.041
& 0.614 $\pm$ 0.072
& \textbf{0.859 $\pm$ 0.051} \\

& TNR
& 0.609 $\pm$ 0.087
& 0.640 $\pm$ 0.291
& \textbf{0.866 $\pm$ 0.138} \\

& Brier $\downarrow$
& 0.203 $\pm$ 0.056
& 0.214 $\pm$ 0.092
& \textbf{0.087 $\pm$ 0.056} \\

& BSS $\uparrow$
& -1.445 $\pm$ 1.989
& -0.878 $\pm$ 0.288
& \textbf{0.279 $\pm$ 0.227} \\

& MCC $\uparrow$
& 0.414 $\pm$ 0.135
& 0.170 $\pm$ 0.112
& \textbf{0.626 $\pm$ 0.087} \\

\midrule

\rowcolor{gray!10}
\multicolumn{5}{l}{\textit{Per-group classification}} \\

& Group 1 F1
& 0.600 $\pm$ 0.112
& 0.518 $\pm$ 0.126
& \textbf{0.806 $\pm$ 0.097} \\

& Group 1 Balanced accuracy
& 0.800 $\pm$ 0.038
& 0.616 $\pm$ 0.086
& \textbf{0.870 $\pm$ 0.055} \\

& Group 1 TNR
& 0.608 $\pm$ 0.081
& 0.622 $\pm$ 0.293
& \textbf{0.867 $\pm$ 0.154} \\

& Group 1 Accuracy
& 0.662 $\pm$ 0.087
& 0.659 $\pm$ 0.191
& \textbf{0.874 $\pm$ 0.118} \\

& Group 2 F1
& 0.597 $\pm$ 0.124
& 0.540 $\pm$ 0.139
& \textbf{0.784 $\pm$ 0.132} \\

& Group 2 Balanced accuracy
& 0.805 $\pm$ 0.042
& 0.619 $\pm$ 0.083
& \textbf{0.845 $\pm$ 0.095} \\

& Group 2 TNR
& 0.618 $\pm$ 0.090
& 0.688 $\pm$ 0.295
& \textbf{0.869 $\pm$ 0.217} \\

& Group 2 Accuracy
& 0.665 $\pm$ 0.099
& 0.707 $\pm$ 0.191
& \textbf{0.880 $\pm$ 0.135} \\

& Group 3 F1
& 0.590 $\pm$ 0.128
& 0.496 $\pm$ 0.160
& \textbf{0.792 $\pm$ 0.083} \\

& Group 3 Balanced accuracy
& 0.798 $\pm$ 0.047
& 0.605 $\pm$ 0.103
& \textbf{0.862 $\pm$ 0.062} \\

& Group 3 TNR
& 0.601 $\pm$ 0.099
& 0.609 $\pm$ 0.329
& \textbf{0.860 $\pm$ 0.133} \\

& Group 3 Accuracy
& 0.652 $\pm$ 0.109
& 0.646 $\pm$ 0.229
& \textbf{0.872 $\pm$ 0.096} \\

\midrule

\rowcolor{gray!10}
\multicolumn{5}{l}{\textit{Macro-quantity MAE $\downarrow$}} \\

& Moving rate
& 0.265 $\pm$ 0.084
& 0.297 $\pm$ 0.079
& \textbf{0.092 $\pm$ 0.079} \\

& Moving rate (group 1)
& 0.259 $\pm$ 0.077
& 0.287 $\pm$ 0.086
& \textbf{0.089 $\pm$ 0.087} \\

& Moving rate (group 2)
& 0.265 $\pm$ 0.090
& 0.294 $\pm$ 0.083
& \textbf{0.096 $\pm$ 0.096} \\

& Moving rate (group 3)
& 0.271 $\pm$ 0.091
& 0.317 $\pm$ 0.095
& \textbf{0.117 $\pm$ 0.095} \\

\bottomrule
\end{tabular}
\caption{Schelling ablation: results of Pre-trained, Macro-only, and \MtwoM{} on the $15$ randomly sampled target configurations ($16\times16$ grid). Values are mean $\pm$ standard deviation across configurations; best value in each row in bold.}
\label{tab:schelling_ablation_all_metrics}
\end{table*}

\paragraph{Gain as a function of the degree of misspecification.}
Each configuration samples a different target rule (\ABMt{}), while the pretraining rule (\ABMm{}) is fixed, so the $15$ configurations correspond to $15$ randomly chosen degrees of misspecification.

To connect the experiment to the theory, for each configuration we estimate the degree of misspecification $d_\pi$ of~\eqref{eq:misspecification} (Section~\ref{sec:neural_abm}), the quantity that controls the error of Pre-trained in Theorem~\ref{thm:main}. Both Schelling rules are deterministic functions of the agent's neighborhood, so we estimate $d_\pi$ with the \emph{rule disagreement}: the expectation over $\rho^\star$ is replaced by an average over the observed target states, and each policy by its deterministic satisfaction rule.

For each configuration, we take the micro-level trajectories of the training split of \ABMt{}, i.e.\ the target's own training data, and reconstruct the $16\times16$ lattice at every time step. To every agent $i$ present at step $t$ we then apply both satisfaction rules:
\begin{itemize}
    \item \ABMm{} (the pretraining ABM): $h^{(1)}_i(t)=\mathbf{1}\big[\sum_{j\in\mathcal{N}_1(i)}\mathbf{1}[c_j(t)=g_i]\geq 3\big]$, i.e.\ the agent is happy if at least $3$ same-group agents lie within Chebyshev radius $1$;
    \item \ABMt{} (the target): $h^{(2)}_i(t)=\mathbf{1}\big[\sum_{j\in\mathcal{N}_2(i),\,c_j(t)=g_i} d(i,j)^{-\alpha}\geq\tau\big]$, i.e.\ the agent is happy if the sum of inverse Euclidean distances, raised to the power $\alpha$, over same-group agents within Chebyshev radius $2$ reaches the threshold $\tau$ of the configuration.
\end{itemize}
The estimated degree of misspecification is the fraction of (agent, step) pairs on which the two rules disagree,
\begin{equation}
\label{eq:schelling_rule_disagreement}
\hat d_\pi(\pi_{\mathrm{pre}},\pi^\star)
=
\frac{\sum_{t}\sum_{i\in\mathcal{A}_t}\mathbf{1}\big[h^{(1)}_i(t)\neq h^{(2)}_i(t)\big]}{\sum_{t}|\mathcal{A}_t|},
\end{equation}
where $\mathcal{A}_t$ is the set of agents at step $t$ and both sums run over all steps of all training trajectories of \ABMt{}. Across configurations, the two deterministic rules disagree on $19\%$ to $53\%$ of these agent snapshots. This fraction is a proxy for the snapshot-conditional policy distance $d_\pi$. Sequential updates can change the neighborhood before an agent acts, so its realized action can differ from the decision prescribed on the snapshot. Computing disagreement uses the simulator rules and target snapshots alone.

Figure~\ref{fig:misspecification_gain} in the main text reports, for each configuration, the Brier skill score and the MCC of the Pre-trained, Macro-only, and \MtwoM{} methods as a function of this degree of misspecification; both metrics are defined in Appendix~\ref{sec:schelling-bss-mcc}.

\FloatBarrier
\subsection{Discussion}

On both grids, Pre-trained retains the dependence on neighbor count seen in \ABMm{}: it predicts far more
moves than \ABMt{} produces, which gives it a low TNR and the largest
move-rate error, and its error barely changes between the two grids.
Macro-only fails in the opposite way: its move probabilities are nearly
flat (Figures~\ref{fig:threshold_and_distribution_small}
and~\ref{fig:threshold_and_distribution_big}), so it does not capture
which agents move and, after thresholding at $0.5$, labels almost all of
them as staying, with a balanced accuracy close to chance at
$64\times64$. \MtwoM{} keeps the dependence on the local
neighborhood learned during pretraining and corrects the aggregate move
level, and is the best method on every metric at both grid sizes. Its
F1 is similar on the two grids ($0.86$ and $0.85$), and its spread
across seeds is smaller on the larger grid.

Across the $15$ sampled targets, \MtwoM{} has the best mean value on each metric in Table~\ref{tab:schelling_ablation_all_metrics}. Pre-trained scores higher than \MtwoM{} on both BSS and MCC in two configurations (Figure~\ref{fig:misspecification_gain}). At disagreement $0.208$, fine-tuning reduces BSS from $0.362$ to $-0.133$ and MCC from $0.644$ to $0.422$. At disagreement $0.278$, the reductions are smaller (BSS from $-0.132$ to $-0.154$, MCC from $0.508$ to $0.487$). At the two highest observed disagreements ($0.515$ and $0.528$), \MtwoM{} exceeds both baselines on both metrics. Each point represents a different target configuration and training seed, so the comparison describes variation across runs.

\FloatBarrier
\newpage

\clearpage
\section{Chiarella}
\label{app:chiarella}

We consider a discrete-time single-asset financial market inspired by the
heterogeneous-agent framework of \cite{chiarella1992dynamics}. As for the
Schelling model (Section~\ref{sec:schelling-spatial-environment}), we first
define the classical, hand-designed ABM and its behavioral rules, and then
describe, in Section~\ref{sec:chiarella-architecture}, how each rule is
replaced by a learned policy trained with the two-stage micro/macro procedure.
The market contains fundamentalists, chartists, and noise traders. At every
step each trader chooses to buy, sell, or hold a fixed lot, the executed
orders are aggregated into an excess demand, and the price moves through a
fixed log-linear market-impact rule. There is no order book and no bilateral
matching: the market clears through aggregate demand, so traders interact only
indirectly, through the shared price. Fundamentalists trade on deviations of
the price from the fundamental value, chartists on the recent trend, and noise
traders at random; their interaction produces delayed adjustment, oscillations,
and recurrent departures from the fundamental value.

We use two variants of this market, \ABMm{} (the pretraining ABM) and
\ABMt{} (the target), which share all the mechanics below and differ only in
the decision rules of fundamentalists and chartists
(Section~\ref{sec:chiarella-abm-comparison}).

\subsection{Market Structure}
\label{sec:chiarella-market-state}

\paragraph{Traders and accounts.}
The market contains $N$ traders who trade a single risky asset against cash.
Every trader starts with cash $c_{i,0}=1000$ and inventory $q_{i,0}=10$
shares. At each step $t$, trader $i$ chooses an action
$a_{i,t}\in\{\mathrm{sell},\mathrm{hold},\mathrm{buy}\}$ for a fixed lot size
$\bar q_i$ that depends on its class; the classes and their decision rules are
described in Section~\ref{sec:chiarella-rules}.

\paragraph{Fundamental value.}
The log fundamental value follows an exogenous mean-reverting process,
\begin{equation}
  \log F_t = \log F_{t-1} + \kappa\,\big(\log \bar F - \log F_{t-1}\big) + \sigma_F\,\varepsilon_t,
  \qquad \varepsilon_t\sim\mathcal N(0,1),
\end{equation}
with $\bar F = F_0 = 100$, $\kappa=0.03$, and $\sigma_F=0.01$. The fundamental
does not depend on the price or on the traders' decisions.

\subsection{Order Submission and Trading Constraints}
\label{sec:chiarella-order-submission}

Requested orders are made feasible before execution. A buy is capped by the
number of whole shares the trader can afford, $\lfloor c_{i,t}/p_t\rfloor$,
and by the inventory limit $q_{\max}=100$; a sell is capped by the shares held,
so that short selling is not allowed. The executed signed order of trader $i$
is therefore
\begin{equation}
  o_{i,t}=
  \begin{cases}
    \min\!\big(\bar q_i,\lfloor c_{i,t}/p_t\rfloor,\,q_{\max}-q_{i,t}\big) & a_{i,t}=\mathrm{buy},\\
    -\min\!\big(\bar q_i,\,q_{i,t}\big) & a_{i,t}=\mathrm{sell},\\
    0 & a_{i,t}=\mathrm{hold}.
  \end{cases}
\end{equation}
All traders decide simultaneously from their pre-trade states, so there are no
priority effects within a step. The executed orders are aggregated into the
excess demand and the traded volume,
\begin{equation}
  D_t=\sum_{i=1}^{N} o_{i,t},
  \qquad
  V_t=\sum_{i=1}^{N} |o_{i,t}|.
\end{equation}

\subsection{Price Formation and Portfolio Updates}
\label{sec:chiarella-price}

The price moves by a log-linear impact rule,
\begin{equation}
  \log p_{t+1} = \log p_t + \lambda\,\frac{D_t}{N},\qquad \lambda=0.03,
  \label{eq:chiarella_impact}
\end{equation}
starting from $p_0=100$, so that net buying raises the price, net selling
lowers it, and the price stays positive. Trades are settled at the pre-impact
price $p_t$,
\begin{equation}
  q_{i,t+1}=q_{i,t}+o_{i,t},
  \qquad
  c_{i,t+1}=c_{i,t}-o_{i,t}\,p_t,
\end{equation}
and the wealth of trader $i$ is marked to market, $w_{i,t}=c_{i,t}+q_{i,t}\,p_t$.

\subsection{Trader Types and Behavioral Rules}
\label{sec:chiarella-rules}

The market has $N=2500$ traders split into three classes: $N_f=1000$
fundamentalists, $N_c=1000$ chartists, and $N_n=500$ noise traders. The lot
size is $\bar q_i=3$ shares for fundamentalists and chartists and $\bar q_i=1$
for noise traders. The three classes differ in the information they act on:
fundamentalists trade on the mispricing, chartists on the trend, and noise
traders ignore the market state. We first describe the signals the traders
observe and the three classes, and then, in
Section~\ref{sec:chiarella-abm-comparison}, how the rules of fundamentalists
and chartists differ between \ABMm{} and \ABMt{}.

\paragraph{Market signals.}
With $r_t=\log(p_t/p_{t-1})$ the log return, traders observe the
log-mispricing
\begin{equation}
  \mu_t=\log\left(\frac{F_t}{p_t}\right),
\end{equation}
the trend, i.e.\ the mean of the last $W_m=5$ returns,
\begin{equation}
  m_t=\frac{1}{W_m}\sum_{k=0}^{W_m-1} r_{t-k},
\end{equation}
and the volatility $v_t$, the standard deviation of the last $W_v=10$
returns.

\paragraph{Score--threshold rule.}
Fundamentalists and chartists follow a noisy score--threshold rule. Each class
$k\in\{f,c\}$ maps a market signal to a score $S^{k}_t$; trader $i$ perturbs it
with idiosyncratic Gaussian noise and compares it with a buy and a sell
threshold $\zeta_k^{\mathrm{sell}}\le\zeta_k^{\mathrm{buy}}$,
\begin{equation}
  \tilde S_{i,t} = S^{k}_t + \eta_{i,t},\quad \eta_{i,t}\sim\mathcal N(0,\sigma_\eta^2),
  \qquad
  a_{i,t} =
  \begin{cases}
    \mathrm{buy}  & \tilde S_{i,t} > \zeta_k^{\mathrm{buy}},\\
    \mathrm{sell} & \tilde S_{i,t} < \zeta_k^{\mathrm{sell}},\\
    \mathrm{hold} & \text{otherwise},
  \end{cases}
  \label{eq:chiarella_threshold_rule}
\end{equation}
with $\sigma_\eta=0.05$. The score fixes the direction of the response to the
signal, and the interval $[\zeta_k^{\mathrm{sell}},\zeta_k^{\mathrm{buy}}]$ is
an inaction band in which the trader, up to the decision noise, holds.

\paragraph{Fundamentalists.}
Fundamentalists believe that the price reverts to the fundamental value. Their
score is proportional to the log-mispricing, $S^{f}_t=\alpha_f\,\mu_t$ with
$\alpha_f=5$, and their thresholds are symmetric,
$\zeta_f^{\mathrm{buy}}=-\zeta_f^{\mathrm{sell}}$: they buy when the asset is
sufficiently undervalued, sell when it is sufficiently overvalued, and hold
otherwise. Their trading pushes the price back toward $F_t$ and stabilizes the
market, and the width of the inaction band sets how large a deviation they
tolerate before acting.

\paragraph{Chartists.}
Chartists ignore the fundamental and extrapolate past price movements. Their
score is a function of the trend, $S^{c}_t=g(m_t)$, where the response $g$
encodes how they react to rising and falling prices. When $g$ is increasing,
chartists are trend followers: they buy after price increases and sell after
price decreases, which amplifies price movements and destabilizes the market.

\paragraph{Noise traders.}
Noise traders ignore the market state and buy and sell with
probability $0.33$ each and hold with probability $0.34$. They supply
liquidity and a source of randomness in the excess demand that is not driven
by any market signal.

\subsubsection{\ABMm{} vs.\ \ABMt{}: Source and Target Markets}
\label{sec:chiarella-abm-comparison}

\ABMm{} and \ABMt{} share the noise traders, the fundamentalist score, and all
the market mechanics of Sections~\ref{sec:chiarella-market-state},
\ref{sec:chiarella-order-submission}, and~\ref{sec:chiarella-price}. They
differ only in the thresholds of the fundamentalists and in the response
function of the chartists (Table~\ref{tab:chiarella_comparison}).

\paragraph{Fundamentalists.}
The fundamentalist rule has the same functional form in the two markets and
differs only in the width of the inaction band. In \ABMm{} the thresholds are
$\zeta_f^{\mathrm{buy}}=-\zeta_f^{\mathrm{sell}}=0.08$; in \ABMt{} they are
$\zeta_f^{\mathrm{buy}}=-\zeta_f^{\mathrm{sell}}=0.20$, so that the
fundamentalists of \ABMt{} are more inert and tolerate larger mispricings
before trading.

\paragraph{Chartists.}
The chartist rule differs in its functional form. In \ABMm{} chartists are
linear trend followers,
\begin{equation}
  g(m_t) = \alpha_c\, m_t, \qquad \alpha_c=50,
\end{equation}
with asymmetric thresholds $\zeta_c^{\mathrm{buy}}=0$ and
$\zeta_c^{\mathrm{sell}}=-0.171$. In \ABMt{} chartists follow a non-monotone
\emph{take-profit} rule,
\begin{equation}
  g(m_t) = \beta\, m_t\left(1-\left(\frac{m_t}{m^\star}\right)^{2}\right),
  \qquad \beta=60,\quad m^\star=0.012,
  \label{eq:chiarella_takeprofit}
\end{equation}
with thresholds $\zeta_c^{\mathrm{buy}}=-\zeta_c^{\mathrm{sell}}=0.1$: they
follow the trend for $|m_t|<m^\star$ and turn contrarian beyond it, betting on
a reversal of strong trends. Since this score is a cubic, non-monotone
function of the trend, no choice of the \ABMm{} parameters
$(\alpha_c,\zeta_c^{\mathrm{buy}},\zeta_c^{\mathrm{sell}})$ can reproduce it.

\paragraph{Role of the two markets.}
\ABMm{} generates the micro-level data used for Stage-A pretraining
(Section~\ref{sec:chiarella-micro-pretraining}), and \ABMt{} the macro-level
target data used for Stage-B training
(Section~\ref{sec:chiarella-macro-training}). The pretraining behavioral rules
are misspecified for both trader types. The fundamentalist rule shares
the target's functional form with different thresholds. The chartist rule
differs from the target in its functional form.

\begin{table}[htb]
\centering
\renewcommand{\arraystretch}{1.3}
\begin{tabular}{lll}
\toprule
& \textbf{\ABMm{} (source)} & \textbf{\ABMt{} (target)} \\
\midrule
Role & Micro data (Stage-A pretraining) & Macro data (Stage-B training) \\
Fundamentalist score & $5\,\mu_t$ & $5\,\mu_t$ \\
Fundamentalist $\zeta^{\mathrm{buy}},\zeta^{\mathrm{sell}}$ & $0.08,\,-0.08$ & $0.20,\,-0.20$ \\
Chartist score & $50\, m_t$ & $60\, m_t\,\big(1-(m_t/0.012)^2\big)$ \\
Chartist $\zeta^{\mathrm{buy}},\zeta^{\mathrm{sell}}$ & $0,\,-0.171$ & $0.1,\,-0.1$ \\
Noise traders & $p_{\mathrm{buy}}=p_{\mathrm{sell}}=0.33$ & $p_{\mathrm{buy}}=p_{\mathrm{sell}}=0.33$ \\
\bottomrule
\end{tabular}
\caption{Decision rules of the source (\ABMm{}) and target (\ABMt{}) Chiarella markets. All the other parameters are shared (Table~\ref{tab:chiarella_init_params}).}
\label{tab:chiarella_comparison}
\end{table}

\subsection{Simulation Algorithm}
\label{sec:chiarella-sim-algo}

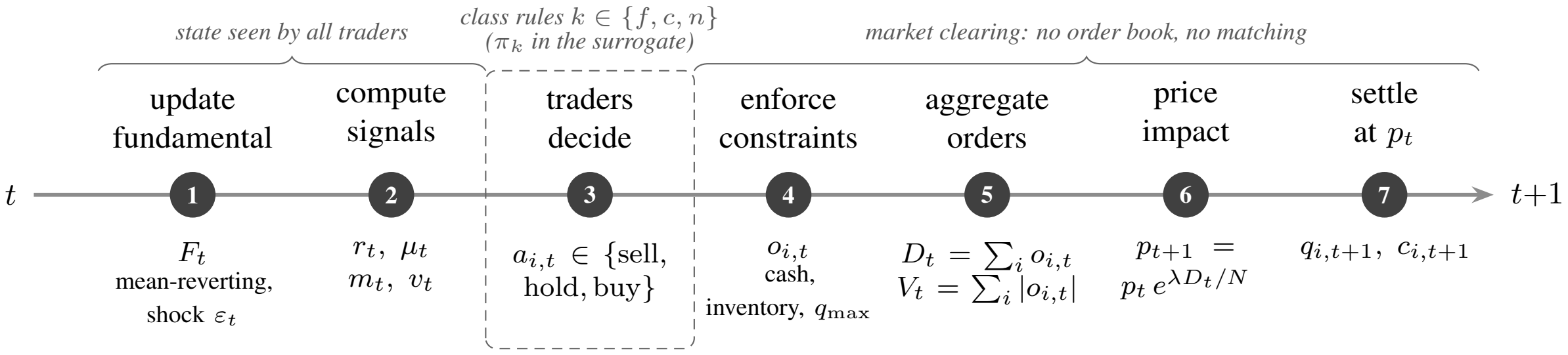
\begin{figure}[h]
\centering
\begin{tikzpicture}[
  >={Stealth[length=2.2mm]},
  ev/.style={circle, fill=black!75, text=white, inner sep=0pt,
             minimum size=4.6mm, font=\scriptsize\bfseries},
  what/.style={font=\small, align=center, text width=21mm, anchor=south},
  outq/.style={font=\footnotesize, align=center, text width=22mm, anchor=north},
  brc/.style={decorate, decoration={brace, amplitude=4pt}, black!60},
  note/.style={font=\scriptsize\itshape, text=black!65, align=center},
]
\def\dx{2.0}
\draw[line width=1.1pt, black!45, ->] (-0.6,0) -- (7*\dx+0.1,0);
\node[font=\small, anchor=east] at (-0.65,0) {$t$};
\node[font=\small, anchor=west] at (7*\dx+0.15,0) {$t{+}1$};
\foreach \k/\name/\outp in {
  1/{update\\fundamental}/{$F_t$\\{\scriptsize mean-reverting,\\ shock $\varepsilon_t$}},
  2/{compute\\signals}/{$r_t,\ \mu_t$\\$m_t,\ v_t$},
  3/{traders\\decide}/{$a_{i,t}\in\{\mathrm{sell},$\\$\mathrm{hold},\mathrm{buy}\}$},
  4/{enforce\\constraints}/{$o_{i,t}$\\{\scriptsize cash,\\ inventory, $q_{\max}$}},
  5/{aggregate\\orders}/{$D_t=\sum_i o_{i,t}$\\$V_t=\sum_i|o_{i,t}|$},
  6/{price\\impact}/{$p_{t+1}=$\\[2pt]$p_t\,e^{\lambda D_t/N}$},
  7/{settle\\at $p_t$}/{$q_{i,t+1},\ c_{i,t+1}$}} {
  \coordinate (e\k) at ({(\k-0.5)*\dx},0);
  \node[ev] (n\k) at (e\k) {\k};
  \node[what] at ($(e\k)+(0,3.5mm)$) {\name};
  \node[outq] at ($(e\k)+(0,-3.5mm)$) {\outp};
}
\draw[densely dashed, black!60, rounded corners=3pt]
  ($(e3)+(-1.05,-1.55)$) rectangle ($(e3)+(1.05,1.25)$);
\node[note, anchor=south] at ($(e3)+(0,1.3)$)
  {class rules $k\in\{f,c,n\}$\\[-1pt]($\pi_k$ in the surrogate)};
\draw[brc] ($(e4)+(-0.95,1.25)$) -- ($(e7)+(0.95,1.25)$)
  node[note, midway, above=4pt] {market clearing: no order book, no matching};
\draw[brc] ($(e1)+(-0.95,1.25)$) -- ($(e2)+(0.95,1.25)$)
  node[note, midway, above=4pt] {state seen by all traders};
\end{tikzpicture}
\caption{One simulation step of the Chiarella market.}
\label{fig:chiarella_sim_step}
\end{figure}

Figure~\ref{fig:chiarella_sim_step} shows one simulation step as a sequence
of events, each annotated with what happens (above the axis) and with the
quantities it produces (below). The events are grouped into three phases:
\begin{itemize}
    \item \textbf{State seen by all traders (1--2).} The fundamental $F_t$ is
    updated with the exogenous mean-reverting process, and the market signals
    $r_t$, $\mu_t$, $m_t$, $v_t$ and the per-trader features are computed on
    the resulting state.
    \item \textbf{Decisions (3).} Every trader draws its action $a_{i,t}$ from
    the rule of its class. All traders decide simultaneously from their
    pre-trade states, so there are no priority effects within a step.
    \item \textbf{Market clearing (4--7).} Without an order book or bilateral
    matching, each action is made feasible given cash, inventory, and the
    inventory limit, yielding $o_{i,t}$; the executed orders are aggregated
    into $D_t$ and $V_t$; the price moves through the impact rule of
    Eq.~\eqref{eq:chiarella_impact}; and trades are settled at the pre-impact
    price $p_t$ before the next step begins.
\end{itemize}
Event~3 (dashed) is the only one that differs between \ABMm{} and \ABMt{},
and the only one that the surrogate of
Section~\ref{sec:chiarella-architecture} replaces with learned policies
$\pi_k$; all other events are market mechanics shared by the two ABMs and the
surrogate.

A single seeded random number generator drives the fundamental shocks, the
decision noise, and the noise-trader actions, so that a run is reproducible
given its seed.

\FloatBarrier
\subsection{Data}
\label{sec:chiarella-data}

For each experimental seed we simulate $R=20$ independent runs of each ABM,
of $T=50$ steps each. Runs of the two ABMs with the same index share the
random seed, hence the same fundamental path. Every run produces a
\emph{micro} panel (state features, action, and executed order of every
trader at every step) and a \emph{macro} panel: price, return, volatility,
mispricing $F_t-p_{t+1}$ (computed on the post-impact price), excess demand $D_t$, traded volume $V_t$, and, for every
class, its net demand, mean inventory, and mean wealth. The first $5$ steps of
each run are discarded as burn-in, and the remaining $45$ are split in time
into training ($31$ steps), validation ($7$), and test ($7$) segments, so
that evaluation is always out of sample in time. Only the \ABMm{} micro panel
and, from the \ABMt{} macro panel, the price and the traded volume enter the
training objectives; the \ABMt{} micro panel enters no loss.

\subsection{Model Architecture}
\label{sec:chiarella-architecture}

As for the Schelling surrogate (Section~\ref{sec:schelling-architecture}), the
learned model mirrors the structure of the ABM: (i) per-class policies that
replace the decision rules, and (ii) a differentiable market simulator that
composes them with the market mechanics of the ABM to generate multi-step
trajectories.

\paragraph{Per-class policies.}
The surrogate keeps the market mechanics of the ABM and replaces the decision
rule of each class $k\in\{f,c,n\}$ with a learnable policy
$\pi_k(a\mid \vs_{i,t})$ that maps the features of trader $i$ to a distribution
over the three actions. Traders are routed to the policy of their class. The
inputs are standardized with the mean and standard deviation of the \ABMm{}
training data.

\paragraph{Fundamentalist policy.}
The fundamentalist policy is a \emph{score--threshold} network that mirrors
Eq.~\eqref{eq:chiarella_threshold_rule}. A one-hidden-layer MLP with $32$
$\tanh$ units computes a scalar score $\hat S_{i,t}$ from all $24$ features
of the trader (price, previous price and price lags, return and return lags, trend,
volatility, fundamental value, mispricing and log-mispricing, previous excess
demand, own cash, inventory, and wealth, both raw and normalized, and previous
action). Two learnable thresholds, parameterized so that
$\hat\zeta^{\mathrm{sell}}<\hat\zeta^{\mathrm{buy}}$, turn the score into
action probabilities,
\begin{equation}
  p^{\mathrm{buy}}_{i,t}=\sigma\!\big(\tau(\hat S_{i,t}-\hat\zeta^{\mathrm{buy}})\big),
  \qquad
  p^{\mathrm{sell}}_{i,t}=\sigma\!\big(\tau(\hat\zeta^{\mathrm{sell}}-\hat S_{i,t})\big),
  \qquad
  p^{\mathrm{hold}}_{i,t}=1-p^{\mathrm{buy}}_{i,t}-p^{\mathrm{sell}}_{i,t},
\end{equation}
with $\tau=40$. As $\tau\to\infty$ this recovers the step rule of the ABM,
while for finite $\tau$ it is differentiable in both the score and the
thresholds.

\paragraph{Chartist policy.}
The chartist policy is an unconstrained classifier: a one-hidden-layer MLP
with $32$ $\tanh$ units followed by a softmax over the three actions. Its only
input is the trend $m_t$, i.e.\ the signal used by the true rule, so that the
learned response $m\mapsto\pi_c(\cdot\mid m)$ can be compared directly with
the true one, and so that a non-monotone rule such as
Eq.~\eqref{eq:chiarella_takeprofit} can be represented.

\begin{figure}[h]
\centering
\begin{tikzpicture}[
  >={Stealth[length=2.2mm]},
  node distance=5mm,
  lin/.style={draw, rounded corners=2pt, fill=blue!10, minimum height=7mm,
              inner sep=3pt, font=\small},
  act/.style={draw, rounded corners=2pt, fill=orange!20, minimum height=7mm,
              inner sep=3pt, font=\small},
  par/.style={draw, rounded corners=2pt, fill=green!15, minimum height=7mm,
              inner sep=3pt, font=\small},
  op/.style={draw, circle, inner sep=1pt, minimum size=6mm, font=\small},
  io/.style={font=\small},
  dim/.style={font=\scriptsize, text=black!60},
  cls/.style={font=\small\itshape, anchor=east},
]
\node[io] (s) {$\vs_{i,t}$};
\node[lin, right=8mm of s] (fl1) {Lin};
\node[dim, below=0.5mm of fl1] (fd1) {$24\!\to\!32$};
\node[act, right=of fl1] (ft) {$\tanh$};
\node[lin, right=of ft] (fl2) {Lin};
\node[dim, below=0.5mm of fl2] (fd2) {$32\!\to\!1$};
\draw[->] (s) -- (fl1);
\draw[->] (fl1) -- (ft);
\draw[->] (ft) -- (fl2);
\node[draw, dashed, rounded corners, inner sep=1.5mm,
      fit=(fl1)(fl2)(fd1)(fd2)] (score) {};
\node[font=\small, anchor=south] at (score.north) {score MLP};
\node[io, right=6mm of fl2] (S) {$\hat S_{i,t}$};
\draw[->] (fl2) -- (S);
\node[act, right=8mm of S, yshift=10mm] (sb)
  {$\sigma\big(\tau(\hat S_{i,t}-\hat\zeta^{\mathrm{buy}})\big)$};
\node[act, right=8mm of S, yshift=-10mm] (ss)
  {$\sigma\big(\tau(\hat\zeta^{\mathrm{sell}}-\hat S_{i,t})\big)$};
\draw[->] (S.east) -- ++(3mm,0) |- (sb.west);
\draw[->] (S.east) -- ++(3mm,0) |- (ss.west);
\node[par] (zeta) at ($(sb.south)!0.5!(ss.north)$)
  {$\hat\zeta^{\mathrm{sell}}<\hat\zeta^{\mathrm{buy}}$};
\draw[->] (zeta) -- (sb);
\draw[->] (zeta) -- (ss);
\node[io, right=5mm of sb] (pb) {$p^{\mathrm{buy}}_{i,t}$};
\node[io, right=5mm of ss] (ps) {$p^{\mathrm{sell}}_{i,t}$};
\draw[->] (sb) -- (pb);
\draw[->] (ss) -- (ps);
\node[io, anchor=west] (ph) at ($(pb.west)!0.5!(ps.west)$)
  {$p^{\mathrm{hold}}_{i,t}=1-p^{\mathrm{buy}}_{i,t}-p^{\mathrm{sell}}_{i,t}$};
\node[cls] at ($(s.west)+(-2mm,0)$) {Fundamentalist};
\node[io] (m) at ($(s)+(0,-26mm)$) {$m_t$};
\node[lin, right=8mm of m] (cl1) {Lin};
\node[dim, below=0.5mm of cl1] {$1\!\to\!32$};
\node[act, right=of cl1] (ct) {$\tanh$};
\node[lin, right=of ct] (cl2) {Lin};
\node[dim, below=0.5mm of cl2] {$32\!\to\!3$};
\node[act, right=of cl2] (csm) {softmax};
\node[io, right=5mm of csm] (pc) {$\pi_c(\cdot\mid m_t)$};
\draw[->] (m) -- (cl1);
\draw[->] (cl1) -- (ct);
\draw[->] (ct) -- (cl2);
\draw[->] (cl2) -- (csm);
\draw[->] (csm) -- (pc);
\node[cls] at ($(m.west)+(-2mm,0)$) {Chartist};
\node[par] (ell) at ($(m)+(0,-16mm)$) {$\bm{\ell}\in\mathbb{R}^3$};
\node[act] (nsm) at (ell -| csm) {softmax};
\node[io, right=5mm of nsm] (pn) {$\pi_n$};
\draw[->] (ell) -- (nsm);
\draw[->] (nsm) -- (pn);
\node[cls] at ($(ell.west)+(-2mm,0)$) {Noise};
\end{tikzpicture}
\caption{Learned per-class policies of the Chiarella surrogate.}
\label{fig:chiarella_policies}
\end{figure}
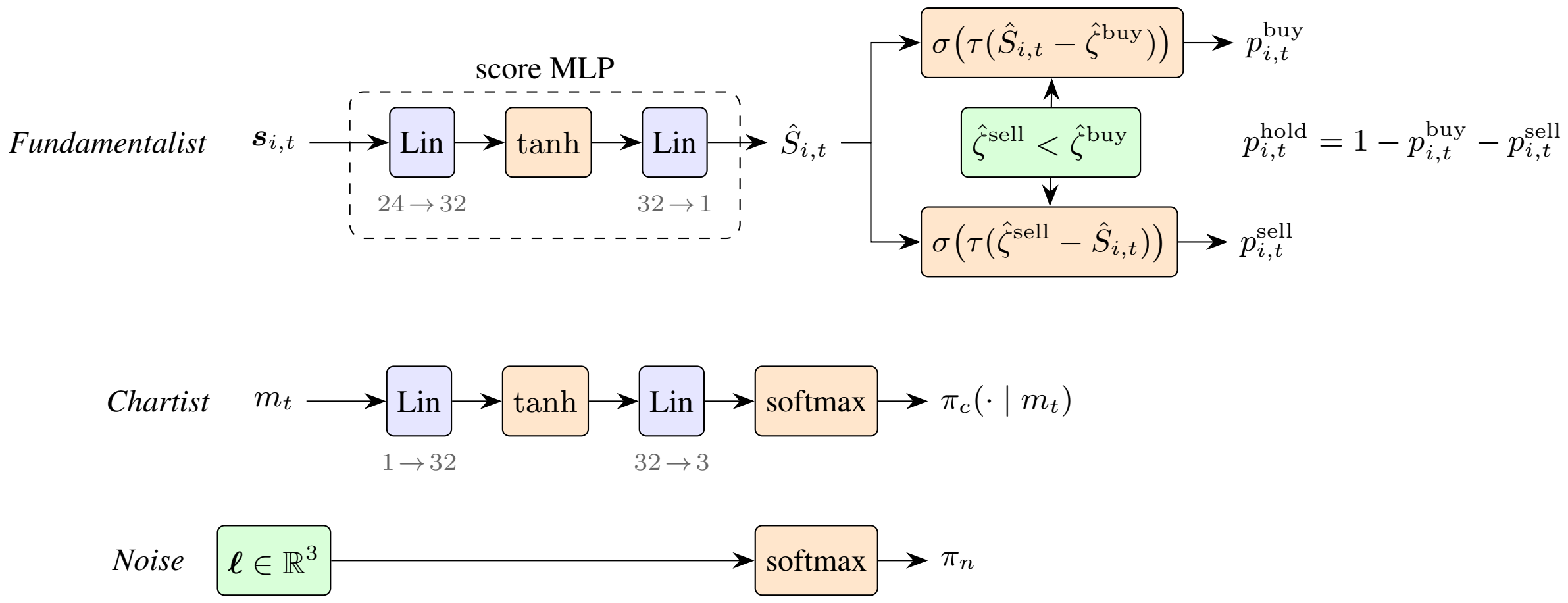

\paragraph{Noise-trader policy.}
The noise-trader policy is a state-independent categorical distribution, with
three learnable logits shared by all noise traders.
The three policies are summarized in Figure~\ref{fig:chiarella_policies},
where affine layers are shown in blue (with their input$\to$output width in
gray), activations and fixed transformations in orange, and input-independent
learnable parameters in green.

\paragraph{Differentiable market simulator.}
To train the policies from macro data, the market of
Sections~\ref{sec:chiarella-market-state}--\ref{sec:chiarella-sim-algo} is
rewritten as a differentiable simulator. At every step the policies output
action probabilities, and each trader submits the \emph{expected} order
\begin{equation}
  \hat o_{i,t} = p^{\mathrm{buy}}_{i,t}\,\min\!\big(\bar q_i,\lfloor c_{i,t}/p_t\rfloor\big)
              - p^{\mathrm{sell}}_{i,t}\,\min\!\big(\bar q_i, q_{i,t}\big),
\end{equation}
where, as in the ABM, buys are limited to whole affordable shares and sells to
the shares held; unlike the ABM, the inventory limit $q_{\max}$ is not enforced.
Prices, cash, inventories, and all derived signals (returns,
trend, volatility, mispricing, wealth) are then updated with the same
equations as the ABM (Eq.~\eqref{eq:chiarella_impact}), so that the whole
rollout is differentiable with respect to the policy parameters. The
fundamental path is exogenous and taken from the data. At inference time the
simulator can also be run with sampled (one-hot) actions.

\subsection{Experimental Setup}
\label{sec:chiarella-experimental-setup}

Pre-trained, \MtwoM{}, and Macro-only are defined as in the main paper
(Section~\ref{sec:setup}), and all methods are evaluated on \ABMt{}. Two
details are specific to Chiarella. First, before Stage~B the output layer of
the pretrained chartist network is scaled by $0.1$: its softmax is saturated
far from the origin of the trend, and the rescaling restores the gradient flow
there, which is precisely where the \ABMt{} rule departs from the \ABMm{} one.
Second, in Macro-only the fundamentalist and chartist networks are
Xavier-initialized, with biases and scalar threshold parameters set to zero,
which places the fundamentalist thresholds at
$\hat\zeta^{\mathrm{buy}}=-\hat\zeta^{\mathrm{sell}}\approx0.35$. In both the
\MtwoM{} and Macro-only the noise-trader policy is warm-started from Stage~A
and is also updated during Stage~B.

\paragraph{Calibrated \ABMm{}.}
As anticipated in the main paper, for Chiarella we add a fourth comparison: a
classical simulation-based calibration of the hand-designed \ABMm{} on the
macro data of \ABMt{}. \ABMm{} is kept as a structural model and only its
decision parameters
$(\zeta_f^{\mathrm{buy}},\zeta_f^{\mathrm{sell}},\alpha_c,
\zeta_c^{\mathrm{buy}},\zeta_c^{\mathrm{sell}})$ are fitted, by minimizing the
variance-normalized squared error between the simulated and the \ABMt{} log
price paths over the training segment. The simulations use the fundamental
shocks of the \ABMt{} runs, whereas the traders' idiosyncratic noise is drawn
independently. The search evaluates $1024$ Latin-hypercube samples within
$\zeta_f^{\mathrm{buy}},\zeta_c^{\mathrm{buy}}\in[0,0.5]$,
$\zeta_f^{\mathrm{sell}},\zeta_c^{\mathrm{sell}}\in[-0.5,0]$, and
$\alpha_c\in[-200,200]$, together with the \ABMm{} parameters, and refines the
$8$ best points with Nelder--Mead (at most $300$ iterations each). The
calibrated model is then evaluated with the same protocol as the neural
methods: the calibrated fundamentalist and chartist rules, with the Gaussian
decision noise integrated out (probit action probabilities), are plugged into
the differentiable simulator and simulated in closed loop, while the noise
traders use the true ABM probabilities ($0.33$ buy, $0.34$ hold, $0.33$ sell).
Since the chartist rule of \ABMm{} is linear and cannot represent the
take-profit rule of \ABMt{}, this baseline measures how far a well-calibrated
but misspecified structural model can go.

The whole pipeline (data generation, Stage~A, Stage~B, and calibration) is
repeated for $15$ independent seeds; each seed generates new \ABMm{} and \ABMt{}
runs and new network initializations. We report mean $\pm$ standard
deviation across seeds.

\subsection{Parameters}
\label{sec:chiarella-parameters}

Table~\ref{tab:chiarella_init_params} collects the parameters of \ABMm{} and
\ABMt{}, and Table~\ref{tab:chiarella_hyperparams} the hyperparameters of the
surrogate for Stage-A pretraining and Stage-B macro training.

\begin{table}[htbp]
\centering
\renewcommand{\arraystretch}{1.12}
\setlength{\tabcolsep}{7pt}
\begin{tabular}{lcc}
\toprule
\textbf{Parameter} & \textbf{\ABMm{}} & \textbf{\ABMt{}} \\
\midrule

\multicolumn{3}{l}{\textit{Market configuration}} \\
\midrule
Runs per seed $R$ & 20 & 20 \\
Time steps $T$ (burn-in) & 50 (5) & 50 (5) \\
Train / validation / test steps & 31 / 7 / 7 & 31 / 7 / 7 \\
Number of traders $N$ & 2500 & 2500 \\
Fundamentalists $N_f$ & 1000 & 1000 \\
Chartists $N_c$ & 1000 & 1000 \\
Noise traders $N_n$ & 500 & 500 \\
Initial price $p_0$ & 100 & 100 \\
Initial cash $c_{i,0}$ & 1000 & 1000 \\
Initial inventory $q_{i,0}$ & 10 & 10 \\
Maximum inventory $q_{\max}$ & 100 & 100 \\
Impact strength $\lambda$ & 0.03 & 0.03 \\
Trend window $W_m$ & 5 & 5 \\
Volatility window $W_v$ & 10 & 10 \\
Decision noise std.\ $\sigma_\eta$ & 0.05 & 0.05 \\

\midrule
\multicolumn{3}{l}{\textit{Fundamental value}} \\
\midrule
Anchor $\bar F=F_0$ & 100 & 100 \\
Reversion speed $\kappa$ & 0.03 & 0.03 \\
Shock volatility $\sigma_F$ & 0.01 & 0.01 \\

\midrule
\multicolumn{3}{l}{\textit{Fundamentalist}} \\
\midrule
Score coefficient $\alpha_f$ & 5 & 5 \\
Buy threshold $\zeta_f^{\mathrm{buy}}$ & 0.08 & 0.20 \\
Sell threshold $\zeta_f^{\mathrm{sell}}$ & $-0.08$ & $-0.20$ \\
Lot size $s$ & 3 & 3 \\

\midrule
\multicolumn{3}{l}{\textit{Chartist}} \\
\midrule
Rule & $\alpha_c m_t$ & $\beta m_t\big(1-(m_t/m^\star)^2\big)$ \\
Linear coefficient $\alpha_c$ & 50 & -- \\
Take-profit coefficient $\beta$ & -- & 60 \\
Reversal trend $m^\star$ & -- & 0.012 \\
Buy threshold $\zeta_c^{\mathrm{buy}}$ & 0 & 0.1 \\
Sell threshold $\zeta_c^{\mathrm{sell}}$ & $-0.171$ & $-0.1$ \\
Lot size $s$ & 3 & 3 \\

\midrule
\multicolumn{3}{l}{\textit{Noise trader}} \\
\midrule
Buy / sell / hold probability & 0.33 / 0.33 / 0.34 & 0.33 / 0.33 / 0.34 \\
Lot size $s$ & 1 & 1 \\

\bottomrule
\end{tabular}
\caption{Chiarella ABM parameters. \ABMm{} generates the Stage-A micro pretraining data and \ABMt{} the Stage-B macro target. ``--'' marks parameters not used by the corresponding chartist rule.}
\label{tab:chiarella_init_params}
\end{table}

\begin{table}[htbp]
\centering
\footnotesize
\begin{tabular}{lc}
\toprule
\textbf{Hyperparameter} & \textbf{Value} \\
\midrule
\multicolumn{2}{l}{\textit{Architecture}} \\
\midrule
Fundamentalist policy & MLP, 1 hidden layer, 32 $\tanh$ units, 24 inputs \\
Chartist policy & MLP, 1 hidden layer, 32 $\tanh$ units, input $m_t$ \\
Noise-trader policy & 3 learnable logits \\
Soft-threshold sharpness $\tau$ & 40 \\
\midrule
\multicolumn{2}{l}{\textit{Stage A: micro pretraining (per class)}} \\
\midrule
Optimizer & Adam, weight decay $10^{-5}$ \\
Gradient-norm clip & 1 \\
Learning rate & $3\times10^{-3}$, cosine decay to $1\%$ \\
Epochs & 20 \\
Batch size & 1024 \\
Action re-weighting $\gamma_f / \gamma_c$ & 0.75 / 0.5 \\
$\lambda^{f}_{\mathrm{order}}$ / $\lambda^{c}_{\mathrm{order}}$ / $\lambda^{n}_{\mathrm{order}}$ & 1.5 / 1.0 / 0.5 \\
Score regression / hinge weight (fundamentalist) & 3 / 1 \\
Rule margin $\delta$ & 0.01 \\
Entropy bonus (noise traders) & 0.1 \\
Model selection & lowest validation loss \\
\midrule
\multicolumn{2}{l}{\textit{Stage B: macro training}} \\
\midrule
Optimizer & Adam, weight decay $10^{-5}$ \\
Learning rate (\MtwoM{} and Macro-only) & $10^{-3}$, cosine decay to $1\%$ \\
Epochs & 40 \\
Window length $H$ (curriculum) & 1 (epochs 1--20), 5 (epochs 21--40) \\
Gradient-norm clip & 1 \\
$\lambda_{\mathrm{vol}}$ / $\lambda_{\mathrm{act}}$ & $3\times10^{-3}$ / 0.05 \\
Chartist output-layer scaling (\MtwoM{}) & 0.1 \\
Model selection & lowest validation loss, last stage \\
\midrule
Training seeds & 15 \\
\bottomrule
\end{tabular}
\caption{Hyperparameters of the Chiarella surrogate.}
\label{tab:chiarella_hyperparams}
\end{table}

\subsection{Micro-Level Pretraining}
\label{sec:chiarella-micro-pretraining}

In Stage~A each policy is trained by behavioral cloning on the \ABMm{} micro
panel of its own class. As for Schelling, pretraining is teacher-forced: the
policy receives the true state and is supervised against the true action and
executed order of every trader. The three classes are trained independently,
each from its own rows of the micro panel, so there is no shared gradient path
between classes at this stage.

The loss of class $k$ is a class-weighted categorical cross-entropy of the
observed actions plus a regression of the soft signed order on the executed
order,
\begin{equation}
  \mathcal L^{k}_{\mathrm{micro}}
  = -\frac{\sum_{i\in B_k} w^{k}_{a_{i,t}}\log \pi_k(a_{i,t}\mid \vs_{i,t})}{\sum_{i\in B_k} w^{k}_{a_{i,t}}}
    + \lambda^{k}_{\mathrm{order}}\,\frac{1}{|B_k|}\sum_{i\in B_k}
    \big(p^{\mathrm{buy}}_{i,t}-p^{\mathrm{sell}}_{i,t}-o_{i,t}\big)^2,
\end{equation}
where $B_k$ is a minibatch of class-$k$ traders and
$\lambda^{k}_{\mathrm{order}}$ is the weight of the order term
(Table~\ref{tab:chiarella_hyperparams}). The weights $w^k_a$ are
inverse action frequencies, computed on the training split and smoothed with
strength $\gamma_k$, $w^k_a=(1-\gamma_k)+\gamma_k\,\iota^k_a$, where $\iota^k_a$ is the
inverse frequency of action $a$ normalized to unit mean; the weights prevent the abundant \emph{hold} actions from
dominating the loss. Since the executed order is not rescaled by the lot size,
the order term cannot reach zero for fundamentalists and chartists: it acts as
a directional regularizer that pushes $p^{\mathrm{buy}}-p^{\mathrm{sell}}$
toward its extremes on executed trades and toward zero on holds.

For the fundamentalist, whose architecture exposes a score, we add two terms:
a squared-error regression of $\hat S_{i,t}$ on the score $S^f_t$ logged by
the ABM (before the decision noise is added), and a hinge
loss that pushes $\hat S_{i,t}$
above $\hat\zeta^{\mathrm{buy}}$, below $\hat\zeta^{\mathrm{sell}}$, or
between the two, according to the observed action, with margin $\delta$,
\begin{equation}
\begin{aligned}
  \mathcal L_{\mathrm{margin}}
  ={}& \operatorname{mean}_{a_{i,t}=\mathrm{buy}}\operatorname{ReLU}\!\big(\hat\zeta^{\mathrm{buy}}+\delta-\hat S_{i,t}\big)^2
  + \operatorname{mean}_{a_{i,t}=\mathrm{sell}}\operatorname{ReLU}\!\big(\hat S_{i,t}-\hat\zeta^{\mathrm{sell}}+\delta\big)^2\\
  &+ \operatorname{mean}_{a_{i,t}=\mathrm{hold}}\Big[\operatorname{ReLU}\!\big(\hat S_{i,t}-\hat\zeta^{\mathrm{buy}}+\delta\big)^2
  + \operatorname{ReLU}\!\big(\hat\zeta^{\mathrm{sell}}+\delta-\hat S_{i,t}\big)^2\Big].
\end{aligned}
\end{equation}
The noise-trader policy receives an entropy bonus, which keeps its
distribution from collapsing onto a single action.

Each class is trained with Adam and cosine learning-rate decay, and
we select the checkpoint with the lowest validation loss for each class.
All weights
($\lambda^{k}_{\mathrm{order}}$, $\gamma_k$, the score-regression and hinge
weights, $\delta$, and the entropy bonus) and the optimization
hyperparameters are listed in Table~\ref{tab:chiarella_hyperparams}.

Table~\ref{tab:chiarella_abm1_results_experiment_test} reports the fidelity of the pretrained
policies on the \ABMm{} test segment. Since the chartist rule learner has no
interpretable threshold parameters to compare against those of the ABM, we
measure fidelity directly on the predicted buy/hold/sell actions against the
true ones: F1, accuracy, recall, true-negative rate (TNR), Matthews correlation
coefficient (MCC), and Brier score, together with
the Jensen--Shannon divergence (JSD) between predicted and true action
frequencies (Appendix~\ref{sec:metrics-classification}). As in the main
results, we evaluate fundamentalists and chartists. The last row reports
the absolute price MAE on one held-out reference trajectory per seed,
with a closed-loop simulation initialized at the start of its test segment.

\begin{table}[ht]
\centering
\renewcommand{\arraystretch}{1.12}
\setlength{\tabcolsep}{6pt}

\begin{tabular}{lc}
\toprule
\textbf{Metric} & \textbf{Value} \\
\midrule

\multicolumn{2}{l}{\textit{Micro rule-learner behavioral fidelity (learned vs.\ true actions)}} \\

Fundamentalist -- F1 & 0.790 $\pm$ 0.015 \\

Fundamentalist -- Accuracy & 0.841 $\pm$ 0.023 \\

Fundamentalist -- Recall & 0.787 $\pm$ 0.014 \\

Fundamentalist -- TNR & 0.913 $\pm$ 0.013 \\

Fundamentalist -- MCC & 0.729 $\pm$ 0.037 \\

Fundamentalist -- Brier score & 0.186 $\pm$ 0.026 \\

Fundamentalist -- JSD (predicted vs.\ true action freq.) & 0.00074 $\pm$ 0.00064 \\

Chartist -- F1 & 0.865 $\pm$ 0.013 \\

Chartist -- Accuracy & 0.932 $\pm$ 0.015 \\

Chartist -- Recall & 0.874 $\pm$ 0.012 \\

Chartist -- TNR & 0.966 $\pm$ 0.009 \\

Chartist -- MCC & 0.873 $\pm$ 0.027 \\

Chartist -- Brier score & 0.073 $\pm$ 0.017 \\

Chartist -- JSD (predicted vs.\ true action freq.) & 0.00017 $\pm$ 0.00017 \\

\midrule

\multicolumn{2}{l}{\textit{Macro-level price error}} \\

Closed-loop price MAE (price units) & 0.2958 $\pm$ 0.2015 \\

\bottomrule
\end{tabular}

\caption{\ABMm{} pretraining diagnostics on the test split (mean $\pm$ std across seeds): behavioral fidelity of the pretrained policies and closed-loop price error.}
\label{tab:chiarella_abm1_results_experiment_test}
\end{table}

\subsection{Macro-Level Training}
\label{sec:chiarella-macro-training}

In Stage~B the policies are trained inside the differentiable simulator to
reproduce the \ABMt{} macro panel; no \ABMt{} action enters the loss. The training segment
of every run is cut into consecutive windows of $H$ steps. Each window starts
from the true \ABMt{} state at its first step, the simulator is rolled
out autonomously for $H$ steps, and the loss is
\begin{equation}
  \begin{aligned}
  \mathcal L_{\mathrm{macro}} = \frac{1}{H}\sum_{t=1}^{H}\Big[&
    \big(\log\hat p_{t+1}-\log p_{t+1}\big)^2
    + \lambda_{\mathrm{vol}}\big(\log(1+\hat V_t)-\log(1+V_t)\big)^2
    \\
    &+ \lambda_{\mathrm{act}}\,\Big(0.05-\frac{1}{N}\sum_{i}\big(p^{\mathrm{buy}}_{i,t}+p^{\mathrm{sell}}_{i,t}\big)\Big)_+
  \Big],
  \end{aligned}
\label{eq:chiarella_macro_loss}
\end{equation}
where hatted quantities are simulated. The last term is a weak regularizer
against the degenerate all-hold solution. We use
$\lambda_{\mathrm{vol}}=3\times10^{-3}$ and $\lambda_{\mathrm{act}}=0.05$; the
objective is therefore dominated by the log-price term. The remaining series of
the macro panel (return, volatility, mispricing, excess demand, and the
per-class net demand, mean inventory, and mean wealth) are not used for
training and serve only for evaluation.

Training lasts $40$ epochs (Adam, weight decay $10^{-5}$, gradient-norm
clipping at $1$, cosine learning-rate decay to $1\%$), with a curriculum on
the window length: $H=1$ for the first $20$ epochs and $H=5$ for the last
$20$. One optimizer step is taken per window. The initial learning rate is
$10^{-3}$ for both \MtwoM{} and Macro-only. The
checkpoint with the lowest validation loss in the last curriculum stage is
retained.

\subsection{Evaluation}
\label{sec:chiarella-evaluation}

All metrics are computed on the \ABMt{} test segment, which is never used for
training or model selection.

\paragraph{Macro level.}
For the results tables, each model is simulated in closed loop from the initial state of each run,
driven only by the true fundamental path, through the burn-in, training, and
validation segments up to the end of the test segment; no true state is
injected along the way. The macro panels of Figure~\ref{fig:main_chiarella_results} instead initialize each model at the true state at the start of the test segment and roll it forward with sampled actions.
The results table reports relative MAE for price, return, volatility, mispricing, excess demand, and traded volume, using the mean absolute target value for each series as the denominator (Appendix~\ref{sec:metrics-macro-mae}). The MAEs are
computed on a closed-loop rollout with sampled (one-hot) actions; the price
term of Eq.~\eqref{eq:chiarella_macro_loss} (price loss) is computed on a
closed-loop rollout with expected orders, as in training.
The relative MAEs of return and excess demand coincide, since
$r_{t+1}=\lambda D_t/N$ by Eq.~\eqref{eq:chiarella_impact} and the constant
factor cancels in the ratio.

\paragraph{Micro level.}
The policies of every method are evaluated on the true \ABMt{} states of the test
segment against the true \ABMt{} actions, which never enter the training loss.
Predicted actions are sampled from the policy's action distribution. For
fundamentalists and chartists we report accuracy, per-action recall, TNR, and
F1, the multiclass Matthews correlation coefficient, and the Brier score of
the predicted action probabilities (Appendix~\ref{app:metrics}). We also
report joint classification metrics, computed on the closed-loop rollout from
the per-step majority actions of fundamentalists and chartists
(Appendix~\ref{sec:metrics-classification}).

\subsection{Results}
\label{sec:chiarella-results-bothtraders}

\begin{figure}[p]
\centering

\includegraphics[width=0.4\textwidth]{Plots/legend.png}

\vspace{0.8em}
\textbf{MAE of aggregate signed demand, price, return, total volume, and volatility.}\par\vspace{0.5em}
\includegraphics[width=0.192\textwidth]{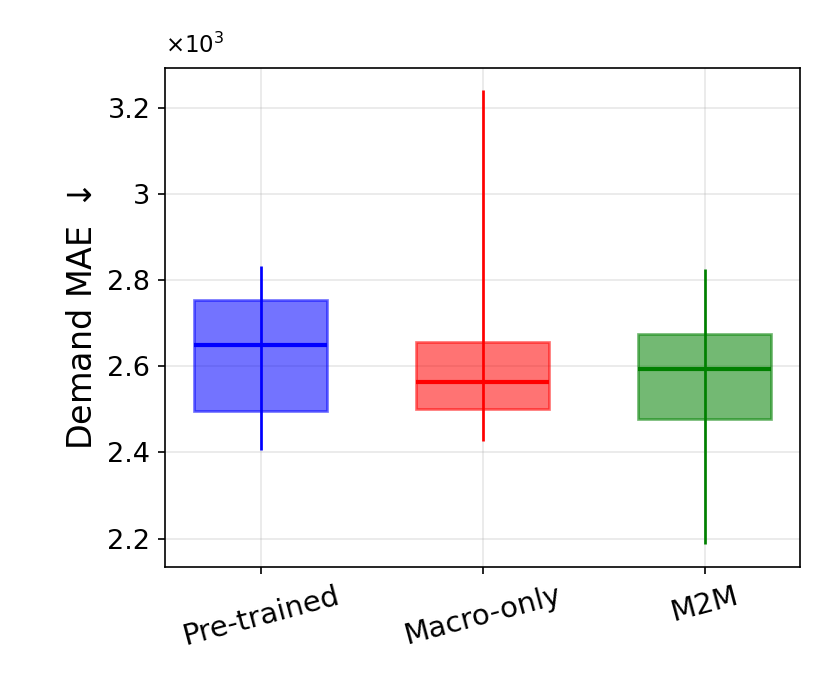}\hfill
\includegraphics[width=0.192\textwidth]{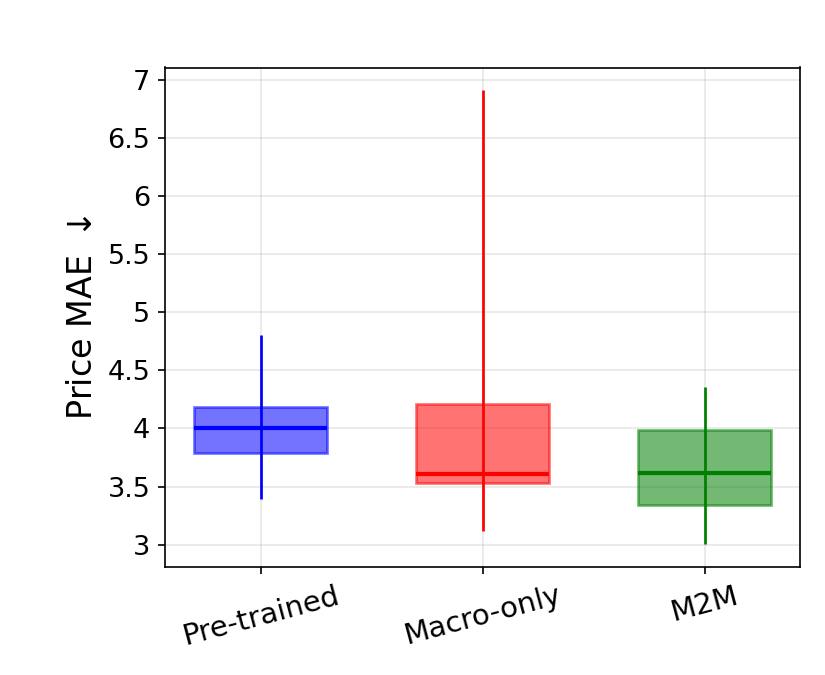}\hfill
\includegraphics[width=0.192\textwidth]{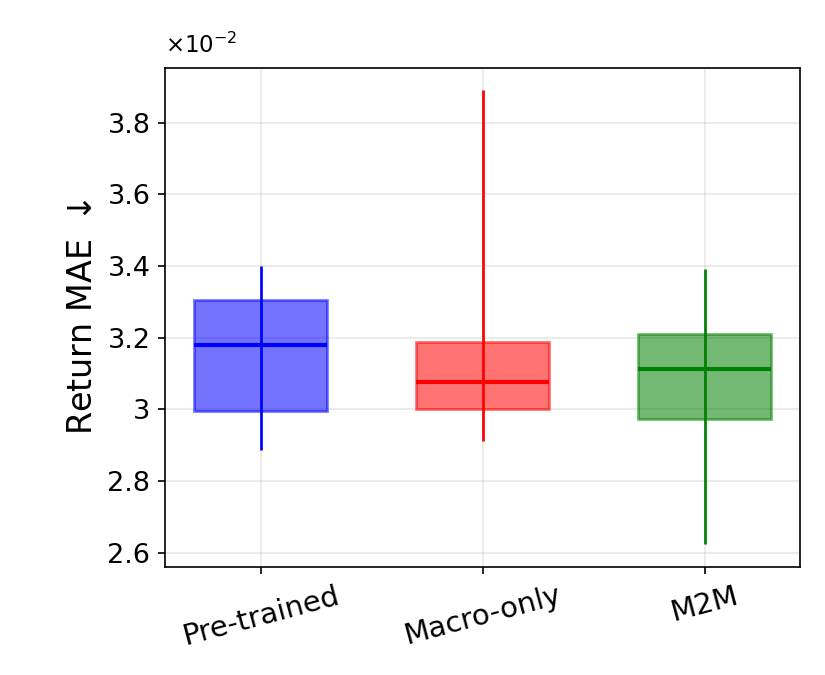}\hfill
\includegraphics[width=0.192\textwidth]{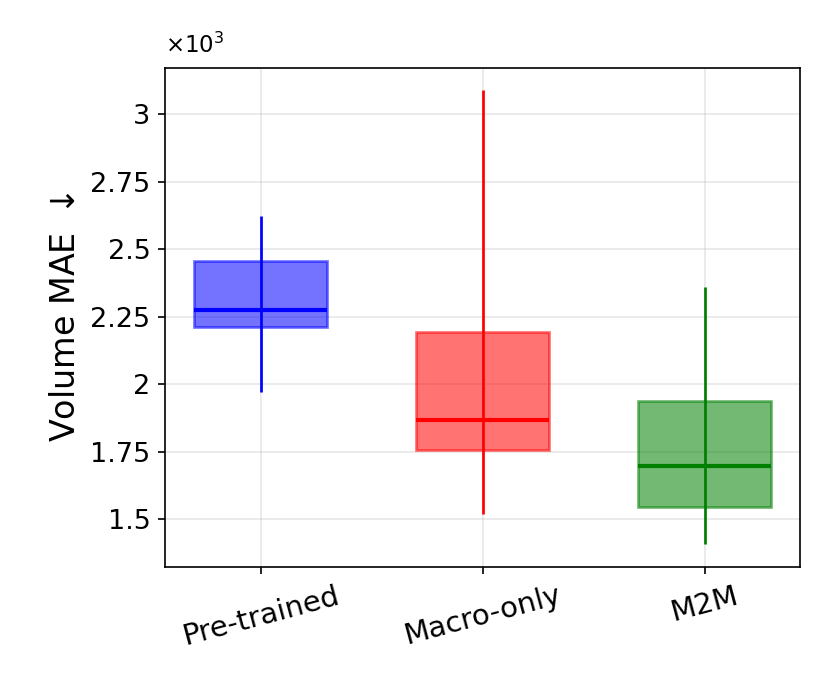}\hfill
\includegraphics[width=0.192\textwidth]{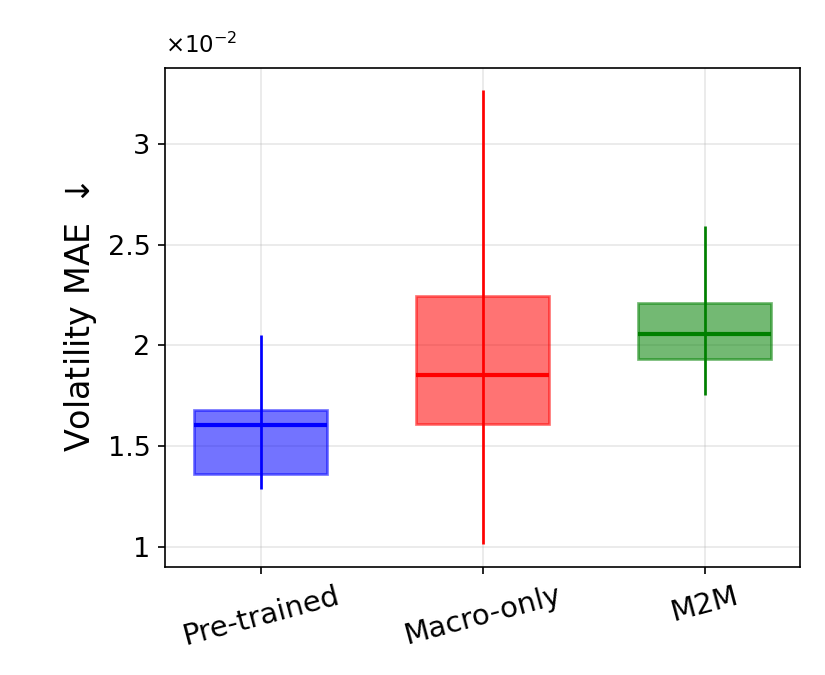}

\vspace{1.5em}
\textbf{F1, accuracy, recall, Brier score, MCC, and TNR of per-trader-type action classification.}\par\vspace{0.5em}
\includegraphics[width=0.31\textwidth]{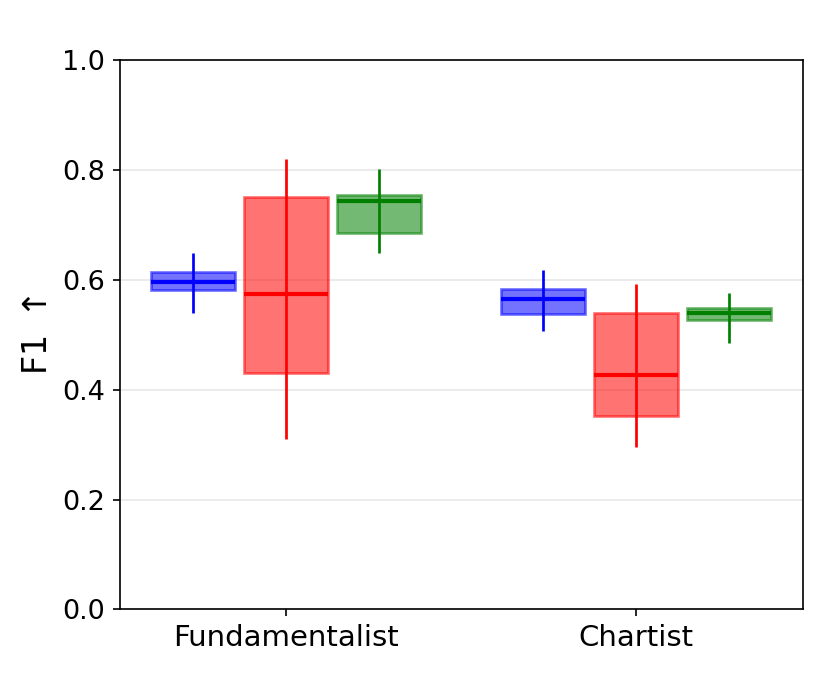}\hspace{0.03\textwidth}%
\includegraphics[width=0.31\textwidth]{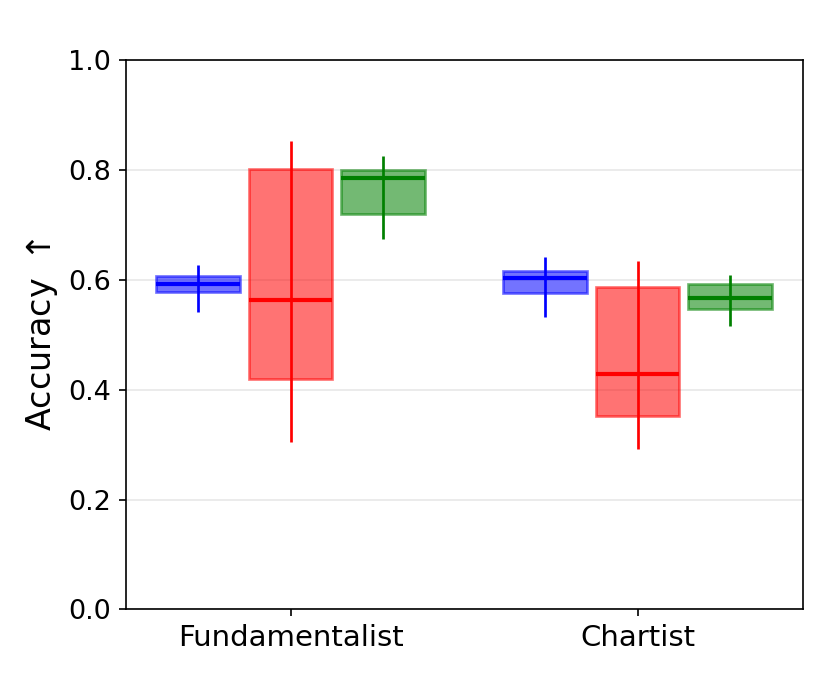}\hspace{0.03\textwidth}%
\includegraphics[width=0.31\textwidth]{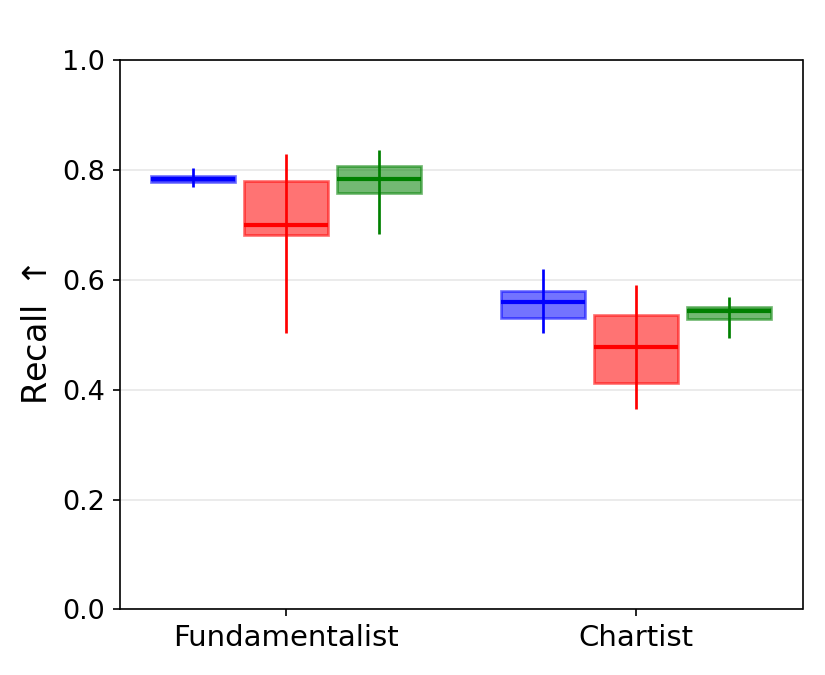}\par\vspace{0.5em}
\includegraphics[width=0.31\textwidth]{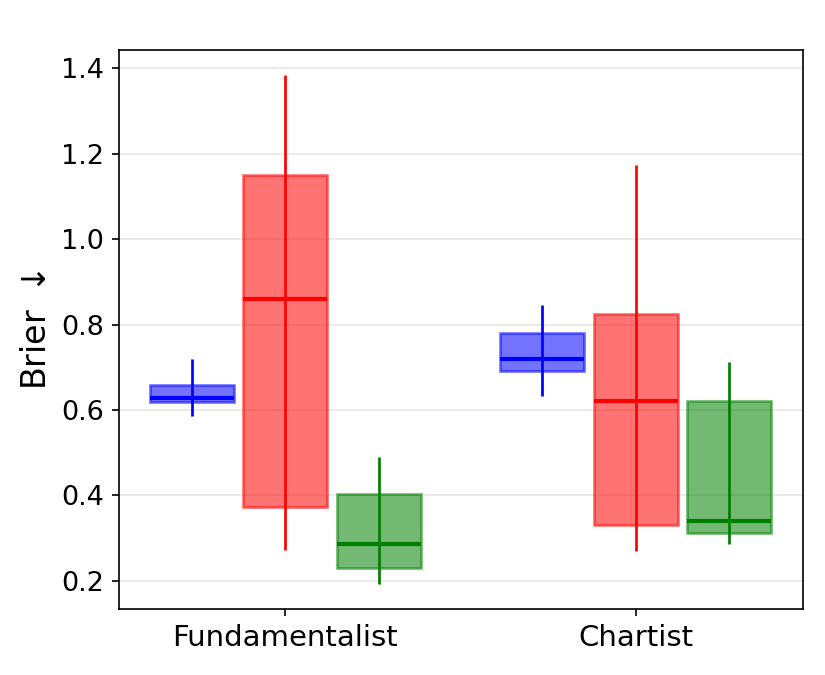}\hspace{0.03\textwidth}%
\includegraphics[width=0.31\textwidth]{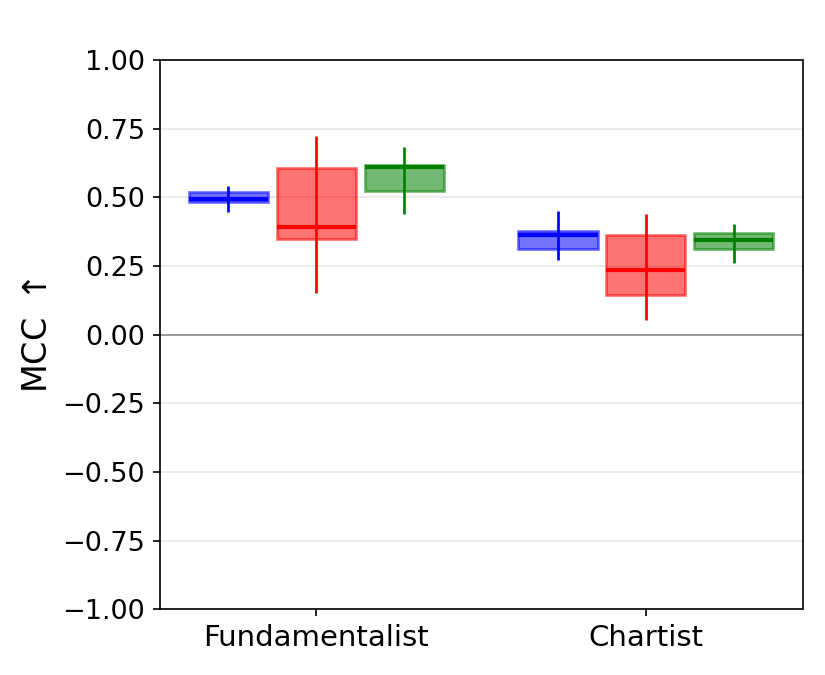}\hspace{0.03\textwidth}%
\includegraphics[width=0.31\textwidth]{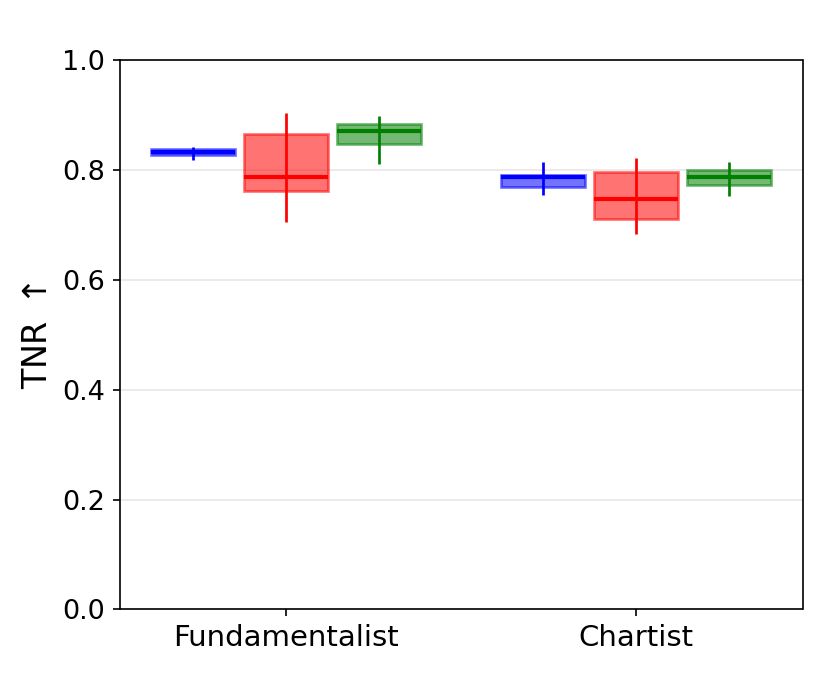}

\vspace{1.5em}
\textbf{F1, accuracy, recall, and TNR per action (sell, hold, buy).}\par\vspace{0.5em}
\includegraphics[width=0.48\textwidth]{Plots/Chiarella/Chiarella/plots/micro/micro_trader_type_f1_per_action.png}\hspace{0.03\textwidth}%
\includegraphics[width=0.48\textwidth]{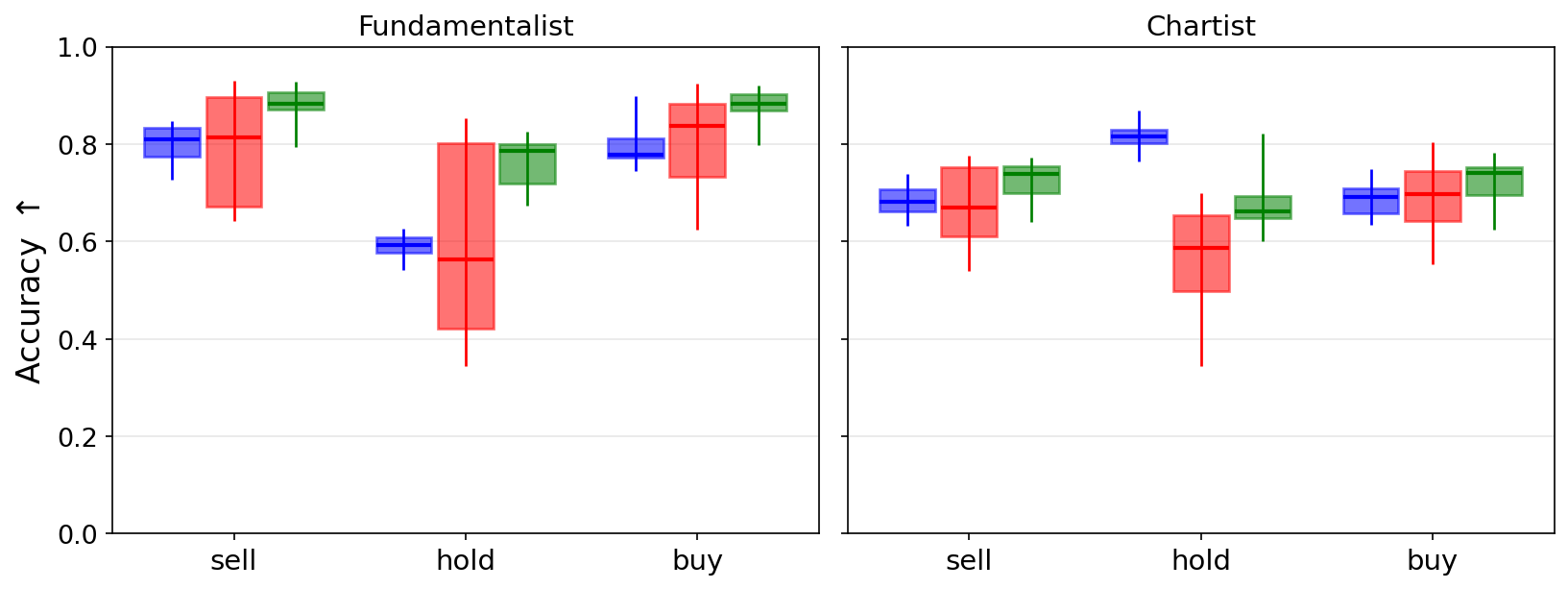}\par\vspace{0.5em}
\includegraphics[width=0.48\textwidth]{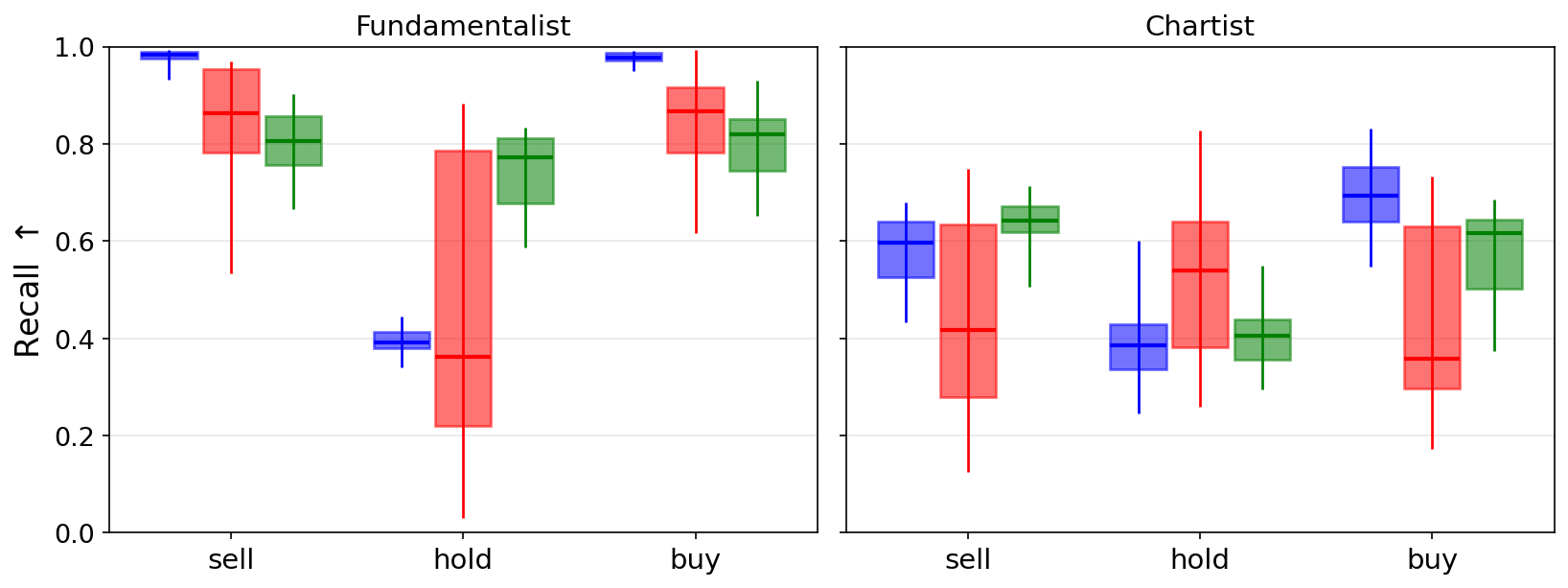}\hspace{0.03\textwidth}%
\includegraphics[width=0.48\textwidth]{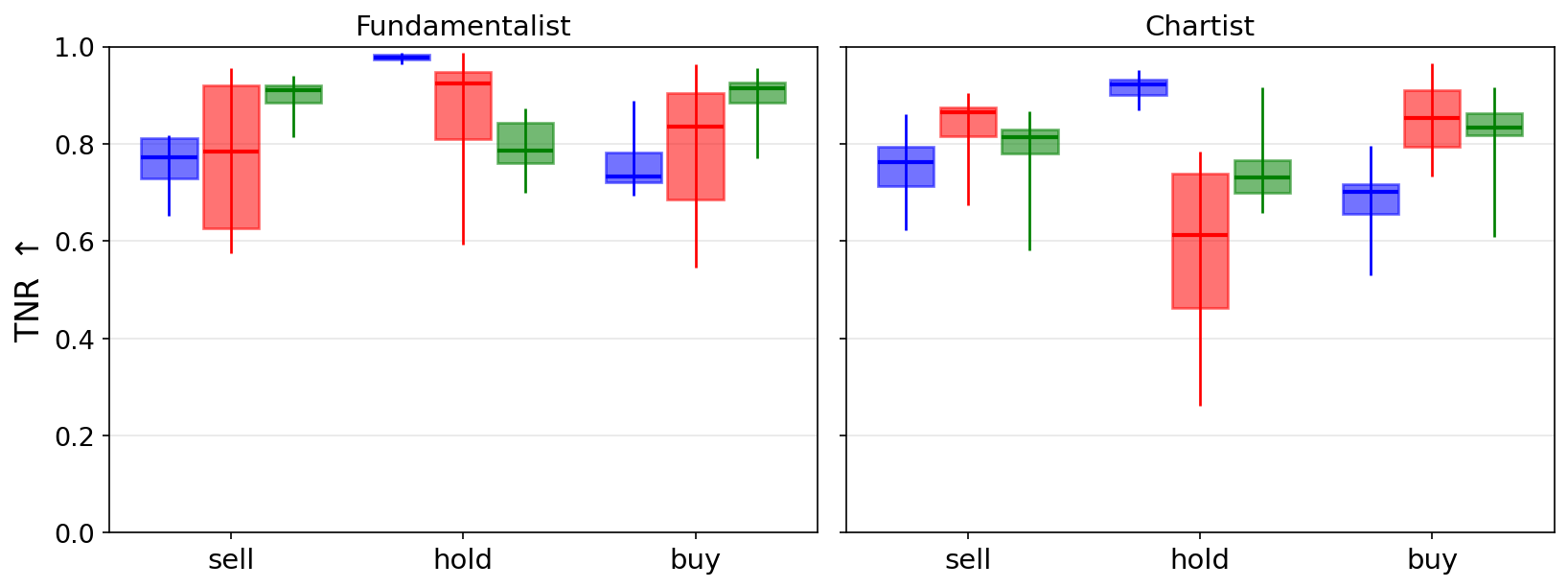}

\vspace{0.5em}
\caption{Chiarella, \ABMt{} test segment: Pre-trained, Macro-only, and \MtwoM{}. Top: macro MAE of aggregate signed demand, price, return, total volume, and volatility. Middle: per-trader-type classification metrics (F1, accuracy, recall, Brier score, MCC, TNR). Bottom: per-action F1, accuracy, recall, and TNR for each trader type. The macro panels show the absolute MAE, whereas Table~\ref{tab:chiarella_all_metrics_results_experiment_test} reports the relative MAE in percent; mispricing is omitted because its absolute MAE coincides with the price MAE (Appendix~\ref{app:metrics}).}
\label{fig:chiarella_plots_bothtraders}
\end{figure}

Table~\ref{tab:chiarella_all_metrics_results_experiment_test} reports all
metrics on the \ABMt{} test segment, and
Figure~\ref{fig:chiarella_plots_bothtraders} their distribution across seeds
for the three neural methods.

\paragraph{Macro level.}
Calibrated \ABMm{} attains the best fit of the price path, together with the
lowest return and excess-demand errors
(Table~\ref{tab:chiarella_all_metrics_results_experiment_test}). This is
expected, since it is fitted directly on the price path with a structural
model that shares the market mechanics of \ABMt{}; it has, however, the
largest volatility and traded-volume errors of all methods. Among the neural
methods, \MtwoM{} has the lowest price, return, and excess-demand errors,
and the lowest traded-volume error of all methods, while Pre-trained has the
lowest volatility error. The differences in mean price error among the neural methods are small relative to the
spread across seeds (Figure~\ref{fig:chiarella_plots_bothtraders}), so we do
not read them as evidence of a uniform macro improvement. Return and excess-demand errors
are high for every method: with sampled actions, the step-level returns of a
closed-loop rollout are dominated by the decision noise and are not tracked
one by one. Macro-only is the least stable method, with the widest spread
across seeds on every macro metric.

\paragraph{Micro level.}
The methods differ much more at the agent level
(Table~\ref{tab:chiarella_all_metrics_results_experiment_test}). For
fundamentalists, \MtwoM{} improves substantially over both Pre-trained and
Macro-only on F1, MCC, and Brier score, and it is far more stable across seeds
than Macro-only; the largest gain is on the hold action
(Figure~\ref{fig:chiarella_plots_bothtraders}). Calibrated \ABMm{} is on par
with \MtwoM{} on fundamentalists: it is slightly better on MCC, recall,
and TNR, while \MtwoM{} is better on accuracy and Brier score.

For chartists, no method improves clearly on Pre-trained in classification.
\MtwoM{} stays close to it in MCC and slightly below it in F1, but
assigns more accurate action probabilities, with a much lower Brier score; Macro-only
is worse and more variable across seeds, and the hold action remains poorly
recovered by both macro-trained neural methods
(Figure~\ref{fig:chiarella_plots_bothtraders}). Calibrated \ABMm{} fails to
identify the chartist behavior: although it fits the price path best, its
mean chartist MCC is close to zero ($0.039$) and its
Brier score is the worst of all methods.

Overall, \MtwoM{} attains the lowest Brier score of all methods on both
trader types: much lower than Pre-trained and Macro-only on both, slightly
lower than Calibrated \ABMm{} on fundamentalists, and far lower on chartists.
On the joint classification of the per-step majority actions, \MtwoM{}
also attains the highest F1 and accuracy. These metrics follow a different
protocol and are not comparable with the per-class ones
(Appendix~\ref{sec:metrics-classification}); in particular, the TNR is close
to $8/9$ for every method and carries little information.

\paragraph{Discussion.}
No per-trader action enters the Stage-B loss, and the macro panel constrains
the policies only partially. The price path constrains only the aggregate
excess demand $D_t$, through the impact rule, and the traded volume only its
total over all classes. The contributions of fundamentalists and chartists to
$D_t$ are therefore not separately identified, and even within a class the
aggregates constrain approximately the difference
$p^{\mathrm{buy}}-p^{\mathrm{sell}}$, not how the remaining probability mass
is split between trading and holding: a chartist that buys with probability
$0.6$ and sells with probability $0.2$ produces the same net demand as one
that buys with probability $0.4$ and never sells. Different random
initializations of Macro-only therefore settle on different policies that fit
the macro panel about equally well, and the variation in micro performance
across seeds is consistent with the under-identification described in
Theorem~\ref{thm:main}(i). Calibrated \ABMm{} shows the same phenomenon in
its sharpest form: a linear chartist cannot represent the take-profit rule,
and the calibration compensates for it with parameters that reproduce the
price path but not the actions, so the best macro fit comes with the worst
chartist behavior.

Both neural methods use the same macro objective. For fundamentalists, the target rule has the same functional form as the pretraining rule and a wider inaction band. The largest F1 gain after fine-tuning is on hold. For chartists, the target take-profit rule reverses the response to strong trends. Fine-tuning improves the predicted buy and sell probabilities, but chartist hold decisions remain difficult to recover.

The lower Brier scores for both trader types are consistent with Theorem~\ref{thm:main}(iii), which gives sufficient conditions involving the pretrained policy's error and the nonlinear remainder. The experiments measure predictive risk directly.

\begin{table*}[ht]
\centering
\renewcommand{\arraystretch}{1.12}
\setlength{\tabcolsep}{2.3pt}

\begin{tabular}{lcccc}
\toprule
\textbf{Metric} & \textbf{Pre-trained} & \textbf{Macro-only} & \textbf{\MtwoM{}} & \textbf{\ABMm{} calibrated} \\
\midrule

\rowcolor{gray!10}
\multicolumn{5}{l}{\textit{Summary macro market metrics}} \\

Price loss
& 0.0024 $\pm$ 0.0004
& 0.0029 $\pm$ 0.0010
& 0.0022 $\pm$ 0.0004
& \textbf{0.0014 $\pm$ 0.0003} \\

Price MAE (\%)
& 4.03 $\pm$ 0.36
& 4.04 $\pm$ 0.95
& 3.67 $\pm$ 0.41
& \textbf{3.07 $\pm$ 0.27} \\

Return MAE (\%)
& 111.54 $\pm$ 6.27
& 112.21 $\pm$ 9.59
& 108.75 $\pm$ 3.82
& \textbf{100.19 $\pm$ 1.73} \\

Volatility MAE (\%)
& \textbf{47.21 $\pm$ 4.98}
& 59.03 $\pm$ 16.79
& 62.87 $\pm$ 6.00
& 86.10 $\pm$ 3.48 \\

Mispricing MAE (\%)
& 132.71 $\pm$ 11.10
& 133.98 $\pm$ 36.70
& 120.39 $\pm$ 7.04
& \textbf{101.20 $\pm$ 6.79} \\

Aggregate signed demand MAE (\%)
& 111.54 $\pm$ 6.27
& 112.21 $\pm$ 9.59
& 108.75 $\pm$ 3.82
& \textbf{100.19 $\pm$ 1.73} \\

Total volume MAE (\%)
& 69.37 $\pm$ 8.16
& 60.91 $\pm$ 12.50
& \textbf{52.64 $\pm$ 7.47}
& 81.76 $\pm$ 2.41 \\

\midrule
\rowcolor{gray!10}
\multicolumn{5}{l}{\textit{Fundamentalist classification}} \\

F1
& 0.595 $\pm$ 0.027
& 0.575 $\pm$ 0.174
& \textbf{0.727 $\pm$ 0.047}
& 0.726 $\pm$ 0.050 \\

Accuracy
& 0.592 $\pm$ 0.024
& 0.587 $\pm$ 0.192
& \textbf{0.762 $\pm$ 0.051}
& 0.741 $\pm$ 0.056 \\

Recall
& 0.784 $\pm$ 0.011
& 0.714 $\pm$ 0.090
& 0.780 $\pm$ 0.041
& \textbf{0.842 $\pm$ 0.019} \\

TNR
& 0.831 $\pm$ 0.008
& 0.808 $\pm$ 0.064
& 0.865 $\pm$ 0.025
& \textbf{0.885 $\pm$ 0.018} \\

MCC
& 0.499 $\pm$ 0.026
& 0.457 $\pm$ 0.164
& 0.582 $\pm$ 0.068
& \textbf{0.622 $\pm$ 0.046} \\

Brier score
& 0.639 $\pm$ 0.038
& 0.808 $\pm$ 0.391
& \textbf{0.316 $\pm$ 0.100}
& 0.339 $\pm$ 0.102 \\

\midrule
\rowcolor{gray!10}
\multicolumn{5}{l}{\textit{Chartist classification}} \\

F1
& \textbf{0.561 $\pm$ 0.032}
& 0.446 $\pm$ 0.101
& 0.535 $\pm$ 0.023
& 0.218 $\pm$ 0.093 \\

Accuracy
& \textbf{0.595 $\pm$ 0.029}
& 0.465 $\pm$ 0.121
& 0.568 $\pm$ 0.029
& 0.256 $\pm$ 0.075 \\

Recall
& \textbf{0.557 $\pm$ 0.034}
& 0.476 $\pm$ 0.071
& 0.538 $\pm$ 0.019
& 0.364 $\pm$ 0.043 \\

TNR
& 0.782 $\pm$ 0.017
& 0.752 $\pm$ 0.047
& \textbf{0.786 $\pm$ 0.018}
& 0.677 $\pm$ 0.024 \\

MCC
& \textbf{0.352 $\pm$ 0.051}
& 0.247 $\pm$ 0.125
& 0.343 $\pm$ 0.043
& 0.039 $\pm$ 0.091 \\

Brier score
& 0.735 $\pm$ 0.062
& 0.623 $\pm$ 0.298
& \textbf{0.454 $\pm$ 0.163}
& 1.373 $\pm$ 0.153 \\

\midrule
\rowcolor{gray!10}
\multicolumn{5}{l}{\textit{Joint classification (fundamentalist \& chartist together)}} \\

F1
& 0.085 $\pm$ 0.028
& 0.071 $\pm$ 0.046
& \textbf{0.096 $\pm$ 0.024}
& 0.037 $\pm$ 0.015 \\

Accuracy
& 0.114 $\pm$ 0.032
& 0.110 $\pm$ 0.075
& \textbf{0.192 $\pm$ 0.050}
& 0.121 $\pm$ 0.032 \\

Recall
& \textbf{0.141 $\pm$ 0.032}
& 0.135 $\pm$ 0.058
& 0.118 $\pm$ 0.033
& 0.126 $\pm$ 0.026 \\

TNR
& \textbf{0.891 $\pm$ 0.003}
& 0.889 $\pm$ 0.005
& 0.890 $\pm$ 0.005
& 0.889 $\pm$ 0.001 \\

\bottomrule
\end{tabular}

\caption{Performance comparison across Pre-trained, Macro-only, \MtwoM{}, and Calibrated \ABMm{} on the \ABMt{} test split. Values are mean $\pm$ standard deviation across seeds. Higher is better for accuracy, MCC, F1, recall, and TNR. Lower is better for price loss, Brier score, and MAE. Macro errors and joint classification use autonomous rollouts. Fundamentalist and chartist classification use observed states (Appendix~\ref{sec:metrics-classification}). The best value in each row is in bold.}
\label{tab:chiarella_all_metrics_results_experiment_test}
\end{table*}

\FloatBarrier

\FloatBarrier

\clearpage
\section{The Chiarella Model on US Stock Data}
\label{app:real_stocks}

We apply the Chiarella model from Appendix~\ref{app:chiarella} to daily prices and trading volumes for US stocks. Since the data do not record individual trader actions, we assess how consistently each method learns the fundamentalists' response to mispricing across random seeds.

\subsection{Setup}
\label{sec:real_setup}

\paragraph{Data.}
We use daily split-adjusted closing prices and volumes from January 2021 to November 2026 for 18
stocks of the S\&P~500, listed in Table~\ref{tab:real_tickers}. For each stock, the last 1250 trading
days form 25 episodes of 50 daily returns, with one preceding close for the first return. Each episode
starts at a rebased price of 100 and has 5 burn-in days, 31 training days, 7 validation days, and 7 test
days. The return scaling is fitted per stock on data up to the end of validation. Volume is rescaled
using the median over the training days of each stock.

\begin{table}[htbp]
\centering
\small
\begin{tabular}{lll@{\hspace{2em}}lll}
\toprule
\textbf{Ticker} & \textbf{Company} & \textbf{Sector} & \textbf{Ticker} & \textbf{Company} & \textbf{Sector} \\
\midrule
AAPL  & Apple                  & Inf.\ Technology     & INTC  & Intel               & Inf.\ Technology \\
ABBV  & AbbVie                 & Health Care          & JNJ   & Johnson \& Johnson  & Health Care \\
AMD   & Advanced Micro Devices & Inf.\ Technology     & JPM   & JPMorgan Chase      & Financials \\
AMZN  & Amazon                 & Cons.\ Discretionary & LLY   & Eli Lilly           & Health Care \\
AVGO  & Broadcom               & Inf.\ Technology     & MA    & Mastercard          & Financials \\
COST  & Costco Wholesale       & Cons.\ Staples       & META  & Meta Platforms      & Comm.\ Services \\
CSCO  & Cisco Systems          & Inf.\ Technology     & MSFT  & Microsoft           & Inf.\ Technology \\
CVX   & Chevron                & Energy               & MU    & Micron Technology   & Inf.\ Technology \\
GOOGL & Alphabet (Class A)     & Comm.\ Services      & NVDA  & NVIDIA              & Inf.\ Technology \\
\bottomrule
\end{tabular}
\caption{The 18 S\&P~500 stocks used in the real-data experiment, with company name and GICS sector.}
\label{tab:real_tickers}
\end{table}

\paragraph{Fundamental value.}
The Chiarella model needs a fundamental price, which is not observed. Proxies built from the price
itself (e.g.\ a moving average) are almost collinear with the trend observed by the chartists, so we
build the fundamental from earnings. For each stock we compute the trailing-twelve-month diluted
earnings per share from the quarterly filings in SEC EDGAR, used only from the filing date onwards so
that no future information enters. The value signal is the earnings yield minus its cross-sectional
median over the 18 stocks (positive when the stock is cheap relative to the market), standardized per
stock on training days to the scale of the log mispricing in \ABMm{}; it defines the log mispricing
$z_t = \log(F_t/p_t)$ seen by the fundamentalists. Inside every multi-step rollout the fundamental is
kept fixed at its value at the start of the rollout.

\paragraph{Training.}
The micro stage is unchanged: the policies are pretrained by behavioral cloning on \ABMm{}
(Appendix~\ref{app:chiarella}). The macro stage uses the same loss and schedule as in the synthetic
experiment, with the real price and volume series as the only targets; no agent action enters the
loss. The unobserved cash, inventories, and previous actions of the traders are obtained before each
epoch by letting the agents trade with their current policies along the true price path. We compare
\emph{Pre-trained}, \emph{Macro-only}, and \emph{\MtwoM{}} as in the main text, for each of the 18
stocks and 15 seeds (810 model evaluations).

\paragraph{Evaluation.}
\label{sec:real-evaluation}
For one-step forecasts, we restart from the observed price and filtered trader state before each test
day and average the simulated prices over sampled actions. We report the mean absolute deviation of
these point forecasts from the observed prices, in rebased price units. For 7-day forecasts, we
start at the test boundary and roll forward autonomously. For each sampled path, we compute
$100|\hat p-p|/p$ at each horizon, where $p$ is the observed price on that day, and average over
paths, horizons $1$--$7$, and episodes. The persistence forecast holds the latest observed price
fixed for the relevant forecast horizon. Lower error is better for both measures.

At the micro level, we read the fundamentalists' action probabilities along the observed price
paths after burn-in. We compute $\psi(z)=P(\mathrm{buy}\mid z)-P(\mathrm{sell}\mid z)$ and
average it within each of the ten mispricing bins defined by the empirical deciles of that stock.
The \emph{dispersion across seeds} is the mean across bins of the sample standard deviation of
these bin averages over the 15 seeds, using bins with at least two seed estimates. Lower dispersion
means the learned response is more consistent across seeds. We compare \MtwoM{} and Macro-only
with a two-sided Wilcoxon signed-rank test on paired per-stock metrics. Since the stocks share the
same market and period, the $p$-values are indicative.

\clearpage
\subsection{Results}
\label{sec:real_results}

\paragraph{Macro level.}
Macro training brings both methods close to the persistence benchmark, with similar test price errors at both horizons (Table~\ref{tab:real_summary}). For AMD and MSFT, the one-step error varies more across seeds under Macro-only than under \MtwoM{} (Table~\ref{tab:real_macro}).

\begin{table}[htbp]
\centering
\small
\begin{tabular}{lccccc}
\toprule
 & \textbf{Pre-trained} & \textbf{Macro-only} & \textbf{\MtwoM{}} & \textbf{Persistence} & $\boldsymbol{p}$ \\
\midrule
\multicolumn{6}{l}{\emph{Macro level: test price error}} \\
One step (rebased units) $\downarrow$ & $2.00 \pm 0.32$ & $1.22 \pm 0.28$ & $\mathbf{1.20 \pm 0.29}$ & $1.19 \pm 0.29$ & $0.37$ \\
7-day rollout (\%) $\downarrow$  & $4.29 \pm 0.63$ & $2.45 \pm 0.60$ & $\mathbf{2.44 \pm 0.60}$ & $2.34 \pm 0.60$ & $0.70$ \\
\midrule
\multicolumn{6}{l}{\emph{Micro level: fundamentalists}} \\
Dispersion across seeds $\downarrow$ & $\mathbf{0.071 \pm 0.015}$ & $0.418 \pm 0.142$ & $0.118 \pm 0.127$ & -- & $8 \times 10^{-6}$ \\
\bottomrule
\end{tabular}
\caption{Real stocks, summary over 18 stocks and 15 seeds: mean $\pm$ standard deviation over
stocks. Dispersion: standard deviation over seeds of the fundamentalist response $\psi$, averaged
over the deciles of the mispricing. $p$: Wilcoxon signed-rank test over stocks, \MtwoM{} vs.\
Macro-only. Best value among the three learned models in bold; persistence is a reference benchmark. Per-stock values are in Tables~\ref{tab:real_macro} and~\ref{tab:real_micro}.}
\label{tab:real_summary}
\end{table}

\begin{table}[htbp]
\centering
\small
\begin{tabular}{lcccccc}
\toprule
 & \multicolumn{3}{c}{\textbf{One-step MAE (rebased units)} $\downarrow$} & \multicolumn{3}{c}{\textbf{7-day price error (\%)} $\downarrow$} \\
\cmidrule(lr){2-4}\cmidrule(lr){5-7}
\textbf{Stock} & \textbf{Macro-only} & \textbf{\MtwoM{}} & \textbf{Persistence} & \textbf{Macro-only} & \textbf{\MtwoM{}} & \textbf{Persistence} \\
\midrule
AAPL  & $1.38 \pm 0.01$ & $1.38 \pm 0.01$ & $1.38$ & $3.09 \pm 0.15$ & $3.05 \pm 0.20$ & $3.03$ \\
ABBV  & $1.28 \pm 0.02$ & $1.29 \pm 0.02$ & $1.26$ & $3.16 \pm 0.13$ & $3.10 \pm 0.06$ & $3.04$ \\
AMD   & $1.19 \pm 0.70$ & $1.01 \pm 0.01$ & $0.99$ & $2.07 \pm 0.30$ & $1.97 \pm 0.03$ & $1.93$ \\
AMZN  & $1.26 \pm 0.01$ & $1.26 \pm 0.01$ & $1.25$ & $2.37 \pm 0.23$ & $2.29 \pm 0.06$ & $2.27$ \\
AVGO  & $1.59 \pm 0.01$ & $1.58 \pm 0.03$ & $1.58$ & $2.65 \pm 0.07$ & $2.60 \pm 0.19$ & $2.48$ \\
COST  & $0.93 \pm 0.01$ & $0.93 \pm 0.01$ & $0.92$ & $1.68 \pm 0.12$ & $1.65 \pm 0.10$ & $1.63$ \\
CSCO  & $0.75 \pm 0.00$ & $0.76 \pm 0.02$ & $0.74$ & $1.47 \pm 0.09$ & $1.61 \pm 0.27$ & $1.43$ \\
CVX   & $1.41 \pm 0.01$ & $1.44 \pm 0.05$ & $1.41$ & $3.19 \pm 0.07$ & $3.31 \pm 0.19$ & $3.11$ \\
GOOGL & $1.75 \pm 0.14$ & $1.72 \pm 0.01$ & $1.72$ & $3.38 \pm 0.12$ & $3.50 \pm 0.15$ & $3.30$ \\
INTC  & $1.07 \pm 0.11$ & $1.06 \pm 0.05$ & $1.03$ & $2.03 \pm 0.22$ & $1.96 \pm 0.18$ & $1.88$ \\
JNJ   & $0.95 \pm 0.01$ & $0.97 \pm 0.01$ & $0.95$ & $2.13 \pm 0.07$ & $2.18 \pm 0.10$ & $2.08$ \\
JPM   & $1.22 \pm 0.08$ & $1.20 \pm 0.01$ & $1.21$ & $2.45 \pm 0.25$ & $2.30 \pm 0.09$ & $2.32$ \\
LLY   & $1.53 \pm 0.01$ & $1.55 \pm 0.05$ & $1.52$ & $3.14 \pm 0.16$ & $3.11 \pm 0.19$ & $2.98$ \\
MA    & $1.16 \pm 0.01$ & $1.16 \pm 0.01$ & $1.16$ & $2.29 \pm 0.06$ & $2.27 \pm 0.08$ & $2.28$ \\
META  & $0.89 \pm 0.08$ & $0.86 \pm 0.02$ & $0.85$ & $2.04 \pm 0.36$ & $2.02 \pm 0.26$ & $1.74$ \\
MSFT  & $1.28 \pm 0.58$ & $1.12 \pm 0.01$ & $1.12$ & $2.19 \pm 0.24$ & $2.08 \pm 0.06$ & $2.05$ \\
MU    & $0.79 \pm 0.03$ & $0.80 \pm 0.03$ & $0.78$ & $1.66 \pm 0.19$ & $1.84 \pm 0.27$ & $1.55$ \\
NVDA  & $1.53 \pm 0.07$ & $1.51 \pm 0.03$ & $1.48$ & $3.06 \pm 0.08$ & $3.11 \pm 0.08$ & $2.91$ \\
\midrule
Mean $\pm$ std & $1.22 \pm 0.28$ & $1.20 \pm 0.29$ & $1.19 \pm 0.29$ & $2.45 \pm 0.60$ & $2.44 \pm 0.60$ & $2.34 \pm 0.60$ \\
Wilcoxon $p$   & & $0.37$ & & & $0.70$ & \\
\bottomrule
\end{tabular}
\caption{Real stocks, macro level: test price errors per stock. The one-step MAE is in rebased
price units and the 7-day error averages the absolute percentage errors over horizons. Persistence is
deterministic, hence has no error bar. Macro-only and \MtwoM{}: mean $\pm$ standard deviation over 15
training seeds. Second-to-last row: mean $\pm$ standard deviation over the 18 stocks. Last row:
Wilcoxon signed-rank test over the 18 stocks, \MtwoM{} vs.\ Macro-only.}
\label{tab:real_macro}
\end{table}

\clearpage

\noindent\begin{minipage}{\linewidth}
\paragraph{Micro level.}
Despite these similar price errors, the fundamentalists' response to mispricing varies more across seeds under Macro-only than under \MtwoM{}. In most Macro-only runs, fundamentalists rarely trade. Even for the same stock, some seeds produce a persistent tendency to buy and others a persistent tendency to sell. Under \MtwoM{}, the dispersion of the response is closer to that of the pretrained policy (Table~\ref{tab:real_summary}).

\paragraph{Discussion and limitations.}
For every stock, pretraining reduces the variation across seeds in the fundamentalists' response to mispricing relative to Macro-only (Table~\ref{tab:real_micro}). This finding is consistent with the role of initialization in Theorem~\ref{thm:main}. Whether the learned response matches actual trader behavior remains open.

\par\medskip
\begingroup
\centering
\small
\begin{tabular}{lcc}
\toprule
 & \multicolumn{2}{c}{\textbf{Fundamentalist dispersion} $\downarrow$} \\
\cmidrule(lr){2-3}
\textbf{Stock} & \textbf{Macro-only} & \textbf{\MtwoM{}} \\
\midrule
AAPL  & $0.326 \pm 0.125$ & $0.022 \pm 0.002$ \\
ABBV  & $0.289 \pm 0.134$ & $0.011 \pm 0.003$ \\
AMD   & $0.341 \pm 0.129$ & $0.248 \pm 0.138$ \\
AMZN  & $0.277 \pm 0.136$ & $0.084 \pm 0.010$ \\
AVGO  & $0.538 \pm 0.091$ & $0.033 \pm 0.004$ \\
COST  & $0.349 \pm 0.143$ & $0.024 \pm 0.005$ \\
CSCO  & $0.346 \pm 0.139$ & $0.035 \pm 0.006$ \\
CVX   & $0.257 \pm 0.151$ & $0.244 \pm 0.129$ \\
GOOGL & $0.384 \pm 0.087$ & $0.042 \pm 0.007$ \\
INTC  & $0.814 \pm 0.081$ & $0.456 \pm 0.077$ \\
JNJ   & $0.436 \pm 0.127$ & $0.019 \pm 0.003$ \\
JPM   & $0.488 \pm 0.111$ & $0.029 \pm 0.009$ \\
LLY   & $0.579 \pm 0.112$ & $0.252 \pm 0.136$ \\
MA    & $0.312 \pm 0.128$ & $0.022 \pm 0.004$ \\
META  & $0.468 \pm 0.075$ & $0.195 \pm 0.062$ \\
MSFT  & $0.288 \pm 0.115$ & $0.037 \pm 0.007$ \\
MU    & $0.527 \pm 0.123$ & $0.257 \pm 0.144$ \\
NVDA  & $0.513 \pm 0.055$ & $0.110 \pm 0.013$ \\
\midrule
Mean $\pm$ std & $0.418 \pm 0.142$ & $0.118 \pm 0.127$ \\
Wilcoxon $p$   & & $8 \times 10^{-6}$ \\
\bottomrule
\end{tabular}
\captionof{table}{Real stocks, micro level: dispersion across seeds of the fundamentalist response per
stock, i.e.\ the standard deviation over the 15 training seeds of $\psi$, averaged over the ten
deciles of the mispricing; $\pm$ is the bootstrap standard error obtained by resampling seeds (1000
resamples). A value near 0 means that all seeds learn the same rule. Second-to-last row: mean $\pm$
standard deviation over the 18 stocks. Last row: Wilcoxon signed-rank test over the 18 stocks,
\MtwoM{} vs.\ Macro-only.}
\label{tab:real_micro}
\par
\endgroup
\end{minipage}
\par

\section{Predator--Prey}
\label{app:predprey}

The main text introduces a spatial predator--prey model in which two populations interact only locally on a lattice, and briefly describes how we relax the predators' hunting rule with a graph neural network trained following the two-stage procedure of Section~\ref{sec:micro_to_macro_background}. This appendix gives the full details of that construction.

We consider two variants of the hunting rule, \ABMm{} (the pretraining ABM) and \ABMt{} (the target), which share the same lattice, update schedule, and prey dynamics and differ only in how a predator chooses where to move: in \ABMm{} each predator moves toward the nearest prey within a hunting radius, while in \ABMt{} prey are perceived through a distance-decaying density kernel and predators prefer the densest local cluster of prey. The surrogate mirrors the five-stage update schedule of the ABM: every stage whose rule is known exactly is a fixed differentiable operator, and only the predators' destination policy is learned. The network is pretrained on micro-level transitions of \ABMm{} and then fine-tuned end-to-end on macro-level population and event counts of \ABMt{}. Sections~\ref{sec:predprey-environment}--\ref{sec:predprey-abm2} define the spatial environment and both hunting rules, Section~\ref{sec:predprey-architecture} describes the graph neural network surrogate, Sections~\ref{sec:predprey-micro-pretraining} and~\ref{sec:predprey-macro-training} describe the micro-level pretraining and macro-level fine-tuning procedures, respectively, and Section~\ref{sec:predprey-results} reports the results.

\subsection{Spatial Environment and Agent Dynamics}
\label{sec:predprey-environment}

Both ABMs are defined on the same bounded (non-periodic) square lattice of
$L \times L$ cells, $\mathcal{V} = \{1,\dots,N\}$, $N=L^2$. With
$\bm{\ell}_i\in\{1,\dots,L\}^2$ the lattice coordinates of cell $i$,
distances are measured with the Chebyshev metric
$d(i,j) = \|\bm{\ell}_i-\bm{\ell}_j\|_\infty$, and $\mathcal{N}_r(i)$
denotes the Moore neighborhood of radius $r$, i.e.\ the cells within
Chebyshev distance $r$ of $i$ (as in
Definition~\ref{def:schelling-moore}); $\mathcal{N}_1(i)$ contains up to
eight cells, all at distance one. The state of cell $i$ at time $t$ is
\[
\vc_i(t) = \big(u_i(t),\, v_i(t),\, k_i(t)\big),
\qquad u_i, v_i \in \{0,1\},\; k_i \in \mathbb{N},
\]
where $u_i$ and $v_i$ indicate the presence of a prey and of a predator,
and $k_i$ counts the steps since the predator in cell $i$ last fed
(its \emph{hunger}). The global state is
$\vx_t=(\vc_1(t),\dots,\vc_N(t))$. Each species is subject to an
exclusion constraint: a cell holds at most one prey and at most one
predator. A prey and a predator may share a cell, and this co-occupancy
is what triggers predation.

\paragraph{Update schedule.}
Each time step $t \to t+1$ consists of five ordered sub-steps, and each
sub-step implements exactly one kind of event:
\begin{enumerate}
  \item \textbf{Prey movement.} Prey are visited in random order. Each
        prey moves to a neighbor drawn uniformly from the cells of
        $\mathcal{N}_1(i)$ that hold no prey. If no such cell exists, the
        prey stays. Prey do not react to predators.
  \item \textbf{Prey reproduction.} Each prey (in random order)
        reproduces with probability $p_{\text{prey}}$. The offspring is
        placed in a uniformly chosen neighboring cell that holds no prey
        and has not already received a newborn in this sub-step.
  \item \textbf{Predator movement and predation.} Predators are visited
        in random order. Each moves to a neighbor that holds no
        predator, chosen by the hunting rule of the ABM variant (see
        Sections~\ref{sec:predprey-abm1} and~\ref{sec:predprey-abm2}).
        If no neighbor is free, the predator stays. If the cell
        it ends in holds a prey, the prey is removed and the hunger is
        reset, $k\leftarrow 0$. Otherwise $k \leftarrow k+1$.
  \item \textbf{Predator starvation.} Predators with
        $k > k_{\max}$ are removed.
  \item \textbf{Predator reproduction.} Predators that have just fed
        ($k=0$) reproduce with probability $p_{\text{pred}}$ into a
        uniformly chosen neighbor that holds no predator. The offspring
        starts with $k=0$.
\end{enumerate}
Agents are updated sequentially (asynchronously) within each sub-step,
so later agents see the moves of earlier ones.

\paragraph{Recorded data.}
For each run we record the full lattice state after every sub-step,
giving six snapshots per time step,
\[
\vx_t^{(0)} \xrightarrow{\text{prey move}}
\vx_t^{(1)} \xrightarrow{\text{prey birth}}
\vx_t^{(2)} \xrightarrow{\text{pred.\ move}}
\vx_t^{(3)} \xrightarrow{\text{starvation}}
\vx_t^{(4)} \xrightarrow{\text{pred.\ birth}}
\vx_t^{(5)} = \vx_{t+1}^{(0)} .
\]
Each consecutive pair $(\vx^{(s-1)}_t, \vx^{(s)}_t)$
isolates a single event type and thus provides an unambiguous training
target for that stage. We also log every realized movement as a
(source, destination) pair at the moment it happens. These logs are used
only for evaluation (Section~\ref{sec:predprey-evaluation}).

\paragraph{Experimental configuration.}
In the experiments reported here (Table~\ref{tab:predprey_init_params}), predator
reproduction is switched off ($p_{\text{pred}}=0$) and the starvation
threshold exceeds the simulation horizon. The predator
population is therefore constant. The dynamics reduce to prey diffusion,
logistic-like prey growth limited by crowding, and prey removal through
predation, which is entirely governed by the hunting rule. This isolates
hunting as the single behavior the surrogate must learn.

\subsection{\ABMm{}: Nearest-Target Hunting}
\label{sec:predprey-abm1}

\begin{figure}[htbp]
\centering
\begin{tikzpicture}[x=7mm,y=7mm,font=\small,text=black,draw=black]
  \begin{scope}
    \fill[black!7] (1,1) rectangle (4,4);
    \fill[teal!28] (2,2) rectangle (3,3);
    \fill[yellow!33!orange!34] (3,3) rectangle (4,4);
    \fill[yellow!33!orange!34] (4,0) rectangle (5,1);
    \draw[black!55,thin,step=7mm] (0,0) grid (5,5);
    \draw (0,0) rectangle (5,5);
    \draw[dashed,semithick] (1,1) rectangle (4,4);
    \node[font=\small\bfseries] at (2.5,5.5) {Before movement};
    \node[font=\small\bfseries] at (2.43,2.43) {P};
    \node[font=\scriptsize] at (3.5,3.5) {Prey};
    \node[font=\scriptsize] at (4.5,0.5) {Prey};
    \draw[-{Stealth[length=2mm]},thick] (2.7,2.7) -- (3.28,3.28);
  \end{scope}
  \begin{scope}[xshift=5.5cm]
    \fill[teal!28] (3,3) rectangle (4,4);
    \fill[yellow!33!orange!34] (4,0) rectangle (5,1);
    \draw[black!55,thin,step=7mm] (0,0) grid (5,5);
    \draw (0,0) rectangle (5,5);
    \node[font=\small\bfseries] at (2.5,5.5) {After capture};
    \node[font=\small\bfseries] at (3.5,3.5) {P};
    \node[font=\scriptsize] at (4.5,0.5) {Prey};
  \end{scope}
  \node at (6.43,-0.6) {\textbf{P = predator}\qquad Dashed box: hunting radius $r_h=1$};
\end{tikzpicture}
\caption{Nearest-target hunting in \ABMm{}.
The predator selects the prey inside its hunting radius, moves to that
cell, and eats it. The prey outside the hunting radius remains in place.}
\label{fig:predprey-nearest-target}
\end{figure}
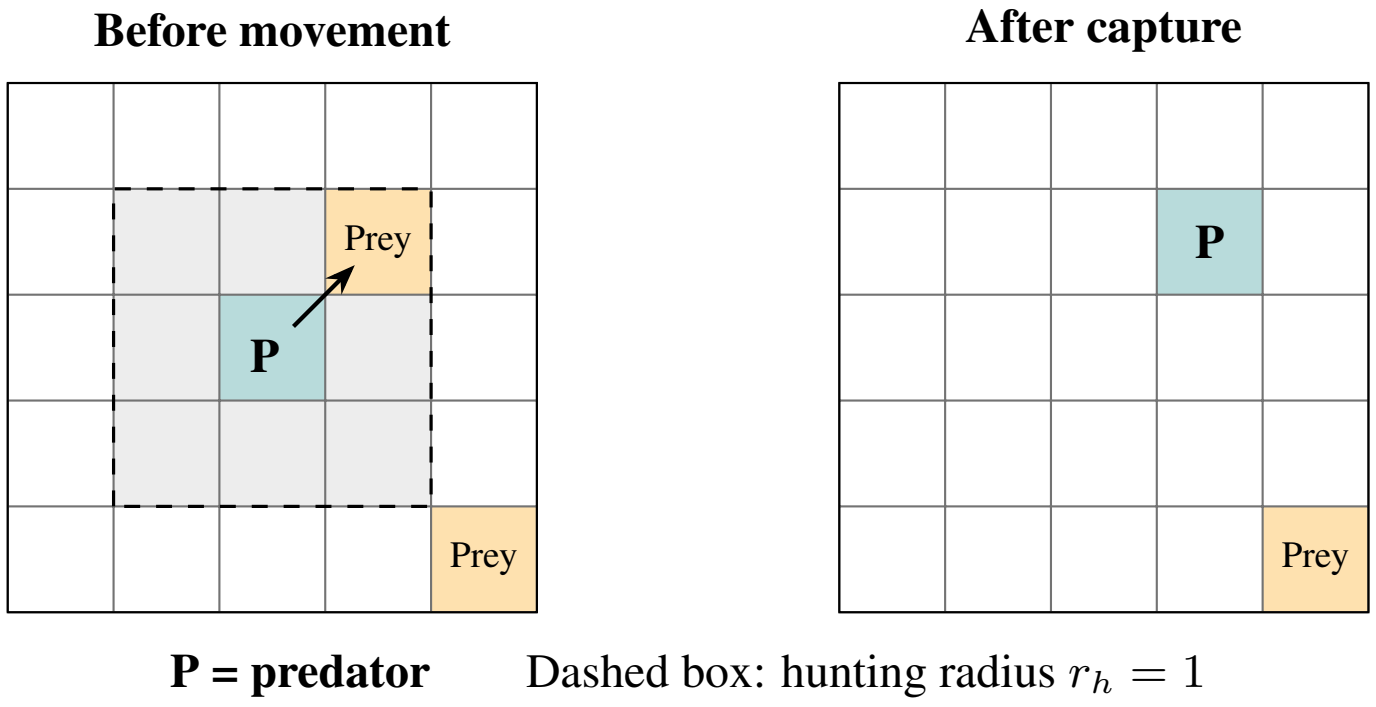

Let $\mathcal{F}_i = \{j \in \mathcal{N}_1(i): v_j = 0\}$ denote the
predator-free neighbors of predator $i$. These cells may contain prey.
The predator selects the closest prey within Chebyshev distance $r_h$, excluding its current
cell. When several prey are equally close, it selects the one with the
largest lattice-cell index. Prey can enter cells occupied by predators
during the prey-movement substep. Such a prey can be selected as a target,
but its cell is excluded from $\mathcal{F}_i$. If a target is found, the
predator moves to a cell in $\mathcal{F}_i$ that minimizes the Chebyshev distance to the target,
breaking ties uniformly at random. In Figure~\ref{fig:predprey-nearest-target},
the target cell is predator-free, so the predator moves directly to it
and eats the prey. If no target is found, it chooses
uniformly from $\mathcal{F}_i$. If $\mathcal{F}_i$ is empty, the predator
stays in place. \ABMm{} generates the micro-level data used for pretraining
(Section~\ref{sec:predprey-micro-pretraining}).

\FloatBarrier

\subsection{\ABMt{}: Distance-Weighted Hunting}
\label{sec:predprey-abm2}

The second ABM perceives prey through a distance-decaying kernel within a
sensing radius $R$. The prey density score of a cell $c$ is
\begin{equation}
  S(c) \;=\; \sum_{p:\,u_p=1,\;\tilde d(c,p)\le R} \tilde d(c,p)^{-\alpha},
  \qquad \tilde d(c,p) = \max\{d(c,p),\,1\},
  \label{eq:pp-score}
\end{equation}
where a prey located on $c$ itself is counted at unit distance. Movement
follows a two-tier rule:
\begin{itemize}
  \item[(i)] \emph{Capture.} If the set of reachable prey
        $\mathcal{E}_i = \{j\in\mathcal{F}_i : u_j = 1\}$ is non-empty,
        the predator always eats. It moves to
        $\arg\max_{j\in\mathcal{E}_i} S(j)$, i.e.\ it prefers the prey
        that sits in the densest local cluster.
  \item[(ii)] \emph{Steering.} Otherwise it moves to
        $\arg\max_{j\in\mathcal{F}_i} S(j)$ if this maximum is positive,
        and chooses uniformly from $\mathcal{F}_i$ if all
        free neighbors have zero score. If $\mathcal{F}_i$ is empty, the
        predator stays in place.
\end{itemize}
Ties are broken uniformly at random in both tiers.
The prey-density kernel is evaluated within radius $R$
of each candidate destination. Moves are limited to $\mathcal{N}_1(i)$.
\ABMt{} guarantees capture whenever a free neighboring cell holds a
prey. In \ABMm{}, capture is guaranteed when the selected prey occupies
a free neighboring cell. \ABMt{} is
the target system whose macro-level statistics are used for fine-tuning
(Section~\ref{sec:predprey-macro-training}). The two variants are
summarized in Table~\ref{tab:predprey_comparison}.

\begin{table}[htb]
\centering
\renewcommand{\arraystretch}{1.4}
\begin{tabular}{p{0.25\textwidth} p{0.32\textwidth} p{0.32\textwidth}}
\hline
\textbf{Characteristic}
&
\textbf{\ABMm{}: Nearest-Target}
&
\textbf{\ABMt{}: Distance-Weighted}
\\
\hline

Role in the pipeline
&
Source of micro pretraining data (misspecified)
&
Macro target
\\
Target or candidate scores
&
Nearest prey within $r_h$, excluding the current cell.
Ties favor the largest cell index. A prey under another predator can
serve as a target.
&
Prey-density score $S(j)$ centered on each candidate
cell, with radius $R$ and decay exponent $\alpha$.
\\
Destination choice
&
Free neighbor closest to the selected prey, with
uniform tie-breaking.
&
Highest-scoring free neighbor, restricted to those
holding prey whenever any exist, with uniform tie-breaking.
\\
Uniform random move
&
When no target is found.
&
When all free neighbors have zero score.
\\
Guaranteed capture
&
When the selected prey occupies a free neighbor.
&
When any free neighbor holds prey.
\\
\hline
\end{tabular}
\caption{Comparison of the two predator hunting rules. Both share the lattice, the prey dynamics, and the update schedule.}
\label{tab:predprey_comparison}
\end{table}

\subsection{GNN-ABM Model Architecture}
\label{sec:predprey-architecture}

The learned model is a differentiable surrogate for a single time step of
the ABM. It mirrors the five sub-steps of
Section~\ref{sec:predprey-environment}: the predators' destination choice
is relaxed into a graph neural network, while all the other stages, whose
rules are shared by \ABMm{} and \ABMt{} and are therefore not a source of
misspecification, are parameter-free differentiable operators. Unlike the
asynchronous ABM, all agents act in parallel within each stage, i.e.\ the
surrogate is a synchronous approximation of the sequential update.

\paragraph{Graph and features.}
The surrogate operates on the lattice graph with node features
\[
\vc_i = \big(u_i,\; v_i,\; \eta_i\big) \in [0,1]^2\times\mathbb{R}_{\ge 0},
\qquad \eta_i = k_i/k_{\max},
\]
so that hunger is expressed in units of the starvation threshold. In the
relaxed model $u_i$ and $v_i$ are continuous occupation masses. Two
graphs are defined on the same lattice:
\begin{itemize}
  \item a \emph{sensing graph} $\mathcal{G}_s$ that connects every cell to
        all cells within Chebyshev distance $r_s$ (24 neighbors in the
        interior for $r_s=2$). It is used for message passing and
        represents what an agent can perceive;
  \item a \emph{movement graph} $\mathcal{G}_m$ that connects every cell
        to its Moore neighborhood ($r=1$). It defines the candidate
        destinations of a single move.
\end{itemize}
Each directed edge $(i,j)$ carries the relative offset
$\ve_{ij} = \bm{\ell}_j-\bm{\ell}_i$ as its attribute, which makes the
model aware of direction.

\begin{figure}[h]
\centering
\begin{tikzpicture}[
  >={Stealth[length=2.2mm]},
  node distance=5mm,
  lin/.style={draw, rounded corners=2pt, fill=blue!10, minimum height=7mm,
              inner sep=3pt, font=\small},
  act/.style={draw, rounded corners=2pt, fill=orange!20, minimum height=7mm,
              inner sep=3pt, font=\small},
  op/.style={draw, circle, inner sep=1pt, minimum size=6mm, font=\small},
  io/.style={font=\small},
  dim/.style={font=\scriptsize, text=black!60},
]
\node[io] (cj) {$\vc_j$};
\node[io, above=1.5mm of cj] (ci) {$\vc_i$};
\node[io, below=1.5mm of cj] (eij) {$\ve_{ij}$};
\node[op, right=6mm of cj] (cat1) {$\Vert$};
\foreach \n in {ci,cj,eij} \draw[->] (\n.east) -- (cat1);
\node[lin, right=8mm of cat1] (l1) {Lin};
\node[dim, below=0.5mm of l1] (d1) {$8\!\to\! d_h$};
\node[act, right=of l1] (r1) {ReLU};
\node[lin, right=of r1] (l2) {Lin};
\node[dim, below=0.5mm of l2] (d2) {$d_h\!\to\! d_h$};
\node[act, right=of l2] (r2) {ReLU};
\draw[->] (cat1) -- (l1);
\draw[->] (l1) -- (r1);
\draw[->] (r1) -- (l2);
\draw[->] (l2) -- (r2);
\node[draw, dashed, rounded corners, inner sep=1.5mm,
      fit=(l1)(r2)(d1)(d2)] (phi) {};
\node[font=\small, anchor=north] at (phi.south) {edge MLP $\phi$};
\node[op, right=6mm of r2] (sum) {$\textstyle\sum_j$};
\draw[->] (r2) -- (sum);
\node[dim, above=0.5mm of sum] {$j\in\mathcal{N}_s(i)$};
\node[op, right=6mm of sum] (cat2) {$\Vert$};
\draw[->] (sum) -- node[above, font=\small] {$\vm_i$} (cat2);
\draw[->] (ci.north) |- ($(cat2)+(0,10mm)$) -- (cat2);
\node[lin, right=of cat2] (l3) {Lin};
\node[dim, below=0.5mm of l3] (d3) {$d_h{+}3\!\to\! d_h$};
\node[font=\small, anchor=south] at ($(l3.north)!0.5!(r3.north)+(0,1mm)$) {node update $\psi$};
\node[act, right=of l3] (r3) {ReLU};
\node[io, right=5mm of r3] (hi) {$\vh_i$};
\draw[->] (cat2) -- (l3);
\draw[->] (l3) -- (r3);
\draw[->] (r3) -- (hi);
\node[io] (hj) at ($(cat1)+(0,-30mm)$) {$\vh_j$};
\node[io, above=1.5mm of hj] (hi2) {$\vh_i$};
\node[io, below=1.5mm of hj] (eij2) {$\ve_{ij}$};
\node[op, right=6mm of hj] (cat3) {$\Vert$};
\foreach \n in {hi2,hj,eij2} \draw[->] (\n.east) -- (cat3);
\node[lin, right=8mm of cat3] (l4) {Lin};
\node[dim, below=0.5mm of l4] (d4) {$2d_h{+}2\!\to\! d_h$};
\node[act, right=of l4] (r4) {ReLU};
\node[lin, right=of r4] (l5) {Lin};
\node[dim, below=0.5mm of l5] (d5) {$d_h\!\to\! 1$};
\draw[->] (cat3) -- (l4);
\draw[->] (l4) -- (r4);
\draw[->] (r4) -- (l5);
\node[draw, dashed, rounded corners, inner sep=1.5mm,
      fit=(l4)(l5)(d4)(d5)(r4)] (rho) {};
\node[font=\small, anchor=north] at (rho.south) {destination head $\rho$};
\node[act, right=12mm of l5] (mask) {mask $j\notin\mathcal{D}_i$};
\draw[->] (l5) -- node[above, font=\small] {$z_{ij}$} (mask);
\node[act, right=of mask, align=center] (smx)
  {softmax$_\tau$\\[-1pt]{\scriptsize(Gumbel in training)}};
\node[io, right=5mm of smx] (pij) {$\pi_{ij}$};
\draw[->] (mask) -- (smx);
\draw[->] (smx) -- (pij);
\node[dim, below=0.5mm of smx] {over $j\in\mathcal{N}_m(i)$};
\draw[->] (hi.south) -- ++(0,-14mm) -| (hi2.north);
\end{tikzpicture}
\caption{Schematic of the learned part of the predator movement stage:
the one-hop message-passing encoder on the sensing graph
$\mathcal{G}_s$, with the edge MLP $\phi$, the sum over the
$r_s$-neighborhood and the node update $\psi$ producing $\vh_i$, followed
by the destination head $\rho$, which scores each candidate destination
$j$ in the Moore neighborhood $\mathcal{N}_m(i)$ from the embeddings of
the source and of the candidate (computed by the same encoder) and their
offset. Illegal candidates are masked out before the (Gumbel-)softmax of
Eq.~\eqref{eq:pp-dest}. The node features $\vc_i=(u_i,v_i,\eta_i)$ have
dimension $3$ and the offsets $\ve_{ij}$ dimension $2$. Blue: affine
layers (input$\to$output width in gray); orange: activations and fixed
operations; $\Vert$: concatenation.}
\label{fig:predprey_encoder}
\end{figure}
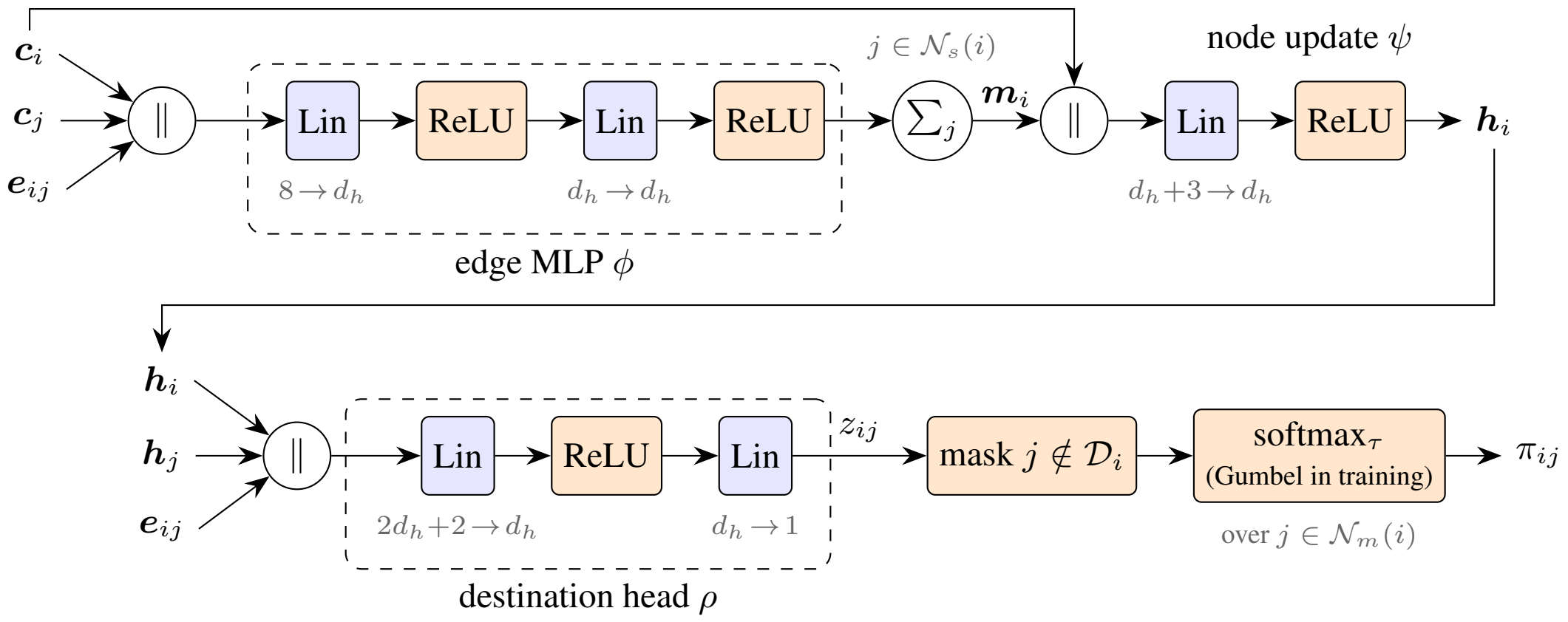

\paragraph{Message-passing encoder.}
The predator movement stage has a one-hop message-passing encoder on
$\mathcal{G}_s$ (top row of Figure~\ref{fig:predprey_encoder}):
\[
\vm_i = \sum_{j \in \mathcal{N}_s(i)}
   \phi\big([\vc_i \,\|\, \vc_j \,\|\, \ve_{ij}]\big),
\qquad
\vh_i = \psi\big([\vm_i \,\|\, \vc_i]\big),
\]
where the edge MLP $\phi$ (dashed box in
Figure~\ref{fig:predprey_encoder}) has two layers with ReLU activations
and the node update $\psi$ is a linear layer followed by a ReLU. Both
have hidden width $d_h$. A single hop is sufficient because the edges of
$\mathcal{G}_s$ already span the agent's perception range.

\paragraph{Stage composition.}
One step of the surrogate,
$\hat{\vx}_{t+1} = F_\Theta(\hat{\vx}_t)$, is the composition
of five stage operators in the same order as the ABM:
\[
F_\Theta = f_{\text{pred-birth}} \circ f_{\text{starv}} \circ
           f_{\text{pred-move+eat}} \circ f_{\text{prey-birth}} \circ
           f_{\text{prey-move}} .
\]
All stages are synchronous, mass-based relaxations of the corresponding
sequential ABM rules, and they are differentiable with respect to the
learned parameters $\Theta$ and to the state.

\paragraph{Movement stages.}
Let $a \in \{u, v\}$ be the channel of the moving species. A candidate
destination $j \in \mathcal{N}_m(i)$ is legal if it is not already
occupied by the same species, $\mathcal{D}_i = \{j : c_{j,a} < 1/2\}$.
The move gate is set to $g_i = \mathbb{1}[\mathcal{D}_i \neq \emptyset]$,
because in both ABMs an agent stays only when it is boxed in. The
destination distribution $\pi_{ij}$ over $\mathcal{D}_i$ is
\begin{itemize}
  \item \emph{fixed} for prey: $\pi_{ij} = 1/|\mathcal{D}_i|$, which
        reproduces the ABM's uniform random walk exactly;
  \item \emph{learned} for predators: a destination head $\rho$ (a
        two-layer MLP, bottom row of Figure~\ref{fig:predprey_encoder})
        scores each legal candidate from the embeddings of the source,
        the candidate, and their offset,
        \begin{equation}
          z_{ij} = \rho\big([\vh_i \,\|\, \vh_j \,\|\, \ve_{ij}]\big),
          \qquad
          \pi_{ij} =
          \begin{cases}
            \operatorname{GumbelSoftmax}_\tau(z_{i\cdot})_j & \text{(training)}\\[2pt]
            \operatorname{softmax}(z_{i\cdot}/\tau)_j & \text{(evaluation)}
          \end{cases}
          \label{eq:pp-dest}
        \end{equation}
        with illegal candidates masked out. Since $\vh_j$ already
        aggregates the $r_s$-neighborhood of $j$, the effective
        receptive field used to score a move extends to distance
        $r_s+1$ from the predator.
\end{itemize}
The mass proposed for transfer from $i$ to $j$ is
$\tilde T_{ij} = c_{i,a}\, g_i\, \pi_{ij}$. Because updates are
synchronous, several sources may target the same cell. Such conflicts
are resolved with a single proportional rescaling, so that no cell
receives more than one unit of mass:
\begin{equation}
  I_j = \sum_i \tilde T_{ij}, \qquad
  T_{ij} = \min\!\big(1,\, I_j^{-1}\big)\, \tilde T_{ij}, \qquad
  c'_{i,a} = c_{i,a} - \sum_j T_{ij} + \sum_k T_{ki}.
  \label{eq:pp-transport}
\end{equation}
Mass that is rejected by the rescaling stays at its source, so the
transport conserves mass exactly.

\paragraph{Predation and hunger.}
Predation is implicit in the predator movement stage, as in the ABM.
After predator transport, the fraction of prey consumed in cell $i$
equals the local predator mass, $\epsilon_i = \operatorname{clip}(v'_i,0,1)$.
With $u_i$ denoting prey occupancy immediately before
predation, the remaining prey mass is $u''_i = u_i(1-\epsilon_i)$.
Hunger moves together with predator mass. The hunger of the arriving and
remaining predators is averaged with mass weights.
The update weights the incremented hunger by predator
presence and by the absence of prey before predation. The denominator
is bounded below by $\delta=10^{-6}$ to avoid division by zero.
\[
\bar\eta_i = \frac{\big(v_i - \sum_j T_{ij}\big)\eta_i + \sum_k T_{ki}\,\eta_k}
                  {\max(v'_i,\,\delta)},
\qquad
\eta'_i = \operatorname{clip}(v'_i,0,1)
  \big[1-\operatorname{clip}(u_i,0,1)\big]\big(\bar\eta_i + 1/k_{\max}\big).
\]
The gradient of the prey-removal term flows back through
Eq.~\eqref{eq:pp-transport} into the destination head $\rho$, so
capturing prey is a differentiable consequence of the movement choice.

\paragraph{Birth and starvation stages.}
In a birth stage a parent stays in place and spawns offspring mass into
legal neighbors, $\tilde B_{ij} = c_{i,a}\, b_i / |\mathcal{D}_i|$, with
the same capacity rescaling as in Eq.~\eqref{eq:pp-transport}. The birth
probability $b_i$ is fixed to the known ABM rate, $p_{\text{prey}}$ for
prey and $0$ for predators. Starvation never occurs within the simulated
horizon, so the starvation stage is the identity in the reported
experiments.

\paragraph{Learned versus fixed components.}
The only trainable parameters are the encoder and the destination head of
the predator movement stage (Figure~\ref{fig:predprey_encoder}). All
other stages are parameter-free operators that reproduce the known ABM
rules: random walk and birth of prey, mass-conserving transport,
predation, and hunger bookkeeping. The learning problem is thus
restricted to the hunting policy, which is the only part of the dynamics
that differs between \ABMm{} and \ABMt{}.

\subsection{Experimental Setup and Parameters}
\label{sec:predprey-parameters}

All parameter values are listed in Table~\ref{tab:predprey_init_params}.
They cover (i) the ABM simulation used to generate training and
evaluation data, (ii) the surrogate architecture, and (iii) the
micro-level and macro-level training stages described in the following
sections. We describe them group by group.

\begin{table}[!htbp]
  \small
  \centering
  \renewcommand{\arraystretch}{1.12}
  \setlength{\tabcolsep}{7pt}
  \begin{tabular}{lr}
    \toprule
    \textbf{Parameter} & \textbf{Value} \\
    \midrule

    \rowcolor{gray!10}
    \multicolumn{2}{l}{\textit{ABM (shared)}} \\
    Grid size $L\times L$ (non-periodic) & $8\times 8$ \\
    Initial prey / predators & 15 / 5 \\
    Prey reproduction probability $p_{\text{prey}}$ & 0.2 \\
    Predator reproduction probability $p_{\text{pred}}$ & 0 \\
    Starvation threshold $k_{\max}$ & 16 \\
    Time steps $T$ per trajectory & 15 \\
    Trajectories per ABM (train/validation/test) & 50 (40/5/5) \\

    \midrule
    \rowcolor{gray!10}
    \multicolumn{2}{l}{\textit{\ABMm{} (micro supervision)}} \\
    Hunting radius $r_h$ & 1 \\

    \midrule
    \rowcolor{gray!10}
    \multicolumn{2}{l}{\textit{\ABMt{} (macro supervision)}} \\
    Sensing radius $R$ & 2 \\
    Kernel exponent $\alpha$ & 3 \\

    \midrule
    \rowcolor{gray!10}
    \multicolumn{2}{l}{\textit{Surrogate}} \\
    Hidden width $d_h$ & 32 \\
    Sensing-graph radius $r_s$ / movement radius & 2 / 1 \\
    Gumbel--softmax temperature $\tau$ & 1.0 \\

    \midrule
    \rowcolor{gray!10}
    \multicolumn{2}{l}{\textit{Micro training}} \\
    Epochs / batch size / learning rate & 40 / 16 / $10^{-4}$ \\
    Learning-rate schedule & Constant \\
    Optimizer / weight decay / gradient-norm clip & Adam / $10^{-5}$ / 1 \\

    \midrule
    \rowcolor{gray!10}
    \multicolumn{2}{l}{\textit{Macro training (macro-only and fine-tuning)}} \\
    Epochs / maximum rollout window $H$ / initial learning rate & 20 / 5 / $10^{-4}$ \\
    Learning-rate schedule / minimum learning rate & Cosine / $10^{-6}$ \\
    Optimizer / weight decay / gradient-norm clip & Adam / $10^{-5}$ / 1 \\

    \midrule
    \rowcolor{gray!10}
    \multicolumn{2}{l}{\textit{Loss weights}} \\
    State reconstruction $\lambda_{\text{st}}$ & 1 \\
    Gate supervision $\lambda_{\text{gate}}$ & 1 \\
    Capacity penalty $\lambda_{\text{cap}}$ & 5 \\
    Event-count loss $\lambda_{\text{ev}}$ & 1 \\

    \midrule
    \rowcolor{gray!10}
    \multicolumn{2}{l}{\textit{Run setup}} \\
    Independent replicates (experiment seeds) & 15 (0--14) \\
    Trajectory seed ($s$ = experiment seed, $i$ = trajectory index)
      & $50s+i$, $i=0,\ldots,49$ \\
    \bottomrule
  \end{tabular}
  \caption{Simulation and training parameters for the predator--prey
    experiments on the $8\times 8$ grid. Each ABM generates 50 trajectories
    per experiment seed.}
  \label{tab:predprey_init_params}
\end{table}

\paragraph{ABM (shared).} These parameters are common to \ABMm{} and \ABMt{}.
\begin{itemize}
\item Grid size $L\times L$ and initial numbers of prey and predators
(Section~\ref{sec:predprey-environment}).
Initial cells are sampled uniformly without replacement
within each species. A prey and a predator can start in the same cell.
\item $p_{\text{prey}}$, $p_{\text{pred}}$: reproduction probabilities of
prey and predators. Predator reproduction is switched off, so the
predator population is constant.
\item $k_{\max}$: starvation threshold, larger than the horizon $T$, so
that no predator starves.
\item $T$: number of time steps per run.
\item Runs per dataset: number of ABM simulations generated for each
seed, split $80/10/10$ into training, validation, and test sets. The
$r$-th simulation of \ABMm{} and of \ABMt{} use the same random seed and
therefore start from the same initial configuration; the split is shared
across both datasets and all training phases.
\end{itemize}

\paragraph{\ABMm{} (micro supervision).}
\begin{itemize}
\item $r_h$: hunting radius of the nearest-target rule
(Section~\ref{sec:predprey-abm1}).
\end{itemize}

\paragraph{\ABMt{} (macro supervision).}
\begin{itemize}
\item $R$, $\alpha$: sensing radius and exponent of the density kernel of
Eq.~\eqref{eq:pp-score}.
\end{itemize}

\paragraph{Surrogate.}
\begin{itemize}
\item $d_h$: hidden width of the encoder and of the destination head
(Section~\ref{sec:predprey-architecture}).
\item $r_s$ and movement radius: radii of the sensing graph
$\mathcal{G}_s$ and of the movement graph $\mathcal{G}_m$.
\item $\tau$: temperature of the (Gumbel-)softmax of Eq.~\eqref{eq:pp-dest}.
\end{itemize}

\paragraph{Micro and macro training.} Number of epochs, batch size,
learning rate and, for macro training, the maximum
rollout window length $H$ (Sections~\ref{sec:predprey-micro-pretraining}
and~\ref{sec:predprey-macro-training}). Both stages use Adam with weight
decay $10^{-5}$ and gradient clipping at norm $1$, and keep the
parameters with the lowest validation loss. Macro-only and \MtwoM{} use
the same learning rate, so that the two methods differ only in their
initialization.

\paragraph{Loss weights.} $\lambda_{\text{st}}$, $\lambda_{\text{gate}}$,
and $\lambda_{\text{cap}}$ are the weights of the micro-level loss in
Eq.~\eqref{eq:pp-micro-loss}, and $\lambda_{\text{ev}}$ is the weight of
the event term of the macro-level loss in Eq.~\eqref{eq:pp-macro-loss}.

\paragraph{Run setup.} Each of the $15$ seeds controls the initial
configurations and all stochastic elements of both the ABM and the
training procedure; results are aggregated over the $15$ seeds.

\FloatBarrier
\subsection{Micro-Level Pretraining}
\label{sec:predprey-micro-pretraining}

The first training stage pretrains the surrogate on cell-level
transitions of \ABMm{}. Pretraining is teacher-forced, stage by stage:
for every run $r$, step $t$, and stage $s$, the stage operator $f_s$
receives the \emph{true} pre-stage snapshot $\vx^{(s-1)}_t$ and its
output is compared with the true post-stage snapshot $\vx^{(s)}_t$. The
per-stage loss is
\begin{equation}
\label{eq:pp-micro-loss}
\mathcal{L}_s = \lambda_{\text{st}}\,\mathcal{L}^{\text{state}}_s
              + \lambda_{\text{gate}}\,\mathcal{L}^{\text{gate}}_s
              + \lambda_{\text{cap}}\,\mathcal{L}^{\text{cap}}_s ,
\end{equation}
with the following terms:
\begin{itemize}
  \item $\mathcal{L}^{\text{state}}_s$ is the mean squared error between
        predicted and true occupancy of the acting species. For the
        predator movement stage it is the sum of the MSEs of all three
        channels (predator position, prey removed by predation, and
        hunger);
  \item $\mathcal{L}^{\text{gate}}_s$ is a binary cross-entropy between
        the predicted probability of leaving a cell and the label
        $\mathbb{1}[c^{(s-1)}_{i,a}>\tfrac12 \wedge c^{(s)}_{i,a}<\tfrac12]$,
        restricted to occupied cells. Since the move gate is fixed
        (Section~\ref{sec:predprey-architecture}), this term does not
        contribute gradients in the reported experiments;
  \item $\mathcal{L}^{\text{cap}}_s = \frac1N\sum_i \operatorname{ReLU}(c'_{i,a}-1)^2$
        penalizes violations of the exclusion constraint.
\end{itemize}
The training objective averages $\mathcal{L}_s$ over all five stages and
over mini-batches of $(r,t)$ pairs. Destinations are sampled with the relaxed (soft)
Gumbel-softmax.

\subsection{Macro-Level Training}
\label{sec:predprey-macro-training}

Following micro-level pretraining, the model is trained end-to-end
through autonomous multi-step rollouts and supervised only with aggregate
quantities from \ABMt{}. Each training trajectory is
split into non-overlapping windows of at most $H$ steps. The final window
can be shorter. Starting from the true state
$\vx_t$ at the beginning of each window, the model is rolled forward,
$\hat{\vx}_{t+h} = F_\Theta(\hat{\vx}_{t+h-1})$, without
any further access to micro states. Let
$\vy_t = \big(N_u(\vx_t), N_v(\vx_t)\big)$ denote the population counts,
where $N_u$ and $N_v$ are the total prey and predator mass, and
$\vy^{\mathrm{ev}}_t$ the per-step event counts read off the sub-step
snapshots,
\begin{equation}
  \begin{aligned}
    y^{\text{prey-birth}}_t &= N_u(\vx^{(2)}_t)-N_u(\vx^{(1)}_t), &
    y^{\text{prey-eaten}}_t &= N_u(\vx^{(2)}_t)-N_u(\vx^{(3)}_t),\\
    y^{\text{starv}}_t &= N_v(\vx^{(3)}_t)-N_v(\vx^{(4)}_t), &
    y^{\text{pred-birth}}_t &= N_v(\vx^{(5)}_t)-N_v(\vx^{(4)}_t).
  \end{aligned}
\end{equation}
The macro loss for a window of actual length $H_w\le H$ is
\begin{equation}
  \label{eq:pp-macro-loss}
  \mathcal{L}_{\text{macro}} =
  \operatorname{MSE}\big(\{\hat{\vy}_{t+h}\}_{h=0}^{H_w},\,
                         \{\vy_{t+h}\}_{h=0}^{H_w}\big)
  + \lambda_{\text{ev}}\,
  \operatorname{MSE}\big(\{\hat{\vy}^{\mathrm{ev}}_{t+h}\}_{h=0}^{H_w-1},\,
                         \{\vy^{\mathrm{ev}}_{t+h}\}_{h=0}^{H_w-1}\big),
\end{equation}
where the event term uses the number of prey eaten and of predator
births (the latter is always zero here, since $p_{\text{pred}}=0$). The number of prey eaten depends directly on the predators'
destination choices. It is therefore a much more informative signal for
the hunting policy than net population counts, which many different
micro-behaviors can reproduce. Gradients propagate through the whole
rollout, including all fixed stages, back to $\rho$ and the predator
encoder. Parameters are updated once per window, with stochastic
Gumbel-softmax rollouts.

Two macro-training strategies are compared (Section~\ref{sec:setup}):
\MtwoM{} initializes the surrogate with the weights obtained during
micro-level pretraining and fine-tunes them on the macro-level
objective, while Macro-only starts from freshly initialized parameters
(Xavier-uniform weight matrices and zero biases). Macro-only sees the
\ABMt{} state at the beginning of each rollout window, but never
cell-level supervision of the predators' moves. Pre-trained is the
pretrained network evaluated zero-shot on \ABMt{}. Their optimization
settings are reported in Section~\ref{sec:predprey-parameters}.

\subsection{Metrics}
\label{sec:predprey-evaluation}

\emph{Micro.} The direction Brier score evaluates predicted direction probabilities against logged predator moves. Hunting KL measures agreement with a reference derived from \ABMt{} hunting scores on eligible moves with prey within the source-centered sensing radius (Appendix~\ref{sec:metrics-predprey}).

\noindent\emph{Macro.} Mean absolute error (MAE) for prey count and for the number of prey eaten per step (Appendix~\ref{sec:metrics-macro-mae}).
For both MAEs, the model starts from the observed
\ABMt{} state at each test step and predicts one step ahead.

\subsection{Results}
\label{sec:predprey-results}

Table~\ref{tab:predatorprey_all_metrics} summarizes performance on the held-out target runs, and Figure~\ref{fig:predprey_results} shows how it varies across seeds.

\par\smallskip\noindent
\begin{minipage}{\linewidth}
\centering
\captionsetup{type=figure}
\begin{subfigure}[t]{0.235\linewidth}
  \centering
  \includegraphics[width=\linewidth]{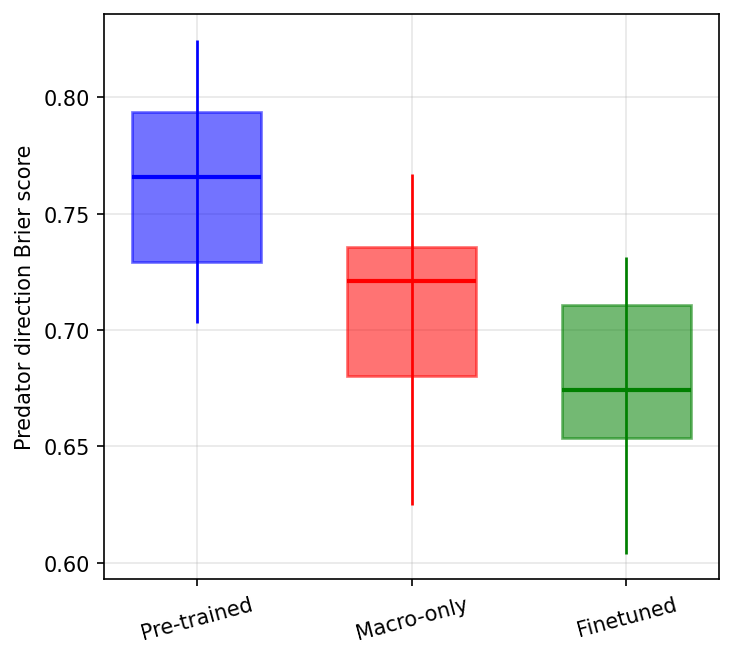}
  \caption{}
  \label{fig:predprey_direction_brier}
\end{subfigure}
\hfill
\begin{subfigure}[t]{0.235\linewidth}
  \centering
  \includegraphics[width=\linewidth]{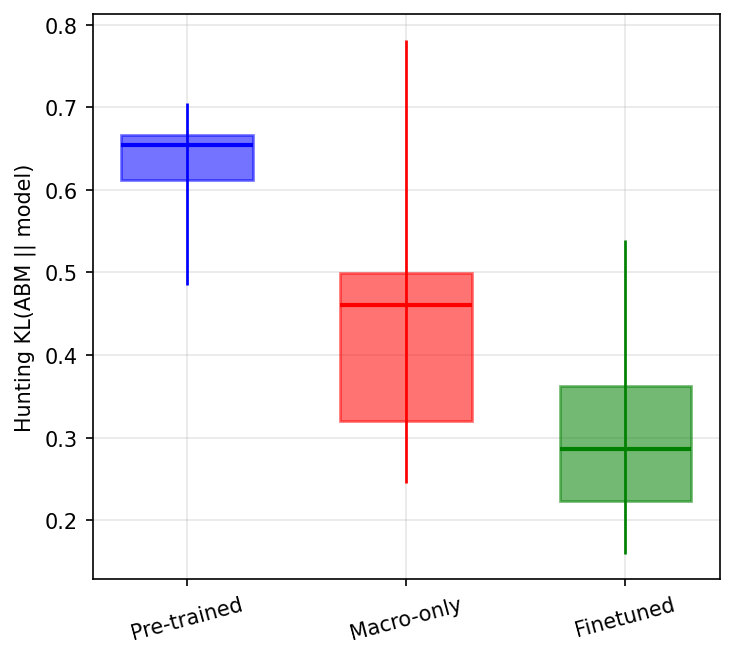}
  \caption{}
  \label{fig:predprey_hunting_kl}
\end{subfigure}
\hfill
\begin{subfigure}[t]{0.235\linewidth}
  \centering
  \includegraphics[width=\linewidth]{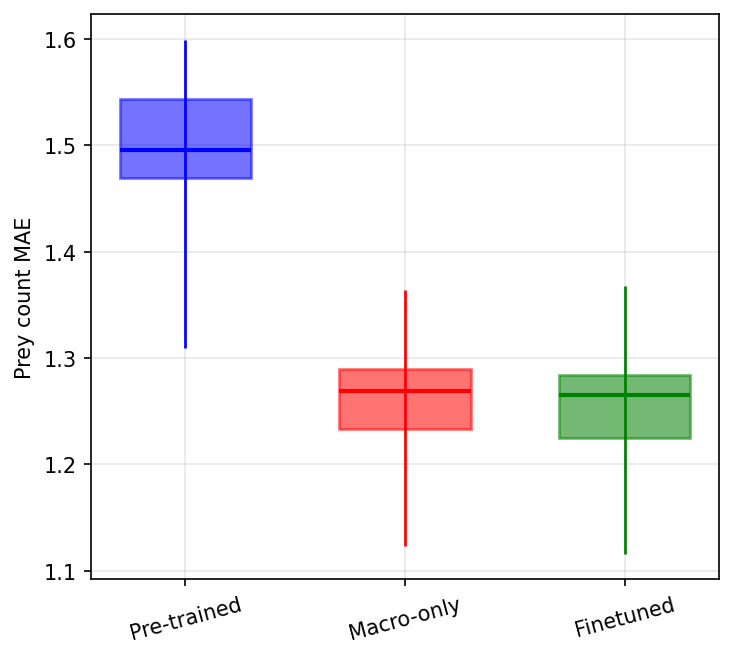}
  \caption{}
  \label{fig:predprey_prey_count_mae}
\end{subfigure}
\hfill
\begin{subfigure}[t]{0.235\linewidth}
  \centering
  \includegraphics[width=\linewidth]{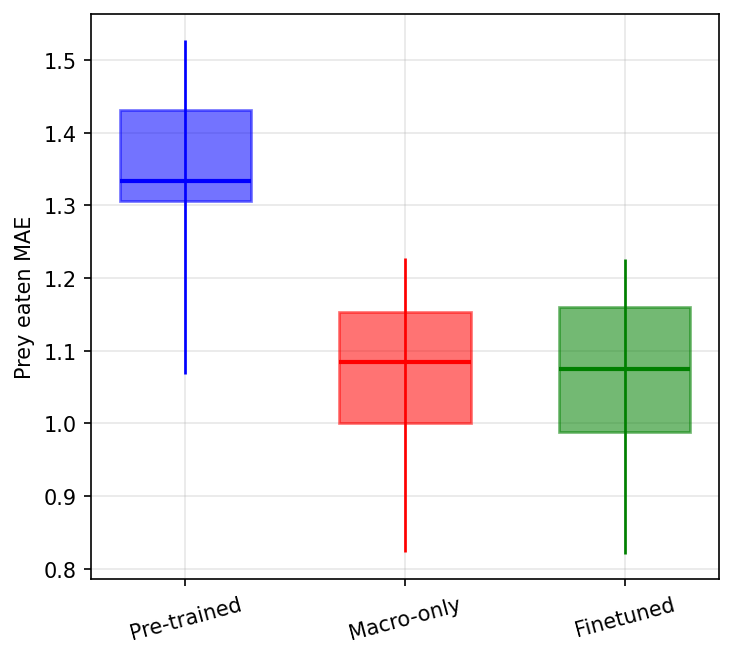}
  \caption{}
  \label{fig:predprey_prey_eaten_mae}
\end{subfigure}
\caption{Predator--prey results across $15$ seeds on held-out \ABMt{} runs.
(a) Direction Brier score, (b) hunting KL, (c) prey count MAE, and
(d) prey eaten MAE. \MtwoM{} is labeled Finetuned. Lower is better.}
\label{fig:predprey_results}
\end{minipage}
\par\smallskip

\MtwoM{} has the lowest mean direction Brier score and hunting KL, followed by Macro-only and Pre-trained.
Macro-only and \MtwoM{} have similar prey-count and prey-eaten MAEs and both improve on Pre-trained.
The benefit of micro pretraining is clearest in the predators' choice of where to move.

\FloatBarrier

\clearpage
\section{Metrics}
\label{app:metrics}

This appendix defines the metrics used in the simulated experiments. Unless stated otherwise, we compute each metric per seed and report the mean $\pm$ standard deviation across seeds. The box plots show the median, the interquartile range, and the minimum and maximum across seeds. Appendix~\ref{sec:real-evaluation} defines the measures used on real stock data.

\subsection{Micro-level classification metrics}
\label{sec:metrics-classification}

At the micro level, we compare predicted and reference actions on held-out states:
move/stay for Schelling and sell/hold/buy for Chiarella. The target is
\ABMt{} in the main experiments and \ABMm{} in the Chiarella pretraining
diagnostics. Predator--prey uses the metrics in
Appendix~\ref{sec:metrics-predprey}. Let $a_i$ and $\hat a_i$ be the
reference and predicted action for observation $i$, respectively. For each
action $c$, the one-vs-rest confusion counts are true positives
$\mathrm{TP}_c$, false positives $\mathrm{FP}_c$, false negatives
$\mathrm{FN}_c$, and true negatives $\mathrm{TN}_c$.
\begin{align}
\text{Accuracy} &= \frac{1}{N}\sum_{i=1}^N \mathbb{1}[\hat a_i = a_i],
& \text{Accuracy}_c &= \frac{\mathrm{TP}_c+\mathrm{TN}_c}{N}, \\
\text{Recall}_c &= \frac{\mathrm{TP}_c}{\mathrm{TP}_c+\mathrm{FN}_c},
& \text{TNR}_c &= \frac{\mathrm{TN}_c}{\mathrm{TN}_c+\mathrm{FP}_c}, \\
\text{Precision}_c &= \frac{\mathrm{TP}_c}{\mathrm{TP}_c+\mathrm{FP}_c},
& \text{F1}_c &= \frac{2\,\text{Precision}_c\,\text{Recall}_c}
                        {\text{Precision}_c+\text{Recall}_c}.
\end{align}
TNR is the true-negative rate (specificity). When the denominator of
precision, recall, TNR, or F1 is zero, the corresponding value is set to
zero. Macro-averaged recall and F1 give equal weight to all $K$ actions,
e.g.\ $\text{F1}=K^{-1}\sum_c\text{F1}_c$. In Schelling, we report
macro-averaged recall as balanced accuracy. With move as the positive
class, the TNR is the recall of the stay class
(Appendix~\ref{sec:schelling-metrics}).

For the fundamentalist and chartist blocks in Chiarella, the policies
receive the logged states and predicted actions are sampled from their
probabilities. The tables report macro-averaged recall, TNR, and F1,
while per-action panels use the one-vs-rest definitions above. The
multiclass Matthews correlation coefficient (MCC) uses the full
confusion matrix. With $N$ observations, $C$ correct predictions, and
true and predicted class counts $t_k$ and $p_k$, it is
\[
\mathrm{MCC} =
\frac{NC-\sum_k t_k p_k}{\sqrt{(N^2-\sum_k t_k^2)(N^2-\sum_k p_k^2)}}.
\]
We set MCC to zero when its denominator vanishes. The binary form used
for Schelling is given in Appendix~\ref{sec:schelling-bss-mcc}.

The Chiarella joint classification block uses actions from autonomous
rollouts. For each test step and each trader type, we take the most
frequent action among its traders in the rollout and in the target.
Each (fundamentalist, chartist) pair defines one of nine joint classes.
Accuracy is the fraction of steps with the correct pair, and F1, recall,
and TNR are macro-averaged over the nine classes.

The \emph{Brier score} measures the accuracy of the predicted class-probability vector $\hat{\vp}_i \in \Delta^{K-1}$ against the one-hot encoding $\ve_{a_i}$ of the true action $a_i$:
\begin{equation}
\text{Brier} = \frac{1}{N}\sum_{i=1}^N \lVert \hat{\vp}_i - \ve_{a_i} \rVert_2^2 .
\end{equation}
For action $c$, the one-vs-rest Brier score averages $(\hat p_{ic}-\mathbb{1}[a_i=c])^2$ over observations. Summing these scores over actions yields the multiclass score. For the binary Schelling problem we report $\text{Brier}=\frac{1}{N}\sum_{i=1}^N (\hat p_i - a_i)^2$, with $\hat p_i = P(\mathrm{move})$ and $a_i\in\{0,1\}$, which is half the value given by the $K$-class formula above.
The \emph{Brier skill score} compares the model with a predictor that
always outputs the empirical action frequencies $f_a$ for the same
evaluation set, computed per seed and per trader type or agent group
when applicable. It is $\mathrm{BSS}=1-\mathrm{Brier}/\mathrm{Brier}_{\mathrm{ref}}$,
with $\mathrm{Brier}_{\mathrm{ref}}=1-\sum_a f_a^2$ for the multiclass
score. The binary Schelling form is given in
Appendix~\ref{sec:schelling-bss-mcc}. Positive BSS means that the model
improves on the constant predictor. BSS is undefined when the reference
Brier score is zero. Higher is better for accuracy, recall, TNR, F1,
MCC, and BSS. Lower is better for the Brier score.

\paragraph{Jensen--Shannon divergence.}
For each trader type in the Chiarella pretraining diagnostics
(Table~\ref{tab:chiarella_abm1_results_experiment_test}), let $p$ be the
mean predicted action-probability vector over the held-out \ABMm{}
observations, and let $q$ be their empirical action frequencies. With
$m=(p+q)/2$, the Jensen--Shannon divergence is
\[
\mathrm{JSD}(p,q) = \tfrac12\mathrm{KL}(p\,\|\,m)
                  + \tfrac12\mathrm{KL}(q\,\|\,m),\qquad
\mathrm{KL}(p\,\|\,m)=\sum_{a:p_a>0} p_a\log\frac{p_a}{m_a}.
\]
We use natural logarithms. Lower values indicate closer agreement
between the action frequencies.

\subsection{Macro-quantity mean absolute error}
\label{sec:metrics-macro-mae}

At the macro level we compare an aggregate $y_i$ predicted by the model
with its observed counterpart $y_i^\star$. Within each seed, the
index $i$ runs over the $M$ evaluation pairs across test trajectories
and steps:
\[
\mathrm{MAE} = \frac{1}{M}\sum_{i=1}^M |y_i-y_i^\star|.
\]
Lower is better throughout. For Chiarella, whose macro quantities differ by orders of magnitude, the target-market tables report relative MAE in percent. For each seed we compute
\begin{equation}
\mathrm{MAE}_{\%} = 100\,\frac{\sum_{i=1}^{M}|y_i-y_i^\star|}{\sum_{i=1}^{M}|y_i^\star|}.
\end{equation}
The main Chiarella figure also uses this normalization, with rollouts restarted at the test boundary (Figure~\ref{fig:main_chiarella_results}). The Chiarella pretraining table reports absolute price MAE on one held-out reference trajectory per seed, initialized at the start of its test segment. For Schelling, $y_t$ is the fraction of agents that move at step $t$ (\emph{move rate}), reported overall and per agent group. For each test step in Schelling, we average the predicted move probabilities of agents on the observed lattice. In predator--prey we advance the relaxed model deterministically by one step from each observed lattice. Prey count is the total prey mass after the step and is compared with the count at the next recorded time. Prey eaten is the drop in prey mass during the predator-movement substep, compared with the observed count of prey eaten in that substep. For Chiarella, the macro quantities are:
\begin{itemize}
    \item \emph{Price} and \emph{price loss}: \emph{price MAE} is computed on the simulated price level $p_t$, whereas \emph{price loss} is the price term of the macro training loss in~\eqref{eq:chiarella_macro_loss}, an MSE on the log-price $\log p_t$. The price loss is computed on the rollout driven by the soft action probabilities, without Gumbel--softmax sampling, as during training, whereas all Chiarella MAEs are computed on the rollout driven by sampled actions (Appendix~\ref{sec:chiarella-macro-training}).
    \item \emph{Return}: the log-return $r_t = \log p_t - \log p_{t-1}$.
    \item \emph{Volatility} is the rolling population standard deviation of the last $W_v=10$ log-returns.
    \item \emph{Mispricing}: the gap $F_t - p_{t+1}$ between the fundamental value $F_t$ and the simulated post-impact price $p_{t+1}$ (Appendix~\ref{sec:chiarella-data}). Since $F_t$ is exogenous and identical in the simulated and target trajectories, the absolute mispricing error coincides, up to a one-step shift in time, with the absolute price error, $|(F_t-\hat p_{t+1})-(F_t-p_{t+1})|=|p_{t+1}-\hat p_{t+1}|$; the relative MAEs differ only through the normalization, which for the mispricing is the small gap $|F_t-p_{t+1}|$ rather than the price level, so the relative mispricing MAE is much larger than the relative price MAE.
    \item \emph{Aggregate signed demand} $D_t = \sum_{i=1}^{N} o_{i,t}$, the net order flow across all traders, where $o_{i,t}>0$ ($o_{i,t}<0$) denotes a buy (sell) order submitted by trader $i$ at time $t$. Positive (negative) values indicate net buying (selling) pressure, and the quantity can be zero even under heavy trading if buy and sell orders cancel out. It directly determines the price change through the market-impact rule, so its relative MAE coincides with that of the return,
    \begin{equation}
        \log p_{t+1} = \log p_t + \lambda\,\frac{D_t}{N}.
    \end{equation}
    \item \emph{Total trading volume} $V_t = \sum_{i=1}^{N} \lvert o_{i,t} \rvert$, the overall amount of trading activity irrespective of direction. Unlike aggregate signed demand, $V_t$ is always non-negative and buy and sell orders do not cancel: it measures trading intensity rather than net direction. For instance, five traders submitting unit buy orders and five submitting unit sell orders give $D_t = 5-5 = 0$ but $V_t = 5+5 = 10$, so the market can exhibit substantial activity while having zero price impact from the net order flow. In the differentiable simulator these are expressed as $D_t = o_t^{\mathrm{buy}} - o_t^{\mathrm{sell}}$ and $V_t = o_t^{\mathrm{buy}} + o_t^{\mathrm{sell}}$, with $o_t^{\mathrm{buy}}$ and $o_t^{\mathrm{sell}}$ the total expected buy and sell orders.
\end{itemize}

\subsection{Degree of misspecification}
\label{sec:metrics-misspecification}

The degree of misspecification $d_\pi(\pi_{\mathrm{pre}},\pi^\star)$ of~\eqref{eq:misspecification} is built on the \emph{total-variation} (TV) distance. For two distributions $p$ and $q$ over the same finite action set $\mathcal{A}$,
\begin{equation}
\mathrm{TV}(p,q)=\frac12\sum_{a\in\mathcal{A}}\lvert p(a)-q(a)\rvert=\max_{B\subseteq\mathcal{A}}\lvert p(B)-q(B)\rvert ,
\end{equation}
i.e.\ the largest difference between the probabilities that $p$ and $q$ assign to the same set of actions. It takes values in $[0,1]$: it is $0$ when the two distributions coincide and $1$ when they put their mass on disjoint actions. For example, if in some state the target rule moves with probability $0.8$ and the pretraining rule with probability $0.5$, then $\mathrm{TV}=\tfrac12(\lvert0.8-0.5\rvert+\lvert0.2-0.5\rvert)=0.3$. The degree of misspecification averages this per-state distance over the states visited by the target ABM. When both rules are deterministic, each $\pi(\cdot\mid \vs)$ puts all its mass on one action, so the TV is $1$ if the two rules choose different actions and $0$ otherwise, and $d_\pi$ reduces to the fraction of decisions on which the two rules disagree. For Schelling we use this rule disagreement as an estimate of $d_\pi$; because of sequential updates it is an approximation of the snapshot-conditional distance, as discussed in Appendix~\ref{sec:schelling-ablation}. Lower values indicate closer agreement between the pretraining and target rules.

\subsection{Schelling: metrics and evaluation protocol}
\label{sec:schelling-metrics}

This subsection specializes the general definitions of
Appendices~\ref{sec:metrics-classification} and~\ref{sec:metrics-macro-mae} to the binary move/stay problem of Schelling
(Appendix~\ref{app:schelling}), and states exactly how the values reported in
Tables~\ref{tab:schelling_summary_main} and~\ref{tab:Sh_all_metrics} are computed.

\paragraph{Evaluation protocol.}
All micro-level metrics are one-step, teacher-forced predictions on the
true trajectories of the \ABMt{}, not on an autonomous rollout: at
every step $t$ of a test trajectory, the model receives the true state
$\vx_t$, and its predicted move probability for each occupied cell is
compared with the inferred move label.

\paragraph{Notation.}
For every occupied cell $i$ at step $t$, let $a_{i,t}\in\{0,1\}$ be the
move label inferred from the snapshots. We set $a_{i,t}=1$ if the cell
is vacant or occupied by a different group at step $t+1$, and $a_{i,t}=0$
otherwise. A move whose source cell is refilled by an agent of the same
group within the step is labeled as a stay
(Appendix~\ref{sec:schelling-observables}). Let
$p_{i,t}=\hat{P}(\text{move}\mid \vx_t)$ be the move probability predicted
by the model, and $\hat{a}_{i,t}=\mathbb{1}[p_{i,t}\geq 0.5]$ the
corresponding predicted action. For each seed, counts are summed over
all agents, all steps, and all test simulations, giving the confusion
matrix
\begin{center}
\begin{tabular}{lcc}
\toprule
 & $\hat{a}=1$ (predicted move) & $\hat{a}=0$ (predicted stay) \\
\midrule
$a=1$ (moved)  & $\mathrm{TP}$ & $\mathrm{FN}$ \\
$a=0$ (stayed) & $\mathrm{FP}$ & $\mathrm{TN}$ \\
\bottomrule
\end{tabular}
\end{center}
with $N=\mathrm{TP}+\mathrm{FP}+\mathrm{FN}+\mathrm{TN}$.

\paragraph{Classification metrics.}
\emph{Accuracy} is the fraction of correctly classified agents,
\[
\mathrm{Acc}=\frac{\mathrm{TP}+\mathrm{TN}}{N}.
\]
It is not class-averaged and is therefore dominated by the stayers, who
are the large majority of the agents at most steps. The \emph{TNR}
(true negative rate, or specificity) is the fraction of stayers that the
model predicts as stayers, i.e.\ the recall of the stay class, and the
TPR is the corresponding recall of the move class:
\[
\mathrm{TPR}=\frac{\mathrm{TP}}{\mathrm{TP}+\mathrm{FN}},
\qquad
\mathrm{TNR}=\frac{\mathrm{TN}}{\mathrm{TN}+\mathrm{FP}}.
\]
The \emph{balanced accuracy} is the mean of the two per-class recalls,
\[
\mathrm{BalAcc}=\frac{\mathrm{TPR}+\mathrm{TNR}}{2},
\]
and coincides with the macro-averaged recall of
Appendix~\ref{sec:metrics-classification}. \emph{F1} denotes the macro-averaged F1
score over the move and stay classes. For each class we compute
precision, recall, and F1,
\[
P_{\mathrm{move}}=\frac{\mathrm{TP}}{\mathrm{TP}+\mathrm{FP}},\quad
R_{\mathrm{move}}=\frac{\mathrm{TP}}{\mathrm{TP}+\mathrm{FN}},\quad
F1_{\mathrm{move}}=\frac{2\,P_{\mathrm{move}}\,R_{\mathrm{move}}}{P_{\mathrm{move}}+R_{\mathrm{move}}},
\]
\[
P_{\mathrm{stay}}=\frac{\mathrm{TN}}{\mathrm{TN}+\mathrm{FN}},\quad
R_{\mathrm{stay}}=\frac{\mathrm{TN}}{\mathrm{TN}+\mathrm{FP}},\quad
F1_{\mathrm{stay}}=\frac{2\,P_{\mathrm{stay}}\,R_{\mathrm{stay}}}{P_{\mathrm{stay}}+R_{\mathrm{stay}}},
\]
and average the two:
\[
\mathrm{F1}=\frac{F1_{\mathrm{move}}+F1_{\mathrm{stay}}}{2}.
\]
Whenever a denominator is zero, the corresponding F1 is set to $0$, as
in \texttt{scikit-learn}. In a binary problem the micro-averaged F1,
which pools the counts of both classes, coincides with the accuracy and
therefore adds no information. The macro average instead gives equal
weight to movers and stayers, which matters here because movers are a
small minority: a policy that predicts \emph{stay} for every agent
attains a high accuracy and TNR, but a balanced accuracy of $0.5$ and an
F1 below $0.5$.

\paragraph{Brier score.}
The Brier score evaluates the predicted probabilities rather than the
thresholded actions,
\[
\mathrm{Brier}=\frac{1}{N}\sum_{t}\sum_{i}\left(p_{i,t}-a_{i,t}\right)^2,
\]
and is lower for models that are both discriminative and well calibrated.

\paragraph{Brier skill score and MCC.}
\label{sec:schelling-bss-mcc}
Raw Brier scores and F1 values depend on the move rate of the target
ABM, which differs across grid sizes, agent groups, and, in the
misspecification study (Figure~\ref{fig:misspecification_gain} and
Appendix~\ref{sec:schelling-ablation}), across target configurations,
so they are not comparable across these settings. We therefore also
report two metrics that account for class imbalance. Both are reported in the misspecification study
(Figure~\ref{fig:misspecification_gain} and
Table~\ref{tab:schelling_ablation_all_metrics}); the BSS is also reported
for the main experiments, in Figure~\ref{fig:main_schelling_results} and
Table~\ref{tab:schelling_summary_main}.

The \emph{Brier skill score} (BSS) compares the Brier score of the model
with that of a trivial predictor that ignores the state and assigns to
every agent the average move rate
\[
m=\frac{1}{N}\sum_{t}\sum_{i} a_{i,t}=\frac{\mathrm{TP}+\mathrm{FN}}{N}.
\]
Since $a_{i,t}\in\{0,1\}$, the Brier score of this predictor is
\[
\mathrm{Brier}_{\mathrm{ref}}
=\frac{1}{N}\sum_{t}\sum_{i}\left(m-a_{i,t}\right)^2
= m(1-m)^2+(1-m)\,m^2
= m(1-m),
\]
and the skill score is
\[
\mathrm{BSS}=1-\frac{\mathrm{Brier}_{\mathrm{model}}}{m(1-m)} .
\]
$\mathrm{BSS}=1$ for a perfect model, $\mathrm{BSS}=0$ for a model that
is no better than the trivial predictor, and $\mathrm{BSS}<0$ for a
model that is worse than it, e.g.\ a pretrained policy that is confidently wrong. The BSS is
unbounded below.

The \emph{Matthews correlation coefficient} (MCC) is the Pearson
correlation between the predicted and the true binary actions,
\[
\mathrm{MCC}=\frac{\mathrm{TP}\cdot\mathrm{TN}-\mathrm{FP}\cdot\mathrm{FN}}
{\sqrt{(\mathrm{TP}+\mathrm{FP})(\mathrm{TP}+\mathrm{FN})(\mathrm{TN}+\mathrm{FP})(\mathrm{TN}+\mathrm{FN})}} .
\]
It ranges from $-1$ to $1$: $\mathrm{MCC}=1$ for perfect predictions,
$\mathrm{MCC}=0$ for a random predictor or one that always predicts the
same action, and $\mathrm{MCC}=-1$ for predictions that are always
wrong. If a factor of the denominator is zero, which happens when the
model predicts a single action for every agent, the MCC is set to $0$,
as in \texttt{scikit-learn}. This expression is the binary form of the multiclass MCC in
Appendix~\ref{sec:metrics-classification}. Unlike accuracy and TNR, the MCC is high only if the
model predicts both movers and stayers correctly. Higher is better for
both the BSS and the MCC.

\paragraph{Move-rate MAE.}
The move-rate MAE follows Appendix~\ref{sec:metrics-macro-mae}. It is
evaluated with the same teacher-forced protocol: at every step the
predicted move rate is the mean predicted move probability
$p_{i,t}$ across agents given the true state $\vx_t$, and it is compared
with the fraction of occupied source cells labeled as moves between
$\vx_t$ and $\vx_{t+1}$.

\paragraph{Per-group metrics and aggregation over seeds.}
The per-group metrics apply the same formulas to observations of agents
in group $g$. Each seed pools the corresponding observations across
test simulations for the micro metrics and averages the per-step
absolute errors for the move-rate MAE. Tables~\ref{tab:schelling_summary_main}
and~\ref{tab:Sh_all_metrics} report the mean and population standard
deviation over $15$ seeds per grid size. The ablation table averages
over $15$ target configurations, each evaluated with one seed.

\subsection{Predator--prey micro-level metrics}
\label{sec:metrics-predprey}

For both metrics, the model receives the true lattice
snapshot at the start of the predator-movement substep. We exclude
logged moves into cells occupied by a predator in that snapshot. The model outputs a softmax distribution over in-bounds, predator-free Moore neighbors, with zero probability for unavailable directions.
\begin{itemize}
    \item \emph{Direction Brier score.} For each eligible move $i$, let $\pi_{ik}$ be the predicted probability of moving in direction $k$ and $d_i$ the logged direction. We average the multiclass Brier score over the $N$ eligible moves in each seed,
    \begin{equation}
    \mathrm{Brier}_{\mathrm{dir}} = \frac{1}{N}\sum_{i=1}^{N}\sum_{k=1}^{8}
    \bigl(\pi_{ik} - \mathbf{1}[k=d_i]\bigr)^2 .
    \end{equation}
    The indicator $\mathbf{1}[k=d_i]$ is $1$ for the logged direction $k=d_i$
    and $0$ for every other direction.
    Lower is better. The score includes random-walk moves and excludes stays.
    \item \emph{Hunting KL.} We average
    $\mathrm{KL}(q\,\|\,\pi)$ over eligible moves, where $\pi$ is the
    model's destination distribution on the pre-movement snapshot.
    Eligibility also requires
    at least one prey within Chebyshev distance $R$ of the predator's
    source cell, excluding that cell. To form the reference $q$, we
    compute $S(j)$ from Eq.~\eqref{eq:pp-score} for each predator-free
    neighbor $j$. If any of these neighbors contain prey, we set the
    scores of the other neighbors to zero. We normalize the resulting
    scores to obtain $q$, using a uniform reference over all predator-free
    neighbors if their total score is zero. The model probabilities retain
    their mass over all predator-free neighbors, including cells assigned
    zero reference mass. For a move, the reported divergence is
    \[
    \mathrm{KL}(q\,\|\,\pi)=\sum_{j:q_j>0} q_j
      \log\frac{q_j}{\max(\pi_j,10^{-8})}.
    \]
    The simulator samples
    uniformly among the candidates with maximal score
    (Appendix~\ref{sec:predprey-abm2}). For illustration, consider three
    candidate destinations with scores $(6,3,1)$ after applying the
    capture restriction. Normalizing by $6+3+1=10$ gives
    $q=(0.6,0.3,0.1)$. The simulator selects the first candidate with
    probability $1$. Lower is better.
\end{itemize}

\section{Computational Resources}

All experiments used the workstation and software environment listed in Table~\ref{tab:hardware}.

\begin{table}[h]
\centering
\begin{tabular}{ll}
\hline
\textbf{Component} & \textbf{Specification} \\
\hline
CPU & AMD Ryzen Threadripper PRO 5995WX \\
Cores / Threads & 64 / 128 \\
Maximum Boost Frequency & 4.5~GHz \\
GPU & NVIDIA GeForce RTX 3080 \\
GPU Memory & 10~GB VRAM \\
System Memory & 256~GB RAM \\
CUDA Version & 13.0 \\
NVIDIA Driver & 580.173.02 \\
\hline
\end{tabular}
\caption{Computational resources used for model training and inference.}
\label{tab:hardware}
\end{table}

\end{document}